\pdfoutput=1
\documentclass[11pt]{article}

\usepackage[utf8]{inputenc}
\usepackage[T1]{fontenc}
\usepackage{newtxtext}
\usepackage[varbb]{newtxmath}
\usepackage[letterpaper,margin=1in]{geometry}
\usepackage{amsmath}

\usepackage{amssymb}

\usepackage{amsthm}
\usepackage{graphicx}
\usepackage{xcolor}
\usepackage[breaklinks=true,colorlinks=true,linkcolor=blue!55!black,citecolor=green!45!black,urlcolor=blue!55!black,bookmarksnumbered=true,bookmarksopen=true,bookmarksopenlevel=1]{hyperref}
\usepackage{xurl}
\usepackage{booktabs}
\usepackage[numbers,sort&compress]{natbib}
\usepackage{caption}
\usepackage{float}
\usepackage[section]{placeins}
\usepackage{enumitem}
\usepackage{microtype}
\usepackage{array}
\usepackage{tabularx}
\usepackage{longtable}
\usepackage{xspace}
\usepackage{multicol}
\usepackage[titles]{tocloft}

\newcolumntype{Y}{>{\raggedright\arraybackslash}X}
\newcolumntype{L}[1]{>{\raggedright\arraybackslash}p{#1}}
\newtheorem{proposition}{Proposition}

\newtheorem{definition}{Definition}
\newtheorem{assumption}{Assumption}
\theoremstyle{remark}

\setlist{itemsep=2pt,topsep=3pt,parsep=0pt}

\newcommand{\Dlab}{\textsf{D}\xspace}   
\newcommand{\Alab}{\textsf{A}\xspace}   
\newcommand{\Clab}{\textsf{C}\xspace}   
\newcommand{\Slab}{\textsf{S}\xspace}   
\newcommand{\Mlab}{\textsf{M}\xspace}   
\newcommand{\Ilab}{\textsf{I}\xspace}   
\newcommand{\Hlab}{\textsf{H}\xspace}   
\newcommand{\Rlab}{\textsf{R}\xspace}   
\newcommand{\ab}{\textsuperscript{a}}

\DeclareMathOperator{\E}{\mathbb{E}}

\newcommand{\Prob}{\mathbb{P}}

\hypersetup{pdftitle={Human Understanding at Machine Speed: A Decision Model of Research Comprehension, with Conditional Bounds and Simulations},
            pdfauthor={George Koomullil},
            pdfkeywords={research comprehension, reader modeling, adaptive teaching, decision under uncertainty, knowledge tracing, formal verification, delayed transfer, human-AI interaction}}

\renewcommand{\cftsecfont}{\normalfont\bfseries}
\renewcommand{\cftsecpagefont}{\normalfont\bfseries}

\renewcommand{\cftsecleader}{\hfill}

\renewcommand{\cftdotsep}{2.2}
\cftsetpnumwidth{2.0em}
\cftsetrmarg{2.6em plus 1fil}
\newcommand{\tocgroup}[1]{\par\addvspace{10pt}{\normalfont\bfseries #1}\par\nobreak\vspace{1pt}}
\newcommand{\tocappendixstyle}{\renewcommand{\cftsecfont}{\normalfont}\renewcommand{\cftsecpagefont}{\normalfont}\renewcommand{\cftsecleader}{\cftdotfill{\cftdotsep}}\setlength{\cftbeforesecskip}{0.5pt}}

\begin{document}
\begin{center}
{\LARGE\bfseries Human Understanding at Machine Speed:\\[4pt]
A Decision Model of Research Comprehension,\\[4pt]
with Conditional Bounds and Simulations\par}
\vspace{14pt}
{\large George Koomullil}\\[3pt]
{\normalsize\href{mailto:george@ascendr.ai}{\texttt{george@ascendr.ai}}}\\[3pt]
{\normalsize Ascendr, PBC}
\end{center}
\vspace{6pt}

\begin{center}\textbf{Abstract}\end{center}
\begin{quote}\small
Research now arrives in greater volume and larger pieces, some produced and checked by machines, and understanding has not been shown to keep pace. We ask what limits a researcher's understanding of a research article, and study one part by computation: how much a short assessment of a reader can save when the system's model of that reader is wrong. We pose comprehension as a decision problem under uncertainty about what a reader knows, with the outcome fixed first: the active time needed to reach a stated quality, unaided, at a delay, on changed problems. Thirteen elementary propositions give conditional bounds. On eight published proof graphs with simulated readers, a system asks ten questions, then teaches or skips each unit. When its model of readers fits, it has about 70 percent of the saving of a tutor who knows the reader's state, 15 points of it from the prior alone. With readers of another kind, whom the model does not fit, it has about 15 percent. Choosing questions by expected saving and by reduction of uncertainty gives similar mean plan times. On small graphs solved exactly, with readers held fixed, a wrong model costs more than looking one step ahead. A scalar reader model trails the graph model at ten questions in every case and catches up with more questions when the graph or state model is wrong. A mixture is the most even in the cases tested. In a time model with assumed constants, five levers give a 2.23-fold paper throughput and a 1.46-fold index of new units retained if returns cost 0.04 of a reading. At the 0.13 we propose the figures are 1.81 and 1.18, and returns then lower throughput while raising the units held. None is an observed human learning gain. We propose a method that keeps unaided, assisted and independent evidence apart, and a protocol to test it with delayed, unaided tasks. The method is not implemented, and we report no experiment with readers.

\end{quote}

\clearpage
\section*{Contents}
\vspace{-4pt}
{\hypersetup{linkcolor=black}\small\setlength{\columnsep}{24pt}\setlength{\parskip}{0pt}%
\begin{multicols*}{2}
\makeatletter\@starttoc{toc}\makeatother
\end{multicols*}}
\clearpage
\section{Introduction}
\label{sec:intro}

Research now arrives in greater volume and in larger pieces than before, some of it produced and checked by machines, and we found nothing that shows understanding has kept pace. We take that as the motivation of this paper. It is a reading of the examples that follow and not a measured comparison of rates. The world published 3.3 million science and engineering articles in 2023~\cite{nsb2025}. Submissions to arXiv doubled between September 2024 and September 2026~\cite{arxiv2026ratelimit}. By one preprint's estimate, most open-access biomedical papers of 2025 show signs of machine-assisted writing~\cite{holzwarth2026}. In November 2026 a proof of the Riemann hypothesis was released as 17.4 million lines of machine-checked Lean, 15.5 million of them code, with a four-page note~\cite{alpoge2026remark,sutherland2026verification,leanfro2026riemann}. In early December 2026 specialists said in public that an argument other mathematicians could understand did not yet exist~\cite{skuse2026riemann,green2026unnatural}. The proof is an extreme case. The ordinary case is the research article, which arrives more often, is denser, and is increasingly written with a machine or by one.

The bottleneck in science has moved twice. AI made results cheap to produce. Formal verification and re-execution are making them cheap to check, wherever a result can be stated formally or run again. What remains is understanding. Others have said so, most directly for mathematics~\cite{tao2026age}. We found no survey of reading that shows a matching rise. In the surveys there are, which predate these tools, a researcher reads a few hundred articles a year and spends about half an hour on each~\cite{king2009}\ab; \cite{tenopir2019}. A summary of any article is now free, and so is a podcast, a mind map, or an explanation at any level. The title of this paper names the problem and not a result. Machines produce at machine speed. Whether human understanding can be brought closer to that pace, and by how much, is an open question, and this paper does not show that it can.

The paper asks what limits a researcher's understanding of a research article, and what could raise it, and it treats the question as one about a system that models its reader. Such a system has to represent what a paper contains and what a reader knows, decide what to ask and what to teach, count the reader's time, and tell what the reader has learned from what its own help has supplied. Each of these is a problem in knowledge representation, in reasoning under uncertainty, or in the use of formal and executable artifacts.

\paragraph{What the paper does.} It makes three claims that can be assessed, and they differ in status.

\begin{enumerate}
\item \emph{A formulation} (Section~\ref{sec:model}). The comprehension of research is posed as a decision problem under uncertainty about what a reader knows. The outcome is fixed first: the active time a reader needs to reach a stated quality, unaided, at a delay, on changed problems. A paper is a graph of units with prerequisites, and a reader is a set of units that the system does not see. Two problems are stated. The diagnostic problem, which question to ask, when to stop asking, and whether to teach or skip each unit, is defined exactly and is implemented. The general problem of choosing among questions, explanations, practice and returns is posed, and its model of learning is left open. The closest precedent is planning of teaching under partial observation of the learner, and Section~\ref{sec:problem} says how the setting differs.
\item \emph{Conditional results and simulations} (Sections~\ref{sec:theory} and~\ref{sec:compute}). Thirteen elementary propositions say how each lever depends on a stated assumption. They are consequences of their assumptions, and their number is no measure of the contribution. The completed computations are a simulated diagnosis with baselines and stress tests, a comparison under unequal costs, an exact reference on small graphs, and scenarios of a time model. The main one asks how much a short assessment of a reader can save when the system's model of that reader is wrong. On eight published dependency graphs of formal proofs, recovering a reader's state exactly needs at least a question for 40 to 79 percent of the units in the worst case, or 40 to 58 percent without one graph in which many units have no link. A short assessment therefore has to aim at decisions and not at the state. In a simulated diagnosis on those graphs, a system asks ten questions and then teaches or skips each unit. When its model of readers fits, it has about 70 percent of the saving of a tutor who knows the reader's state, and 15 points of that come from the prior alone. The figure is computed from mean plan times, and by graph it runs from 21 to 88 percent. With readers of another kind who know as much, whom the model does not fit, the system has about 15 percent, and with no question that model does worse than teaching everything. The two cases differ in their readers as well as in the fit of the model. Choosing questions by expected saving and by the fall in uncertainty gives similar mean plan times, and with unequal costs the first is ahead by at most 0.035 of the time of teaching everything. On small graphs where the best policy can be computed and the readers can be held fixed, a wrong model costs more than looking only one step ahead. A scalar model of the reader, fitted to the same prior, is behind the graph model at ten questions in every case tested. It comes level or passes it from about twenty questions when the system's links are wrong or states are not closed, and only near forty when readers are of another kind. A mixture of the two is the most even in the cases tested. In scenarios of a time model with assumed constants, five levers together give a paper throughput of 2.23 and an index of newly retained units of 1.46 if returns cost 0.04 of a reading. At the 0.13 of the schedule of returns that we propose, the figures are 1.81 and 1.18, and returns then lower the paper throughput from 1.68 to 1.64 and raise the index of units held from 1.68 to 2.11. These are completed, in simulation only, and none is a measured human gain.
\item \emph{A method and a protocol} (Sections~\ref{sec:design} to~\ref{sec:program}). The method keeps three records of evidence apart (before help, with help, and independent checks), ties explanations and tasks to the source, gives every executable check a contract that states its scope, and counts all of the reader's time. The protocol says how to test whether the method improves delayed transfer for the active time spent. Both are proposed and not carried out.
\end{enumerate}

A review of the evidence that bears on the model, from psychology, interfaces, medicine, devices and AI tutoring, is given in brief in Section~\ref{sec:evidence} and in full in Appendices~\ref{sec:limits} to~\ref{sec:ai}. It is supporting material. It gives directions for the model and does not fix its constants.

\paragraph{What the paper does not claim.} It reports no experiment with readers. It does not show that any system works, that the constants of its model describe any reader, or that fitting a paper to a reader beats a good fixed method. We have built no benchmark with validated tasks, and no part of the method beyond the simulated diagnosis has been implemented. The model's numbers are illustrations, and the simulated readers are invented. Section~\ref{sec:program} says which observations would settle each claim.

\paragraph{Conventions.} Every quantitative statement from the literature carries a label for its kind of evidence: \Dlab\ for a description or measurement, \Alab\ for an association or quasi-experiment, \Clab\ for a controlled experiment, and \Slab\ for a synthesis or meta-analysis. Statements of our own are labeled \Mlab\ when they follow from the model, \Ilab\ when they are an inference or calculation made here, \Hlab\ for a hypothesis, and \Rlab\ for a recommendation. A superscript \textsuperscript{a} after a citation marks a statement taken from the abstract or record of a source whose full text was not consulted. Most effect sizes are standardized mean differences in test score. They come from different outcomes, comparison groups and delays, so they show a range and should not be added or ranked against one another, and where a study found no difference we say that none was detected unless it tested for equivalence. Estimates adjusted for selective reporting are given beside published ones where a source provides them. Appendix~\ref{app:sources} describes how sources were found and checked, and what that checking does not guarantee.

\paragraph{How to read the paper.} The completed work is in Sections~\ref{sec:model} to~\ref{sec:compute}: the outcome and the decision problem, the conditional results, and the computations. Section~\ref{sec:caveats} states their limits. Sections~\ref{sec:design} to~\ref{sec:program} are a proposal: a method, what a claim about it would mean, and a protocol for testing it. Section~\ref{sec:problem} gives the problem and the closest prior work, and Section~\ref{sec:evidence} summarizes the evidence in one table. The appendices are of three kinds. Appendices~\ref{app:further} to~\ref{app:code} support the completed work, with further results, proofs, constants, sources and code. Appendices~\ref{sec:brief} to~\ref{sec:ai} review the evidence, and the argument of the paper does not rest on the reviews of biology and of devices. Appendices~\ref{sec:detail} and~\ref{sec:extensions} give detail and extensions. A reader who wants only the contribution can read Sections~\ref{sec:model} to~\ref{sec:compute} and Appendices~\ref{app:further} to~\ref{app:code}.
\section{The problem and the closest prior work}
\label{sec:problem}

\subsection{Production, verification and the reader}
\label{sec:problem-volume}

The world published 3.3 million science and engineering articles in 2023, against 2.2 million in 2014~\cite{nsb2025} (\Dlab). Most of that growth came before language models wrote papers. Since then the curve has steepened where it can be watched most closely. arXiv received 20{,}569 submissions in September 2024 and 40{,}363 in September 2026, and in October 2026 it limited each submitter to two submissions a month~\cite{arxiv2026ratelimit} (\Dlab). A year earlier its computer science section began to require that survey and position papers be accepted at a peer-reviewed journal or conference before submission, citing an influx it could not manage~\cite{arxiv2025csreview}. The main track of one large AI conference received nearly 29{,}000 papers for 2026, and the roughly 23{,}000 that went to review were nearly twice the number reviewed the year before~\cite{aaai2026frontmatter} (\Dlab). At one journal, submissions rose 42 percent after late 2022 while writing quality fell, and the rise in AI-generated writing accounted for nearly all of both trends~\cite{gartenberg2026}\ab\ (\Alab).

We found no evidence of a matching rise in reading. Faculty at five US universities reported about 240 article readings and 132 hours of reading a year, which is 33 minutes a reading~\cite{king2009}\ab\ (\Dlab, \Ilab). A 2018 international survey found almost 20 readings a month, with a median of 30 minutes a reading and a mean of 59~\cite{tenopir2019} (\Dlab; 606 self-selected respondents). In these surveys a researcher reads a few hundred articles a year, about half an hour each. The surveys are few, self-reported and earlier than the tools discussed here, so they describe the reader and do not show that reading has stayed the same since. Appendix~\ref{sec:limits} reviews why faster intake alone is unlikely to change that figure.

The size of a single result has also changed, and mathematics shows it most plainly because its results can be counted in lines. On 20 November 2026 a mathematician employed by Anthropic released a proof of the Riemann hypothesis, found working with the company's model Claude, as a library for the Lean proof assistant: 175{,}187 files and 17{,}374{,}215 lines, of which 15.5 million are code, with a four-page note and no paper~\cite{alpoge2026remark,sutherland2026verification,skuse2026riemann} (\Dlab). Independent proof checkers accepted it within hours. The organizations that maintain Lean and its mathematical library stated the next day that both the statement and the proof are correct~\cite{leanfro2026riemann}. Five theorems are machine-checked: the Riemann hypothesis and its generalization to Dirichlet $L$-functions~\cite{sutherland2026verification}. Within a week, a second employee of that company released two shorter editions, written by Claude, one of about 300{,}000 lines of code described as readable and one of about 76{,}000 described as compact, with the statement that no mathematician had read the proof through~\cite{sernau2026grh}. By early December, AI-assisted expositions of several hundred pages had been posted, none of them refereed~\cite{liu2026written,li2026exposition}, a collaborative project had opened with a human-readable and understandable proof among its goals~\cite{sahay2026polymath}, and specialists were saying in public that the proof was not yet an argument that mathematicians could understand or present~\cite{skuse2026riemann,green2026unnatural}. We found no documented assessment of anyone's understanding of it. Reading the 15.5 million lines of code at one line a second, far faster than anyone reads a proof, would take 4{,}314 hours, or 2.2 working years of 2{,}000 hours (\Ilab).

The proof is an extreme case and not an isolated one. Appendix~\ref{sec:detail} gives others, in mathematics and in fields where scale takes other forms, with the evidence on how much of the literature is now written with AI. The ordinary papers were getting harder before any of this: across 709{,}577 abstracts from 123 journals between 1881 and 2015, readability fell steadily, with a growing use of general scientific jargon~\cite{plavensigray2017} (\Dlab).

Is knowledge moving as fast as the documents? Over the history of modern science the number of publications has grown at about 4.10 percent a year, which doubles it every 17.3 years~\cite{bornmann2021} (\Dlab). Several proxies for new knowledge grow more slowly, and some studies suggest that AI widens the gap (Appendix~\ref{sec:detail}). We read this as a hypothesis (\Hlab): the number of documents is growing faster than what the documents contain. The measures behind it are proxies, and none counts units of knowledge. If the hypothesis holds, the reader faces two problems that call for different tools. One is the flood: many documents, each with little that is new for a given reader. The other is depth: a few results that are very large. Triage addresses the first (Proposition~\ref{prop:triage}). The model of Section~\ref{sec:model} and the method of Section~\ref{sec:design} address the second, and the ordinary research article sits between the two.

\subsection{Why understanding matters}
\label{sec:problem-why}

A science that predicts well and is not understood is a different thing from science as it has been practiced. One analysis observes that if an oracle correctly predicted the outcome of every experiment, scientists would still want to comprehend how it made its predictions, and that this understanding is one of the main aims of science~\cite{krenn2022}. Another names the risk as a phase of research in which more is produced and less is understood~\cite{messeri2024}\ab. Mathematicians said the same in 2026 about their own field. An essay written before the Riemann hypothesis proof anticipated ``a verified proof of a major result that no human understands well enough to explain'' and proposed that such a proof ``should be viewed as incomplete, even if it has been formally verified''~\cite{tao2026age}. After the proof, one mathematician who had run the verification said that a proof is also supposed to be an argument that other mathematicians can understand, and that by that standard none yet existed~\cite{skuse2026riemann}.

Understanding does practical work that verification does not. It lets a person choose the next problem, apply a result somewhere new, teach it, and take responsibility for it. It also catches errors that a checker cannot see. A formal check certifies the formal statement. Whether that statement says what the paper claims is a separate question, and in 2026 it was answered in the negative more than once. One analysis showed that the Lean formalization accompanying the Navier-Stokes argument does not correspond to the written proof~\cite{bastounis2026} (\Dlab, preprint). A survey of 290 machine-generated theorems with Lean code found about 38 whose code does not state the main theorem of its paper~\cite{xena2026checked} (\Dlab). An advisory group of mathematicians warned that AI can now produce arguments ``without the human who prompted it being able to understand the arguments, verify them, or take responsibility for them''~\cite{agmai2026release}.

Cheap summaries do not close the gap. They shorten finding and decoding, and the part of their effect that is confined to that time is bounded by Proposition~\ref{prop:levers}. They can also carry errors behind fluent prose (Appendix~\ref{sec:ai}).

\subsection{Closest prior work and what this paper adds}
\label{sec:problem-related}

\paragraph{The observation.} That human understanding now lags machine production is not a new observation, and this paper does not claim it. It has been stated for mathematics as ``proof indigestion''~\cite{tao2026age} and repeated in testimony that ``the answers flood in first'' while understanding lags~\cite{tao2026testimony}. It has been named ``noetic debt'' for science at large~\cite{braynen2026}\ab, a ``legibility problem''~\cite{carter2026}, and, earlier, a ``one-brain barrier''~\cite{carette2019}\ab. One essay on AI in science makes human understanding the purpose that problem solving serves~\cite{kapoor2025}. In software the same gap is called comprehension debt, which arises when teams produce code faster than they can understand it~\cite{gorman2025}, and cognitive debt at the level of a team~\cite{storey2026}\ab. An economic model studies readers of fixed attention when the cost of writing falls faster than the cost of reading~\cite{kuhle2026}. That model's reader is a referee who verifies, and the attention a verification takes is a constant. Here the reader is a learner, and the time understanding takes is the object of study.

\paragraph{Verification or understanding.} A second line of work places the bottleneck at verification~\cite{ma2026}. The evidence that human checking does not scale is strong. Journal reviewers found on average 2.58 of nine major errors planted in a manuscript~\cite{schroter2008}\ab\ (\Dlab). Automated auditors given only the paper produced by an AI research system detected its flaws with 55 percent accuracy, against 82 percent when they also had its logs and code~\cite{luo2025} (\Dlab, preprint). A public test of AI-written proofs needed about 30 expert referees for 39 solutions~\cite{abouzaid2026second} (\Dlab, preprint). We agree that verification binds first. Our claim is about what binds next. Verification can be handed to a machine wherever a result can be stated formally or re-executed, and the Riemann hypothesis proof was checked within hours. Understanding cannot be handed over in the same way, because its product is a change in a person. The two are also linked: the person who understands is the one who can tell whether the verified statement is the intended one.

\paragraph{Adaptive teaching as planning under uncertainty.} The decision problem of Section~\ref{sec:model-decision} has a close precedent. Planning of teaching actions under uncertainty about what the learner knows has been formulated as a partially observable Markov decision process and tested on two concept-learning tasks with adults. In the first experiment learners taught by the planned policies reached the mastery criterion in a median of 232 seconds, against 321 for a random policy~\cite{rafferty2016}. In a second experiment the planned policies did not differ significantly from a policy that maximized immediate information gain~\cite{rafferty2016} (\Alab; assignment in the first experiment was by time of participation). The tasks were mappings and number concepts learned in minutes, and the outcome was time to a criterion with no delay. We do not claim the formulation. We place it in a different setting: units tied to a research source, prerequisite graphs that may be wrong, checkers of limited scope, retention over days, and an outcome measured unaided at a delay.

\paragraph{Models of what a learner knows.} Knowledge tracing estimates mastery of each skill from a sequence of answers~\cite{corbett1995,piech2015}, and knowledge space theory represents a learner's state as one of a family of feasible sets of items, in the simplest case the sets closed under a prerequisite order, and locates it by adaptive questioning~\cite{falmagne1990}\ab; \cite{falmagne2006}. Language models aligned with the experience of a group of readers, students of biology and of physics, fit that group's late reading measures better than a model of higher linguistic accuracy~\cite{skrjanec2026}. A language model prompted with a researcher's own publications predicts which terms that researcher knows a little better than a baseline, and the task remains difficult~\cite{guo2024} (\Dlab). Section~\ref{sec:model} builds on these. What we add is the application to the units of a research result, bounds on what a short assessment can find (Propositions~\ref{prop:answer} to~\ref{prop:window}), and a comparison in simulation of a graph model of the reader with a scalar one when the system's assumptions are wrong (Section~\ref{sec:compute-search}).

\paragraph{Scheduling of memory.} Half-life regression predicts the chance of recalling an item from the time since it was last practiced and a half-life estimated from the practice history. Fitted to 12.9 million practice records from two weeks of a language-learning application, it predicted recall with at least 45 percent less error than the scheduling rule then in use~\cite{settles2016} (\Dlab). A later method derives the review schedule as the solution of an optimal control problem under a stated model of forgetting, in which the rate of review rises as the chance of recall falls. Its support is a natural experiment on about 12 million study sessions from two weeks of the same kind of application, with no intervention~\cite{tabibian2019} (\Alab). Both concern vocabulary. They are the baselines against which any schedule of returns to research material should be compared, and we do not propose a scheduler of our own (Proposition~\ref{prop:gap}).

\paragraph{Tools for reading papers.} Interfaces that surface definitions, highlight key passages, or simplify sections~\cite{lo2024} have been tested in the laboratory with 19 to 27 readers~\cite{head2021,fok2023,august2023} (\Dlab). In the three reports that tested comprehension or accuracy against a control, the tools saved time or effort and showed no statistically detectable difference in comprehension, and one of the three reports a test of non-inferiority~\cite{head2021,fok2023,august2023} (\Clab). We found no study of such a tool that measured what researchers could do later without it (Appendix~\ref{sec:ai}). Systems that turn a paper into a code repository or into a set of callable tools~\cite{seo2025,miao2025}\ab, and benchmarks that score an agent on replicating a paper~\cite{starace2025,siegel2024}\ab, are the nearest prior work to the use we propose for executable artifacts. They test agents. None uses the artifact to test a human reader.

\paragraph{Checkers as graders, and measurement.} Letting an instrument, not a person or a language model, score a learner's answer is established in teaching, one discipline at a time. Systems ask students questions about programs the students have just written. In one course 90 percent of students solved the programming task, and 27 percent failed at least one question about their own code~\cite{lehtinen2021,lehtinen2023}\ab\ (\Dlab). In a randomized comparison with a test one week later, the authors report that students who ordered prewritten proof lines, graded automatically, learned as much as students who wrote proofs, in less time ($n = 332$)~\cite{poulsen2023}\ab\ (\Clab). Large parts of an examination have been graded almost automatically by a proof assistant~\cite{jacobsen2023}\ab. In physics, students who predicted the outcome of a demonstration before seeing it understood it better than students who only watched~\cite{crouch2004}\ab\ (\Alab). A benchmark of question types has been proposed for measuring scientific understanding in people and machines, with no executable grader~\cite{barman2024}\ab. In test theory, a hierarchical framework models the correctness and the time of each response jointly~\cite{vanderlinden2007}\ab. It is a model of measurement on test items, and a foundation for measuring speed and accuracy together, not evidence about instruction. Section~\ref{sec:design} proposes checks of this kind for research results, each with a stated scope, and Section~\ref{sec:program} proposes to measure time and delayed quality together.

\paragraph{What this paper adds, and what it does not.} The paper makes three claims that can be assessed, and they differ in status. First, it formulates the comprehension of research tied to a source as a decision problem under uncertainty about what a reader knows, with an outcome defined as the active time needed to reach a stated quality, unaided and at a delay (Section~\ref{sec:model}). The diagnostic part of that problem is defined exactly. The wider problem of choosing among teaching actions is posed and not solved. Second, it gives conditional results on the levers of time and on diagnosis (Section~\ref{sec:theory}), and a computational study of diagnosis when the model of the reader is wrong (Section~\ref{sec:compute}). Rules for choosing questions and for ending them are compared on eight published proof graphs, under a graph model, a scalar model and a mixture of the two. Readers do or do not fit what the system assumes, and the rules are also set against the exact optimum on small graphs. That is completed, in simulation only. It has two main findings. At full size, plan time differs far more between readers who fit the system's model and readers who do not than between rules for choosing questions or ending them, a contrast that changes the readers as well as the fit. On small graphs solved exactly, with the readers held fixed, a wrong model costs more than looking only one step ahead. Third, it specifies a method and a protocol for testing whether the method improves delayed transfer for the active time spent (Sections~\ref{sec:design} to~\ref{sec:program}). That is proposed and not carried out. Two things are not new. The planning formulation is that of the work on adaptive teaching cited above, and so is the observation that a rule based on expected value may fail to beat a simpler one. What is specific to this paper is the setting of a research source, the tests on graphs of real structure with wrong links and wrong models of the reader, and the comparison of graph, scalar and mixed beliefs. We have built no benchmark with validated tasks, no part of the method beyond the simulated diagnosis has been implemented, and no reader has been tested. The paper does not show that anyone learns faster.
\section[Outcome, reader and decision problem]{The outcome, the reader and the decision problem}
\label{sec:model}

The model has four parts: a definition of what counts as having learned, a representation of what a paper contains and what a reader knows, a statement of the decision that an adaptive system faces, and an account of the time a reading takes. A fifth idea, a measure of what a paper costs one reader, is stated as a hypothesis in Appendix~\ref{app:further}. It is deliberately small. Its use is to say which quantity a claim of faster understanding depends on, so that the results of Section~\ref{sec:theory} can be stated exactly and the evidence of Appendices~\ref{sec:limits} to~\ref{sec:ai} can be attached to named constants as hypotheses. Table~\ref{tab:notation} in Appendix~\ref{app:constants} lists the symbols, and Section~\ref{sec:model-limits} lists what the model assumes.

\subsection{The outcome}
\label{sec:model-gates}

\begin{definition}[Three gates, durable learning, and speed]
\label{def:gates}
Fix a population of readers, a goal, a family of tasks that the goal defines, and a delay of $H$ days, counted from the end of the reader's first session on the paper. Take one unit of a paper and one later occasion of use, which supplies a cue and a task. Three events are needed for the reader to use the unit on that occasion. The unit was \emph{understood}: the reader built it during the reading, or held it already. It is \emph{stored}: the reader still holds it when the occasion comes. And it is \emph{retrieved and applied}: given the cue, the reader brings it back and applies it correctly to the task. Use is the conjunction of the three, so by the chain rule
\[ \Prob(\text{use}) = \Prob(\text{understood}) \cdot \Prob(\text{stored} \mid \text{understood}) \cdot \Prob(\text{retrieved and applied} \mid \text{understood}, \text{stored}), \]
where every probability is for the same reader, unit, cue and task. A reader's \emph{durable learning} from a paper at horizon $H$ is the expected number of goal-relevant units that the reader can use $H$ days later, unaided and on a changed problem, and could not use before. The \emph{quality} of a reader's delayed performance is the score on a sample of the tasks, taken unaided at the delay. The \emph{active time} of a method at horizon $H$ is all the time a reader spends because of it up to the test: orientation, diagnosis, reading, practice, feedback, corrections and every return that falls before the test. For a target quality $q^*$, the \emph{speed} of a method relative to a baseline is
\begin{equation}
\label{eq:speed}
S(H, q^*) = \frac{T_{\mathrm{baseline}}(H, q^*)}{T_{\mathrm{method}}(H, q^*)},
\end{equation}
where each $T$ is the expected active time needed to reach quality $q^*$ at the delay, for the same population and the same tasks.
\end{definition}

A speed of 1.5 means a third less active time for the same delayed quality, and a speed of 2 means half. A method that does not reach $q^*$ has no speed at that quality, and this has to be reported as it is. Speed in this sense has to be estimated from readers assigned at random to time budgets, or from a design that measures time to a criterion and confirms it at the delay. It cannot be obtained by dividing an average score by an average time. Elapsed delay is not active time. The time of the people and machines that prepare the material is a second budget, reported apart (Section~\ref{sec:design}). This paper measures no speed. The outputs of the time model below are different quantities, and are named differently.

The three gates separate things that are often confused. A reader can understand a unit during reading and not store it. A reader can store it and fail to retrieve it when the occasion comes, because no cue brings it back. And a reader can retrieve a statement and apply it where its assumptions fail, which is why the third gate is retrieval and application together and not recall alone. Tests given minutes after reading measure mostly the first gate, and most of what is known about formats and media was measured that way (Appendix~\ref{sec:channels}). The product is a way of seeing where a loss can occur. What a study measures is the delayed, unaided score on the tasks, and none of the three probabilities is observed separately.

The horizon fixes what is counted. A return scheduled after the test cannot have caused the score and is not part of the active time at that horizon. A method that plans such returns has a maintenance budget beyond the horizon, which is reported apart. With a test at one week, a return on day two counts and a return on day fourteen does not. With a test at thirty days both count.

The outcome has qualifiers, and each excludes a way of appearing to learn. \emph{Unaided} excludes performance that belongs to the assistant (Proposition~\ref{prop:answer}). \emph{At a delay} excludes what was understood and not kept. \emph{On a changed problem} excludes recall of the wording, and it has degrees: new numbers under the same cue, changed wording, a new surface domain, a problem that does not name the concept, and use together with another result. Counting only units that the reader could not use before excludes credit for what was already known. Counting all active time excludes a method that keeps more only because it takes longer.

Two distinctions follow. First, three outcomes have to be kept apart when a method trades them: first acquisition of a unit, recovery of a unit once usable and lost, and maintenance of a unit that was usable throughout. Second, random assignment does not make different ratios interchangeable. It balances what readers knew beforehand, in expectation. It does not make total units usable at the delay per minute the same measure as newly acquired units per minute. Suppose both arms of a trial start with eight usable units. One method ends with ten in two minutes and the other with nine in a minute and a half. The first adds one new unit a minute and the second two thirds of one, while the totals per minute are five and six. The ranking reverses, because what was known beforehand is divided by different times. A trial should therefore report time and outcome separately, adjust the delayed outcome for what was known at baseline, and compare at a fixed time budget where it can (Section~\ref{sec:program}).

\subsection{Papers, units, and what a reader knows}
\label{sec:model-units}

\begin{definition}[Paper model]
\label{def:paper}
A paper, or any scientific result, is a finite set $U$ of \emph{units} with a prerequisite relation. A unit is one concept, claim, or relation, together with a task scope: a family of probes, each with a checkable answer, that tests whether a reader can use it. Two units, in one paper or in two, are the same if the same family of probes tests both. We write $u \prec v$ when $u$ must be usable before $v$ can be built by the route the paper takes, and require that $\prec$ has no cycle. Its reflexive and transitive closure $\le$ is a partial order on $U$. A \emph{goal} $g \subseteq U$ is the set of units the reader wants to be able to use, and the units the goal needs are $N_g = \{u \in U : u \le v \text{ for some } v \in g\}$, with $N = |N_g|$.
\end{definition}

The definition covers a range of sources. In an empirical article the units are the claims, the evidence for each claim, the methods that produced the evidence, and the assumptions behind the methods. The relation among them is not written down by the authors. It has to be extracted, by a person or a model, and it is approximate. In a derivation the units are the steps. In a formal proof the units can be taken to be declarations, and the dependencies among them are those that a proof checker has verified. Projects that formalize a proof also publish a coarser graph, the blueprint, whose units are the definitions and lemmas of a human-written plan and whose links are declared by its authors and are not machine-checked.

A dependency in a proof and a prerequisite for a reader are different things. The first records what one derivation invokes. The second records what a reader needs in order to perform a task. A reader may apply a theorem without being able to reproduce its proof. Another may reach the result by a different route. And background that a reader needs may lie outside the graph altogether. Section~\ref{sec:compute} uses blueprint graphs because they are public and are at the grain at which a person reads a proof. They are case studies of structure, and not measurements of what readers need. A goal matters because few readers want all of a paper. A reader who needs one result, to cite it or to build on it, needs the part of the graph below that result and nothing else.

The grain of a unit is a choice, and quantities that count units change with it. One probe is not enough to fix a unit, since one probe can call on several skills and can be passed by different strategies, so the definition asks for a family of probes with a stated scope. Knowing a unit also has more than one meaning. We distinguish three capabilities: recognizing or recalling the unit, applying it under the right conditions, and explaining or reconstructing its justification. A reader who can apply a rule and cannot derive it is ready for one paper and not for another, and a reader can hold a misconception, a confident and systematic wrong answer. The goal fixes which capability is required. How units are extracted from an article, how their probes are validated, and how a unit in one paper is matched to the same unit in another are open problems that the model takes as solved (Section~\ref{sec:design-open}).

\begin{definition}[Reader state]
\label{def:state}
For a stated capability, the \emph{state} of a reader is the set $K \subseteq U$ of units that the reader can use unaided, in the sense that the reader answers probes of the unit correctly on cases not seen before. As a baseline we assume that $K$ is closed downward: if $v \in K$ and $u \le v$ then $u \in K$. The \emph{frontier} of the reader is the set of units outside $K$ all of whose prerequisites lie in $K$.
\end{definition}

The baseline says that a reader who can use a unit can use what it rests on. It is the assumption of the ordinal case of knowledge space theory~\cite{falmagne1990}\ab, and the frontier is what that theory calls the outer fringe of a state~\cite{doignon1999}. In general that theory also lets a unit be reached from alternative sets of prerequisites, some of which must hold together and some of which replace one another. The baseline is an idealization. A reader can know how to apply a theorem and have forgotten a lemma behind it, and the leader of one large formalization reports that many contributors worked on one part without understanding the whole~\cite{tao2023zulip}. We keep the baseline for a single reader learning a paper, because it gives the model its structure. Section~\ref{sec:compute} tests in simulation what happens when readers violate it and when the system's picture of how states arise is wrong, and Proposition~\ref{prop:coverage} drops it for a group that divides a large result. The frontier is where learning can happen next: a unit on it can be built now, and a unit above it cannot be built until a missing prerequisite is repaired.

\begin{figure}[t]
\centering
\includegraphics[width=\textwidth]{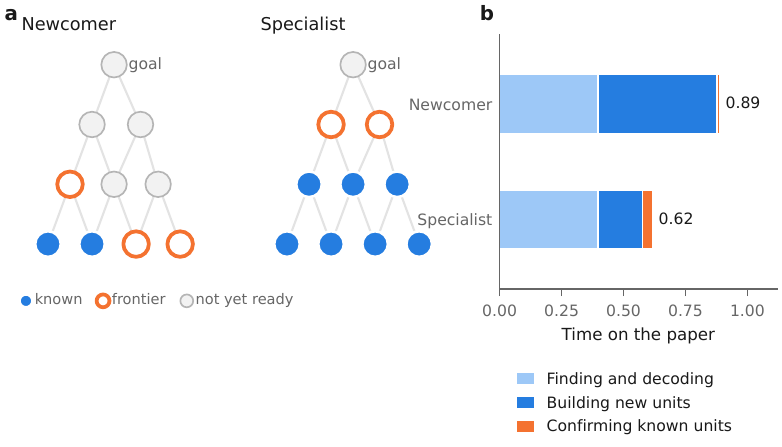}
\caption{One paper, two readers (\Mlab). (a) The same ten units and their prerequisites for a newcomer and a specialist. Filled units are in the reader's state, ringed units are on the frontier, where learning can happen next, and grey units cannot be built until a prerequisite is. (b) Modeled time on the paper for each reader under Equation~\eqref{eq:time}, in units of a first reading of an all-new paper, with exposure at 40 percent and a known unit costing a tenth of a new one. The readers differ only in what they already know. Exposure is the same for both, so it is 45 percent of the newcomer's time and 64 percent of the specialist's.}
\label{fig:model}
\end{figure}

Two consequences follow at once. First, what a paper costs a reader to build is set by $N_g \setminus K$, the needed units the reader lacks, and by where those units sit relative to the frontier. It is set less by the length of the paper than by what the reader brings to it. Second, two readers of the same paper face different papers (Figure~\ref{fig:model}).

\subsection{The decision problem}
\label{sec:model-decision}

A system that adapts a paper to a reader does not see $K$. It holds a belief $b$: a probability for each state, and in a fuller model for each capability, misconception and state of memory, and for the links of the graph themselves. It can take actions. It can ask an unaided question, give a short explanation or a worked example, set an application or a contrast between two cases, or schedule a return. Each action $a$ takes some of the reader's time, $t_a$, and each changes the belief, the reader, or both.

\paragraph{The general problem.} Let $T^*(b)$ be the least expected active time, over all policies, that brings a reader from belief $b$ to the goal at the target quality. It satisfies
\begin{equation}
\label{eq:bellman}
T^*(b) = \min_{a} \bigl\{ t_a + \E\bigl[T^*(b_a)\bigr] \bigr\} \ \text{ for } b \notin \mathcal{G}, \qquad T^*(b) = 0 \ \text{ for } b \in \mathcal{G},
\end{equation}
where $b_a$ is the belief after action $a$, the expectation is over what the action reveals and what it changes in the reader, and $\mathcal{G}$ is the set of beliefs under which the reader meets the target with a stated probability. If no policy reaches $\mathcal{G}$, $T^*(b)$ is infinite. A system that is allowed to end outside $\mathcal{G}$ needs one more term, a penalty for the expected shortfall in quality, and can end only by paying it. The best action at $b$ is one that attains the minimum.

Two things follow from Equation~\eqref{eq:bellman}. First, the problem needs a model of how each action changes the reader: what an explanation teaches, what a return restores, and what is forgotten in between. Second, an action cannot be judged by the time it saves against $T^*$ itself. By the equation the best action saves exactly nothing against $T^*$ and no other action saves anything, so a rule that acts only while some action has a positive saving of that kind would never act. A reader whom the system knows to lack one unit that takes three minutes to teach has $T^* = 3$. Teaching it costs three minutes and leaves nothing to do, a saving of zero, and it is still the right action. A saving is meaningful only against a fixed alternative. We do not solve the general problem. It is the frame for the method of Section~\ref{sec:design}, whose teaching actions are specified and not implemented.

\paragraph{The diagnostic problem that is implemented.} The simulations of Section~\ref{sec:compute} treat a narrower problem in which the alternative is fixed. The system may ask unaided questions, which measure and do not teach. It must then commit to a plan that teaches or skips each unit. Under belief $b$, let $p_i$ be the probability that the reader can use unit $i$, let $c_i$ be the time to teach it, and let $L_i$ be the time lost later if the reader lacks it and the plan skips it. The expected time of the best plan made now is the \emph{plan risk},
\begin{equation}
\label{eq:risk}
\mathcal{R}(b) = \sum_{i} \min\bigl\{ c_i ,\ (1 - p_i)\, L_i \bigr\}.
\end{equation}
The \emph{net value} of a question $a$ is the expected fall in the plan risk less the time of the question:
\begin{equation}
\label{eq:value}
V(a; b) = \mathcal{R}(b) - \E_{y}\bigl[\mathcal{R}(b_{a,y})\bigr] - t_a ,
\end{equation}
where $b_{a,y}$ is the belief after answer $y$. Here $a$ is an action and $b$ a belief. Proposition~\ref{prop:answer} uses the letters $a$ and $b$ for the error rates of a grader, and they are defined again there. Computed under the system's own belief, the expected fall is never negative, because the system can ignore an answer. Under a wrong model the fall that readers actually get can be negative. The rule asks the candidate question of greatest net value while that value is positive. When no candidate has positive net value, or a cap on the number of questions is reached, the system stops asking and carries out the plan. Stopping ends the diagnosis and not the learning. For one unit, Proposition~\ref{prop:window} gives the costs for which a question has positive net value.

Three remarks. First, the rule values information by what it changes in the plan, and not by how much uncertainty it removes. Second, it looks one step ahead, over a limited set of candidate questions. Two questions can pay together when neither pays alone, so the rule is an approximation, and Section~\ref{sec:compute-exact} measures what it loses on small graphs where the best policy can be computed. The penalty $L_i$ is a modeled cost of a missing unit and not a measured time of repair. Third, the formulation is not new. Teaching has been posed as planning under partial observation of the learner, with policies that choose among teaching and testing actions by their expected effect on a learner whose knowledge is not seen~\cite{rafferty2016}. What this paper adds is the setting: units tied to a research source, prerequisites that may have alternatives and may be wrong, checkers with a stated scope, retention over calendar time, and one budget of reader time. Of these, the simulations implement the diagnostic problem on graphs from research sources, with prerequisites that may be wrong. The rest is specified in Section~\ref{sec:design} and is not implemented.

\subsection{A time model for scenarios}
\label{sec:model-time}

The decision problem needs costs. For the scenarios of Section~\ref{sec:compute} we use a simple account of where a reader's time goes.

\begin{assumption}[Time on a paper]
\label{as:time}
An unaided first reading of a paper whose units are all new to the reader takes one unit of time and reaches a fixed level of understanding. A share $f$ of that time is \emph{exposure}: finding the relevant passages and decoding them, up to the point at which the reader can say what a passage states. The rest is \emph{building}: relating each unit to what is known and practicing until it can be used on a new case. A better representation divides exposure time by $s \ge 1$. A better activity or explanation lowers the cost of building a unit by a share $q$, $0 \le q < 1$. A unit the reader already knows costs a fraction $\nu < 1$ of a build to confirm. A share $\kappa = |N_g \cap K|/N$ of the needed units is known. Exposure is paid in full whatever the reader knows. Scheduled returns to the paper take active time $r$.
\end{assumption}

Under Assumption~\ref{as:time} the modeled time on one paper is
\begin{equation}
\label{eq:time}
T = \frac{f}{s} + (1-f)\bigl[\kappa\,\nu + (1-\kappa)(1-q)\bigr] + r .
\end{equation}
The first term is the lever of delivery: summaries, structure, audio, maps, and any other change in how the content is shown. The second term carries two levers. One is what the reader already knows, $\kappa$. The other is how cheaply each new unit is built, $q$. The third term is the price of making knowledge last. The assignment of a representation to the first term alone is a simplification. Representations can also change how a unit is encoded and how it is retrieved (Appendix~\ref{sec:channels}), which in this account would enter through $q$ and through retention.

Because exposure is paid in full, it is a larger share of the time of a reader who knows more. We write
\begin{equation}
\label{eq:phi}
\phi = \frac{f}{f + (1-f)\bigl[\kappa\,\nu + (1-\kappa)(1-q)\bigr]} \;\ge\; f
\end{equation}
for the share of a reader's own time, before any change in delivery, that is exposure. With $f = 0.4$ and $\nu = 0.1$ it is 0.40 for a reader to whom everything is new, 0.45 for one who knows a fifth of the units, and 0.62 for one who knows 66 percent (\Mlab). The value of better delivery to a reader depends on $\phi$ and not on $f$ (Proposition~\ref{prop:levers}), so it grows with what the reader knows. Whether exposure really stays fixed as knowledge grows has not been measured. A reader who knows a passage may skim it, and a system that knows the reader can fold it away, and either would make exposure fall with knowledge. Assumption~\ref{as:time} is the case most favorable to delivery.

Knowledge links one paper to the next. Suppose that the papers a researcher reads in a field draw their units uniformly from a common stock, that a paper teaches a share $\lambda$ of the stock the reader does not yet know, and that a share $\rho$ of what the reader knows, old and new alike, survives from one paper to the next. Then the share known when the next paper is opened follows
\begin{equation}
\label{eq:recurrence}
\kappa' = \rho\,\bigl[\kappa + (1-\kappa)\lambda\bigr],
\end{equation}
with steady state $\kappa^* = \rho\lambda/(1 - \rho + \rho\lambda)$ (Proposition~\ref{prop:compound}). In this account retention $\rho$ enters the time of every later paper through $\kappa$.

Three outputs summarize a steady state, and none of them is the speed of Equation~\eqref{eq:speed}. \emph{Paper throughput} is the reciprocal of $T$, relative to a reference reader. It is the rate at which papers are processed at the level of understanding that the model assumes. The model does not measure quality at a delay, and a reader can process familiar papers quickly while acquiring little. The \emph{held-unit index} is $\rho/T$. At the end of a reading the reader can use all $N$ needed units, a share $\rho$ of them is still usable when the next paper is opened, and the index counts them all, those known beforehand included. It is a measure of maintenance, and it rises with retention almost by construction, since it contains $\rho$. The \emph{new-unit index} is $\rho(1-\kappa)/T$. It counts only the units that were not known at the start of the reading and are held at the next paper. Some of those were learned before and forgotten, so the index mixes first acquisition with recovery. In a steady state it need not rise with retention, because a reader who keeps more has less left to learn from each paper. In all three, $\rho$ is retention over the gap between two papers, which at a few hundred papers a year is a day or two, and not performance at a horizon of a week or a month. We report the three side by side, each relative to a reference reader. None is a measured gain.

\subsection{What the model assumes and leaves out}
\label{sec:model-limits}

The model is an accounting device, and its conclusions are only as good as its assumptions.

\emph{Three pictures of the reader.} A reader is a down-closed set of units in Definition~\ref{def:state}, in Proposition~\ref{prop:locate} and in most of the simulation of Section~\ref{sec:compute}. A reader is a share $\kappa$ of a common stock in Equation~\eqref{eq:recurrence}. And a reader knows each unit independently with one probability in Propositions~\ref{prop:routes} and~\ref{prop:coverage}. The three agree only in special cases. Each result says which it uses.

\emph{Two accounts of cost.} Equation~\eqref{eq:time} has building and confirming. Proposition~\ref{prop:window} and the simulation have teaching and skipping, with a penalty for skipping a unit the reader lacks. The second is the account of a system that must decide. The first is the account of the reader's time.

\emph{Exposure does not fall with knowledge, and a representation acts on exposure only.} The first favors delivery for readers who know more. The second understates what a good representation may do for building and for memory.

\emph{One stock, sampled uniformly.} Equation~\eqref{eq:recurrence} treats the units of each paper as a uniform sample of one stock. It applies the same forgetting to old and new knowledge, although retrieval strengthens what is retrieved (Proposition~\ref{prop:gap}). It holds $\rho$ fixed when the reader reads faster, although faster reading shortens the gap between papers. It has no stream of units that are new to the field, and it gives a unit that many later papers need the same weight as a peripheral fact. Each of these choices favors the retention lever or hides a trade.

\emph{Equal units and one capability.} Units are equal in cost and in value, and a unit is known or not for one stated capability. The underlying quantity is graded: a reader with experience scans a formula by its structure, where a newcomer has a dozen symbols to relate. Appendix~\ref{app:further} states a graded measure, reader-relative information, as a hypothesis (Definition~\ref{def:info}).

\emph{Knowledge that stands still during diagnosis.} The simulation treats a question as a measurement. A question with feedback also teaches.

\emph{No measured constants.} The model has no term for motivation, for fatigue, or for the time a reader does not have. Its constants are not measured for research articles: surveys give only the total time on a paper (Section~\ref{sec:problem}), and we found no measurement of how that time divides between exposure and building. The evidence of Section~\ref{sec:evidence} is in differences in test scores, and the constants are shares of time. No conversion is made. Section~\ref{sec:compute} therefore reports results over ranges of the constants, and Section~\ref{sec:program} lists the measurements that would replace the ranges with estimates.
\section{Conditional results}
\label{sec:theory}

This section states six propositions that the scenarios and the simulations of Section~\ref{sec:compute} use. Seven more, on the narrowest stage, the size of steps, channels, the gap before a review, triage, coverage by a group, and the design of trials, are in Appendix~\ref{app:further}. All thirteen are conditional: each follows from a stated model, and by itself it says nothing about people. Each is elementary, and several restate known inequalities in the terms of Section~\ref{sec:model}. They are not thirteen findings about human learning, and their number is no measure of the paper's contribution. Seven follow by counting or probability once a structure is stated (Propositions~\ref{prop:answer}, \ref{prop:locate}, \ref{prop:window}, \ref{prop:routes}, \ref{prop:bottleneck}, \ref{prop:coverage} and~\ref{prop:trials}), and one is accounting (Proposition~\ref{prop:triage}). In four of the seven the structure is itself an idealization about readers: states closed downward (Proposition~\ref{prop:locate}), units known independently (Propositions~\ref{prop:routes} and~\ref{prop:coverage}), and one chain of stages (Proposition~\ref{prop:bottleneck}). The other five rest on a form of model that is itself an empirical assumption: additive time (Proposition~\ref{prop:levers}), one stock with fixed retention (Proposition~\ref{prop:compound}), a convex cost of step size (Proposition~\ref{prop:grain}), one model of traces (Proposition~\ref{prop:channels}) and exponential forgetting (Proposition~\ref{prop:gap}). They are stated because each one shows how a design decision depends on an assumption, and so which assumption a test must target. Proofs are in Appendix~\ref{app:proofs}, and where a part is a known result the proof says which. A number marked \Mlab\ follows from a proposition once its constants are named. A number marked \Ilab\ needs more than the proposition: a simulation, data, or a sample of settings. The code of Appendix~\ref{app:code} produces them. Six of the thirteen restate, in the notation of Section~\ref{sec:model}, results from an unpublished working paper by the author, which this paper supersedes (Propositions~\ref{prop:levers}, \ref{prop:window}, \ref{prop:compound}, \ref{prop:channels}, \ref{prop:gap} and~\ref{prop:trials}). Proposition~\ref{prop:answer} generalizes a seventh. The other six are stated here for the first time in this setting.

Unless a statement says otherwise, the constants of Assumption~\ref{as:time} lie in these ranges: $0 < f < 1$, $s \ge 1$, $0 \le q < 1$, $0 < \nu < 1$, $0 \le \kappa \le 1$, $0 < \rho < 1$, $0 < \lambda \le 1$ and $r \ge 0$.

\subsection{The levers of time}
\label{sec:theory-limit}

\begin{proposition}[Three levers]
\label{prop:levers}
Under Assumption~\ref{as:time} with $r = 0$, the modeled time on a paper, at a fixed level of understanding and with the other constants held fixed, falls relative to a first reading of an all-new paper by the factor
\[ \Theta = \Bigl[\frac{f}{s} + (1-f)\bigl(\kappa\,\nu + (1-\kappa)(1-q)\bigr)\Bigr]^{-1}. \]
(i) For any reader, a better representation alone raises $\Theta$ by a factor of less than $1/(1-\phi)$, however large $s$ is, where $\phi$ is the share of that reader's own time that is exposure (Equation~\ref{eq:phi}). For a reader to whom the whole paper is new and who builds at the standard cost, $\phi = f$ and the bound is $1/(1-f)$.
(ii) Knowledge helps whenever confirming is cheaper than building, $\nu < 1-q$.
(iii) In minutes, what a better representation saves and what knowledge or cheaper building saves add. As ratios they reinforce each other: if $\nu < 1-q$ the gain in $\Theta$ from $\kappa$ rises with $s$, and if $\kappa < 1$ so does the gain from $q$. Knowledge and cheaper building are substitutes in minutes, since a unit already known cannot be built more cheaply.
(iv) As exposure becomes free, $\Theta \to [(1-f)(\kappa\,\nu + (1-\kappa)(1-q))]^{-1}$, which no longer depends on the representation.
\end{proposition}

Part (i) is the bound that limits any gain confined to one stage of a process~\cite{amdahl1967}. If finding and decoding are 40 percent of the time a reader actually spends, no summary, podcast or map that acts only on that time can cut the reader's modeled time by more than the factor $1/0.6 = 1.67$. The bound is on the reader's own time, and so it differs between readers. In the scenarios of Section~\ref{sec:compute}, exposure is 40 percent of a first reading of an all-new paper, which is 45 percent of the time of a reader who already knows 19 percent of the units. The bound for that reader is 1.80, and a representation that divides exposure by three reaches 1.42 (\Mlab). For a reader who knows 66 percent of the units the bound is 2.6. Delivery is worth more to a reader who knows more, which is the content of part (iii).

Two conditions should be read with the proposition. It compares times at the same level of understanding, which the model assumes and no data in this paper establish. And it assigns a representation to exposure alone. A representation can also change how cheaply a unit is built and how well it is kept, as diagrams, worked examples and retrieval cues do (Appendices~\ref{sec:learning} and~\ref{sec:channels}). In the model such effects enter through $q$ and $\rho$, and the bound of part (i) applies only to the part of a representation's effect that is exposure.

\begin{proposition}[Retention compounds]
\label{prop:compound}
Under Equation~\eqref{eq:recurrence} with $0 < \rho < 1$ and $0 < \lambda \le 1$:
(i) the share known converges geometrically to $\kappa^* = \rho\lambda/(1 - \rho + \rho\lambda)$, which rises with $\rho$;
(ii) the time per paper converges to $T_\infty = f/s + (1-f)[(1-q) - (1-q-\nu)\kappa^*] + r$;
(iii) raising retention from $\rho_0$ to $\rho_1$ with added return time $\Delta r$ per paper shortens the steady-state time per paper if and only if $\Delta r < (1-f)(1-q-\nu)(\kappa^*_1 - \kappa^*_0)$;
(iv) it raises the held-unit index, $\rho/T_\infty$, if and only if it lengthens the time per paper by less than the factor $\rho_1/\rho_0$.
\end{proposition}

In the stock model of Section~\ref{sec:model}, retention compounds. With $\lambda = 0.1$, a reader who keeps 70 percent from one paper to the next opens each paper knowing 19 percent of its units. One who keeps 90 percent knows 47 percent, and one who keeps 95 percent knows 66 percent (\Mlab; Figure~\ref{fig:memory}a). Part (iii) is the test that matters for time, and it is a test of cost: the returns pay only if they take less time than they save. Part (iv) is weaker, and it holds almost by construction, since the index contains $\rho$. The new-unit index of Section~\ref{sec:model} need not rise at all: a reader who keeps more has less left to learn from each paper. What retention buys in a steady state of this model is time per paper and knowledge held. At the central constants, and in about two in three of the settings sampled in Appendix~\ref{app:further}, it does not buy a higher new-unit index (\Ilab). Returns also have a start-up cost. Started from the steady state without them, at the constants of Section~\ref{sec:compute}, the first two papers read with returns cost more than they save, the third saves slightly more than its return costs, and the cumulative cost is repaid on the sixth paper (\Mlab).

The recurrence is a scoped approximation. It draws every paper's units uniformly from one fixed stock, forgets old and new knowledge alike, and holds $\rho$ fixed from paper to paper. Research adds new units, reuses some prerequisites far more than others, and forgets at rates that depend on the unit and on the calendar. A reader who reads faster also shortens the gap between papers, which the fixed $\rho$ ignores. And the new-unit index counts units not known at the start of a reading, which include units learned earlier and forgotten, so it mixes first acquisition with relearning. The proposition should be read as the algebra of one simple case, to be compared with data on sequences of papers before it is used to forecast.

\subsection{Knowing the reader}
\label{sec:theory-reader}

A system can use the knowledge lever only if it knows the reader's state. Three propositions bound how well it can.

\begin{proposition}[What one answer reveals]
\label{prop:answer}
Let a reader answer an item correctly, unaided, with probability $\theta \in (0,1)$. Suppose the system records an answer that would have been wrong as right with probability $a$, and one that would have been right as wrong with probability $b$, with $a + b < 1$. The recorded answer is right with probability $\pi = a + (1-a-b)\theta$.
(i) One recorded answer carries Fisher information $(1-a-b)^2/[\pi(1-\pi)]$ about $\theta$. Relative to one exact unaided answer this is
\[ R = \frac{(1-a-b)^2\,\theta(1-\theta)}{\pi(1-\pi)} \le 1, \]
with equality only when $a = b = 0$.
(ii) Help that rescues a share $\alpha$ of the answers that would have been wrong is the case $a = \alpha$, $b = 0$. Then recorded success exceeds $\theta$ by $\alpha(1-\theta)$, most for those who know least, and one exact unaided answer carries as much information as $[\alpha + (1-\alpha)\theta]/[(1-\alpha)\theta]$ assisted ones. The information in an assisted answer falls to zero as $\alpha \to 1$.
(iii) A grader that errs is the case in which $a$ is its rate of false acceptance and $b$ its rate of false rejection. The recorded rate $\pi$ differs from $\theta$ by $a(1-\theta) - b\theta$. The corrected estimate $(\pi - a)/(1-a-b)$ is unbiased, and it needs both rates.
(iv) If $a$ or $b$ is unknown, a record of right and wrong alone does not identify $\theta$, however long it is. It bounds it: with help of unknown strength and a grader that makes no error, $\theta \le \pi$.
\end{proposition}

\begin{figure}[t]
\centering
\includegraphics[width=\textwidth]{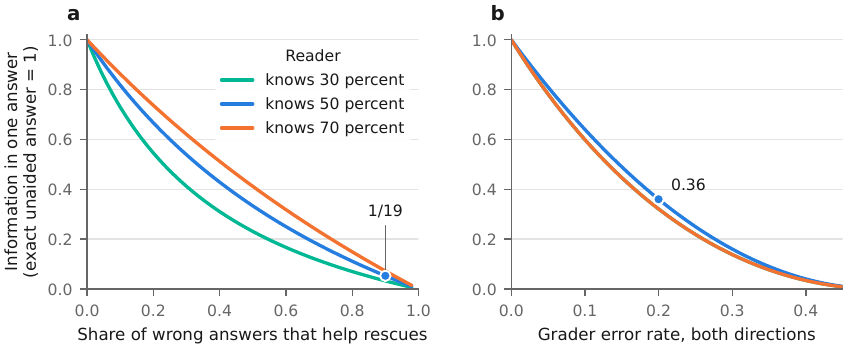}
\caption{What one answer reveals about a reader (\Mlab, Proposition~\ref{prop:answer}). (a) Information in one assisted answer, relative to one exact unaided answer, against the share of wrong answers that help rescues, for readers who would answer 30, 50 and 70 percent unaided. At nine in ten rescued and a reader at 50 percent it is 1/19. (b) Information in one unaided answer scored by a grader that errs at the same rate in both directions. The curves for 30 and 70 percent coincide.}
\label{fig:answer}
\end{figure}

The proposition puts two problems of measurement in one form. Part (i) is the classical loss of information under misclassification. The first problem is assistance. For a reader who would answer half of a set of questions unaided, with help that rescues nine in ten of the rest, recorded success is 95 percent and one unaided answer is worth nineteen assisted ones (\Mlab). At $\alpha = 0.5$, 0.8 and 0.95 the figure is 3, 9 and 39. A system that sees only assisted right and wrong learns little about what its reader could do alone, and if it does not know how strong its own help is, it learns only an upper bound. The second problem is grading. A grader that accepts one wrong answer in ten and rejects one right answer in ten yields 0.64 of the information of an exact check at $\theta = 0.5$. At rates of 0.2 in both directions it yields 0.36, so that nearly three graded answers are needed for one exact one, and the recorded rate for a reader at $\theta = 0.7$ is 0.62 (\Mlab; Figure~\ref{fig:answer}).

Four qualifications apply. First, the proposition concerns a record that holds right and wrong only. A system that logs the first unaided attempt and the help used after it has more evidence than that. In one tutoring system the help that students needed predicted later examination scores better than right and wrong alone~\cite{feng2009}\ab\ (\Dlab). Requests for hints, kinds of error and success after a reduced hint are evidence, and Section~\ref{sec:design} keeps them in a record of their own. Second, the proposition is about measurement. Help also teaches, and so changes the state that later questions measure. Third, identification under part (iv) needs information from outside the record: known error rates, a sample of judgments audited against a trusted reference, or more structure. A second grader whose error rates are also unknown does not supply it. Two binary graders in one population give three independent observed frequencies, against five unknowns: the share of answers that are truly right and two error rates for each grader. That count holds even if the two graders err independently given the truth. The classical result that estimates the error rates of two tests without a reference needs both tests applied to two populations with different shares, the same error rates in both populations, errors that are independent given the truth, and a constraint from prior knowledge~\cite{hui1980}. Graders built on related language models are unlikely to err independently (\Hlab). Fourth, three things have to be kept apart: whether the answer is correct, whether the item tests the unit it is meant to test, and whether the scoring is accurate. The proposition concerns the third. A checker that decides an answer exactly within its contract has $a = b = 0$ for the scoring of that answer, and says nothing about the second (Section~\ref{sec:design-truth}).

\begin{proposition}[Locating the reader]
\label{prop:locate}
Let $(U, \le)$ be the partial order of Definition~\ref{def:paper}, with $n$ units and largest antichain of size $w$, and let $i(U)$ be the number of its down-closed subsets, which are the possible reader states under Definition~\ref{def:state}. A question asks whether one unit is in the reader's state.
(i) With error-free answers, any questioning strategy that recovers the state exactly needs at least $\lceil \log_2 i(U) \rceil$ questions in the worst case, and $i(U) \ge 2^w$, so at least $w$.
(ii) Binary search along each chain of a minimum chain cover, which has $w$ chains $C_1, \dots, C_w$, recovers the state with $\sum_{j} \lceil \log_2(|C_j| + 1) \rceil$ error-free questions.
(iii) Let the state be drawn from a prior $\mu$ and let the answers err independently from one question to the next, given the state, at rates that do not depend on the unit: an answer is wrong with probability $\sigma$ when the unit is known and right with probability $\gamma$ when it is not. Let $C_{\mathrm{ans}}(\sigma, \gamma) \le 1$ be the capacity in bits of that binary channel. After any $k$ questions, chosen adaptively, the remaining uncertainty about the state is at least $\max\{0,\ H(\mu) - k\,C_{\mathrm{ans}}\}$ bits, and any guess of the state is wrong with probability at least $\max\{0,\ [H(\mu) - k\,C_{\mathrm{ans}} - 1]/\log_2 i(U)\}$.
(iv) With error-free answers and a state drawn from $\mu$, the expected number of questions of any strategy that recovers the state exactly is at least $H(\mu)$.
\end{proposition}

Parts (i) and (ii) bracket the worst case of exact recovery: (i) is a counting bound and (ii) rests on a classical theorem on chains and antichains~\cite{dilworth1950}. A second classical result bounds the worst case in terms of the number of states alone: some unit always lies in between 17 and 83 percent of the states, so that $3.73 \log_2 i(U)$ well-chosen questions always suffice~\cite{linial1985central}. These are bounds on exact recovery under one model of states. They do not say how many questions an implemented interview needs, because a system does not need the exact state. Section~\ref{sec:compute} computes them for eight published proof graphs, as a case study of structure. In the eight graphs the largest antichain holds 29 to 69 percent of the units, exact recovery needs in the worst case a question for 40 to 79 percent of them (40 to 58 percent without one graph that has many unlinked units), and the general guarantee exceeds the number of units (\Ilab).

Parts (iii) and (iv) say what a short assessment can do. Each answer removes at most $C_{\mathrm{ans}}$ bits: 0.56 at a slip rate of 0.10 and a guess rate of 0.08, and 0.15 at a slip rate of 0.10 and a guess rate of 0.5, the case of a yes-or-no item (\Mlab). These rates are assumptions of the response model and not properties of an interface. Asking for a confidence rating, or allowing ``I do not know'', does not by itself produce a low guess rate, which depends on incentives, partial knowledge and the design of the item, and has to be measured for the tasks in use. If confidence and abstention are recorded, the observation is richer than the binary channel of the proposition, and a model with more response categories should replace it. With that caveat, ten binary answers remove fewer than six bits, so the number of questions is governed by the entropy of the prior, and a short assessment needs a prior that is far from uniform. One deployed system based on knowledge spaces gives the scale: it placed a student among 57{,}147 possible states, about 16 bits, in 24 questions~\cite{falmagne2006} (\Dlab). That is two thirds of a bit a question, within the bound, and it was possible because the structure of the course left few of the subsets of its problems as possible states. A second thing makes a short assessment workable: the system does not need the state. It needs a decision for each unit, and most decisions do not depend on fine distinctions between states. The next proposition makes that precise.

One alternative should be named. If readers differ mainly in one dimension, how far along they are, a single number places a reader with about $\log_2(n+1)$ questions, as adaptive tests do. The evidence that learners differ mainly in where they start (Appendix~\ref{sec:limits}) is consistent with that simpler picture. Section~\ref{sec:compute-search} compares a graph model of the reader with such a scalar model in simulation. Which predicts real readers better is an empirical question that this paper does not settle.

\begin{proposition}[Probe window]
\label{prop:window}
Take one unit, considered alone, with a calibrated prior probability $p$ of being known. Teaching it costs $c > 0$ minutes whether or not it is known. Skipping it costs nothing if it is known and $L > c$ minutes, in later confusion and repair, if it is not. A question costs $t \ge 0$ minutes, does not change what the reader knows, is answered wrongly by a reader who knows with probability $\sigma$, and correctly by one who does not with probability $\gamma$. Let $J = 1 - \sigma - \gamma > 0$.
(i) Without a question it is best to teach when $p < p^* = 1 - c/L$ and to skip otherwise.
(ii) The time a question saves, before its own cost, is single-peaked in $p$, with its maximum at $p^*$ equal to $c(1 - c/L)J = L\,p^*(1-p^*)\,J$.
(iii) Asking pays if and only if $t < c(1-c/L)J$ and
\[ \frac{t + \gamma(L-c)}{(1-\sigma)c + \gamma(L-c)} \;<\; p \;<\; \frac{(1-\gamma)(L-c) - t}{(1-\gamma)(L-c) + \sigma c}. \]
\end{proposition}

This is a calculation of the value of information~\cite{howard1966}, with the slip and guess rates of knowledge tracing~\cite{corbett1995}. The value of a question is the cost of a wrong skip, times the variance of the unknown state at the threshold, times the quality of the item, where $J$ is the index by which diagnostic tests are compared~\cite{youden1950}. With $c = 3$ and $L = 10$ minutes, a 30-second question with $\sigma = 0.10$ and $\gamma = 0.08$ is worth at most 103 seconds and pays only for priors between 0.33 and 0.88 (\Mlab). A yes-or-no question, with $\gamma = 0.5$, pays only between 0.65 and 0.79. Outside the window the system should teach without asking, or skip without asking.

The proposition treats one unit alone, a reader whose knowledge the question does not change, and one decision. Each is a simplification. With dependencies an answer about one unit moves others, and the one-step quantity is the expected fall in the risk of the whole plan, less the time of the question (Equation~\eqref{eq:value}). The one-step rule asks while that quantity is positive for some question, and then stops asking and carries out the plan. It can stop too early, since two questions can pay together when neither pays alone. Outside the window an answer can still be ignored, so the information in it is never worth less than nothing. It is only worth less than its time. Reducing uncertainty is not the aim: an uncertain unit of little consequence is not worth a question, and a nearly certain prerequisite on which the next explanation rests may be. The simulation of Section~\ref{sec:compute-search} implements this rule beside one that reduces uncertainty, and finds little difference between them on the graphs studied. And a question with feedback also teaches, so an attempt is an intervention as well as a measurement. The proposition does not model that.

\subsection{Choosing a route}
\label{sec:theory-content}

\begin{proposition}[Choice of route]
\label{prop:routes}
Suppose a goal can be reached by any of $m$ routes, each a set of $n$ units that suffices for the same goal, and that the reader knows each unit independently with probability $\kappa$, an idealization that ignores the prerequisite order within a route. An unknown unit costs one build and a known unit costs $\nu < 1$. Let $W_j$ be the number of units on route $j$ that the reader does not know.
(i) The cheapest route for this reader costs $\nu n + (1-\nu)\min_j W_j$. The expected saving against a fixed route, $\Delta_m = (1-\nu)\,(\E W_1 - \E \min_j W_j)$, is nonnegative and does not fall as $m$ grows.
(ii) If the routes share no unit, $\E \min_j W_j = \sum_{u=1}^{n} \Prob(W_1 \ge u)^m$ and
\[ \Delta_m \le (1-\nu)\,\sqrt{n\kappa(1-\kappa)}\;\frac{m-1}{\sqrt{2m-1}} . \]
As a share of the cost of one route the saving therefore falls at least as fast as $1/\sqrt{n}$.
(iii) If the routes have one common set of a fraction $o$ of their units and share nothing else, the saving is that of routes of $(1-o)n$ units that share nothing, and it vanishes as $o \to 1$.
(iv) If the route is chosen by a rule that carries no information about which units the reader knows, the expected saving is zero.
\end{proposition}

Choosing a route is a way to raise $\kappa$ without teaching anything. The saving in builds comes from the variation in how much of each route the reader already holds, which under independence is largest for readers who know about half the units. As a share of the cost of a fixed route the saving keeps growing until the reader knows 85 to 90 percent of the units, because the fixed route itself becomes cheap (Figure~\ref{fig:content}b). Either way it needs a unit-by-unit picture of the reader. For routes of 10 units that share nothing, the best of three costs 89, 79 and 77 percent of a fixed route when the reader knows 19, 47 and 53 percent of the units (\Mlab; a known unit costs a tenth of an unknown one). For routes of 30 units the figures are 93, 88 and 87 percent. Three routes that share five of their ten units save about a third less, and a choice based on a reading of the reader that is right on 80 percent of units keeps about 60 percent of the saving (\Ilab, Appendix~\ref{app:further}). The bound in part (ii) is a classical one on the expected extreme of a sample~\cite{hartley1954,gumbel1954}.

Independence is a strong assumption, and dependence can move the saving in either direction. Take three routes of ten units and a reader who knows half the units. Under independence the best route costs 78 percent of a fixed one. If knowledge is clustered within routes, so that the reader knows each route entirely or not at all, the best route costs 39 percent of a fixed one, a saving of 61 percent against 22. If the reader's knowledge is the same on every route, there is nothing to choose between and the saving is zero (\Mlab, \Ilab). Dependence across routes can also raise the saving. Let each route again be known entirely or not at all, each with probability one half, and let the reader always know one or two of the three routes and never none. A known route is then always on offer, and the best route costs 18 percent of a fixed one, against 39 percent when the routes are known independently of one another. So in these constructions clustering within a route raises the saving, a copy of the same knowledge on every route removes it, and negative dependence between routes raises it further. Other structures of dependence can behave differently, and no general direction follows. Under the assumptions of the proposition, units that the routes share lower the saving (part iii). Two further conditions are in the statement and should not be lost. The routes must reach the same goal, and a route that is shorter because it covers less is a different trade. And a route that is cheapest today may avoid a unit that later papers need, which Section~\ref{sec:design} takes up.

Table~\ref{tab:props} in Appendix~\ref{app:further} collects the thirteen results, the main assumption of each, and the decision it bears on.
\section{Computational results}
\label{sec:compute}

This section reports the computations. No reader took part in any of them. The graph structures are measurements on public records (\Dlab). Everything else is a model result (\Mlab, \Ilab). A computation that reproduces an equation checks the implementation of that equation. It does not check the equation as a model of people. The code and data are described in Appendix~\ref{app:code}.

The central question is how much a short assessment of a reader can save when the system's model of that reader's knowledge is wrong. Sections~\ref{sec:compute-graphs} to~\ref{sec:compute-exact} address it: the structure of eight proof graphs, a simulated diagnosis on them, and two checks on its conclusions, one with unequal costs and one against the exact optimum on small graphs. Section~\ref{sec:compute-gain} gives the scenarios of the time model and Section~\ref{sec:compute-routes} the choice of route. Table~\ref{tab:status} says which parts of the model are implemented and what each supports.

\begin{table}[t]
\centering
\caption{What is implemented in this paper, and what each part supports.}
\label{tab:status}
\small
\begin{tabularx}{\textwidth}{@{}L{4.6cm}L{4.6cm}Y@{}}
\toprule
Part of the model & Status & What it supports \\
\midrule
Choice of questions, and the plan to teach or skip (Equations~\eqref{eq:risk} and~\eqref{eq:value}) & Implemented on eight graph structures, with invented readers & A completed experiment on diagnostic decisions \\
\addlinespace[2pt]
The best policy for that problem & Computed exactly on 23 small graphs of 8 to 10 units & A reference for the one-step rule \\
\addlinespace[2pt]
Teaching, practice and returns as actions (Equation~\eqref{eq:bellman}) & Posed. No model of learning, and no policy & Nothing computed \\
\addlinespace[2pt]
The time model and its three indices & Computed at assumed constants and over sampled ranges & Scenarios, not estimates \\
\addlinespace[2pt]
A check with a contract (Section~\ref{sec:design-example}) & One worked example, a finite numerical test & An illustration, not a validated instrument \\
\addlinespace[2pt]
Speed at equal delayed quality (Equation~\eqref{eq:speed}) & Defined and not measured & The outcome for later work. Neither the indices nor the plan time estimates it \\
\addlinespace[2pt]
What readers know & Assumed, in four generative forms & The shape of a proof graph does not validate a model of people \\
\bottomrule
\end{tabularx}
\end{table}

\subsection{The structure of eight proof graphs}
\label{sec:compute-graphs}

Proposition~\ref{prop:locate} bounds the number of questions that recover a reader's state in terms of the shape of the dependency graph. To see what the bounds mean we need graphs. Research articles do not publish theirs. Formal proofs do. Projects that formalize a result in the Lean proof assistant~\cite{demoura2021} commonly publish a \emph{blueprint}: a human-written plan of the proof whose definitions and lemmas are linked by declared dependencies~\cite{massot2020}. We use eight projects that publish one dependency graph for the whole document, as retrieved on 5 December 2026. They are the polynomial Freiman-Ruzsa conjecture~\cite{gowers2025,pfr2023repo}, Carleson's theorem~\cite{becker2024}, sphere eversion~\cite{vandoorn2023}, the prime number theorem and its extensions~\cite{pnt2024repo}, implications among equational laws of magmas~\cite{bolan2025}, the Kelley-Meka bound on Roth numbers~\cite{apap2023repo}, sphere packing in dimension 8~\cite{spherepacking2024repo}, and infinity-cosmos theory~\cite{cosmos2024repo}. Three further projects that we looked at publish their graphs by chapter or by section only and were left out~\cite{liquid2021repo,flt2023repo,connf2022repo}. The eight are a convenience sample of projects known to us. They are not the result of a documented search, and many other projects use the same tool. The graphs are written by the project authors and are not machine-checked, and several projects are still in progress.

These graphs are a case study of structure. A link in a blueprint records what a proof invokes, which is not the same as what a reader needs (Section~\ref{sec:model-units}), and a node can hold very different amounts of work, so a count of nodes is not a count of minutes. For each graph we computed the longest chain, the largest antichain, a minimum cover by chains, and the exact number of down-closed sets, which is the number of reader states that Definition~\ref{def:state} allows. Table~\ref{tab:graphs} gives the results, and Figure~\ref{fig:graphs} in Appendix~\ref{app:further} shows them as shares of the units.

\begin{table}[t]
\centering
\caption{Eight published proof dependency graphs (\Dlab, \Ilab). Depth is the number of units on the longest chain. The last two columns bound the error-free yes-or-no questions needed in the worst case to recover a state exactly: the least that any strategy needs, $\lceil \log_2 i(U) \rceil$, and the number that binary search uses along the minimum chain cover that our matching finds (Proposition~\ref{prop:locate}). A minimum chain cover is not unique, and another one gives a different number in the last column.}
\label{tab:graphs}
\small
\begin{tabularx}{\textwidth}{@{}Yrrrrrrr@{}}
\toprule
 & & & & Largest & $\log_2$ of & \multicolumn{2}{c}{Questions} \\
\cmidrule(l){7-8}
Result formalized & Units & Links & Depth & antichain & states & least & chain search \\
\midrule
Kelley-Meka bound & 49 & 61 & 12 & 17 & 24.06 & 25 & 39 \\
Sphere eversion & 73 & 101 & 11 & 31 & 40.01 & 41 & 63 \\
Infinity-cosmos theory & 85 & 103 & 9 & 38 & 48.54 & 49 & 66 \\
Sphere packing in dimension 8 & 158 & 254 & 19 & 46 & 62.97 & 63 & 110 \\
Carleson's theorem & 179 & 212 & 24 & 74 & 96.02 & 97 & 150 \\
Equational theories & 214 & 185 & 10 & 148 & 168.52 & 169 & 200 \\
Polynomial Freiman-Ruzsa conjecture & 219 & 403 & 25 & 63 & 87.74 & 88 & 143 \\
Prime number theorem and extensions & 403 & 567 & 17 & 171 & 214.70 & 215 & 326 \\
\bottomrule
\end{tabularx}
\end{table}

The graphs are wide. The largest antichain holds between 29 and 69 percent of the units. A graph of 219 units has $2^{87.74}$ possible states under the model, and recovering one of them exactly takes at least 88 error-free questions and at most 143 by the chain search we ran. Across the eight graphs the least possible number is 40 to 79 percent of the units, and 40 to 58 percent without the equational theories project, in which 64 of the 214 units have no declared link. Chain search along the cover we found uses 65 to 93 percent. The general guarantee of $3.73 \log_2 i(U)$ questions~\cite{linial1985central} exceeds the number of units in every one of the eight. With answers that carry 0.56 bits each (slip 0.10, guess 0.08) and a uniform prior, ten questions leave the chance of naming the state wrongly above 0.72 on the smallest graph and above 0.92 on the one with 219 units (\Mlab; Proposition~\ref{prop:locate}, part iii).

So exact recovery from scratch is out of reach of a short assessment on graphs of this shape. That is a property of the state model on these graphs and not of any questioning method, and it does not say what an interview needs, because a system needs decisions and not the state. Two costs of exact recovery should be kept apart. The least possible number of questions is a lower bound. At half a minute a question and three minutes to teach a unit it comes to 7 to 13 percent of the time of teaching everything, and it is necessary and may not be sufficient. Chain search is a strategy, and in the error-free model it recovers the state at 11 to 16 percent of that time. Both shares follow from assumed costs and neither is a measured burden on a reader: for a paper of 219 units they stand for at least 88 questions, and 143 by chain search. With answers that err, neither number guarantees recovery.

\subsection{Simulated diagnosis}
\label{sec:compute-search}

Propositions~\ref{prop:locate} and~\ref{prop:window} point to a prior and a decision rule. We simulated both on the eight graphs, with baselines and with deliberate mismatches between what the system assumes and how its readers are (\Ilab). The simulation implements the diagnostic problem of Section~\ref{sec:model-decision}: which question to ask, when to stop asking, and whether to teach or skip each unit. Questions measure and do not teach, and nothing in it models learning, forgetting or a delayed test.

\emph{Readers.} In the base case each simulated reader has an expertise drawn uniformly between 0.01 and 0.15. Each unit is mastered directly with that probability, and a reader who has mastered a unit knows everything it rests on, so the state is the down-closure of the mastered units. Readers know 41 percent of units on average, and between 15 and 64 percent depending on the graph.

\emph{System.} The system holds 3{,}000 states sampled from that process and reweights them after each answer. Answers are noisy: a reader who knows a unit answers wrongly with probability 0.10, and one who does not answers rightly with probability 0.08. After each answer the system plans. It teaches a unit when the probability that the reader knows it is below $1 - c/L = 0.7$, with $c = 3$ minutes to teach and $L = 10$ minutes lost when a unit the reader lacks is skipped (Proposition~\ref{prop:window}), and each question costs half a minute. The ten minutes are a modeled penalty and not a measured time of repair. The plan time includes the questions and is given relative to teaching every unit. A tutor who knew the state would teach exactly the units the reader lacks.

\emph{Ways of choosing the question.} Four rules use the graph model. The first asks about a random unit. The second asks about the unit whose probability of being known is nearest one half. The third asks, among the 25 most uncertain units, about the one whose answer is expected to lower the summed uncertainty over all units the most. The fourth asks, among up to 30 candidates near the decision threshold or near one half, about the one of greatest net value (Equation~\eqref{eq:value}). It looks one step ahead, and over those candidates and not over every unit. It also ends the questions: when no candidate is expected to save more than the half minute it costs, or at a cap of 40 questions, the system stops asking and carries out the plan. The third and fourth rules search different candidate sets, so the main comparison is between two procedures as implemented. Section~\ref{sec:compute-exact} runs both criteria on one candidate set, and Appendix~\ref{app:code} gives the procedure step by step.

\emph{Two other models of the reader.} A scalar model has one level for each reader and one difficulty for each unit, and no prerequisite links. It is fitted to the graph prior and is not independent of it. Its difficulties are set so that its prior unit probabilities equal those of the graph prior. The spread of its level is the one of eight candidate values that brings the spread of the share known nearest that of the graph prior. That second fit is approximate: across the eight graphs the scalar model's spread is 91 to 103 percent of the target, and on four graphs the largest candidate value was chosen (Appendix~\ref{app:code}). When the system's links are made wrong, the scalar model inherits the changed unit probabilities. It is therefore a test of what explicit links add to the same prior information, and not a model built without the graph. A mixed model holds both, starts with equal weight on each, and reweights them by how well each predicted the answers so far. Both choose questions by expected saving and use the same stopping rule.

\emph{Kinds of reader.} Besides readers as the system assumes, we drew three other kinds. In the second, knowledge is built upward: a unit can be known only if all its prerequisites are, and is then known with a probability specific to the reader, set graph by graph so that these readers know the same share of the units as the system expects, to within three points. The system is then right about how much its readers know and wrong about where. The third kind uses the same upward process with one range of probabilities for every graph, so that the share known is also wrong, by up to 36 points on one graph. The fourth kind violates the state model itself: readers are drawn by the assumed process and then lose each known unit with probability 0.2, so that they hold results whose prerequisites they lack. The expertise range of the process is scaled up, graph by graph, so that the share known after the loss again matches what the system expects to within three points. Only 7 percent of those states are closed downward.

There are 150 readers on each graph and one seed for the main results. At ten questions chosen by expected saving, standard errors over readers on a single graph are at most 0.015 for the share of teach-or-skip decisions that are right and at most 0.032 for the plan time. The same readers face every rule, and their answers are drawn separately for each rule. Differences between rules are therefore paired by reader, and they still carry the noise of two sets of answers. For each difference we give the mean over the eight graphs with a 95 percent $t$ interval that treats the graphs as the units. The intervals describe these eight graphs and one seed. They are not tests of equivalence. No setting of the simulation was fitted to the graphs, but all were chosen by us with the graphs in hand, and eight graphs are a small sample.

\begin{table}[t]
\centering
\caption{Simulated diagnosis on eight proof graphs: time of the resulting plan, questions included, relative to teaching every unit (\Ilab). Means over the graphs, 150 readers each. Columns give the plan after 10 and 20 questions and at the point where the stopping rule ends the questions, with the mean number of questions asked in parentheses. Questioning is capped at 40 questions. For 5 to 49 percent of readers, depending on the model and the kind of reader, the rule had not stopped by then, so the numbers in parentheses are means under the cap. Lower is better, and 1 is teaching everything.}
\label{tab:diagnosis}
\small
\begin{tabularx}{\textwidth}{@{}Yrrrrrrrrr@{}}
\toprule
 & \multicolumn{3}{c}{Readers as assumed} & \multicolumn{3}{c}{Another kind, same share} & \multicolumn{3}{c}{States not closed} \\
\cmidrule(lr){2-4}\cmidrule(lr){5-7}\cmidrule(l){8-10}
Model and rule & 10 & 20 & Stop & 10 & 20 & Stop & 10 & 20 & Stop \\
\midrule
No question & \multicolumn{3}{c}{0.94} & \multicolumn{3}{c}{1.03} & \multicolumn{3}{c}{0.99} \\
Graph, random unit & 0.78 & 0.75 & & 1.03 & 1.01 & & 0.93 & 0.92 & \\
Graph, most uncertain unit & 0.73 & 0.72 & & 1.03 & 1.01 & & 0.90 & 0.90 & \\
Graph, fall in uncertainty & 0.71 & 0.71 & & 0.95 & 0.93 & & 0.89 & 0.89 & \\
Graph, expected saving & 0.71 & 0.70 & 0.71 (22) & 0.94 & 0.92 & 0.92 (16) & 0.89 & 0.89 & 0.89 (22) \\
Scalar, expected saving & 0.79 & 0.77 & 0.75 (27) & 1.00 & 0.96 & 0.93 (28) & 0.91 & 0.88 & 0.86 (29) \\
Mixed, expected saving & 0.72 & 0.71 & 0.70 (23) & 0.94 & 0.92 & 0.91 (21) & 0.89 & 0.88 & 0.87 (26) \\
Tutor who knows the state & \multicolumn{3}{c}{0.59} & \multicolumn{3}{c}{0.58} & \multicolumn{3}{c}{0.57} \\
\bottomrule
\end{tabularx}
\end{table}

\begin{figure}[t]
\centering
\includegraphics[width=\textwidth]{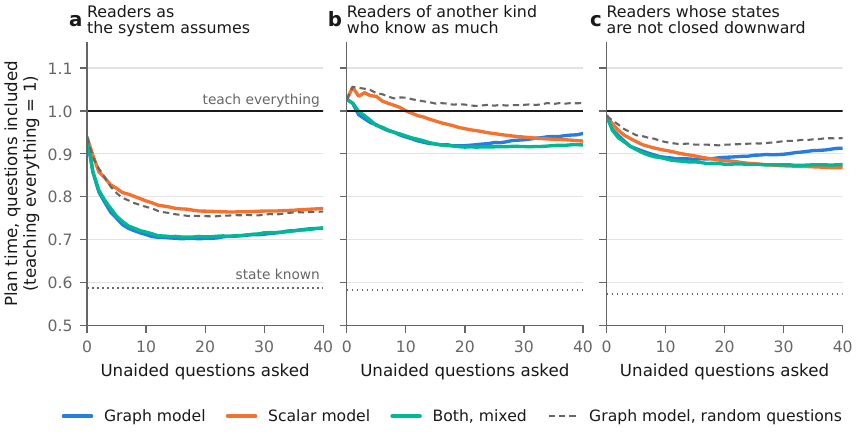}
\caption{Simulated diagnosis: time of the plan, questions included, against the number of unaided questions asked, for three kinds of reader (\Ilab). Means over eight proof graphs, 150 readers each. Solid lines choose questions by expected saving under a graph model of the reader, a scalar model, and a mixture of the two. The dashed line asks about random units under the graph model. The dotted line is a tutor who knows the state. The curves rise at the right because each question costs half a minute.}
\label{fig:diagnosis}
\end{figure}

Table~\ref{tab:diagnosis} and Figure~\ref{fig:diagnosis} give the main results. Seven things follow.

\emph{With a prior that fits, the system after ten questions has most of the attainable saving.} Before any question the plan takes 94 percent of the time of teaching everything, and a tutor who knew the state would need 59 percent. After ten questions chosen by expected saving the plan is at 71 percent. Computed from these mean plan times, the system then has 70 percent of the saving of a tutor who knows the state. The prior alone has 15 percent. The questions add 55 points, and they close 65 percent of the gap that the prior left. Graph by graph the share runs from 21 to 88 percent, with a mean of 63 percent, and the plan from 44 to 97 percent of teaching everything. The share of units that the reader lacks and the plan skips falls from 4 to 2 percent, and the share of known units that it teaches falls from 68 to 34 percent.

\emph{Choosing by expected saving and choosing by the fall in uncertainty give similar mean plan times.} With readers as assumed the two rules give 0.711 and 0.710 at ten questions and 0.703 and 0.707 at twenty. Paired by reader, the difference is $+0.002$ at ten questions (interval $-0.005$ to $+0.008$) and $-0.004$ at twenty ($-0.007$ to $-0.001$). The difference is expected saving less fall in uncertainty, so a negative value favors expected saving. Over five other seeds it is $-0.003$ at ten, from $-0.007$ to $+0.003$. With readers of another kind the expected-saving rule is ahead, by 0.008 at ten questions ($-0.016$ to $-0.0004$) and by 0.014 at twenty ($-0.022$ to $-0.007$), where it is ahead on all eight graphs. Over five other seeds it is ahead in each, by 0.006 on average. These are small differences in mean modeled cost under the tested settings. They do not show that the two rules are equivalent. They are small beside the distance between the two kinds of reader, 0.71 against 0.94 at ten questions. Both rules beat the most uncertain unit (0.73) and a random unit (0.78).

\emph{The stopping rule does about as well as a number of questions fixed without hindsight, and no better.} Under the cap of 40 questions, which 28 percent of readers reached, the rule asks 22 questions on average and ends at 0.707. One number for all graphs chosen with hindsight, 19, gives 0.702, and the best number for each graph chosen with hindsight gives 0.695. Both are optimistic references, because they are chosen on the results they are scored on. A number chosen for each graph from the other seven graphs gives 0.706, against 0.707 for the rule. With readers of another kind the rule ends at 0.923 against 0.919 for a number chosen that way, and with states not closed at 0.895 against 0.887, so there the rule is slightly behind. The rule stops after 8 questions on the smallest graph and after more than 30 on the two largest. The plan time is flat between 10 and 25 questions, so little depends on where the questioning ends, and it rises after that because the questions cost more than they save.

\emph{The graph model beats the scalar model when its structure is right, and loses its edge after about twenty questions when it is wrong.} With readers as assumed, the scalar model is at 0.79 after ten questions against 0.71, a paired difference of 0.078 (0.042 to 0.114). At ten questions the scalar model is behind the graph model in every case we ran, the mismatched ones included. With readers of another kind who know as much, the graph model is at 0.94 after ten questions, which is 15 percent of the saving of a tutor who knows the state (from mean plan times; by graph the share runs from $-5$ to 30 percent, with a mean of 12). The scalar model is slower to start, at 1.00 after ten questions, and catches up by 40 questions (0.93 against 0.95). When states are not closed downward, the scalar model is ahead from about twenty questions on. Every model then skips more of the units that readers lack. The share rises from 10 percent before any question to 20 percent after ten under the graph model and to 18 percent under the scalar model, and after twenty it is 23 against 18 percent. The few points by which the graph model is worse are consistent with its inferring prerequisites from the units above them.

\emph{A mixture of the two models is the most even across the cases tested.} It is within 0.01 of the better model in every case in the table. It ends at 0.70, 0.91 and 0.87 for the three kinds of reader, against 0.71, 0.92 and 0.89 for the graph model and 0.75, 0.93 and 0.86 for the scalar model. Paired by reader where the questions end, the mixture differs from the graph model by $-0.005$ ($-0.011$ to $+0.001$), $-0.012$ ($-0.024$ to $-0.001$) and $-0.026$ ($-0.037$ to $-0.016$). In these cases hedging across models of the reader costs almost nothing when the graph model is right and helps a little when it is wrong. It is not shown to dominate in general, and a mixture can still be confidently wrong when both models leave out the same thing.

\emph{A level set too low is corrected in the case tested. A wrong structure is not.} When readers follow the assumed process and are far more expert than the system expects, knowing 75 percent of the units against an expected 42, the system after ten questions has 75 percent of the saving of a tutor who knows the state. When the share known is right and the structure is wrong, it has 15 percent. When both are wrong, the system starts with a plan that takes 13 percent longer than teaching everything and reaches 0.95 after ten questions, about what it reaches when only the structure is wrong.

\emph{Under a wrong structure the saving is small, depends on the model, and can fail to appear.} With readers of another kind who know as much, the plan with no question is 3 percent slower than teaching everything, so the prior alone does harm. After ten questions the graph model is at 0.94 on average, between 0.84 and 1.01 by graph, and below teaching everything on six of the eight graphs. Where its questions end it is at 0.92. The mixture ends at 0.91 and is below teaching everything on seven graphs. A short assessment under this mismatch therefore still pays a little on average, question time included, and on some graphs it does not pay.

\begin{table}[t]
\centering
\caption{Stress tests of the simulated diagnosis (\Ilab). Plan time after 10 and 20 questions chosen by expected saving, relative to teaching every unit; means over the eight graphs, 100 readers each. The first block has readers as the system assumes, and the second has readers of another kind who know as much.}
\label{tab:stress}
\small
\begin{tabularx}{\textwidth}{@{}Yrrrrrrr@{}}
\toprule
 & No & \multicolumn{2}{c}{Graph model} & \multicolumn{2}{c}{Scalar model} & \multicolumn{2}{c}{Mixed} \\
\cmidrule(lr){3-4}\cmidrule(lr){5-6}\cmidrule(l){7-8}
Setting & question & 10 & 20 & 10 & 20 & 10 & 20 \\
\midrule
Central: slip 0.10, guess 0.08 & 0.96 & 0.71 & 0.71 & 0.80 & 0.78 & 0.72 & 0.71 \\
Slip 0.05, guess 0.02 & 0.96 & 0.70 & 0.70 & 0.78 & 0.76 & 0.70 & 0.70 \\
Slip 0.20, guess 0.25 & 0.96 & 0.79 & 0.76 & 0.85 & 0.82 & 0.80 & 0.77 \\
Slip 0.20, guess 0.25, system assumes central & 0.96 & 0.80 & 0.81 & 0.87 & 0.85 & 0.81 & 0.80 \\
20 percent of the system's links wrong & 1.00 & 0.84 & 0.84 & 0.87 & 0.85 & 0.84 & 0.83 \\
40 percent of the system's links wrong & 1.01 & 0.93 & 0.92 & 0.94 & 0.91 & 0.92 & 0.90 \\
Readers far more expert than assumed & 0.82 & 0.44 & 0.43 & 0.49 & 0.45 & 0.45 & 0.43 \\
\addlinespace[3pt]
Another kind: central rates & 1.02 & 0.93 & 0.91 & 0.98 & 0.95 & 0.93 & 0.91 \\
Another kind: slip 0.20, guess 0.25 & 1.02 & 0.98 & 0.97 & 1.01 & 1.00 & 0.98 & 0.97 \\
Another kind: those rates, system assumes central & 1.02 & 1.01 & 1.01 & 1.04 & 1.02 & 1.00 & 0.99 \\
\bottomrule
\end{tabularx}
\end{table}

\paragraph{Stress tests.} Table~\ref{tab:stress} varies what was held fixed. Noisier answers cost about a third of the gain from ten questions: at a slip rate of 0.20 and a guess rate of 0.25 the plan after ten questions is at 0.79 in place of 0.71, against 0.96 with no question. With readers of another kind they cost more than half of a smaller gain (0.98 in place of 0.93, against 1.02). A system that is also wrong about those rates loses a little more. A dependency graph with wrong links costs more: with 20 percent of the system's links wrong the plan is at 0.84, and with 40 percent at 0.93, at which point the scalar model does as well after twenty questions. A share of wrong links understates the change in the prerequisite relation. With 20 percent of the links wrong, 41 percent of the original pairs in which one unit lies below another are lost (29 to 57 percent by graph), and new pairs amounting to 28 percent of the original number are added. With 40 percent wrong, 65 percent are lost. When the structure of knowledge and the error rates are both wrong, no model brings the plan more than 0.02 below teaching everything in ten or twenty questions. Over five seeds the plan after ten questions under the graph model ranges from 0.696 to 0.713 with readers as assumed and from 0.920 to 0.942 with readers of another kind, and in every seed the scalar model is behind the graph model at ten questions.

The belief of the graph model is a weighted sample of states, and it degenerates as answers come in. With 3{,}000 sampled states and readers as assumed, the effective number of states falls to 86 after ten questions and to 31 after twenty, when 44 percent of readers have fewer than ten effective states. With readers of another kind it falls to 9 after twenty questions. A posterior that puts weight on states outside the sample cannot be recovered by reweighting. The plan time is not sensitive to this within the range we tried: with 1{,}000, 3{,}000 and 10{,}000 sampled states the plan after ten questions is 0.72, 0.71 and 0.71. The probabilities are another matter. With readers as assumed, the calibration error of the system's unit probabilities is 0.01 after ten questions and 0.03 after twenty. With readers of another kind the calibration error after ten questions is 0.24 for the graph model, 0.15 for the scalar model and 0.21 for the mixture. A system in that position is confidently wrong, and nothing in its own belief tells it so.

\paragraph{What the simulation shows and does not show.} It shows that plan time differs far more between readers who fit the system's model of how knowledge is arranged and readers who do not than between ways of choosing questions or of ending them. That contrast is between two populations of readers. It changes the readers as well as the fit of the model, and it does not isolate what a wrong model costs. Section~\ref{sec:compute-exact} holds the readers fixed on small graphs. It shows that a simple model of the reader is behind a graph model at ten questions in every case. With twenty or more questions it comes level with the graph model or passes it when the graph or the state model is wrong, and mixing the two was a cheap hedge in these cases. We have not traced plan time against the rate of units wrongly skipped under each kind of error, which a robust rule would need (Appendix~\ref{sec:extensions-mechanisms}). It does not show what a questionnaire will do with people. The readers are invented. Their knowledge does not change during the diagnosis, although a question with feedback teaches. In the main simulation every unit costs the same to teach and to miss, and Section~\ref{sec:compute-exact} varies that. Each probe targets exactly one modeled unit, and its answer follows the stated slip and guess rates. Whether real items would measure their units, or draw on other units as well, is not estimated. Concepts that the paper assumes and the graph omits are not modeled. And the eight graphs come from formal proofs. A next step that needs no readers is to make the system's uncertainty about the graph and the state model part of its belief, and to let questions teach as well as measure (Appendix~\ref{sec:extensions-mechanisms}).

\subsection{Two checks: unequal costs, and the exact optimum on small graphs}
\label{sec:compute-exact}

Two features of the main simulation could explain why the two ways of choosing a question behave alike. Every unit costs the same, and the rule that the decision problem recommends is implemented as an approximation: one step ahead, over a limited candidate set, with a sampled belief. We checked both (\Ilab).

\paragraph{Unequal costs.} With equal costs, the unit whose answer removes the most uncertainty is often the unit whose answer changes the plan most. We repeated the simulation with unequal costs, at the scale of the stress tests: 100 readers a graph and up to 20 questions. In the first setting the time to teach a unit varies between half a minute and nine and a half. In the second the penalty for a missing unit grows with the number of units that rest on it. In the third, 5 percent of the units that others rest on cost six times as much to miss. In the fourth only the units at or below one result count, 24 percent of the graph on average, and the other units cost nothing. In all four the fall in uncertainty is summed over the units that count. Table~\ref{tab:costs} gives the results.

\begin{table}[t]
\centering
\caption{Simulated diagnosis with unequal costs (\Ilab). Plan time, questions included, relative to teaching every unit that counts; means over the eight graphs, 100 readers each. The third column runs the uncertainty criterion on the candidate set of the expected-saving rule. The first block has readers as the system assumes, and the second has readers of another kind who know as much.}
\label{tab:costs}
\small
\begin{tabularx}{\textwidth}{@{}Yrrrrrrr@{}}
\toprule
 & No & \multicolumn{2}{c}{Fall in uncertainty} & \multicolumn{2}{c}{Expected saving} & Mixed & Tutor who \\
\cmidrule(lr){3-4}\cmidrule(lr){5-6}
Costs & question & 10 & same set, 10 & 10 & stop & 10 & knows \\
\midrule
Teaching time varies & 0.84 & 0.69 & 0.69 & 0.69 & 0.68 & 0.70 & 0.59 \\
Penalty grows with dependents & 0.98 & 0.72 & 0.72 & 0.72 & 0.70 & 0.73 & 0.59 \\
A few costly prerequisites & 0.96 & 0.72 & 0.72 & 0.72 & 0.71 & 0.73 & 0.59 \\
One goal & 0.86 & 0.54 & 0.52 & 0.53 & 0.50 & 0.53 & 0.41 \\
\addlinespace[3pt]
Another kind: teaching time varies & 0.88 & 0.87 & 0.87 & 0.86 & 0.87 & 0.85 & 0.58 \\
Another kind: penalty grows with dependents & 1.03 & 0.96 & 0.97 & 0.93 & 0.92 & 0.94 & 0.58 \\
Another kind: a few costly prerequisites & 1.02 & 0.94 & 0.94 & 0.93 & 0.92 & 0.93 & 0.58 \\
Another kind: one goal & 1.05 & 0.86 & 0.85 & 0.83 & 0.84 & 0.83 & 0.52 \\
\bottomrule
\end{tabularx}
\end{table}

With readers as assumed, the two criteria stay within 0.01 of each other at ten questions in every setting, and every interval of the difference from the uncertainty rule as implemented includes zero. With readers of another kind the expected-saving rule is ahead in every setting, by 0.010 to 0.029 at ten questions. The interval excludes zero when teaching time varies ($-0.015$ to $-0.008$), when the penalty grows with dependents ($-0.038$ to $-0.007$) and with a few costly prerequisites ($-0.017$ to $-0.002$), and includes it for one goal ($-0.062$ to $+0.004$). With equal costs, on one candidate set and at this scale, the two criteria give 0.718 and 0.714 with readers as assumed and 0.937 and 0.931 with readers of another kind. So unequal costs do favor a criterion that looks at the plan over one that looks at uncertainty, mainly when the model of readers is wrong. Against the rule as implemented the advantage is at most 0.03 of the time of teaching everything, and on one candidate set at most 0.035. The two kinds of reader differ by far more. With equal costs the plan after ten questions is at 0.93 with readers of another kind and at 0.71 with readers as assumed, a difference of about 0.22. That contrast changes the readers as well as the fit of the model, so it is not the cost of a wrong model alone. The small graphs below hold the true readers fixed and isolate that cost.

\paragraph{The exact optimum on small graphs.} On a small graph the diagnostic problem can be solved exactly. From each of the eight graphs we took the first results in the order of the graph, up to three, whose down-sets have 8 to 10 units. A down-set is the part of the graph that a reader with that one goal needs. That gives 23 small graphs, with 15 to 121 states each. They are not independent: two have the same shape, and some taken from one graph share units. On each, the belief is exact, every unit not yet asked is a candidate, and dynamic programming over sets of answers gives the policy that minimizes expected plan time plus question time, with each unit asked at most once. Every rule is then scored exactly, with no sampling. Readers are as in the main simulation, who know 21 percent of these units, or more expert, with an expertise between 0.05 and 0.50, who know 54 percent. Costs are equal or unequal. In the unequal case the time to teach a unit is $3e^{0.7z}$ minutes, kept between 0.5 and 9.5. The penalty for missing it is $10e^{0.7z'}$ minutes, kept between 1.2 times the teaching time and 60. Here $z$ and $z'$ are standard normal, and each graph has three such draws. The true readers are as assumed or of another kind who know as much. In the second case each rule decides with the system's belief and is scored against the true readers, and one more policy is added: the optimum for a system that had the right model. Table~\ref{tab:exact} gives the means.

\begin{table}[t]
\centering
\caption{An exact reference on 23 small graphs of 8 to 10 units (\Ilab). Expected plan time, questions included, relative to teaching every unit, computed by enumeration with no sampling. The two rules with a fixed number of questions are each given their best number, chosen with hindsight. The one-step rule is the expected-saving rule of the main simulation over every unit, with its stopping test. Means over 23 problems with equal costs and 69 with unequal costs.}
\label{tab:exact}
\small
\begin{tabularx}{\textwidth}{@{}Yrrrrrrr@{}}
\toprule
 & & \multicolumn{2}{c}{Best fixed number} & One-step & \multicolumn{2}{c}{Optimum} & Tutor \\
\cmidrule(lr){3-4}\cmidrule(lr){6-7}
Readers and costs & No & Uncer- & One- & rule with & system's & right & who \\
 & question & tainty & step & stopping & belief & model & knows \\
\midrule
\multicolumn{8}{@{}l}{\emph{Readers as in the main simulation (21 percent known)}} \\
As assumed, equal costs & 1.00 & 0.95 & 0.95 & 0.93 & 0.91 & 0.91 & 0.79 \\
As assumed, unequal costs & 0.98 & 0.93 & 0.92 & 0.91 & 0.90 & 0.90 & 0.80 \\
Another kind, equal costs & 1.00 & 0.99 & 0.99 & 1.00 & 1.00 & 0.96 & 0.79 \\
Another kind, unequal costs & 0.98 & 0.97 & 0.95 & 0.96 & 0.96 & 0.93 & 0.80 \\
\addlinespace[3pt]
\multicolumn{8}{@{}l}{\emph{More expert readers (54 percent known)}} \\
As assumed, equal costs & 0.97 & 0.67 & 0.67 & 0.65 & 0.64 & 0.64 & 0.46 \\
As assumed, unequal costs & 0.82 & 0.64 & 0.63 & 0.62 & 0.61 & 0.61 & 0.47 \\
Another kind, equal costs & 0.97 & 0.72 & 0.72 & 0.76 & 0.72 & 0.66 & 0.46 \\
Another kind, unequal costs & 0.81 & 0.69 & 0.68 & 0.68 & 0.68 & 0.63 & 0.47 \\
\bottomrule
\end{tabularx}
\end{table}

Three things follow. First, when the model fits, the one-step rule loses 0.008 to 0.025 of the time of teaching everything against the optimum. That is 3 to 4 percent of what the optimum gains from its questions with the more expert readers. It is 13 to 27 percent with the readers of the main simulation, for whom questions gain little on graphs this small. The largest loss on any one graph is 0.089. The rule asks fewer questions than the optimum, 1.4 against 2.5 and 4.0 against 4.3, which is what a rule does that cannot see two questions paying together. Second, with an exact belief and every unit a candidate, the mean plan times of the two criteria are still within 0.001 of each other at equal costs, each at its best fixed number of questions. At unequal costs the expected-saving criterion is ahead by 0.004 to 0.014. On these small graphs the near-equality at equal costs therefore does not come from a sampled belief or from the candidate search, because it remains when both are removed. Unequal costs open a small gap there. In the full simulation the gap appears mainly when the model of readers is wrong, with equal or unequal costs (Table~\ref{tab:costs}), and no run at full size uses an exact belief. Third, a wrong model costs more than the one-step approximation does. With readers of another kind, the optimum computed under the system's belief is 0.04 to 0.06 slower than the optimum for a system with the right model, on the same readers. Optimizing under the wrong model does not remove that penalty, and it does not consistently beat the simpler rules that share its belief. At equal costs it does not beat the uncertainty rule at its best fixed number of questions, chosen with hindsight: 1.00 against 0.99 with the readers of the main simulation, and 0.72 against 0.72 with more expert ones. It does improve on the one-step rule with its stopping test for the more expert readers, 0.72 against 0.76. At unequal costs it is ahead of the uncertainty rule by 0.005 and 0.014. Against the one-step rule at its best fixed number it is behind by 0.009 in one case and level in the other. In these cases better optimization helped a little in places and did not make up for a wrong model.

These graphs are small, each has one result at the top, and the readers are invented. The check does not show what an optimal policy would do on graphs of hundreds of units, where it cannot be computed this way.

\subsection{Scenarios of the time model}
\label{sec:compute-gain}

\begin{figure}[t]
\centering
\includegraphics[width=\textwidth]{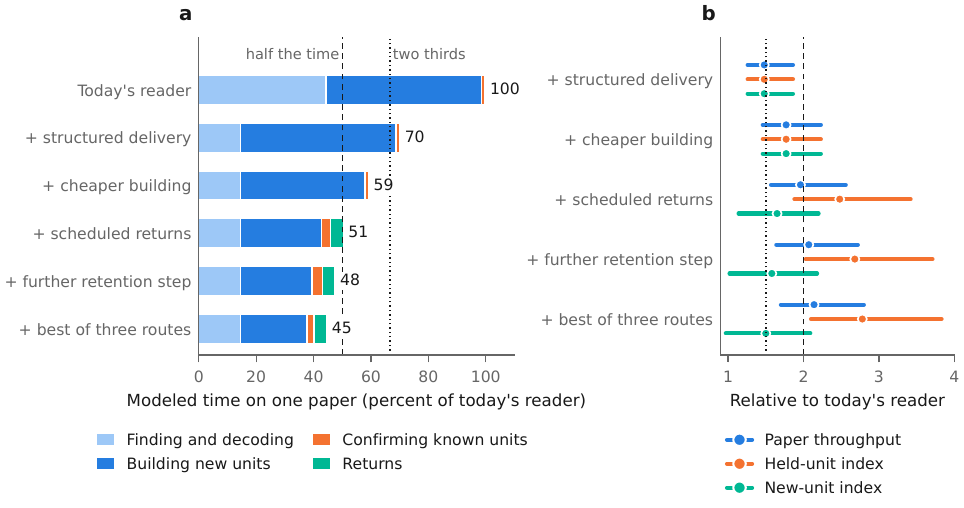}
\caption{Scenarios of the time model (\Mlab, \Ilab). (a) Modeled time on one paper as levers are added, at the constants of Table~\ref{tab:scenarios}, by part. The dashed line marks half the time of today's reader and the dotted line two thirds. (b) The same five cumulative scenarios over 20{,}000 settings of the constants sampled from the first set of ranges of Table~\ref{tab:ranges}: median and 5th to 95th percentile of paper throughput, of the held-unit index and of the new-unit index, relative to today's reader. The spread is that of the sampled ranges, which are judgments. It is not the uncertainty of an estimate.}
\label{fig:scenarios}
\end{figure}

The diagnosis study concerns one part of a reader's time, the choice of what to teach. Equation~\eqref{eq:time} lets us ask where a saving of time on a whole paper could come from. Table~\ref{tab:scenarios} and Figure~\ref{fig:scenarios}a apply it to one reader, adding one lever at a time. The constants are illustrative. None has been measured for research articles. Exposure is 40 percent of a first reading of an all-new paper ($f = 0.4$). Confirming a known unit costs a tenth of building it ($\nu = 0.1$). A paper teaches a tenth of the stock the reader does not yet know ($\lambda = 0.1$). Today's reader keeps 70 percent of what they know from one paper to the next ($\rho = 0.70$), and so opens a new paper knowing 19 percent of its units. Structured delivery divides exposure time by three. A better activity lowers the cost of building a unit by 20 percent. Scheduled returns raise retention to 90 percent at a cost of 4 percent of a first reading per paper. A further step assumes that retention rises to 92 percent. That value is an assumption, and no source in Appendix~\ref{sec:body} gives it. A choice among three routes of ten units that share nothing is the most favorable case of Proposition~\ref{prop:routes} under independence.

\begin{table}[t]
\centering
\caption{Modeled time on one paper as levers are added, for a reader who keeps 70 percent of what they know from one paper to the next (\Mlab). Time is a percentage of today's reader. Throughput is its reciprocal. Held is the held-unit index, $\rho/T$, and New is the new-unit index, $\rho(1-\kappa^*)/T$, both relative to today's reader (Section~\ref{sec:model-time}). In the last cumulative row New counts only the units that the chosen route makes the reader build (Appendix~\ref{app:constants}). All constants are assumptions, and no column is a measured gain in learning.}
\label{tab:scenarios}
\small
\begin{tabularx}{\textwidth}{@{}Yrrrrrrrrr@{}}
\toprule
Scenario & $s$ & $q$ & $\rho$ & $r$ & $\kappa^*$ & Time & Throughput & Held & New \\
\midrule
Today's reader & 1 & 0 & 0.70 & 0 & 0.19 & 100 & 1.00 & 1.00 & 1.00 \\
+ structured delivery & 3 & 0 & 0.70 & 0 & 0.19 & 70 & 1.42 & 1.42 & 1.42 \\
+ cheaper building & 3 & 0.2 & 0.70 & 0 & 0.19 & 59 & 1.68 & 1.68 & 1.68 \\
+ scheduled returns & 3 & 0.2 & 0.90 & 0.04 & 0.47 & 51 & 1.98 & 2.54 & 1.65 \\
+ further retention step & 3 & 0.2 & 0.92 & 0.04 & 0.53 & 48 & 2.09 & 2.75 & 1.58 \\
+ best of three routes & 3 & 0.2 & 0.92 & 0.04 & 0.46 & 45 & 2.23 & 2.93 & 1.46 \\
\addlinespace[2pt]
Delivery made free, nothing else & $\infty$ & 0 & 0.70 & 0 & 0.19 & 55 & 1.80 & 1.80 & 1.80 \\
\bottomrule
\end{tabularx}
\end{table}

The three outputs tell different stories, and the difference is the main result of the table. With all five levers the reader processes papers 2.23 times as fast and holds 2.93 times as many of a paper's units per unit of time, and the new-unit index is 1.46. The new-unit index is highest, at 1.68, with delivery and cheaper building alone. Each later step lowers it, to 1.65, 1.58 and 1.46. That does not show that retention or routes are bad. It shows that maintaining knowledge, covering less of a paper, and acquiring new units are different aims, which one number hides. None of the three outputs is the speed of Equation~\eqref{eq:speed}, and none is a measured gain.

Four further things follow at these constants, for this reader.

\emph{Delivery alone stops short.} Dividing exposure by three brings the modeled time to 70 percent of today's. Making exposure free would bring it to 55 percent and no lower, a throughput of 1.80.

\emph{Two levers reach a throughput of 1.5.} Structured delivery with a 20 percent cut in the cost of building gives 59 percent of today's time, a throughput of 1.68.

\emph{Retained knowledge takes the modeled time to about half.} With returns the time comes to 51 percent of today's, and with the further retention step to 48 percent. Raising retention from 70 to 90 percent raises the share of a new paper that is already known from 19 to 47 percent. The returns have a start-up cost: started from the steady state without returns, the third paper is the first whose saving exceeds the cost of its return, and the cumulative cost is repaid on the sixth.

\emph{A choice of route trades coverage for time.} It brings the time to 45 percent. Choosing the route with the fewest unknown units also means building about a quarter fewer units, so the paper teaches less, and the share known at the next paper falls from 0.53 to 0.46.

\paragraph{Readers who know more.} These results describe a reader who knows about a fifth of the units of a new paper. For a reader who knows more, exposure is a larger share of the time and delivery is worth more (Proposition~\ref{prop:levers}). Appendix~\ref{app:further} repeats the calculation for such readers (Table~\ref{tab:knowledge}). The conclusion that delivery stops short is a statement about readers who know little of what they open.

\paragraph{What the returns cost.} The result for returns depends on what is counted as their time, and on which output is read. The central value, 0.04 of a first reading, is under two minutes a paper if a first reading takes 45 minutes. The schedule proposed in Section~\ref{sec:design} is heavier: its two returns of three minutes are 0.13 of such a reading. Three returns of six minutes would be 0.40. Table~\ref{tab:returns} repeats the scenarios at those costs. At the cost of the proposed schedule, returns lower the paper throughput from 1.68 to 1.64. They raise the held-unit index from 1.68 to 2.11, since the share of a new paper already known still rises from 19 to 47 percent, and they lower the new-unit index from 1.68 to 1.37. What disappears at that cost is the gain in paper throughput, and not the retention that the returns are assumed to bring. At a return time of 0.20 the throughput with returns is 1.46 and the new-unit index 1.22, and at 0.40 they are 1.10 and 0.92. At the central constants returns shorten the time per paper only if they take less than 0.119 of a first reading, which is 5.4 minutes of a 45-minute reading, and they raise the new-unit index only if they take less than 0.031 (Proposition~\ref{prop:compound}). None of the three outputs is the speed of Equation~\eqref{eq:speed}, and the calculation is no argument against retrieval practice or spacing. It assumes their benefit and counts their time. The break-even time is lower for readers who keep more and for activities that save more: it runs from 0.154 at a baseline retention of 0.70 with no saving in building to 0.060 at a retention of 0.95 with a saving of 40 percent (\Mlab). Time spent on sleep, rest or exercise for the purpose of learning, and on set-up, reminders and interruptions, belongs in the same budget when it is added by a method.

\begin{table}[t]
\centering
\caption{The scenarios with scheduled returns, and with all five levers, at five values of the return time per paper (\Mlab). The return time is a share of a first reading of an all-new paper, and 0.13 is the schedule proposed in Section~\ref{sec:design}, two returns of three minutes on a 45-minute reading. Other constants are those of Table~\ref{tab:scenarios}. Delivery and cheaper building alone give 1.68 on all three outputs.}
\label{tab:returns}
\small
\begin{tabular}{@{}rrrrrrr@{}}
\toprule
 & \multicolumn{3}{c}{With scheduled returns} & \multicolumn{3}{c}{With all five levers} \\
\cmidrule(lr){2-4}\cmidrule(l){5-7}
Return time & Throughput & Held & New & Throughput & Held & New \\
\midrule
0.04 & 1.98 & 2.54 & 1.65 & 2.23 & 2.93 & 1.46 \\
0.10 & 1.75 & 2.24 & 1.46 & 1.94 & 2.55 & 1.27 \\
0.13 & 1.64 & 2.11 & 1.37 & 1.81 & 2.38 & 1.18 \\
0.20 & 1.46 & 1.88 & 1.22 & 1.60 & 2.10 & 1.04 \\
0.40 & 1.10 & 1.42 & 0.92 & 1.18 & 1.55 & 0.77 \\
\bottomrule
\end{tabular}
\end{table}

\paragraph{Sampled settings.} A single setting of unmeasured constants proves little, so we repeated the calculation over 20{,}000 settings of the constants, sampled from two sets of ranges (Appendix~\ref{app:further}, Table~\ref{tab:sensitivity}). Under ranges in which every lever has some effect and returns cost 0.02 to 0.08 of a first reading, the pattern of Table~\ref{tab:scenarios} holds. All five levers reach a throughput of 2 in 67 percent of the sampled settings, and the new-unit index reaches 2 in 8 percent. Under ranges in which a lever may do nothing or harm and returns may cost up to 0.40, the median throughput with returns is 1.23, below the 1.55 without them. With all five levers the new-unit index is then below today's reader in 40 percent of the settings. The shares describe ranges that we chose. They are not chances that a method works. Appendix~\ref{app:further} gives the table, a variance decomposition, and the four quantities that it suggests measuring first.

\subsection{Routes}
\label{sec:compute-routes}

Under independence, and with the reader read correctly, a choice among three routes of ten units saves 11 to 23 percent of the cost of a fixed route for the readers of Table~\ref{tab:scenarios} (\Mlab). Under independence, shared units and an imperfect picture of the reader lower the saving, and dependence between units can raise it or lower it (\Ilab). Take three routes of ten units and a reader who knows half the units. The best route costs 78 percent of a fixed one under independence. It costs 39 percent if the reader knows each route entirely or not at all, 18 percent if in addition the reader always knows one or two of the three routes, and 100 percent if the reader's knowledge is the same on every route. These are constructions, and no general direction follows from them (Section~\ref{sec:theory-content}). Appendix~\ref{app:further} gives the table and the further calculations.
\section{The evidence in brief}
\label{sec:evidence}

Six bodies of research bear on the model. Each is reviewed in an appendix, with its sources, sample sizes, comparison groups and corrections for selective reporting: the limits of the learner (Appendix~\ref{sec:limits}), how understanding forms and lasts (Appendix~\ref{sec:learning}), senses and interfaces (Appendix~\ref{sec:channels}), biology and medicine (Appendix~\ref{sec:body}), the always-carried device (Appendix~\ref{sec:device}), and AI as tutor and as hazard (Appendix~\ref{sec:ai}). The reviews are supporting material, and the last two before AI lie outside the method proposed in this paper. This section states what the evidence suggests for the model, in one table. Appendix~\ref{sec:brief} gives a paragraph on each body of evidence with its main numbers.

Three cautions govern all of it. The effects are standardized differences in test scores, mostly from students, simple material and tests within days, and they come from different comparators, outcomes and delays, so they are neither ranked nor added. A difference in scores does not identify any constant of the time model, so every assignment of an intervention to a constant in Table~\ref{tab:evidence} is a hypothesis, and an intervention may act on other constants as well. And where a study found no difference, we say that none was detected, unless it tested for equivalence.

\begin{table}[t]
\centering
\caption{What each body of evidence suggests for the model (\Hlab). The second column names the constants on which the evidence may bear. The studies motivate candidate mechanisms and do not identify the constants. Sizes are standardized mean differences in test score from the sources cited in the appendices.}
\label{tab:evidence}
\small
\begin{tabularx}{\textwidth}{@{}L{2.5cm}L{1.9cm}YL{1.4cm}@{}}
\toprule
Evidence & May bear on & What it shows & Appendix \\
\midrule
Limits of the learner & The shape of the model & Published rates differ by orders of magnitude between the senses and memory, in experiments that are not commensurate. Learners differ in where they start more clearly than in how much they gain per practice opportunity, and judge poorly what they understood. & \ref{sec:limits} \\
\addlinespace[2pt]
How understanding forms and lasts & $\kappa$, $q$, $\rho$, $r$ & Over a given explanation, an activity adds about 0.1 to 0.35. Spaced returns raise later scores, and whether people do them can be the limit. Help should fall as knowledge rises. & \ref{sec:learning} \\
\addlinespace[2pt]
Senses and interfaces & $s$, possibly $q$ and $\rho$ & A change of carrier shows no reliable average difference in comprehension. A representation that fits the content adds 0.2 to 0.3. We found no evidence that headsets or neural interfaces improve understanding, and in one comparison a headset lowered learning. & \ref{sec:channels} \\
\addlinespace[2pt]
Biology and medicine (supporting) & $\rho$ & Pooled estimates for sleep, rest, cues in sleep, stimulants and stimulation are small, and several are uncertain after adjustment. Little bears on understanding. The time these levers take is not counted. & \ref{sec:body} \\
\addlinespace[2pt]
Always-carried device (supporting) & $\rho$, $r$, retrieval & Reliance on a store lowered unaided recall in several experiments. Scheduled returns raised later test scores. Cues at the moment of use are untested on a device. & \ref{sec:device} \\
\addlinespace[2pt]
AI assistance & $q$, $\rho$, $s$ & A tutor raised scores on immediate tests. Open access to an AI that can do the task lowered unaided scores in three trials and raised them in two. In the studies found, reading tools changed time or effort with no detectable difference in comprehension. A summary's errors pass into every format made from it. & \ref{sec:ai} \\
\bottomrule
\end{tabularx}
\end{table}

\paragraph{What the evidence adds up to.} Three conclusions carry into the rest of the paper. First, the reported effects are small: most pooled estimates lie between 0.1 and 0.5 in standardized test score (Tables~\ref{tab:learning-effects} and~\ref{tab:body}), and those adjusted for selective reporting lie lower. No single lever is large in these studies. Second, the levers can be sorted by the gate on which each is thought to act, formats on exposure, activities on building, returns on what is kept, and that sorting is a set of hypotheses with likely cross-effects, not a finding. Third, almost none of this evidence comes from researchers reading research articles, with a test given days later and without help. The evidence therefore gives directions and not constants. It is in standardized differences in scores, the constants of the model are shares of time, and we make no conversion between them (Appendix~\ref{app:constants}). Every constant in Section~\ref{sec:compute} is an assumption to be tested.
\section[Knowledge-adaptive reading: a proposal]{A method proposal: knowledge-adaptive reading}
\label{sec:design}

This section proposes a method. A reader brings a paper to it in order to understand the paper, keep it, and bring it back later. The method is a specification. Of everything in it, only the choice of questions and of what to teach or skip has been implemented, in the simulation of Section~\ref{sec:compute-search}. The rest has no implementation, no prototype and no evaluation, and the open problems are listed in Section~\ref{sec:design-open}. Every element is a recommendation (\Rlab) or a hypothesis (\Hlab). We found no test of any of them on research articles with a delayed, unaided measure, and Section~\ref{sec:program} gives the tests.

\subsection{The method in eight steps}
\label{sec:design-loop}

The method aims at the outcome of Definition~\ref{def:gates}: delayed, unaided performance on changed problems, for the active time spent. It proceeds as follows.

\begin{enumerate}
\item \emph{Parse the source.} Turn the target result into candidate claims, each tied to a passage, figure, equation or formal declaration, with its assumptions and its possible prerequisites. Mark what the paper states, what the authors infer, and what the system added. Have experts validate a small set.
\item \emph{Map the goal to tasks.} From the reader's goal, fix the capability required of each unit (to recognize it, to apply it, or to explain it) and the tasks that test it. Hold back independent variants of the tasks for evaluation.
\item \emph{Start from a calibrated belief.} Take the reader's record and a brief baseline assessment, and keep an explicit state of ``unknown'' for units with no evidence.
\item \emph{Value the candidate actions.} For each question that could come next, estimate its net value by Equation~\eqref{eq:value}. For each explanation, example or exercise, estimate its time and what it is expected to change in the reader, within the problem of Equation~\eqref{eq:bellman}. The second needs a model of learning that the first does not.
\item \emph{Act, attempt first.} Take a short action. Record the reader's first unaided attempt, and then give help.
\item \emph{Update.} Revise the belief with a model of what an answer shows given the help that preceded it, and of what the help taught.
\item \emph{Schedule returns that pay.} Schedule a return only when its expected benefit justifies its full time. Allow the system to stop asking, and to abstain where it has no evidence. Stopping the questions is not stopping the teaching.
\item \emph{Evaluate apart.} Test with hidden tasks, scored blind, at a delay, and report the quality reached and every component of time.
\end{enumerate}

Four components carry this. A \emph{paper model} holds the graph of Definition~\ref{def:paper} in two layers: a concept layer of units and prerequisites, and an argument layer in which each claim has its evidence, the reason the evidence counts, and the condition under which the claim would fail. A \emph{reader model} holds, for each unit and capability, a probability that the reader can use it and the evidence behind that probability. \emph{Activities} make the reader do the work: a short attempt before every explanation, then help fitted to what the reader knows. A \emph{memory layer} schedules short returns.

Table~\ref{tab:session} shows what a reader does in a first session of 45 minutes. Most of the time is the reader's own work. The schedule of returns is explicit: two returns of three minutes, about two days and two weeks later. Those six minutes are 0.13 of the session. They belong in the active time at any horizon that lies after them. For a test at one week only the first return has happened, and the active time is 48 minutes. For a test at thirty days both count, and it is 51 minutes (Definition~\ref{def:gates}). Table~\ref{tab:returns} shows what a return time of that size does to the scenarios of Section~\ref{sec:compute}: at the central constants it lowers the paper throughput and raises the units held. The closing display reports three numbers apart: what was right with help, what was right without help, and, after the first return, what was right without help at a delay. It lists the units that were not assessed, and it never declares the paper learned.

\begin{table}[t]
\centering
\caption{A first session at a budget of 45 minutes, with two later returns of three minutes each (a proposal to be tested).}
\label{tab:session}
\small
\begin{tabularx}{\textwidth}{@{}L{2.3cm}YY@{}}
\toprule
Step & The reader & The system \\
\midrule
Goal, 1 min & Says what the paper must support, by when, and to whom it will be explained. & Selects the units the goal needs, the capability each requires, and the horizon. \\
Diagnose, 6 min & Answers a few unaided probes. May say ``I do not know''. & Starts from the record. Asks while a question is expected to save more than it costs, and then stops. \\
Orient, 3 min & Predicts the main result before seeing it. & Shows the question, the design and the decisive figure without its result. \\
Repair, 7 min & Explains each repaired prerequisite in their own words. & Repairs only the gaps that block the goal, smallest help first. \\
Trace, 11 min & Reads the paper's own figures and methods. States each conclusion, the reason it holds, and its limit. & Links each claim to its evidence and asks before telling. \\
Generate, 7 min & Rebuilds the argument from memory, compares, and explains the differences. & Checks against the source and names the exceptions left out. \\
Retrieve, 8 min & Closes everything and explains the paper, with one boundary case. & Scores against a visible rubric or a check within its contract, and gives corrective feedback. \\
Schedule, 2 min & Chooses the units to keep and sees what was not assessed. & Sets two returns and sends confident errors back within a week. \\
Returns, 2 $\times$ 3 min & Answers unaided on changed problems. & Records the result as independent evidence. \\
\bottomrule
\end{tabularx}
\end{table}

\subsection{Three records of evidence}
\label{sec:design-records}

Proposition~\ref{prop:answer} shows that an assisted answer says little about what a reader could do alone. It does not follow that assisted work is worthless as evidence. Requests for hints, kinds of error, time to correction, and success after a reduced hint all bear on what the reader knows, and the help itself changes what the reader knows. The method therefore keeps three records apart for each unit.

\begin{itemize}
\item \emph{Before help.} The first unaided attempt. This is evidence of what the reader could do on arrival.
\item \emph{With help.} What help was asked for, what errors were made, how long correction took, and whether the reader succeeded as support was reduced. This is evidence about learning in progress, and it needs a model of what an answer shows given the help that preceded it.
\item \emph{Independent checks.} Later answers given with no assistant, on changed problems. This is the only evidence of unaided ability after learning.
\end{itemize}

One rule holds throughout: an assisted answer is never counted as proof of unaided ability. Within a unit, help starts with the smallest useful hint after a first attempt and is reduced across related tasks, and learners who lack the prerequisites are given them and not left to struggle (Appendix~\ref{sec:learning}). Whether a reader model that uses the second record decides better than one that uses only unaided answers is a question for the tests of Section~\ref{sec:program}.

\subsection{A paper rewritten relative to the reader, and tied to the source}
\label{sec:design-rewrite}

A reader-relative version of a paper does four things. It marks or folds away the units that this reader has shown unaided that they can use. It finds the few prerequisites the reader lacks and repairs those first, next to where they are needed. It orders the rest so that each new unit sits on the reader's frontier when it is met (Definition~\ref{def:state}). And it sets the size of its steps to the reader, since under Proposition~\ref{prop:grain} both too much and too little detail cost time.

Structure alone is not the lever for a reader who knows little of a paper. In the three laboratory reports that tested reading interfaces against a control, the tools saved time or effort with no statistically detectable difference in comprehension (Appendix~\ref{sec:ai}). In the model the part of that saving that is exposure is bounded by the share of the reader's own time that is exposure (Proposition~\ref{prop:levers}). That share is 45 percent at the central constants for a reader who knows a fifth of a paper, and larger for one who knows most of it (Table~\ref{tab:knowledge}).

\label{sec:design-anchor}An explanation produced by a language model can widen a claim, drop a condition, or be wrong, and read well throughout (Appendix~\ref{sec:ai}). Every explanatory sentence is therefore tied to a node of the paper model, and through it to a passage, figure, equation or declaration with its assumptions and its version. A simplification of notation, or an analogy, has to say which properties it preserves and where it breaks. The system looks for a counterexample as well as a confirming example. And it abstains when the source is ambiguous or no check applies. Where the source is formal, a stronger check is available in principle: translate the plain-language statement back into the formal language and prove the two equivalent. That is far from reliable at research level. On 619 statements from six formalization projects, a strong general model produced a formal statement equivalent to the reference 1.5 percent of the time from the statement alone, and 25 to 32 percent of the time with the surrounding file as context, by an automatic check that misses about half of the correct statements~\cite{poiroux2025} (\Dlab). Errors of the source, assumptions left out, misleading simplifications and disagreements between checkers should be logged as kinds of failure, so that the reliability of the explanations can be measured.

\subsection{Checks with a contract}
\label{sec:design-truth}

Many results in science, engineering and mathematics come with something that can be executed or computed: a proof assistant, code and its tests, a simulation, a deposited dataset, a calculation. A reader can be asked to predict, and the check answers. Table~\ref{tab:truth} gives the form this takes in each discipline. The tasks are proposals.

A check of this kind is deterministic. That is not the same as being right about the result, and it is not the same as measuring what the reader knows. A test suite can accept a wrong program because its tests are incomplete. A numerical check depends on a tolerance and on floating-point behavior. A simulation checks behavior within its model and not whether the model describes the world. A proof checker verifies a formal statement under declared axioms and does not check that the statement says what the paper says, or that an item tests the intended concept. Recomputing a reported statistic checks the arithmetic and not the identification of the effect. So every task carries a \emph{contract}: the claim, its assumptions, the domain of answers, the checker, the tolerance, the scope, and how a failure is to be read. And every verdict is one of three: verified within the contract, refuted by a counterexample that can be recomputed, or unresolved. For a check that samples or computes numerically, verified within the contract means that a finite set of tests passed. It is not a proof, even for the class of cases from which the tests were drawn.

The third verdict matters most for questions about why an assumption is needed. If a hypothesis is dropped and the proof no longer checks, that shows only that this proof uses the hypothesis. The theorem may still hold without it, by another proof. Necessity is established by a verified counterexample, and until one is found the status is unresolved.

\begin{table}[t]
\centering
\caption{Predict, then check, in each discipline (\Rlab). Each check gives a verdict within a stated contract, and a failed check after a change is inconclusive unless it yields a counterexample. None of these tasks has been tested on research articles with a delayed measure.}
\label{tab:truth}
\small
\begin{tabularx}{\textwidth}{@{}L{2.1cm}L{2.5cm}YY@{}}
\toprule
Discipline & Executable check & Predict, then check & Change it and see \\
\midrule
Mathematics & Proof assistant & Which earlier result does this step need? Does this weaker statement still follow? & Drop a hypothesis and look for a counterexample. A proof that fails is not one. \\
\addlinespace[2pt]
Computer science & Code and tests & What will this function return on this input? Which test fails if this line is removed? & Change a parameter or a seed and run again. Passing tests cover only what they test. \\
\addlinespace[2pt]
Physics & Limiting cases, units, a simulation & What happens to the result as this quantity goes to zero? What are the units of this term? & Switch off one term in the simulation, within the range where the model holds. \\
\addlinespace[2pt]
Chemistry and materials & Computed properties, balanced reactions & Which product forms? Is this structure stable against that one? & Substitute one element or group and compute again, at a stated level of theory. \\
\addlinespace[2pt]
Biology and medicine & Deposited data and analysis code & Sketch the figure before seeing it. Which group will be higher, and by about how much? & Remove a control or a covariate and compute the statistic again. This checks arithmetic, not cause. \\
\addlinespace[2pt]
Statistics, in any field & Recalculation & Given these counts, what is the agreement after correcting for chance? & Change the base rate and watch the predictive value move. \\
\bottomrule
\end{tabularx}
\end{table}

A check of this kind offers three things. It is an activity of a kind that has support: predicting before seeing, attempting before being told, and comparing one's own answer with a correct one all raised test scores in the studies reviewed in Appendix~\ref{sec:learning}. Its feedback does not depend on a model's fluent explanation. And within its contract it scores the answer without the error of a human or a language-model grader, which is the case $a = b = 0$ of Proposition~\ref{prop:answer} for the scoring. The item still has a slip rate and a guess rate, and they have to be measured. At an assumed slip rate of 0.10, a yes-or-no prediction that can be guessed half the time carries at most 0.15 bits about whether the reader holds the unit (\Mlab), so predictions should ask for a value, a choice among many, or a reason. A language model used as the grader is a different instrument. Its agreement with experts is high mainly on questions it can itself answer, and it favors text like its own (Appendix~\ref{sec:ai}).

Four limits are part of the method.

\emph{What a checker can score.} Research on proof comprehension separates local understanding, such as the meaning of terms and the justification of each step, from holistic understanding, such as the main idea, the modular structure, and the transfer of the method to another setting~\cite{mejiaramos2012}\ab; \cite{davies2020}. A check can score the local kind. The holistic kind, explanation, and far transfer need a rubric and expert judgment. In one study, experts' comparative judgments of proof summaries were reliable and correlated only 0.28 with a multiple-choice comprehension test of the same proof~\cite{davies2020} (\Dlab). Any measure scored by a checker has to be validated against expert judgment before it is trusted.

\emph{Passing a check is not understanding.} In one course, about a quarter of students failed at least one question about a program of their own that had passed its tests (Section~\ref{sec:problem}). Items must vary, and the changed-problem condition of Definition~\ref{def:gates} is part of the measure.

\emph{The artifact can be wrong about the claim.} A formal statement can fail to say what the paper says~\cite{bastounis2026}, code can fail to implement the method described, and deposited data can differ from the data analyzed. A check built on the artifact inherits that gap, so the correspondence between artifact and source has to be audited. An article with no usable artifact, or one whose artifact does not match its text, is a finding in itself.

\emph{Something has to write the questions.} If a language model writes the items and the checker only scores them, the model's blind spots decide what is tested, and a system can come to optimize its own examination. Items should be generated from the structure of the artifact, reviewed by people who did not build the system, and kept in hidden variants.

\subsection{A running example}
\label{sec:design-example}

One result shows the pieces together. The result is a standard fact of optimization, the descent lemma: if a function $f$ has a gradient that is Lipschitz with constant $L$, then one step of gradient descent with step size $1/L$ gives $f(x^+) \le f(x) - \|\nabla f(x)\|^2/(2L)$. The readers and the costs below are invented, and the checks are run by the code of Appendix~\ref{app:code} (\Ilab).

\emph{Units and routes.} The goal is to apply the lemma. One route to it has six units: the gradient, the Lipschitz condition on the gradient, the quadratic upper bound that the condition implies, the substitution of the step, the inequality, and the condition on the step size. A second route replaces the second and third units by a second-order expansion with a bounded Hessian. It is shorter for a reader who knows such expansions, and it assumes that $f$ is twice differentiable, which the first route does not. The system has to say so when it offers the second route.

\emph{Two readers.} A newcomer to optimization answers two unaided questions and is found to hold the gradient and the substitution of a step, and to lack the Lipschitz condition, the quadratic bound, the inequality and the condition on the step size. At illustrative costs of three minutes to build a unit, 0.3 to confirm one and half a minute a question, the plan confirms two units and builds four, 13.6 minutes against 18 for building all six. An experienced reader answers one question, has five units confirmed and builds only the condition on the step size, 5.0 minutes.

\emph{The contract and three verdicts.} The contract names the claim, the assumption (a Lipschitz gradient, with no convexity), the answer domain, a numerical checker and two tolerances, one for the claim and one for a reader's numerical answer. Its scope is quadratics, convex or not, with $L$ the largest absolute eigenvalue of the Hessian, logistic losses, and one other function that is not convex, at 2{,}000 sampled points. The claim passes on all of them. The verdict is that the finite test set passed, which is what ``verified within the contract'' means here. It is evidence on those instances and not a proof. A step of $2.5/L$ on $f(x) = 2x^2$ takes $f$ from 2.00 to 4.50, a counterexample that refutes the claim for that step. For $f(x) = |x|^{1.5}$, which has no Lipschitz gradient, a fixed step from $x = 0.01$ raises $f$, a counterexample that shows the assumption is needed for a fixed step. Dropping convexity changes nothing, since the claim never used it. And a reader's one-sentence account of why the step must stay below $2/L$ is outside what the checker can decide. Its verdict is ``unresolved'', and the answer goes to a rubric.

\emph{Three delayed tasks.} A week later the reader is given a ridge regression loss with its data and asked to choose a step that guarantees a decrease and to state the decrease for the first step. The task does not name the lemma, so it tests whether the reader calls on it unprompted. A second task asks whether a step taken on one batch of the data lowers the full loss. The lemma, applied to the batch with the batch's own constant, bounds the batch loss and says nothing about the full loss. The code gives a case in which the batch loss falls from 1 to 0 and the full loss rises from 1 to 2, and carrying the guarantee over counts as an error. A third task asks what the lemma gives at a point where the gradient is zero. It gives no increase and not a decrease, and a reader who answers that every step lowers $f$ has overstated it. The first task tests transfer. The other two test whether the reader knows where the result stops.

\subsection{Routes, and prerequisites worth an investment}
\label{sec:design-paths}

The same knowledge can be reached by different paths. A path can differ in \emph{order}, the same units in a different sequence. It can differ in \emph{route}, a different set of units that reaches the same goal, such as another derivation, a worked case in place of the general argument, or an analogy from a field the reader knows. And it can differ in \emph{mode}, the representation and the activity (Appendix~\ref{sec:channels}).

The evidence on choosing an order or a route for a learner is reviewed in Appendix~\ref{sec:extensions}. In short, sequencing by algorithm has a long record with modest results, routes are little studied, learners left to choose their own path gain almost nothing, and prior knowledge is the selector that the evidence supports. So the system proposes the path from what the reader has shown, and the reader is free to overrule it.

Proposition~\ref{prop:routes} gives the size of what a choice of route can save and its conditions. A procedure follows (\Rlab). Map the routes to each main result and check each against the source. Locate the reader on them from the record and a few questions. Estimate the time of each route, with the risk that a prerequisite is missing. Take the cheapest, and show the alternative when two are close. Record the time and the delayed, unaided result for each route taken. Let the reader switch. Routes written by one model share that model's errors of fact, so each needs its own check.

The cheapest route today is not always the best. A route that avoids a concept needed by many later papers saves time now and costs it later, each time the concept has to be worked around. A unit should therefore carry a value that depends on the later tasks expected to need it, and the choice of route should sometimes invest in a reusable prerequisite. The investment can be wasted if reuse is overestimated, so the number of later tasks needed to repay it should be reported and checked over a sequence of papers (\Hlab). The steady-state calculation of Proposition~\ref{prop:compound} is no substitute for that check.

\subsection{Memory, discrimination and cues}
\label{sec:design-memory}

Four further elements bear on whether what is learned can be used later, and Appendix~\ref{sec:extensions} sets each out with its evidence. Returns are scheduled by the expected use of a unit, with predictions of recall from the history of each unit and reader, and with established schedulers as the baselines to beat~\cite{settles2016,tabibian2019}. A return asks for a varied application or a counterexample and not a repeated answer, since for solving probability problems the measured advantage of relearning in separate sessions was small~\cite{rawson2020}\ab. Practice includes telling apart concepts that are easily confused, which is where interleaving has support, and not alternating between unrelated texts~\cite{brunmair2019}\ab. And delayed tasks form a ladder of cues, from new numbers under the same cue to a problem that does not name the concept. Readiness to learn the next paper is a separate outcome~\cite{schwartz1998}. We found no test of any of the four on research articles.

\subsection{Two budgets and two products}
\label{sec:design-budgets}

Learner time is one budget. The time of experts and machines to parse sources, build and review tasks, and run checks is a second. A method that needs hours of expert work for each paper is worth deploying only if the work is reused by enough readers, so the second budget and its amortization should be reported beside the first.

There are also two products worth having: knowledge the reader retains, and better work done with an external memory at hand. An assistant may improve the second while lowering unaided recall, and whether that is acceptable depends on the task and on the need to catch the assistant's errors. This paper takes retained, unaided knowledge as the primary outcome. Performance with the tool should be reported as a second outcome, under its own name.

\subsection{What the proposal does not specify}
\label{sec:design-open}

Nine things would have to be settled before the method could be built, and each is a research problem in its own right.

\begin{enumerate}
\item \emph{Extraction.} How the unit graph of an article is extracted, by what, and how its error is measured. The stress tests of Section~\ref{sec:compute-search} show that a graph with a fifth of its links wrong loses a large part of the gain from diagnosis.
\item \emph{Units, capabilities and probes.} How a unit's family of probes is written and validated, for each capability, and how alternative prerequisites are represented.
\item \emph{Matching.} How a unit in a new paper is matched to a unit in the reader's record.
\item \emph{The belief and its update.} How the probability that the reader can use a unit is revised after an answer, with or without help, and how the system's uncertainty about its own model of readers is carried. The simulation reweights a sample of states and is confidently wrong when its model does not fit.
\item \emph{The first-time reader.} Where the prior comes from for a reader with no record.
\item \emph{The costs.} How the cost of teaching a unit, the cost of skipping one that the reader lacks, and the slip and guess rates of an item are set and measured. The cost of a wrong skip is not observable at the time of the decision.
\item \emph{The boundary.} How independent checks are kept independent when the reader can open another assistant in another window.
\item \emph{The items and their contracts.} How items are generated from the structure of an artifact, reviewed, and given contracts, and how the correspondence between artifact and source is audited.
\item \emph{Longer horizons.} How actions that pay over many papers, such as a reusable prerequisite or a return, are valued beyond one step.
\end{enumerate}

Three further proposals follow from the same model and are set out in Appendix~\ref{sec:extensions}: a standard for machine-written results that are ready to be understood, a map of who has shown understanding of which parts of a large result, and a view of the reviewed disciplines as layers. The same appendix lists eight further mechanisms, each with a test that could show it fails (Appendix~\ref{sec:extensions-mechanisms}). Among them are a robust objective for diagnosis, questions that teach as well as measure, and returns allocated by expected need.
\addtocontents{toc}{\protect\columnbreak}
\section[What faster understanding would mean]{What a claim of faster understanding would mean}
\label{sec:targets}

A goal for this work has to be stated so that it cannot be met by accident. A reader who finishes sooner and knows less has not learned faster, and a reader who scores well with the assistant open has shown little about what was learned (Proposition~\ref{prop:answer}). This paper establishes no gain in speed. This section says what such a claim would have to mean and what the scenarios of Section~\ref{sec:compute} do and do not contribute to it.

\subsection{The meaning of 1.5 and of 2}
\label{sec:targets-levels}

By Definition~\ref{def:gates}, a speed of 1.5 means that the method reaches the same delayed, unaided quality on the same tasks in about a third less active time than the baseline, for a stated population. A speed of 2 means half the time. Neither means an immediate score that is half as high again, a shorter session with a lower score, or a faster reading by a favorable subgroup. A lower confidence bound above 1 is evidence of some gain. A lower bound above a threshold fixed in advance supports a claim of that size. If only one population or one family of tasks benefits, that is the scope of the claim. A method that does not reach the target quality has no speed at that quality.

\subsection{What the scenarios contribute}
\label{sec:targets-scenarios}

The scenarios do not measure speed. They show where a saving of modeled time could come from if the constants were as assumed (\Ilab). Three points carry over.

First, the outputs disagree, and a target has to say which it means. At the central constants, with returns at 0.04 of a first reading, the five levers together give a paper throughput of 2.23, a held-unit index of 2.93 and a new-unit index of 1.46. With returns at the 0.13 of the proposed schedule they give 1.81, 2.38 and 1.18. The new-unit index is highest, at 1.68, before returns are added. Over the settings sampled from ranges in which every lever has some effect, throughput reaches 2 in 67 percent with all five levers, and the new-unit index reaches 2 in 8 percent. Those shares describe the ranges, which are judgments. They are not chances of success.

Second, the result for returns depends on what they cost and on which output is read. With returns that cost 0.02 to 0.08 of a first reading they take the share of sampled settings that reach a throughput of 2 from 19 to 45 percent. At the 0.13 of the schedule proposed in Section~\ref{sec:design}, and the central constants, they lower the paper throughput from 1.68 to 1.64 and raise the held-unit index from 1.68 to 2.11. In ranges that let a lever fail and let returns cost up to 0.40, which covers the schedule proposed in Section~\ref{sec:design}, adding returns shortens the time per paper in 13 percent of the sampled settings. The cost of returns, and what they remove of the forgetting between papers, are the first things to measure.

Third, the picture depends on the reader. For a reader who knows about a fifth of a new paper, structured delivery alone gives a throughput of 1.42 at the central constants, and delivery made free gives 1.80. For a reader who already knows most of a paper, exposure is most of that reader's time and delivery fitted to the reader is worth more (Table~\ref{tab:knowledge}).

Reports of large savings of time exist in training, with tutors built for one course and tests close to the training. Appendix~\ref{sec:extensions} reviews them with their cautions. None concerns expert readers and research articles, and none measures speed as defined here.

\subsection{Stating a target that can be tested}
\label{sec:targets-statement}

Five things follow for anyone who sets a target in this area (\Rlab). State it as the speed of Equation~\eqref{eq:speed}, with the population, the tasks, the delay, the target quality and the accounting of time fixed in advance. Take as a first target a speed of 1.5 at a delay of one week on changed problems, against a strong baseline. Decide it by a confidence interval from a design able to detect it, and not by a point estimate. A point estimate below a threshold does not refute the approach, and a favorable one does not confirm it. Treat a claim of 2 as a claim about a sequence of related papers with returns, in which first acquisition, recovery and maintenance are reported apart. And report the model's three outputs side by side whenever the scenarios are quoted, with the statement that none is a measured gain.
\section{An evaluation protocol}
\label{sec:program}

The paper's claims about readers are hypotheses. This section sets out how to test them, in three stages, and what would count against the method. It is a protocol proposed for others and for later work, and nothing in it has been carried out.

\subsection{What every study should report}
\label{sec:program-standard}

Almost none of the literature reviewed here measures the outcome of Definition~\ref{def:gates}. We propose that a study of any method for understanding research report (\Rlab): performance that is unaided, delayed by at least several days, and on changed problems, with the active time of every condition recorded in full, returns included, and elapsed delay and the time of authors and machines reported apart. The comparison should be a strong one. The scoring should be by a check within its contract where one applies and by a visible rubric scored blind where it does not. The sample should include dozens of papers (Proposition~\ref{prop:trials}). Time and quality should be reported separately before any ratio, and null results with their intervals.

\subsection{Stage one: calibrate the instruments}
\label{sec:program-calibrate}

Build a benchmark of some 24 to 40 paper modules across several subfields and levels of expertise, with conceptual, mathematical and empirical-method modules. The range is a practical starting point and not a sample size derived from power. For each module, prepare the prerequisite annotations, explanations tied to the source, independent variants of each task, and at least one boundary or counterexample task. Have reviewers who did not build the system judge two things: whether each explanation is faithful to the source, and whether each task tests the unit and capability it is meant to test.

A pilot with a few dozen readers across levels of expertise can then estimate what a confirmatory trial needs. It gives the burden of a session, attrition, the difficulty of items, and the slip and guess rates of each kind of item. It also gives the spread of response times, the rate of checker errors, and whether the time budget is plausible. It cannot support a claim about speed. Its estimates of variance and of compliance design the next stage, and the items of the final test stay out of the development of the method.

\subsection{Stage two: test the complete method}
\label{sec:program-test}

Compare the complete method with an active baseline in one primary comparison, with enough readers and papers to detect the target. The baseline should be a good workflow for reading a paper: the source, notes, a good AI explanation, and retrieval practice of the usual kind, and not passive reading. Hold the source material and the total active time comparable. Assign time budgets at random, or use a design that measures time to a criterion and confirms the criterion at the delay. Randomize by reader when strategies or knowledge carry over between conditions. If readers cross over, use unrelated modules in balanced order and model the carry-over. A study with four arms that takes the method apart is useful, and it needs its own calculation of power, not that of a comparison of two conditions within readers (Proposition~\ref{prop:trials}). With limited means, test the whole method first and take it apart afterward. Table~\ref{tab:protocol} gives the components.

\begin{table}[t]
\centering
\caption{Components of a confirmatory trial of the method (\Rlab).}
\label{tab:protocol}
\small
\begin{tabularx}{\textwidth}{@{}L{3.0cm}Y@{}}
\toprule
Component & Specification \\
\midrule
Primary endpoint & Quality on delayed, changed-problem tasks, scored blind, at a fixed total active time, adjusted for ability at baseline. \\
Speed endpoint & The ratio of Equation~\eqref{eq:speed} at a quality fixed in advance, estimated across randomized time budgets, with its uncertainty. \\
Delay & Seven days for a first endpoint and thirty days for durability, each counted from the end of the first session. The thirty-day test is best taken by a separate panel of readers who took no test at seven days, since a test at seven days itself raises performance at thirty and may do so unequally across methods. If the same readers take both, use separate items and estimate the effect of the earlier test. \\
Families of tasks & Application, explanation, recognition of where a result stops, choice of the right concept when it is not named, and use together with another result, reported separately. \\
Time & Orientation, diagnosis, reading, practice, feedback, corrections, switching between tasks, and every return that falls before the test. A return on day fourteen counts for the thirty-day endpoint and not for the seven-day one. Returns planned after the test, elapsed delay and authoring time are reported apart. \\
Random effects & Reader, paper or module, item, and the variation of the treatment effect across papers. \\
Missing outcomes & Analysis by assignment, documented attrition, sensitivity analysis, and readers who do not reach the target quality counted as such. \\
Blinding & Graders who do not know the condition. Authors of tasks separate from builders of the system where feasible. \\
Generalization & Papers and readers held out from development, strata of expertise, sources with errors, and mismatched prerequisites. \\
Decision rule & A confidence interval for the benefit and a least acceptable margin for quality, both fixed in advance, with no choice of the best endpoint afterward. \\
\bottomrule
\end{tabularx}
\end{table}

\subsection{Stage three: explain the mechanism}
\label{sec:program-questions}

Take the method apart while holding total time fixed: remove diagnosis, repair of prerequisites, choice of route, reduction of help, and scheduling, one at a time. Compare questions chosen by expected saving with questions chosen to reduce uncertainty, which gave similar plan times in the simulations of Section~\ref{sec:compute}. Compare a graph with uncertain links against a fixed graph and against no graph, and a graph model of the reader against a scalar level. In each case ask whether the added complexity improves decisions on tasks not seen in fitting, and not only the fit to answers already given. Secondary outcomes are mechanisms and not substitutes for delayed learning: the accuracy and calibration of the diagnosis, units wrongly skipped, units taught without need, errors of the source, disagreement between checkers, and effort as readers report it. Follow readers across a sequence of at least six related papers, which is where the model puts the payback of returns (Proposition~\ref{prop:compound}), so that the recurrence and the cost of returns are tested and not assumed. Table~\ref{tab:questions} in Appendix~\ref{sec:extensions} lists ten open questions with a first test of each.

\subsection{Analysis, and what would change the method}
\label{sec:program-wrong}

Register in advance the quantity to be estimated, the primary outcome, the quality threshold, the model of analysis, the rules of exclusion and the treatment of multiple outcomes. Compute power by simulation of the design to be used, with realistic variation between readers, papers and items, expected missing data, and variation of the effect across papers. Report intervals for time and for quality. If a curve of quality against time is used to derive a speed, carry the uncertainty of the whole curve into the ratio and say where the ratio cannot be estimated.

Four results would each change the method of Section~\ref{sec:design}. The first is that a good AI explanation alone does as well in equal time on the delayed, unaided measure. The activities of Appendix~\ref{sec:learning} would then add nothing detectable for expert readers. The second is that reader-relative versions save no time. Prior knowledge would then be a smaller lever for researchers reading in their field than the model assumes. The third is that returns are not done in practice, or cost more than they save. In one trial, reminders to use a spacing application gave no statistically significant difference in use (Appendix~\ref{sec:learning}). In the model, at the central constants, returns stop shortening the time per paper at a return time of 0.119, just below the 0.13 of the schedule proposed here, and stop raising the new-unit index at 0.031. At 0.13 they still raise the held-unit index, from 1.68 to 2.11, so the model's verdict depends on which of its outputs is the aim. The fourth is that tasks scored by checkers agree poorly with expert judgments of understanding. The measure would then be measuring something else.

Three weaker results would narrow the method without overturning it. If a system's model of readers is as wrong as in the mismatched cases of Section~\ref{sec:compute-search}, short assessments yield much smaller savings that depend on the model, and they can fail to pay. In the simulation the plan after ten questions was 6 percent below teaching everything on average, question time included, and was no better than teaching everything on two of the eight graphs. A simpler or a mixed model of the reader may lower that risk, and so may a record built over several papers before it is relied on. If most readers know most of each paper they open, the model itself says that delivery fitted to the reader, and triage, matter more than the levers that act on building (Table~\ref{tab:knowledge}). And if most of what a reader lacks in a paper is not in the paper's own graph but in background the paper assumes, the units to diagnose are those of the field and not of the article.

A null result is information about the implementation and the population that were tested. It can count against a component, the calibration, the cost in time, or the proposed mechanism. It does not rule out every route to faster learning, and a positive result would not confirm every proposition in this paper.

\subsection{Order of work}
\label{sec:program-horizon}

The parts of the method differ in how much rests on each and in what each needs. The first to build and test are the repair of missing prerequisites and a diagnosis that asks only when asking is expected to pay. The simulated diagnosis shows how much time a fitting model of the reader can save, and how easily that saving is lost. Returns scheduled by the calendar, and practice aimed at transfer and at telling similar concepts apart, come next. All of these can be tested with software alone. New sensory channels, the levers of Appendix~\ref{sec:body}, devices that are always carried, and collections of equivalent summaries come later, and only where direct evidence on a task shows that they remove a cost that matters. Drugs, brain stimulation and implants are outside the scope of work on reading.
\section{Limitations, risks and ethics}
\label{sec:caveats}

\subsection{Limits of the evidence, the model and the simulations}
\label{sec:caveats-evidence}

\emph{No gain is established.} The paper reports no experiment with readers and no measurement of speed in the sense of Definition~\ref{def:gates}. Its numbers are outputs of a model with assumed constants and of simulations with invented readers.

\emph{The model's outputs are not learning.} Paper throughput, the held-unit index and the new-unit index are computed at a level of understanding that the model assumes. Retention in the model is per paper and not at a fixed delay. The result for returns depends on a return time that we set low. At the cost of the proposed schedule returns lower the paper throughput at the central constants, while the units held still rise (Table~\ref{tab:returns}), and the favorable pattern does not survive ranges in which returns may cost that much (Table~\ref{tab:sensitivity}). The model charges exposure in full whatever the reader knows, assigns a representation to exposure only, treats units as equal, and draws every paper from one stock. The shares of sampled settings describe ranges that we chose and are not probabilities.

\emph{The simulated readers are invented.} In the diagnosis study the system's model of readers is right by construction in one case and wrong by construction in the others. Real readers are neither. Knowledge does not change during the simulated diagnosis, and background that a paper assumes is not modeled. Each probe targets exactly one modeled unit, and its answer follows the stated slip and guess rates. Whether real items would measure their units, or draw on other units as well, is not estimated. The comparison at full size between readers who fit the model and readers who do not changes the readers as well as the fit. Only the small graphs hold the readers fixed, so only they isolate what a wrong model costs. Costs are equal for every unit in the main simulation and unequal in four further settings, all of them invented. The penalty for a missing unit is a modeled cost and not a measured time of repair. The main results use one seed and 150 readers on each graph, and the stress tests five seeds and 100 readers. The comparisons between rules are descriptive. Their intervals treat eight graphs as the units, and none is a test of equivalence. The fixed numbers of questions against which the stopping rule is set are chosen with hindsight, except where the text says otherwise. The exact optimum is computed only on graphs of 8 to 10 units. The scalar model is fitted to the graph prior, so it is not evidence about a system built without a graph.

\emph{Proof graphs are not readers' prerequisites.} Eight dependency graphs written for formal proofs, a convenience sample of the projects known to us, stand in for the unit graphs of research articles, which we did not find published and which may have a different shape. A link in a blueprint records what a proof invokes and not what a reader needs.

\emph{The evidence is indirect.} Most of the findings in Appendices~\ref{sec:limits} to~\ref{sec:ai} come from students, from simple material, and from tests given minutes after study. Few studies used research articles, expert readers, or a delay. The effects are differences in scores. They come from different outcomes, comparison groups and delays, they are not additive, and they do not identify the constants of the model. Every claim about the method is a hypothesis until it is tested on the readers it is meant for.

\emph{The route model is idealized.} It assumes that a reader knows each unit independently. Real knowledge is dependent, and the dependence can raise the saving from a choice of route or lower it. In the constructions of Section~\ref{sec:theory-content}, clustering within a route raises it, the same knowledge on every route removes it, and negative dependence between routes raises it. We found no evidence on which structure holds for real readers and routes, and the paper claims no general direction.

\emph{The checking of sources has limits.} The literature was searched by topic, with attention to syntheses and to the years 2023 to 2026, and not by a registered protocol. Comparing a reference with its record in a registry confirms that it exists and how it is described. It does not confirm the claim for which it is cited. The numbers taken from sources were checked against the sources by a second reading, from the full text or from the abstract as marked, and that check is not a guarantee. Corrections that change a result or an analysis are cited where the articles are used. Some fields were not covered: nutrition beyond a summary, aging beyond Appendix~\ref{sec:limits}, and commercial products whose evidence is not public. Appendix~\ref{app:sources} describes the procedure.

\emph{The 2026 sources are new.} Several are preprints, company reports or web pages, and some changed during the weeks in which this paper was written. The account of the Riemann hypothesis proof describes its status in early December 2026: the proof was machine-checked and had not been refereed, and we found no documented assessment of anyone's understanding of it. That is a statement about what has been recorded, and not about what any person knows.

\emph{The measures of knowledge are proxies.} Words in titles, resemblance of text, citation patterns and counts of researchers stand in for knowledge, and one of the main results in that literature is contested. The exercise on title phrases in Appendix~\ref{sec:detail} is one more proxy, and nothing in the main text rests on it.

\emph{The method is not built.} Section~\ref{sec:design} is a specification with nine open problems. We found no benchmark of validated tasks for this purpose, and we have not built one.

\subsection{Risks}
\label{sec:caveats-risks}

\emph{Dependence.} A tool that makes people feel they understand while they understand less would do harm. Some studied forms of unrestricted AI assistance lowered later unaided performance, others raised it, and the effect varies with design, task and population (Appendix~\ref{sec:ai}). Independent, delayed checks are the safeguard. Their results should be shown to the reader, including the gap between what was right with help and what was right without.

\emph{A filter can hide what mattered.} Triage that sets documents aside can set aside the one that changes a field, and novelty judged by a model inherits the model's blind spots. Any triage has to be measured by the value of what it loses, against what experts later say they needed (Proposition~\ref{prop:triage}).

\emph{A confident system can be wrong.} When its model of readers did not fit, the simulated system was badly calibrated and nothing in its own belief showed it (Section~\ref{sec:compute-search}). A system of this kind needs a check from outside its model.

\emph{Measurement will be gamed.} A record of demonstrated understanding will be valued, and so it will be gamed. The checks must vary, each with its contract, and a record should state what it does not cover.

\emph{A check can mislead.} A formal statement, a code repository or a dataset can fail to match the claim in the text, and a deterministic check can be incomplete. A reader graded against the artifact may be learning the artifact and not the result.

\subsection{Ethics}
\label{sec:caveats-ethics}

\emph{Privacy.} A record of what a person knows and does not know is sensitive, and more so if an employer or a funder can see it. The record should belong to the reader. It should be portable and erasable, and it should not be shown to an employer at the level of an individual. A sparse record should not be used to rank people. A device that listens or watches captures other people as well, and needs their consent.

\emph{Human enhancement.} Drugs, stimulation and implants raise questions of safety, of fairness, and of pressure to use them. Work on reading should stay with ordinary behaviors and leave the rest to medicine.

\emph{Who benefits.} Help fitted to what a reader knows should help most those who start furthest away: newcomers to a field and readers working in a second language, who need more time on the same paper (Appendix~\ref{sec:limits}). Whether it does is an empirical question. A system tuned on its most expert users may serve others least, and averages can hide harm to one group, so effects should be reported by expertise.
\section{Conclusion}
\label{sec:conclusion}

AI has made the production of science fast and is making its verification fast. Understanding has not been shown to keep pace. This paper has asked what limits it and what could raise it, for the ordinary case of a researcher reading a research article, and it has answered with a formulation, conditional results and simulations. It has not shown that anyone learns faster.

The formulation treats comprehension as a decision problem, with success defined as the active time needed to reach a stated quality, unaided and at a delay. A system that does not know what its reader knows chooses what to ask, when to stop asking, and what to teach or skip, by the expected fall in the time of its plan. That diagnostic problem is defined and implemented. The wider problem of choosing among explanations, practice and returns is posed, and needs a model of learning that the paper does not supply. The conditional results say how each lever depends on an assumption. A wider channel into the senses does not raise the capacity bound, though performance below the bound may still improve. The part of a representation's effect that is exposure is bounded by the share of the reader's own time that exposure takes, which is larger for readers who know more. Assisted answers say little about what a person could do alone, a grader with unknown error is not corrected by adding a second such grader on the same answers, and a check gives a verdict only within its contract.

The computations are sobering in three ways. In the time model with assumed constants, five levers together give a paper throughput of 2.23 and a new-unit index of 1.46 with returns at 0.04 of a reading, and 1.81 and 1.18 at the 0.13 of the schedule we propose. The two numbers measure different things. At the cost of the schedule of returns that we propose, returns lower the paper throughput at the central constants, from 1.68 to 1.64, while the index of units held rises from 1.68 to 2.11. In simulation on eight proof graphs, a system that asks ten questions has about 70 percent of the saving of a tutor who knows the reader's state when its model of readers fits, 15 points of it from the prior alone. With readers of another kind, whom the model does not fit, it has about 15 percent, and the prior alone does worse than teaching everything. Choosing questions by expected saving and by the fall in uncertainty gives similar mean plan times, and on small graphs where the best policy can be computed and the readers are held fixed, a wrong model costs more than looking one step ahead. A simple scalar model of the reader was behind the graph model at ten questions in every case, and came level or passed it with twenty or more when the graph or the state model was wrong. A mixture of the two was the most even in the cases tested. None of these is a measured human gain.

What remains is a proposal and a protocol. The method keeps three records of evidence apart, ties explanations and checks to the source, and counts every minute of the reader's time. The protocol says how to find out whether it works: validated tasks, a strong baseline, delayed and unaided tests on changed problems, intervals and not point estimates, and a sequence of papers long enough to see whether returns repay their cost. The first things to measure are how a researcher's time on a paper divides and whether that changes with knowledge, how much a better representation shortens exposure, and what a return removes of the forgetting between papers and what it costs. If those answers are favorable, the tests set out here can establish a gain. If they are not, the same tests will show it.

\section*{Use of generative AI}
\addcontentsline{toc}{section}{Statements}

The author used large language models to assist with literature searches and summaries, checking cited numerical claims against available abstracts and full texts, drafting and revising the manuscript, and writing and testing code. The author reviewed the manuscript and takes responsibility for its contents.

\section*{Competing interests}

The author is the founder and chief executive of Ascendr, PBC, a company that builds software for the analysis of research and that intends to develop products based on ideas in this paper. The work received no external funding.

\section*{Data and code availability}

The code that produces every model-derived number and every figure, the dependency graphs as retrieved, the samples of titles, the results, and the tables of effect sizes copied from the sources are held as one versioned archive with checksums and a record of the software versions used. The archive is available from the author and is described in Appendix~\ref{app:code}.

\begin{multicols*}{2}
\bibliographystyle{paperrefs}
\bibliography{references}
\end{multicols*}

\clearpage
\appendix
\addtocontents{toc}{\protect\setcounter{tocdepth}{1}}
\addtocontents{toc}{\protect\tocgroup{Appendices}}
\addtocontents{toc}{\protect\tocappendixstyle}

\section{Further conditional results and computations}
\label{app:further}

This appendix collects the thirteen conditional results in one table and states the seven propositions that Section~\ref{sec:theory} names and does not state, with their figures. It gives the detail behind Sections~\ref{sec:compute-gain} and~\ref{sec:compute-routes}: the sampled settings, readers who know more, routes, and a variance decomposition. It also states the hypothesis of reader-relative information. The propositions are conditional and elementary in the same sense as those of the main text, and their proofs are in Appendix~\ref{app:proofs}.

Table~\ref{tab:props} collects the thirteen results, the main assumption of each, and the decision it bears on.

\begin{table}[!htb]
\centering
\caption{The conditional results, the assumption each one rests on most, and the decision it bears on. Propositions~\ref{prop:levers} to~\ref{prop:routes} are stated in Section~\ref{sec:theory} and the rest in this appendix.}
\label{tab:props}
\small
\begin{tabularx}{\textwidth}{@{}L{0.5cm}L{3.0cm}L{4.5cm}Y@{}}
\toprule
 & Result & Rests on & Bears on \\
\midrule
\ref{prop:levers} & Three levers & Additive time, exposure paid in full, equal understanding & The part of a representation that acts on exposure is bounded by the share of the reader's time that is exposure. \\
\ref{prop:compound} & Retention compounds & One stock sampled uniformly, fixed retention per paper & Pay for returns when they cost less than the time they save on later papers. \\
\ref{prop:answer} & What one answer reveals & A record of right and wrong, constant error rates & Keep unaided evidence apart from assisted evidence. Calibrate any grader against a trusted reference. \\
\ref{prop:locate} & Locating the reader & States closed downward, answers that err independently & Do not try to recover the full state. Use a prior and decide unit by unit. \\
\ref{prop:window} & Probe window & One unit, a question that does not teach & Ask where the answer is expected to save more than it costs, and otherwise teach or skip without asking. \\
\ref{prop:routes} & Choice of route & Units known independently, routes to the same goal & Offer the route with the fewest units unknown to this reader. Dependence can raise or lower the saving. \\
\addlinespace[3pt]
\ref{prop:bottleneck} & The narrowest stage sets a bound & One chain for one content, with stage capacities that are not measured here & A wider channel into the senses does not raise the bound. Look first at what the reader needs. \\
\ref{prop:grain} & Understanding is not compression & A convex cost of step size that is not estimated & Fit the size of steps to the reader. Shorter is not faster. \\
\ref{prop:channels} & When more channels help & One model of traces, cues and shared fate & Add a format for a different cue or kind of content. Measure the dependence. \\
\ref{prop:gap} & Review horizon and best gap & Exponential forgetting with one stability & Return after a gap that grows with the time until use. \\
\ref{prop:triage} & Triage & Equal yields, or errors independent of yield & Judge a filter by the knowledge it loses, weighted by value. \\
\ref{prop:coverage} & Verified is not understood & Units held independently & Record who has shown they can use which units and links. An unrecorded link is unassessed. \\
\ref{prop:trials} & Papers limit trials & Balanced crossed design, independent effects & Test methods on dozens of papers, and simulate power for the design used. \\
\bottomrule
\end{tabularx}
\end{table}

\subsection{Where a bound lies}
\label{sec:theory-bound}

\begin{proposition}[The narrowest stage sets a bound]
\label{prop:bottleneck}
Let the content of a paper be a random variable $X$ and let $Z$ be what the reader knew beforehand. Suppose that, given $Z$, the content reaches memory through stages in series, $X \to Y_1 \to \dots \to Y_m$, a Markov chain conditional on $Z$ in which every stage carries information about the same $X$, and that over a session of $t$ seconds stage $j$ passes at most $C_j$ bits a second, in the sense that $I(Y_{j-1}; Y_j \mid Z) \le t\,C_j$ with $Y_0 = X$. Then:
(i) $I(X; Y_m \mid Z) \le t \min_j C_j$;
(ii) raising $C_j$ at any stage other than the narrowest leaves this bound unchanged;
(iii) if $X$ can be reconstructed from $Y_m$ and $Z$, so that $H(X \mid Y_m, Z) = 0$, then $t \ge H(X \mid Z)/\min_j C_j$.
\end{proposition}

Part (iii) gives the motive of this paper in one line. The numerator is the information in the paper that the reader's knowledge does not already supply, and it changes with the reader. The denominator is the capacity of the narrowest stage.

What the proposition does not say matters as much. It is the data-processing inequality with a definition. Raising the capacity of a stage that is not the narrowest does not raise the bound. It does not follow that achieved performance cannot improve, because performance can lie below the bound: a better representation can cut distraction, direct attention, or change the task, while the bound stays where it was. The bound concerns exact reconstruction over a session of fixed length, and understanding is not that. And the capacities are not measured for this chain. The published rates of Appendix~\ref{sec:limits} come from different experiments, with different random variables, coding conventions and time scales. Expressing them in bits per second does not make them estimates of one channel, and they are not a calibrated bound on the comprehension of research. We use them as an illustration of scale: they suggest that the senses are not where a reader of research is limited, and so that the first place to look for a gain is in what the reader needs from the paper. Whether a given representation saves time is an empirical question that the proposition does not settle.

\subsection{Shaping the content}
\label{sec:theory-shape}

\begin{proposition}[Understanding is not compression]
\label{prop:grain}
Suppose a derivation requires a reader to build $D$ elementary relations, presented in steps. Let a step that asks for $x$ relations at once cost the reader $\omega + \beta\,\zeta(x/\chi)$, where $\omega > 0$ is the overhead of any step, $\beta > 0$, $\chi \ge 1$ is the number of elementary relations that the reader's knowledge packs into one familiar chunk, and $\zeta$ is increasing, differentiable and strictly convex with $\zeta(0) = 0$ and $y\zeta'(y) - \zeta(y) \to \infty$ as $y \to \infty$. Let $\omega$, $\beta$ and $\zeta$ be the same for all readers, treat the number of steps as a positive real number, and let $D$ be at least the step size $x^*$ defined below.
(i) Among expositions with a given number of steps, equal steps take the least time.
(ii) The time per relation is least at a unique step size $x^* = \chi\,y^*$, where $y^*$ solves $y\zeta'(y) - \zeta(y) = \omega/\beta$. The best step size is proportional to the reader's chunk size.
(iii) The best exposition has $D/x^*$ steps and takes time $(D/\chi)\,[\omega + \beta\zeta(y^*)]/y^*$. Both are inversely proportional to $\chi$.
(iv) For $\zeta(y) = y^\eta$ with $\eta > 1$, an exposition whose steps are $z$ times the reader's best size takes $[(\eta - 1) + z^\eta]/(\eta z)$ times the least time. This exceeds one for every $z \ne 1$ and grows without bound as $z \to 0$ and as $z \to \infty$.
\end{proposition}

\begin{figure}[!htb]
\centering
\includegraphics[width=\textwidth]{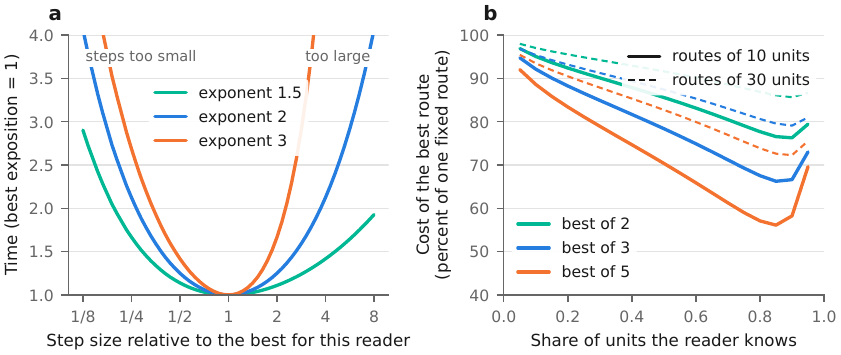}
\caption{Shaping the content (\Mlab). (a) Time to understand an exposition whose steps are larger or smaller than the best size for the reader, relative to the best exposition, for three values of the exponent in Proposition~\ref{prop:grain}. (b) Cost of the best of two, three or five routes that share no unit, as a percentage of one fixed route, against the share of units the reader knows, with units known independently (Proposition~\ref{prop:routes}; a known unit costs a tenth of an unknown one). Solid lines are routes of 10 units and dashed lines routes of 30.}
\label{fig:content}
\end{figure}

The convexity of $\zeta$ is the assumption that matters, and it is an assumption: we found no estimate of the cost function. It says that relations met in one step interact: each must be held while the others are related to it, and working memory holds few new relations at once (Appendix~\ref{sec:limits}). Under it, shortening an exposition below its best length makes it slower to understand, and the best length depends on the reader. A reader whose knowledge packs half as many relations into a chunk needs twice as many steps, and at best twice the time. With $\eta = 2$, steps four times too large cost 2.1 times the least time, and so do steps four times too small (\Mlab; Figure~\ref{fig:content}a). The optimum is that of a continuous relaxation. A real exposition has a whole number of steps, so the best feasible number is one of the two whole numbers nearest $D/x^*$, and the limits in part (iv) are mathematical: a step cannot be smaller than one relation or larger than the derivation. The second half of the proposition is the expertise reversal effect in formal dress: detail that helps a newcomer slows an expert (Appendix~\ref{sec:learning}). The first half is why a summary is not an explanation. The shorter editions of the Riemann hypothesis proof illustrate the trade. The edition written to be read is about four times the length of the edition written to be short, whose own description says that its proofs ``are written to be short, not to be easy to read''~\cite{sernau2026grh}.

\begin{proposition}[When more channels help]
\label{prop:channels}
Let a total time $\tau > 0$ be divided among channels, $\sum_j t_j = \tau$. Let cue class $i$ occur with probability $\pi_i$ at the time of use, let channel $j$ serve it with weight $m_{ij} \ge 0$, and let recall have probability $\sum_i \pi_i[1 - \exp(-\sum_j m_{ij}h_j(t_j))]$, with each $h_j$ increasing, concave, differentiable, and $h_j(0) = 0$.
(i) With one kind of cue and traces that grow in proportion to time, all the time should go to the single best channel.
(ii) With one kind of cue and strictly diminishing returns within a channel, a second channel should be used if and only if its first minute is worth more than the last minute of the first, $m_2h_2'(0) > m_1h_1'(\tau)$.
(iii) With two kinds of cue, $\pi_1 \ge \pi_2 > 0$, each served by one channel whose trace grows at rate $\vartheta > 0$, the second channel should be used if and only if $\vartheta\tau > \ln(\pi_1/\pi_2)$. If $\pi_2 = 0$ the second channel gets no time.
(iv) If a second channel runs throughout $\tau$ and slows the first by a factor $1-d$, with $0 < d \le 1$, recall falls whenever $m_{i1}[h_1(\tau) - h_1((1-d)\tau)] > m_{i2}h_2(\tau)$ for every cue class that occurs. If the second channel adds nothing of its own, $h_1$ is strictly increasing, and the first channel serves some cue that occurs, recall falls. With $d = 0$ the first channel is not slowed and recall does not fall.
(v) If $R$ routes to the same unit each succeed with probability $p$ and with probability $\varsigma$ share their fate, recall has probability $\varsigma p + (1-\varsigma)[1 - (1-p)^R]$, and the gain over one route vanishes as $\varsigma \to 1$.
\end{proposition}

More formats are not automatically more learning. Under this model a second channel earns its time when it serves a different cue or when the first has reached diminishing returns. Part (v) describes one structure of dependence, and its parameter $\varsigma$ has to be measured. At $p = 0.3$ and three formats, recall is 0.66 if their failures are independent and 0.37 if they share their fate four times in five (\Mlab). Two kinds of dependence should be kept apart when the proposition is applied to derivatives made by AI. A summary, a podcast and a mind map made by one model from one text share that text's errors of fact and of selection. That is a dependence of fidelity, and it is real (Appendix~\ref{sec:ai}). Whether a reader's failures to recall are dependent across the three is a different matter: formats made from one source can still give different routes for encoding and retrieval, and formats that look different can add almost nothing. A shared source does not fix $\varsigma$ at either end.

\subsection{Making it last}
\label{sec:theory-memory}

\begin{proposition}[Review horizon and best gap]
\label{prop:gap}
Let a first session of $x$ minutes build knowledge $A(x) > 0$, increasing in $x$, which decays as $e^{-t/\varSigma}$ with $\varSigma > 0$. Suppose $y$ minutes, $0 < y < x$, are moved to a review at time $u < H$ that retrieves what is available and multiplies its stability $\varSigma$ by $B(u) \ge 1$.
(i) At horizon $H$ the review retains more than the longer session if and only if $B(u) > 1$ and
\[ H > u + \varSigma\,\frac{B(u)}{B(u)-1}\,\ln\frac{A(x)}{A(x-y)}. \]
(ii) If retrieval strengthens more after a longer gap, with $B(0) = 1$, $B$ increasing and twice differentiable, and $\ell(u) = 1 - 1/B(u)$ strictly concave, the best gap lies strictly between $0$ and $H$, solves $(H-u)\ell'(u) = \ell(u)$, and grows with $H$.
\end{proposition}

A spaced return is an investment that pays beyond a horizon. Take a 45-minute session whose yield is $A(x) = 1 - e^{-x/20}$, 5 minutes moved to a review one day later, a stability of 7 days and $B = 2.5$. The review wins for any use more than 1.4 days away. With $B(u) = 1 + 3(1 - e^{-u/\varSigma})$ the best gap is 2.2, 5.8, 10.4 and 18.5 days for horizons of 7, 30, 90 and 365 days (\Mlab). The constants are illustrative. The shape is what the evidence on spacing shows: the best gap is a shrinking fraction of a growing horizon (Appendix~\ref{sec:learning}). The proposition is a two-constant illustration and not a scheduler. Established methods estimate memory for each item and learner from the history of successes and failures and schedule by predicted recall~\cite{settles2016,tabibian2019}. They were fitted to vocabulary, and whether their predictions carry over to conceptual material is open. The proposition also leaves out differences between units, the calendar, and whether readers do the reviews.

\subsection{The flood, the group, and the trial}
\label{sec:theory-flood}

\begin{proposition}[Triage]
\label{prop:triage}
Let a share $\psi \in [0,1)$ of the documents that reach a reader contain no unit that is new for that reader. Let a document that holds something new take one unit of time to read, and one that holds nothing new take $t_0 \in (0, 1]$. Let a triage step take time $\tau_0 \ge 0$ per document, set aside a document that holds nothing new with probability $a$, and set aside one that does hold something new with probability $b < 1$. Suppose that documents with something new hold equally many new units, or that whether the step sets such a document aside does not depend on how many it holds.
(i) The new units gained per unit of time change by the factor
\[ \Gamma = \frac{(1-b)\,(\psi t_0 + 1 - \psi)}{\tau_0 + \psi(1-a)t_0 + (1-\psi)(1-b)} , \]
and a share $b$ of the new units is lost.
(ii) $\Gamma > 1$ if and only if $\psi\,t_0\,(a - b) > \tau_0$.
(iii) If $t_0 = 1$ and every document that was wrongly set aside must later be found and read at an added cost of $M_0$ readings, triage saves time if and only if $\psi\,a - \tau_0 > (1-\psi)\,b\,M_0$.
(iv) Without the supposition on yields, let $b_Y$ be the share of the new units that lie in the documents wrongly set aside. Then a share $b_Y$ of the new units is lost, and $\Gamma$ is the expression of part (i) with the factor $(1-b)$ in the numerator replaced by $(1-b_Y)$.
\end{proposition}

\begin{figure}[t]
\centering
\includegraphics[width=\textwidth]{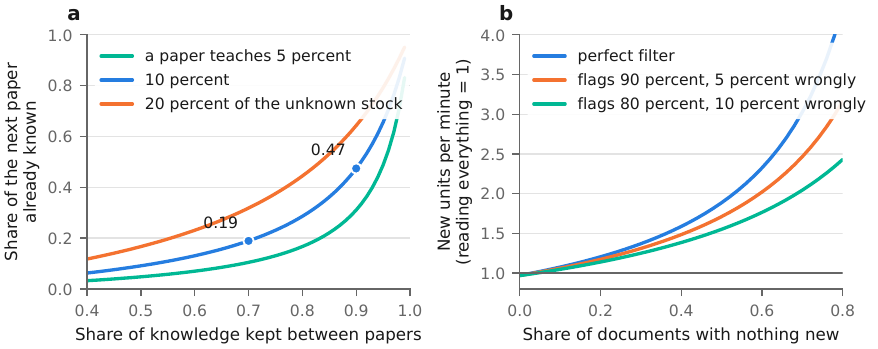}
\caption{Two levers that act across papers (\Mlab). (a) The share of the next paper's units that a reader already knows in the steady state of Equation~\eqref{eq:recurrence}, against the share of knowledge kept from one paper to the next, for three values of the share of the unknown stock that a paper teaches (Proposition~\ref{prop:compound}). (b) New units gained per minute with triage, relative to reading every document, against the share of documents that hold nothing new for the reader, for three filters. Triage takes one thirty-third of a reading, documents yield equally, and a document with nothing new is assumed to take as long as any other, the case most favorable to triage (Proposition~\ref{prop:triage}).}
\label{fig:memory}
\end{figure}

Triage is a lever outside Equation~\eqref{eq:time}: it changes how many papers are read, not how fast one is read. Under equal yields it pays when the share of documents with nothing new, times the time such a document would have taken, times the quality of the filter, exceeds the cost of filtering, and $a - b$ is again the index of Proposition~\ref{prop:window}. The share $\psi$ is not known for any field or reader. Suppose it were one third and the filter took a minute for a 33-minute paper. If a document with nothing new took as long as any other, a perfect filter would raise the new units gained per minute by a factor of 1.43, and a filter with $a = 0.8$ and $b = 0.1$ by 1.29 while losing a tenth of what was new. That case favors triage. If a document with nothing new took 0.46 of the time of an all-new paper, which is what Equation~\eqref{eq:time} gives for a paper whose units are all known, the two factors fall to 1.18 and 1.12 (\Mlab; Figure~\ref{fig:memory}b shows the first case).

Part (iv) is the case that matters for research. The share of documents wrongly set aside is not the share of knowledge lost. If a filter sets aside one of two documents that hold 1 and 100 new units, and it is the second, it loses half the documents and 99 percent of the units. If the documents that the filter above wrongly sets aside hold twice the average, it loses a fifth of the new units and its factor falls from 1.29 to 1.15. At five times the average it loses half and the factor is 0.72, below reading everything (\Mlab). Papers differ greatly in what they hold, and a filter's evidence of novelty is likely to be poorest for work unlike what it has seen. Part (iii) states the related risk: a filter that hides the paper that mattered is expensive in proportion to $M_0$, and $M_0$ is large for the rare papers that change a field. A triage step should therefore be judged by the knowledge it loses, weighted by value, and should leave room to read some documents it is unsure about.

\begin{proposition}[Verified is not understood]
\label{prop:coverage}
Let a result have units $U$ with the links of Definition~\ref{def:paper}, and let a group of $G$ people be such that person $i$ holds the units in $K_i \subseteq U$, meaning that person $i$ can use each of them unaided, taking the units it rests on as given. The sets $K_i$ are not assumed closed downward. Say a set of units is \emph{covered} if some one person holds all of it.
(i) Machine verification of the result places no constraint on the sets $K_i$. A result can be fully verified with every $K_i$ empty.
(ii) Coverage of every unit does not imply coverage of any link. If the units are divided among people so that no person holds both ends of a link, for example one unit to each person, every unit is covered and no link is.
(iii) If each person holds each unit independently with probability $p \in (0,1)$, a given set of $k$ units is covered with probability $1 - (1 - p^k)^G$. Covering it with probability $1 - \delta$ needs $G \ge \ln\delta/\ln(1 - p^k)$ people, about $\ln(1/\delta)/p^k$.
(iv) Under the same supposition, every one of $\ell$ given sets of $k$ units is covered with probability at least $1 - \ell\,(1-p^k)^G$, so $G \ge \ln(\delta/\ell)/\ln(1-p^k)$ people suffice for all of them at once with probability $1 - \delta$.
\end{proposition}

The proposition leaves the closure of Definition~\ref{def:state} aside on purpose. Under that closure a link would be covered whenever its upper end is, and parts (ii) to (iv) would be empty. They describe a group whose members hold results that they use as tools and could not rebuild, which is how large proofs are in fact divided (Section~\ref{sec:model}). Part (i) is a definition more than a theorem. Parts (ii) to (iv) say why a division of labor does not by itself produce understanding of the whole. If each person holds each unit with probability 0.1, 29 people are enough for a 95 percent chance that someone holds a given unit, 299 are needed for both ends of a given link, and about 30{,}000 for a chain of four. Part (iii) is a statement about one link. For all 403 links of one of the graphs of Section~\ref{sec:compute} at once, 895 people suffice by part (iv), against the 299 that one link needs (\Mlab).

Two limits apply. Holding both ends of a link is the least that understanding the link requires, and it is not enough: a person can hold two results and not see why one is needed for the other. Evidence about a link has to be evidence about the relation. And coverage is a statement about records. A link that no one has been recorded as holding is a link that has not been assessed. It is not a link that nobody understands. A map of which units and which links someone has shown they can use is the collective counterpart of the reader state $K$, and Appendix~\ref{sec:extensions} returns to it.

\begin{proposition}[Papers, not only readers, limit what a trial can show]
\label{prop:trials}
Let $P$ readers each learn $M$ of $Q$ papers, reading a paper at most once, half of them under each of two conditions, with all papers used equally often and each paper used equally often in each condition. Let the papers be a sample from a population. Let the effect of treatment vary over readers with standard deviation $\sigma_{RT}$ and over papers with $\sigma_{PT}$, let $\sigma_\varepsilon$ be the residual standard deviation, and let the random effects and the residuals be independent of one another, with residuals of equal variance. The variance of the estimated mean effect is $\sigma_{RT}^2/P + \sigma_{PT}^2/Q + 4\sigma_\varepsilon^2/(PM)$. In the normal approximation, with the variances taken as known, the smallest effect detectable with 80 percent power in a two-sided test at 5 percent is therefore at least $2.80\,\sigma_{PT}/\sqrt{Q}$ for any number of readers. If instead readers keep one of four arms for all their papers, with each paper used equally often in each arm, the variance of a pairwise contrast is $8\sigma_R^2/P + \sigma_{PT}^2/Q + 8\sigma_\varepsilon^2/(PM)$, where $\sigma_R$ is the standard deviation of readers' levels within an arm.
\end{proposition}

The proposition is a version of a known result for designs with crossed random factors~\cite{judd2012,westfall2014}, and it matters because of how the literature was built. Studies of learning from research articles have used a handful of texts. With $\sigma_{PT} = 0.3$ and six papers, the approximation puts the floor at 0.34 standard deviations whatever the number of readers. With 24 papers it is 0.17. The two designs in the statement are different designs with different answers. With 24 papers, $\sigma_{RT} = 0.3$, $\sigma_\varepsilon = 0.8$ and 240 readers who each read four papers, two within each condition, the detectable effect is 0.23. With the same readers and papers in four arms, and a standard deviation of 0.6 between readers, it is 0.41 (\Mlab). Both are in standard deviations of a score. Neither is a power calculation for a claim about the time needed to reach a fixed quality, which has to be simulated for the design actually used, with its attrition, its several outcomes and the readers who do not reach the criterion (Section~\ref{sec:program}). What the proposition does establish is the direction: a trial able to see a gain of a tenth to a third of a standard deviation needs dozens of papers.

\subsection{The scenarios over sampled settings}
\label{sec:further-sampled}

A single setting of unmeasured constants proves little, so we repeated the calculation of Section~\ref{sec:compute-gain} over 20{,}000 settings, with every constant sampled independently and uniformly from a range (Table~\ref{tab:ranges} in Appendix~\ref{app:constants}). Table~\ref{tab:sensitivity} gives the result for two sets of ranges. In the first, every lever is assumed to have some effect. Exposure is between 25 and 55 percent of a first reading, and a representation divides it by 2 to 6. Building is cheaper by 10 to 30 percent, and baseline retention is between 0.55 and 0.85. Returns remove 40 to 80 percent of the forgetting between papers, at a cost of 2 to 8 percent of a first reading. In the second, a lever may do nothing or harm, and returns may cost much more. A representation divides exposure by 1 to 6. The cost of building changes by between a rise of 10 percent and a saving of 30 percent. Returns remove none to 80 percent of the forgetting, at a cost of 2 to 40 percent of a first reading. A further retention step closes none to 30 percent of what is left.

The entries are shares of sampled settings. A share of settings sampled from ranges that we chose is not the chance that a method works, and the ranges are not a calibrated distribution of interventions. The independent uniform sampling also ignores that the constants are likely to be related.

\begin{table}[t]
\centering
\caption{Paper throughput and the new-unit index, relative to today's reader, over 20{,}000 settings of the constants sampled from two sets of ranges (\Ilab). For throughput the table gives the median with the 5th and 95th percentiles and the share of sampled settings that reach 1.5 and 2. For the new-unit index it gives the median, the share that reaches 2, and the share below today's reader. The shares describe the sampled ranges. They are not probabilities of success.}
\label{tab:sensitivity}
\small
\begin{tabularx}{\textwidth}{@{}Ylrrrrr@{}}
\toprule
 & \multicolumn{3}{c}{Paper throughput} & \multicolumn{3}{c}{New-unit index} \\
\cmidrule(lr){2-4}\cmidrule(l){5-7}
Scenario & Median (5th to 95th) & $\ge 1.5$ & $\ge 2$ & Median & $\ge 2$ & $< 1$ \\
\midrule
\multicolumn{7}{@{}l}{\emph{Every lever assumed to have some effect, returns cost 0.02 to 0.08}} \\
+ structured delivery & 1.48 (1.26 to 1.86) & 47\% & 1\% & 1.48 & 1\% & 0\% \\
+ cheaper building & 1.77 (1.46 to 2.23) & 92\% & 19\% & 1.77 & 19\% & 0\% \\
+ scheduled returns & 1.96 (1.57 to 2.56) & 98\% & 45\% & 1.65 & 14\% & 2\% \\
+ further retention step & 2.07 (1.64 to 2.72) & 99\% & 58\% & 1.58 & 12\% & 4\% \\
+ best of three routes & 2.14 (1.70 to 2.80) & 100\% & 67\% & 1.50 & 8\% & 6\% \\
Delivery made free, nothing else & 1.84 (1.44 to 2.48) & 88\% & 36\% & 1.84 & 36\% & 0\% \\
\addlinespace[3pt]
\multicolumn{7}{@{}l}{\emph{A lever may do nothing or harm, returns cost 0.02 to 0.40}} \\
+ structured delivery & 1.42 (1.09 to 1.84) & 37\% & 1\% & 1.42 & 1\% & 0\% \\
+ cheaper building & 1.55 (1.15 to 2.09) & 57\% & 8\% & 1.55 & 8\% & 0\% \\
+ scheduled returns & 1.23 (0.89 to 1.88) & 21\% & 3\% & 1.14 & 1\% & 30\% \\
+ further retention step & 1.26 (0.91 to 1.96) & 25\% & 4\% & 1.13 & 1\% & 33\% \\
+ best of three routes & 1.30 (0.94 to 2.03) & 29\% & 6\% & 1.07 & 1\% & 40\% \\
\bottomrule
\end{tabularx}
\end{table}

Three things stand out. First, under the favorable ranges the pattern of Table~\ref{tab:scenarios} holds: delivery with cheaper building reaches a throughput of 1.5 in 92 percent of the sampled settings and 2 in 19 percent, returns take the share that reaches 2 to 45 percent, and all five levers take it to 67 percent. On the new-unit index the full package reaches 2 in 8 percent of the sampled settings, its 5th percentile is 0.97, and it is below today's reader in 6 percent. Second, adding returns to delivery and cheaper building shortens the time per paper in 87 percent of those settings and raises the new-unit index in 35 percent. Third, the pattern does not survive ranges that allow a lever to fail and returns to cost what the schedule of Section~\ref{sec:design} would cost. There the median throughput with returns is 1.23, below the 1.55 without them. Returns shorten the time per paper in 13 percent of the sampled settings, and with all five levers the new-unit index is below today's reader in 40 percent. The case for returns as a way to raise paper throughput in this model rests on the return time staying small, and that has to be measured.

One row shows how much turns on a constant that has not been measured. If delivery were made free and nothing else changed, throughput would reach 2 in 36 percent of the settings sampled from the favorable ranges. Those are exactly the settings in which exposure is at least half of today's reader's time, $\phi \ge 0.5$, which happens for values of $f$ as low as 0.35 when the reader knows much of the paper.

A first-order variance decomposition of these outputs is given below. It varies with the ranges and does not rank interventions. We use it only to choose what to measure first (Section~\ref{sec:program}). The first quantity is how a researcher's time on a paper divides between exposure and building, and whether exposure shrinks as knowledge grows. The second is how much a better representation shortens exposure. The third is what share of the forgetting between papers a return removes, and what that return costs. The fourth is the reader's baseline retention.

\subsection{The scenarios for readers who know more}
\label{sec:further-know}

The scenarios of Section~\ref{sec:compute-gain} describe a reader who knows about a fifth of the units of a new paper. Equation~\eqref{eq:time} charges exposure in full whatever the reader knows, so for a reader who knows more, exposure is a larger share of the time and delivery is worth more (Proposition~\ref{prop:levers}). Table~\ref{tab:knowledge} repeats the calculation for readers who start with higher retention. With a baseline retention of 0.95 the reader knows 66 percent of a new paper, exposure is 62 percent of that reader's time, structured delivery alone gives a throughput of 1.70, free delivery 2.62, and returns add 0.29 to the 1.91 that delivery and cheaper building give. The conclusion that delivery stops short is therefore a statement about readers who know little of what they open. Whether the time spent finding and decoding really stays fixed as knowledge grows has not been measured, and it decides which lever matters for expert readers.

\begin{table}[t]
\centering
\caption{The same levers for readers who know more (\Mlab). Each row is a reader with a different baseline retention and therefore a different share of a new paper already known. Entries are paper throughput relative to that reader without any lever. Returns remove two thirds of the forgetting between papers, as in Table~\ref{tab:scenarios}.}
\label{tab:knowledge}
\small
\begin{tabular}{@{}rrrrrrr@{}}
\toprule
Baseline & Share of new & Exposure share & Delivery & + cheaper & + returns & Free delivery \\
retention & paper known & of own time, $\phi$ & ($s = 3$) & building & & alone \\
\midrule
0.70 & 0.19 & 0.45 & 1.42 & 1.68 & 1.98 & 1.80 \\
0.90 & 0.47 & 0.54 & 1.56 & 1.80 & 2.18 & 2.16 \\
0.95 & 0.66 & 0.62 & 1.70 & 1.91 & 2.20 & 2.62 \\
0.98 & 0.83 & 0.73 & 1.94 & 2.09 & 2.12 & 3.64 \\
\bottomrule
\end{tabular}
\end{table}

\subsection{Reader-relative information: a hypothesis}
\label{sec:model-info}

Equation~\eqref{eq:time} treats a unit as known or unknown. The underlying quantity is graded (Appendix~\ref{sec:limits}).

\begin{definition}[Reader-relative information]
\label{def:info}
Fix a canonical statement of each unit of a paper and an order $u_1, u_2, \dots$ consistent with the prerequisites. Let $\mathcal{M}$ be a predictive model of text, conditioned on a record $Z$ of what a reader has shown, unaided, that they know. The \emph{reader-relative information} of unit $u_i$ is its surprisal under that model, $I(u_i \mid Z) = -\log_2 P_{\mathcal{M}}(u_i \mid u_1, \dots, u_{i-1}, Z)$, and that of a paper is the sum over its needed units.
\end{definition}

The definition extends an established idea. The time a reader spends on a word rises with the word's surprisal given its context~\cite{hale2001}; \cite{levy2008,smith2013}\ab, and language models aligned with the experience of a group of readers fit that group's reading measures better than a general model does~\cite{skrjanec2023}\ab; \cite{skrjanec2026}. Definition~\ref{def:info} moves the idea from words to units and from a group to one person's record. We state its use as a hypothesis (\Hlab): the time a reader needs to build a unit rises with $I(u \mid Z)$. We found no study that conditions a model on one reader's record of unaided answers and tests it against that reader's time on the units of a research article.

The hypothesis has known weaknesses, and it should be tested as a candidate predictor and no more. Surprisal in tokens changes with the tokenizer, the wording, the notation and what the model has memorized. A sentence can be predictable to a language model and unknown to the reader, or surprising in wording and familiar in content. Conditioning a model on a profile of a reader does not make its probabilities that reader's knowledge. And information is not the work of acquiring it: for a coherent probability model the total surprisal of a fixed set of statements does not depend on the order in which they are taken, while the cost of learning them depends strongly on the order. A fair test would ask whether $I(u \mid Z)$ predicts a reader's time and errors beyond length, expertise, vocabulary and the general difficulty of the unit, on readers and papers held out from fitting. In practice the uncertainty about a reader's success on a task is a more direct quantity than the entropy of tokens. We do not use the definition to bound a rate of learning.

\subsection{Routes: further computations}
\label{sec:further-routes}

Table~\ref{tab:routes} gives the cost of the best of several routes for the readers of Table~\ref{tab:scenarios}, under independence. There, with the reader read correctly, three routes of ten units save 11 to 23 percent. Measured in builds, the saving is largest for a reader who knows about half the units. As a share of the cost of a fixed route it keeps growing until the reader knows 87 percent of them, where the best of three routes of ten costs 66 percent of a fixed one. It shrinks for long routes.

\begin{table}[!htb]
\centering
\caption{Cost of the best of several routes to a goal, as a percentage of the cost of one fixed route (\Mlab, Proposition~\ref{prop:routes}). Routes share no unit, a known unit costs a tenth of an unknown one, and the reader knows each unit independently with the probability shown. The three probabilities are the steady-state shares of the first five rows of Table~\ref{tab:scenarios}. These are best cases under independence.}
\label{tab:routes}
\small
\begin{tabular}{@{}lrrr@{}}
\toprule
Units on each route, share known & Best of 2 & Best of 3 & Best of 5 \\
\midrule
10 units, 19 percent known & 93 & 89 & 84 \\
10 units, 47 percent known & 86 & 79 & 72 \\
10 units, 53 percent known & 85 & 77 & 69 \\
30 units, 19 percent known & 96 & 93 & 91 \\
30 units, 47 percent known & 92 & 88 & 83 \\
30 units, 53 percent known & 91 & 87 & 82 \\
\bottomrule
\end{tabular}
\end{table}

Three further calculations qualify the saving (\Ilab). First, shared units lower it. For three routes of ten units and a reader who knows 53 percent of the units, the best route costs 77 percent of a fixed one when the routes share nothing, 80 percent when they share two of their ten units, 84 percent when they share five, and 90 percent when they share eight. Second, the saving depends on reading the reader correctly. If the system's picture of which units the reader knows is right for 90 percent of units, the chosen route costs 82 percent of a fixed one. At 80 percent it costs 86 percent, at 70 percent 91 percent, and at 50 percent, which is no information, the saving is gone. Third, dependence between units can move the saving either way. For three routes of ten units and a reader who knows half the units, the best route costs 78 percent of a fixed one under independence. It costs 49 percent if each route is all-or-none for the reader half the time, and 39 percent if every route is all-or-none. It costs 89 percent if the reader's knowledge is the same on every route half the time, and 100 percent if it is always the same. We found no evidence on which kind of dependence holds for real readers and real routes.

\subsection{Variance decomposition and the graph bounds}
\label{sec:further-variance}

A first-order variance decomposition~\cite{sobol2001,saltelli2010} says which constants the outputs vary with under the favorable ranges. For the throughput from delivery and cheaper building, 41 percent of the variance comes from $f$, 31 percent from $s$ and 25 percent from $q$. For free delivery alone, 85 percent comes from $f$. For the throughput with returns added, 27 percent comes from $s$, 21 percent from the share of forgetting that returns remove, 12 percent from $f$ and 11 percent from $q$. For the new-unit index with all five levers, 44 percent comes from baseline retention (\Ilab). An index of this kind measures a contribution to variance under the sampling that was chosen. It does not say which intervention is better, and it changes with the ranges.

\begin{figure}[!htb]
\centering
\includegraphics[width=0.7\textwidth]{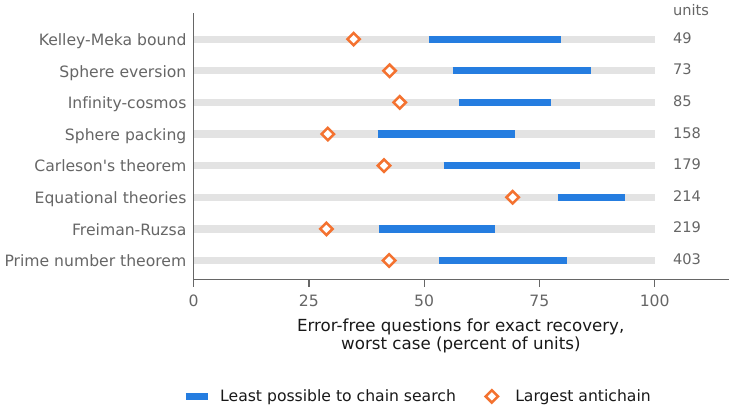}
\caption{Exact recovery of a state on eight published proof dependency graphs, in the worst case, as a percentage of the units (\Ilab). The blue bar runs from the least number of error-free questions that any strategy needs to the number used by chain search along the cover we found. The diamond marks the largest antichain. These are bounds on exact recovery under the state model of Definition~\ref{def:state}, and not the number of questions an interview needs.}
\label{fig:graphs}
\end{figure}

Figure~\ref{fig:graphs} shows the bounds of Table~\ref{tab:graphs} as shares of the units.

\section{Proofs}
\label{app:proofs}

Symbols are those of Section~\ref{sec:model}, or are local to a proposition and defined in its statement, and the constants lie in the ranges given at the start of Section~\ref{sec:theory}. Numbers quoted with the propositions are computed by the code of Appendix~\ref{app:code}. Several parts restate known results, and each proof says where.

\paragraph{Proposition~\ref{prop:levers} (three levers).}
Write $b_0 = \kappa\nu + (1-\kappa)(1-q)$ and $d_0 = f/s + (1-f)b_0$, so that $\Theta = 1/d_0$. Since $\nu > 0$ and $q < 1$, $b_0 > 0$. (i) The ratio of the reader's time at $s = 1$ to the time at $s$ is $[f + (1-f)b_0]/[f/s + (1-f)b_0] < [f + (1-f)b_0]/[(1-f)b_0] = 1/(1-\phi)$, with $\phi = f/[f + (1-f)b_0]$ as in Equation~\eqref{eq:phi}. Since $b_0 \le 1$, $\phi \ge f$, with equality when $\kappa = q = 0$. (ii) $\partial \Theta/\partial\kappa = (1-f)[(1-q) - \nu]/d_0^2$, which is positive if and only if $\nu < 1-q$. (iii) $d_0$ is the sum of a term in $s$ and a term in $(\kappa, q)$, so savings in time add. For the ratio, $\partial^2 \Theta/\partial s\,\partial\kappa = -2(f/s^2)(1-f)(\partial b_0/\partial\kappa)/d_0^3$, which is positive when $\nu < 1-q$, and likewise for $q$ when $\kappa < 1$. Since $\partial^2 d_0/\partial\kappa\,\partial q = 1-f > 0$, knowledge and cheaper building are substitutes in time. (iv) As $s \to \infty$, $d_0 \to (1-f)b_0$. \qed

\paragraph{Proposition~\ref{prop:compound} (retention compounds).}
(i) The map $\kappa \mapsto \rho[\kappa + (1-\kappa)\lambda]$ is linear with slope $\rho(1-\lambda) \in [0, 1)$, so iteration converges geometrically to its fixed point $\kappa^* = \rho\lambda/(1 - \rho + \rho\lambda)$, and $\partial\kappa^*/\partial\rho = \lambda/(1 - \rho + \rho\lambda)^2 > 0$. (ii) Substitute $\kappa^*$ in Equation~\eqref{eq:time}. (iii) Write $T_{\infty,0}$ and $T_{\infty,1}$ for the steady-state times before and after. Then $T_{\infty,1} - T_{\infty,0} = \Delta r - (1-f)(1-q-\nu)(\kappa^*_1 - \kappa^*_0)$, which is negative under the stated condition. (iv) $\rho_1/T_{\infty,1} > \rho_0/T_{\infty,0}$ if and only if $T_{\infty,1}/T_{\infty,0} < \rho_1/\rho_0$. \qed

\paragraph{Proposition~\ref{prop:answer} (what one answer reveals).}
The recorded answer is Bernoulli with success probability $\pi(\theta) = (1-b)\theta + a(1-\theta) = a + J\theta$, where $J = 1-a-b > 0$. (i) The Fisher information of a Bernoulli observation about $\theta$ is $(\partial\pi/\partial\theta)^2/[\pi(1-\pi)] = J^2/[\pi(1-\pi)]$. For an exact unaided answer it is $1/[\theta(1-\theta)]$, which gives the ratio $R$. Since $1 - \pi = b + J(1-\theta)$,
\[ \pi(1-\pi) = ab + aJ(1-\theta) + bJ\theta + J^2\theta(1-\theta) \ge J^2\theta(1-\theta), \]
with equality if and only if $a = b = 0$. Hence $R \le 1$. (ii) With $a = \alpha$ and $b = 0$, $\pi - \theta = \alpha(1-\theta)$ and $1 - \pi = (1-\alpha)(1-\theta)$, so $R = (1-\alpha)\theta/[\alpha + (1-\alpha)\theta]$, which falls from one to zero as $\alpha$ rises from zero to one. Its reciprocal is the number of assisted answers that carry the information of one exact answer. (iii) $\pi - \theta = a(1-\theta) - b\theta$. The mean of the recorded answers is an unbiased estimate of $\pi$, so $(\pi - a)/J$, with $\pi$ replaced by that mean, is an unbiased estimate of $\theta$. (iv) The data determine $\pi$ only. Whichever rate is unknown, every value of $\pi$ in $(0,1)$ is produced by a continuum of values of that rate and of $\theta$. With $b = 0$, $\pi = a + (1-a)\theta \ge \theta$ for every $a$. \qed

\paragraph{Proposition~\ref{prop:locate} (locating the reader).}
(i) Each error-free answer splits the set of states still possible into two, so a strategy with at most $k$ questions distinguishes at most $2^k$ states, and $k \ge \log_2 i(U)$. Let $A$ be an antichain of size $w$. For each $A' \subseteq A$ the set $\{u : u \le v \text{ for some } v \in A'\}$ is down-closed, and its maximal elements are exactly $A'$, because no element of $A$ lies below another. Distinct subsets therefore give distinct states, and $i(U) \ge 2^w$. (ii) A chain cover with $w$ chains exists by Dilworth's theorem~\cite{dilworth1950}. A down-closed set meets a chain in an initial segment of the chain, because if it contains an element it contains every element below it. An initial segment of a chain of length $l$ is one of $l + 1$ possibilities, and binary search finds it with $\lceil \log_2(l + 1) \rceil$ questions. Doing this for each chain identifies the state. (iii) Let $Y_1, \dots, Y_k$ be the answers and let $B_t$ indicate whether the unit asked about at step $t$ is in the state $K$. Given the earlier answers, the unit asked is fixed, and because answers err independently from one question to the next, $Y_t$ depends on $K$ and on the earlier answers only through $B_t$. By the chain rule, $I(K; Y_1, \dots, Y_k) = \sum_t I(K; Y_t \mid Y_1, \dots, Y_{t-1}) \le \sum_t I(B_t; Y_t \mid Y_1, \dots, Y_{t-1}) \le k\,C_{\mathrm{ans}}$, where $C_{\mathrm{ans}}(\sigma,\gamma) = \max_{p}\,[h(\gamma + (1-\sigma-\gamma)p) - p\,h(\sigma) - (1-p)\,h(\gamma)]$ and $h$ is the binary entropy function. So $H(K \mid Y_1, \dots, Y_k) \ge H(\mu) - k\,C_{\mathrm{ans}}$, and an entropy is never negative. Fano's inequality~\cite{cover2006} bounds the probability of error of any guess from below by $[H(K \mid Y_1, \dots, Y_k) - 1]/\log_2 i(U)$, and a probability is never negative, which gives the two maxima with zero. When a bound is zero it says nothing. This is the standard converse for a channel used with feedback. (iv) A strategy that identifies the state from error-free answers is a binary decision tree with the states at its leaves. The sequences of answers form a prefix code for the states, and the expected length of a prefix code is at least the entropy of the source~\cite{cover2006}. \qed

\paragraph{Proposition~\ref{prop:window} (probe window).}
Without a question the best action costs $\min\{c, (1-p)L\}$, which gives (i). With a question followed by ``skip if right, teach if wrong'', the expected cost before the question's own time is $(1-p)\gamma L + [p\sigma + (1-p)(1-\gamma)]c$. For $p \le p^*$ teaching is the better default and the saving is $p(1-\sigma)c - (1-p)\gamma(L-c)$. For $p \ge p^*$ skipping is the better default and the saving is $(1-p)(1-\gamma)(L-c) - p\sigma c$. The first expression rises and the second falls in $p$, so the saving is single-peaked at $p^*$, where both equal $c(1-c/L)(1-\sigma-\gamma)$. Since $c = L(1-p^*)$ this is $L\,p^*(1-p^*)J$. Setting each expression equal to $t$ gives the endpoints of (iii), and they bracket $p^*$ if and only if $t < c(1-c/L)J$. Where the saving is positive, following the answer is optimal, because ignoring it would leave the cost at its value without a question. The assumption charges nothing for skipping a known unit and the same for teaching a known and an unknown one, and it takes the reader's knowledge to be unchanged by the question. \qed

\paragraph{Proposition~\ref{prop:routes} (choice of route).}
(i) The cost of route $j$ is $\nu(n - W_j) + W_j = \nu n + (1-\nu)W_j$, least for the route with the smallest $W_j$. The minimum over more routes is no larger, so $\Delta_m$ is nonnegative and does not fall as $m$ grows. (ii) With no shared unit the $W_j$ are independent, each binomial with $n$ trials and success probability $1-\kappa$. For a nonnegative integer variable, $\E\min_j W_j = \sum_{u \ge 1}\Prob(\min_j W_j \ge u) = \sum_{u=1}^{n}\Prob(W_1 \ge u)^m$. For the bound, let $F$ be the distribution function of $W_1$, with mean $\mu_W$ and standard deviation $s_W = \sqrt{n\kappa(1-\kappa)}$, and let $F^{-1}$ be its quantile function. The minimum of $m$ independent copies has the distribution of $F^{-1}(V)$ with $V$ the minimum of $m$ independent uniform variables, whose density is $m(1-v)^{m-1}$. Hence
\begin{align*}
\mu_W - \E\min_j W_j &= \int_0^1 \bigl(F^{-1}(v) - \mu_W\bigr)\bigl(1 - m(1-v)^{m-1}\bigr)\,dv \\
&\le s_W\,\Bigl[\int_0^1 \bigl(1 - m(1-v)^{m-1}\bigr)^2 dv\Bigr]^{1/2} = s_W\,\frac{m-1}{\sqrt{2m-1}},
\end{align*}
by the Cauchy-Schwarz inequality and $\int_0^1 m^2(1-v)^{2m-2}dv = m^2/(2m-1)$. This is the classical bound on the expected extreme of a sample~\cite{hartley1954,gumbel1954}. Dividing by the cost of one route, $n[\nu + (1-\nu)(1-\kappa)]$, bounds the share by a quantity that falls as $1/\sqrt{n}$. (iii) Write $W_j = W_0 + W_j'$, where $W_0$ counts the unknown units among the common ones, of which there are $o\,n$, and $W_j'$ those among the $(1-o)\,n$ units specific to route $j$. Then $\min_j W_j = W_0 + \min_j W_j'$ and $\E W_1 - \E\min_j W_j = \E W_1' - \E\min_j W_j'$, which is the saving for routes of $(1-o)n$ units that share nothing and is zero when $o = 1$. (iv) If the index $j^*$ of the chosen route is independent of $(W_1, \dots, W_m)$, then $\E W_{j^*} = \sum_j \Prob(j^* = j)\,\E W_j = \E W_1$. \qed

\paragraph{Proposition~\ref{prop:bottleneck} (the narrowest stage sets a bound).}
(i) Given $Z$ the chain $X \to Y_1 \to \dots \to Y_m$ is Markov, so the data-processing inequality, applied conditionally on $Z$, gives $I(X; Y_m \mid Z) \le I(Y_{j-1}; Y_j \mid Z) \le t\,C_j$ for every $j$~\cite{cover2006}. Taking the smallest bound gives the claim. (ii) The bound depends on the capacities only through their minimum. (iii) $H(X \mid Z) = I(X; Y_m \mid Z) + H(X \mid Y_m, Z) = I(X; Y_m \mid Z) \le t\min_j C_j$. This is the standard converse for a source that is to be recovered with side information at the receiver. \qed

\paragraph{Proposition~\ref{prop:grain} (understanding is not compression).}
(i) For a fixed number of steps $m$ with sizes $x_1, \dots, x_m$ summing to $D$, the time is $m\omega + \beta\sum_j \zeta(x_j/\chi)$. By Jensen's inequality and the strict convexity of $\zeta$, the sum is least when all $x_j = D/m$. (ii) With equal steps of size $x$ the time is $D$ times the time per relation, $[\omega + \beta\zeta(x/\chi)]/x$. Put $y = x/\chi$. The derivative of the time per relation in $x$ has the sign of $\beta\,g(y) - \omega$, where $g(y) = y\zeta'(y) - \zeta(y)$. For $y_1 < y_2$, strict convexity gives $\zeta(y_1) > \zeta(y_2) + \zeta'(y_2)(y_1 - y_2)$ and $\zeta'(y_1) \le \zeta'(y_2)$, hence $g(y_2) - g(y_1) > (\zeta'(y_2) - \zeta'(y_1))\,y_1 \ge 0$. So $g$ is strictly increasing. It is continuous, because the derivative of a differentiable convex function is continuous. It is zero at $y = 0$ and unbounded by assumption. So the root $y^*$ of $g(y) = \omega/\beta$ exists and is unique, the time per relation falls before it and rises after it, and $x^* = \chi y^*$. The root does not depend on $\chi$, because $\omega$, $\beta$ and $\zeta$ do not. (iii) Substitute $x^*$: the number of steps is $D/(\chi y^*)$ and the time is $D\,[\omega + \beta\zeta(y^*)]/(\chi y^*)$. (iv) For $\zeta(y) = y^\eta$, $g(y) = (\eta-1)y^\eta$ and $y^* = [\omega/(\beta(\eta-1))]^{1/\eta}$, so $\beta\,(y^*)^\eta = \omega/(\eta-1)$. For steps of size $zx^*$ the time relative to the least is
\[ \frac{1}{z}\cdot\frac{\omega + \beta z^\eta (y^*)^\eta}{\omega + \beta (y^*)^\eta} = \frac{(\eta - 1) + z^\eta}{\eta z}. \]
Its derivative in $z$ has the sign of $z^\eta - 1$, so the ratio is least, and equal to one, at $z = 1$. It tends to infinity as $z \to 0$ because of the term $(\eta-1)/(\eta z)$, and as $z \to \infty$ because $\eta > 1$. \qed

\paragraph{Proposition~\ref{prop:channels} (when more channels help).}
Write $P(t) = \sum_i \pi_i[1 - \exp(-\sum_j m_{ij}h_j(t_j))]$ on the simplex $\sum_j t_j = \tau$, $t_j \ge 0$, with $\tau > 0$. (i) With one cue class and $h_j(t) = \vartheta_j t$ the exponent is linear in $t$, so it is largest at a vertex, the channel with the largest $m_j\vartheta_j$. (ii) With one cue class and $h_j$ strictly concave, maximizing $P$ is maximizing a strictly concave sum. The first-order conditions are $m_jh_j'(t_j) = \Lambda$ for channels in use and $m_jh_j'(0) \le \Lambda$ for the rest, for a multiplier $\Lambda$. With two channels and the first the better alone, the maximum puts all time on the first if and only if $m_2h_2'(0) \le m_1h_1'(\tau)$. (iii) With two cue classes, each served by one channel at rate $\vartheta$, $P = \pi_1(1 - e^{-\vartheta(\tau - t_2)}) + \pi_2(1 - e^{-\vartheta t_2})$, which is concave in $t_2$ with derivative $\vartheta(\pi_2 - \pi_1e^{-\vartheta\tau})$ at $t_2 = 0$. With $\pi_2 > 0$ and $\vartheta > 0$ the derivative is positive if and only if $\vartheta\tau > \ln(\pi_1/\pi_2)$. With $\pi_2 = 0$ it is negative, and all the time goes to the first channel. (iv) The exponent for class $i$ is $m_{i1}h_1((1-d)\tau) + m_{i2}h_2(\tau)$, which is below $m_{i1}h_1(\tau)$ under the stated condition for every class with $\pi_i > 0$, so $P$ falls. If $m_{i2} = 0$ for all $i$, $d > 0$ and $h_1$ is strictly increasing, then $h_1((1-d)\tau) < h_1(\tau)$ because $\tau > 0$, the exponent falls for every class with $m_{i1} > 0$ and is unchanged for the others, and $P$ falls if one class with $m_{i1} > 0$ has $\pi_i > 0$. With $d = 0$ no exponent falls. (v) With probability $\varsigma$ the $R$ routes act as one, with success $p$. Otherwise they are independent, with success $1-(1-p)^R$. The gain over one route is $(1-\varsigma)[(1-p) - (1-p)^R]$, which tends to zero as $\varsigma \to 1$. The model leaves out interference between units and the effect of compound cues, which can make two cues worth more than independence allows (Appendix~\ref{sec:limits}). \qed

\paragraph{Proposition~\ref{prop:gap} (review horizon and best gap).}
One session retains $A(x)e^{-H/\varSigma}$. A session of $x - y$ and a review at $u$ retain $A(x-y)\,e^{-u/\varSigma}\,e^{-(H-u)/(B(u)\varSigma)}$, with no credit for feedback. (i) The logarithm of the ratio is $\ln[A(x-y)/A(x)] + (H-u)\ell(u)/\varSigma$ with $\ell = 1 - 1/B$, which is positive if and only if the stated inequality holds. (ii) With $B(0) = 1$, $B' > 0$ and $\ell$ strictly concave, $(H-u)\ell(u)$ vanishes at $u = 0$ and at $u = H$, is positive between, and has second derivative $-2\ell' + (H-u)\ell'' < 0$. It has one interior maximum, where $(H-u)\ell'(u) = \ell(u)$. From $H = u + \ell/\ell'$, $dH/du = 2 - \ell\ell''/\ell'^2 > 0$, so the best gap grows with $H$. \qed

\paragraph{Proposition~\ref{prop:triage} (triage).}
(i) Let a document with something new hold $Y$ new units, with mean $\bar Y > 0$. Without triage a document takes $\psi t_0 + 1 - \psi$ on average and yields $(1-\psi)\bar Y$ new units on average. With triage a document takes $\tau_0$, plus $t_0$ if it holds nothing new and is not set aside, which has probability $\psi(1-a)$, plus one if it holds something new and is not set aside, which has probability $(1-\psi)(1-b)$. It yields $(1-\psi)\,\E[Y\,\mathbf{1}\{\text{not set aside}\}]$ new units on average. If $Y$ is constant, or if being set aside is independent of $Y$, this is $(1-\psi)(1-b)\bar Y$. The ratio of the two rates is then $\Gamma$, and the share of new units in documents set aside is $b$. (ii) $\Gamma > 1$ if and only if $(1-b)(\psi t_0 + 1 - \psi) > \tau_0 + \psi(1-a)t_0 + (1-\psi)(1-b)$, which rearranges to $\psi t_0 (a-b) > \tau_0$. (iii) With $t_0 = 1$, if every document with something new is read in the end, at a cost of $1 + M_0$ for those first set aside, the time per document is $\tau_0 + \psi(1-a) + (1-\psi)(1 + bM_0)$. This is below one if and only if $\psi a - \tau_0 > (1-\psi)bM_0$. (iv) In general $\E[Y\,\mathbf{1}\{\text{not set aside}\}] = (1-b_Y)\bar Y$ by the definition of $b_Y$, and the time per document is as in (i), since time depends on how many documents are read and not on what they hold. \qed

\paragraph{Proposition~\ref{prop:coverage} (verified is not understood).}
(i) A machine check is a property of the result and its formal statement. It refers to no person, so it is consistent with any sets $K_i$, the empty ones included. (ii) The stated division is an example. It is possible because the $K_i$ need not be closed downward. (iii) One person holds all of $k$ given units with probability $p^k$, so none of $G$ independent people does with probability $(1-p^k)^G$. Setting this equal to $\delta$ gives $G = \ln\delta/\ln(1-p^k)$, and $-\ln(1-p^k) \approx p^k$ for small $p^k$. (iv) Each of the $\ell$ sets is uncovered with probability $(1-p^k)^G$, so by the union bound some set is uncovered with probability at most $\ell(1-p^k)^G$, whatever the dependence between sets that share units. This is at most $\delta$ when $G \ge \ln(\delta/\ell)/\ln(1-p^k)$. \qed

\paragraph{Proposition~\ref{prop:trials} (papers limit trials).}
Code the treatment as $\pm\tfrac12$, and let reader effects, paper effects, the two kinds of slope and the residuals be independent, with residuals of equal variance. The estimator is $2/(PM)$ times the sum of treated minus the sum of control observations. Reader effects cancel within readers and paper effects across readers, by the balance. The reader slopes enter as their mean over $P$ and the paper slopes as their mean over $Q$, since each paper carries $PM/Q$ observations with weight $(2/PM)\cdot\tfrac12$ each. The residuals contribute $(2/PM)^2PM\sigma_\varepsilon^2 = 4\sigma_\varepsilon^2/(PM)$. As $P \to \infty$ the variance tends to $\sigma_{PT}^2/Q$. If the estimator is taken to be normal with that variance known, the detectable effect is the standard error times the sum of the standard normal quantiles for a two-sided test at 5 percent and 80 percent power, which is 2.80. The variance formula is exact under the stated assumptions. The factor 2.80 is a large-sample approximation and not a consequence of the second moments alone. In four parallel arms, with each paper used equally often in each arm, each arm mean has reader variance $\sigma_R^2/(P/4)$ and residual variance $\sigma_\varepsilon^2/(PM/4)$, and a contrast of two arms has twice each, plus the variance of paper effects. With few papers the reference distribution has few degrees of freedom and the detectable effect is larger still. \qed
\section{Symbols, constants and ranges}
\label{app:constants}

Table~\ref{tab:notation} lists the symbols of the model.

\begin{table}[!htb]
\centering
\caption{Symbols of the model. Symbols used in one proposition only are defined where they appear, and a few letters are reused there.}
\label{tab:notation}
\small
\begin{tabularx}{\textwidth}{@{}L{1.9cm}YL{3.4cm}@{}}
\toprule
Symbol & Meaning & Lever or gate \\
\midrule
$S(H, q^*)$ & Speed: ratio of active time needed to reach quality $q^*$ at delay $H$, baseline over method & Outcome, not measured here \\
$U$, $\prec$, $\le$ & Units of a paper, the prerequisite relation, and the partial order it generates & Content \\
$g$, $N_g$, $N$ & Goal, the units it needs, and their number & Content \\
$K$ & Reader state: units usable unaided for a stated capability, closed downward as a baseline & Reader \\
$T^*(b)$ & Least expected active time from belief $b$ to the goal at the target quality, Equation~\eqref{eq:bellman}; posed, not solved & Decision \\
$p_i$, $c_i$, $L_i$ & Probability that the reader can use unit $i$; time to teach it; time lost if it is lacked and skipped (a modeled penalty) & Decision \\
$\mathcal{R}(b)$, $V(a; b)$ & Plan risk, Equation~\eqref{eq:risk}, and net value of a question, Equation~\eqref{eq:value} & Decision \\
$\kappa$ & Share of the needed units already known, $|N_g \cap K|/N$ & Knowledge \\
$f$ & Share of a first reading of an all-new paper that is exposure (finding and decoding) & Delivery \\
$\phi$ & Share of a reader's own time that is exposure, Equation~\eqref{eq:phi} & Delivery \\
$s$ & Factor by which a better representation divides exposure time & Delivery \\
$q$ & Share of the cost of building a unit saved by a better activity or explanation & Activity \\
$\nu$ & Cost of confirming a known unit, relative to building it & Knowledge \\
$\rho$ & Share of knowledge kept from one paper to the next & Stored, retrieved \\
$\lambda$ & Share of the unknown stock that one paper teaches & Field \\
$r$ & Active time spent on scheduled returns, per paper & Stored, retrieved \\
$T$ & Modeled time on one paper, in units of an unaided first reading of an all-new paper & Model output \\
$I(u \mid Z)$ & Reader-relative information of unit $u$ given the reader's record $Z$ & Hypothesis \\
\bottomrule
\end{tabularx}
\end{table}

Table~\ref{tab:ranges} gives the constants used in Section~\ref{sec:compute}. The central values are those of Table~\ref{tab:scenarios}. The ranges are judgments about what is plausible for a researcher reading in their own field. None is an estimate from data on research articles, and none is derived from a cited effect: the evidence of Section~\ref{sec:evidence} is in standardized differences in scores, the constants are shares of time, and no conversion is made. The table gives two ranges for five of the constants. In the first, every lever has some effect and returns are cheap. In the second, a lever may do nothing or harm, and returns may cost up to 0.40 of a first reading, which covers the schedule proposed in Section~\ref{sec:design}. Each sampled setting takes every constant independently and uniformly from its range, and retention with returns and with the further step is formed from the baseline as shown. The number of units on a route is sampled as a real number and rounded. Independent uniform sampling is a way to explore a box of values. It is not a distribution of plausible interventions, the constants are likely to be related, and a share of sampled settings is not a probability that a method works.

\begin{table}[h]
\centering
\caption{Constants of the time model: central value and the two sets of ranges used in Table~\ref{tab:sensitivity} (assumptions). Where the second range is blank it equals the first.}
\label{tab:ranges}
\small
\begin{tabularx}{\textwidth}{@{}L{1.3cm}Yrll@{}}
\toprule
Symbol & Meaning & Central & Every lever works & A lever may fail \\
\midrule
$f$ & Share of a first reading that is exposure & 0.40 & 0.25 to 0.55 & \\
$s$ & Factor by which structured delivery divides exposure & 3 & 2 to 6 & 1 to 6 \\
$q$ & Share of the cost of building saved by a better activity. A negative value is a cost. & 0.20 & 0.10 to 0.30 & $-0.10$ to 0.30 \\
$\nu$ & Cost of confirming a known unit, relative to building it & 0.10 & 0.05 to 0.25 & \\
$\lambda$ & Share of the unknown stock that one paper teaches & 0.10 & 0.05 to 0.20 & \\
$\rho_0$ & Retention between papers without returns & 0.70 & 0.55 to 0.85 & \\
 & Share of the forgetting between papers that scheduled returns remove, so that $\rho_1 = \rho_0 + \text{share} \times (1 - \rho_0)$ & 0.67 & 0.40 to 0.80 & 0 to 0.80 \\
$r$ & Active time for returns per paper, as a share of a first reading & 0.04 & 0.02 to 0.08 & 0.02 to 0.40 \\
 & Share of the remaining forgetting that a further retention step removes, so that $\rho_2 = \rho_1 + \text{share} \times (1 - \rho_1)$ & 0.20 & 0.10 to 0.30 & 0 to 0.30 \\
$n$ & Units on each of three routes & 10 & 10 to 30 & \\
$o$ & Share of units that the routes have in common & 0 & 0 to 0.5 & \\
\bottomrule
\end{tabularx}
\end{table}

\emph{The three outputs.} Paper throughput is $1/T$. At the end of a reading the reader can use all the needed units, a share $\kappa$ of which were known before, and a share $\rho$ of them is usable when the next paper arrives. The held-unit index is $\rho/T$ and the new-unit index is $\rho(1-\kappa)/T$. Each is reported relative to today's reader. With a choice of route the new-unit index counts only the units that the chosen route makes the reader build. None of the three is the speed of Equation~\eqref{eq:speed}.

\emph{Route choice in the scenarios.} The last scenario multiplies the building and confirming terms of Equation~\eqref{eq:time} by the ratio of Proposition~\ref{prop:routes} for three routes, computed with a build at its reduced cost $1-q$. Choosing the route with the fewest unknown units also means building fewer units, about three quarters as many at the central values, so the paper teaches less of the stock. The scenario scales $\lambda$ by that share and solves for the steady state, which lowers the share known from 0.53 to 0.46. Under independence, the central values of ten units on a route and no shared units are the most favorable end of their ranges.

\emph{Variance decomposition.} First-order indices were estimated from two base matrices of 20{,}000 draws and, for each constant, the first matrix with that column taken from the second~\cite{saltelli2010}. For the paper throughput with all five levers they sum to 0.95, so interactions between constants account for little of the variance. The indices describe the variance of an output under the sampling that was chosen. They change with the ranges and do not rank interventions.

\section{Sources and how they were checked}
\label{app:sources}

\emph{Search.} Sources were found by topic, starting from an earlier unpublished working paper by the author and from the reference lists of recent syntheses, and extended by searches of bibliographic indexes and the web for the years 2023 to 2026. Meta-analyses and randomized trials were preferred to single studies, and estimates adjusted for selective reporting were recorded beside published ones wherever a source gave them. The search was not registered and does not amount to a systematic review.

\emph{Checking.} Two kinds of check were made, and they establish different things. First, every reference in the list was compared field by field with a record of it: authors in order, title, year, journal or proceedings, volume, issue and pages. Of the 427 references, 345 have a registered DOI and were compared with the record in Crossref or DataCite, 34 with the record on arXiv, 47 with the page at their web address, and one with its record in the ERIC index of education research. For 390 every field agrees apart from typographic marks. For 36 the fields agree apart from one difference or notice, each described in the file that records the comparison. Examples are a publisher's record that carries the title of the neighboring article, a chapter registered under its volume, and a notice of correction. One report could not be opened and was not read, and the text says so where it is cited (Appendix~\ref{sec:extensions}). A registry record can itself be wrong, so a second record was compared where one could be had. For the 183 references that are indexed in PubMed, authors, volume, issue and pages were compared with that record, and no difference was found. For the nine with a DOI of the Association for Computational Linguistics, the publisher's own record was compared. For two papers in one volume of proceedings its page ranges differ from those in Crossref, and the reference list follows the publisher. For 41 more, the citation data on the publisher's page were compared, and the few differences are described in the file. The other 113 references with a DOI rest on the registry record alone, because their publishers' pages refuse automated requests or carry no citation data. The reference list prints the DOI or the arXiv identifier of every item that has one. A match confirms that the reference exists and how it is described. It does not confirm the claim for which it is cited, the quality of the study, or its bearing on research comprehension. Second, the numbers quoted from sources were located in the source by a reading separate from the drafting: in the full text where it was open, and otherwise in the abstract. A superscript \textsuperscript{a} after a citation marks a statement that rests on the abstract or the record only. A file that accompanies the paper lists every sentence that cites a source, with where to find each source and which of its sources were read from the abstract or record only, so that each claim can be traced. A second file records the lookup of every reference. Records were checked for retractions, corrections and published critiques. Two retracted meta-analyses are cited, each as retracted (Appendices~\ref{sec:body} and~\ref{sec:ai}). Corrections that change a result, an analysis, a data file or the text of an abstract are cited where the articles are used, with what each changes. Three further notices change only a license, an author's affiliation or the citation line of an issue, and are not cited. The correction to the study of word pairs played during sleep~\cite{zust2019}\ab\ replaces cell values in supplementary Table S4, which had been duplicated from Table S2, and restores a missing word in the description of Table S6~\cite{zust2019correction} (\Dlab). It states that the marginal means and the analyses were correct and that the main results and conclusions are not affected. What we take from that study rests on its abstract. The kind and level of each interval quoted in the appendices were checked in the source in a separate pass, and where a source does not state them the text says so. Where a source prints only ``CI'' and its method is not Bayesian or was not seen, we read it as a confidence interval. The check is not a guarantee that every number, comparison group and inference is right. The checking was done with the AI assistance described in the statement on generative AI, working from the sources themselves and not from memory. It produced more than forty corrections to the working draft, among them the scope of the sensory capacity in Appendix~\ref{sec:limits}, the estimate for the method of loci, the source of the bias-adjusted average for AI in education, and the size and status of several 2026 events.

\emph{Web sources.} Events of 2026 are cited from the primary documents where they exist: the author's note, the statement of the organizations that maintain the proof assistant, the verification page of a mathematician who ran the checks, and the repositories themselves. Company reports are marked as such. Every web source was read on 5 December 2026, and the principal ones were read again on 6 December. All but three were opened again on 7 December to compare their titles, authors and dates with the reference list. The three would not open that day, and the file that records the comparison says how each was confirmed. Several have changed since they first appeared.

\emph{Evidence labels.} \Dlab\ marks a description or measurement, \Alab\ an association or quasi-experiment, \Clab\ a controlled experiment, \Slab\ a synthesis or meta-analysis, \Mlab\ a result that follows from a model, \Ilab\ an inference or calculation made in this paper, \Hlab\ a hypothesis, and \Rlab\ a recommendation.

\section{Code and data}
\label{app:code}

All model-derived numbers, tables and figures are produced by Python programs that need only the standard library, NumPy and Matplotlib. \texttt{model.py} holds the formulas of Sections~\ref{sec:model} and~\ref{sec:theory}. \texttt{graphs.py} computes the structure of a dependency graph. \texttt{diagnose.py} holds the simulated diagnosis, and \texttt{run\_diagnosis.py} runs every setting of it. \texttt{exact\_small.py} computes the exact reference on small graphs. \texttt{example\_contract.py} runs the checks of the running example of Section~\ref{sec:design-example}. \texttt{titles.py} computes the title-phrase measure. \texttt{run\_all.py} calls them and writes the quoted model numbers, with a label, to one text file, the series behind each figure and table to a file of its own, and the rows of the tables of Section~\ref{sec:compute}, formatted from the stored values with no intermediate rounding of means. \texttt{figures.py} draws the figures. \texttt{fetch\_blueprints.py} and \texttt{fetch\_titles.py} download the public data, and \texttt{test\_graphs.py} checks the graph algorithms. One command runs everything, simulations included. A second mode reuses the saved simulations, and the documentation describes both. Random seeds are fixed and each simulation has its own seed, so the output is the same on every run, with one exception: a file that records computing time, which depends on the machine. The code, the data as retrieved, the results and a record of the software versions are kept as one versioned archive with checksums. These checks concern the implementation: that the code computes what the paper says it computes. They are not checks that the model describes people.

\emph{Simulated diagnosis.} Each of the main runs has 150 readers on one graph, 3{,}000 sampled states and up to 40 questions. The stress tests have 100 readers and up to 20 questions. They vary the seed (five), the number of sampled states (1{,}000 and 10{,}000), the error rates of answers, and the level of the readers. They also vary the share of the system's links that are wrong (20 and 40 percent, by removing links at random and adding as many others). Further tests at the scale of the stress tests use unequal costs in four settings, and run the uncertainty criterion on the candidate set of the expected-saving rule. The mixed model starts with equal weight on the two models and multiplies the odds by the ratio of the probabilities that each gave to the answer observed. Calibration is the mean absolute gap between the system's probability and the share of units known, in ten bins of probability, over all units and readers.

\emph{The diagnostic procedure, step by step.} For one reader, the graph model proceeds as follows. The scalar model and the mixture follow the same steps with their own beliefs.
\begin{enumerate}
\item \emph{Belief.} Hold the sampled states with weights, equal at the start. The probability $p_i$ that the reader can use unit $i$ is the total weight of the states that contain it.
\item \emph{Plan.} Teach unit $i$ if $p_i < 1 - c_i/L_i$, and skip it otherwise. The plan risk is $\mathcal{R} = \sum_i \min\{c_i, (1 - p_i)L_i\}$ (Equation~\eqref{eq:risk}).
\item \emph{Candidates.} Among the units not yet asked, take the 15 whose $p_i$ is nearest the threshold $1 - c_i/L_i$ and the 15 whose $p_i$ is nearest one half, up to 30 distinct units. The uncertainty rule takes the 25 nearest one half.
\item \emph{Value.} For each candidate, compute the probability of a right answer, the belief that would follow each answer, and the net value $V$ of Equation~\eqref{eq:value} with $t = 0.5$ minutes. The uncertainty rule computes the expected sum over units of the binary entropy of $p_i$ instead.
\item \emph{Stop or ask.} If no candidate has positive net value, or 40 questions have been asked, stop asking and carry out the plan of step 2. Otherwise ask about the candidate of greatest net value. The test is over the candidates and not over every unit.
\item \emph{Update.} Multiply the weight of each state by the probability of the observed answer under that state, which is $1 - \sigma$ or $\sigma$ if the state contains the unit and $\gamma$ or $1 - \gamma$ if it does not, and renormalize. Return to step 1.
\end{enumerate}
The recorded cost is the time of the plan against the reader's true state plus half a minute for each question, relative to teaching every unit. The program records the plan where the rule first stops and goes on to the cap, so that fixed numbers of questions can be compared on the same readers.

\emph{The scalar model and its fit.} The scalar model has 81 levels on a grid, with a normal prior on the level, and for each level a probability for each unit that rises with the level. It is fitted to the graph prior in two steps. The difficulty of each unit is set so that the model's prior probability for the unit equals that of the graph prior. The targets are kept within 0.005 and 0.995, which changed no unit on these graphs, and the two sets of probabilities agree to within $10^{-14}$. The standard deviation of the level is then one of eight candidate values, from 0.25 to 3.0. The value chosen brings the standard deviation across levels of the expected share known nearest the standard deviation of the share known across the sampled states of the graph prior. That quantity leaves out the variation among readers of one level, and the candidate values are few, so the match is approximate. With that variation included, the scalar model's standard deviation of the share known is between 0.084 and 0.314 on the eight graphs, against targets between 0.081 and 0.346, a ratio of 0.91 to 1.03. On four graphs the largest candidate value was chosen. The model uses no link of the graph, and its inputs come from the graph prior.

\emph{The exact reference.} For each of 23 small graphs the program lists every down-closed set and computes the prior over them exactly, by quadrature over the expertise of the reader. It then solves the problem of which unit to ask about and when to stop by dynamic programming over sets of answers, with each unit asked at most once. Every rule is scored by following it through every sequence of answers. No random number is used except to draw the unequal costs.

\emph{Computing time.} On the machine used, each question for each reader took about 3.5 milliseconds of computing under the graph model with the expected-saving rule, 3.8 with the uncertainty rule, 3.9 under the mixture and 0.5 under the scalar model. Memory use was a few megabytes. These are costs of the machine, reported apart from the reader's time. They depend on the machine and are not part of the reproducible results.

\emph{Dependency graphs.} The eight graphs were taken on 5 December 2026 from the dependency-graph page that each project publishes, and are stored as lists of links with the address and date of retrieval. The repositories are under the Apache 2.0 licence. The graphs change as projects move, so a recomputation from the live pages will differ. The number of down-closed sets is counted exactly, by recursion on one unit at a time, with independent components multiplied and results cached. Counting such sets is hard in general~\cite{provan1983}, and the count was feasible here because the graphs are sparse. The largest antichain is the number of units minus a maximum matching on the transitive closure, which also gives a minimum chain cover. The test program compares all three with exhaustive enumeration on 300 random orders of up to 12 elements.

\emph{Titles.} Titles were sampled through the arXiv API, whose metadata is released under CC0. For each of five categories, each year from 2016 to 2026 and each month from January to November, one contiguous block of up to 150 records was taken from a random position among the records first submitted in that month. The identifiers of the sampled records are stored with the titles.

\emph{Effect sizes.} The pooled estimates quoted in Appendices~\ref{sec:learning} to~\ref{sec:ai} are stored in tables that give, for each value, the source, the number of studies, whether it is adjusted for selective reporting, and whether the full text or the abstract was read. An earlier version of the paper drew them in one figure. The figure was removed because it set sizes from different populations, comparators and delays on one scale (Table~\ref{tab:matrix}).
\section{The evidence reviews in brief}
\label{sec:brief}

This appendix gives a paragraph on each body of evidence that Section~\ref{sec:evidence} summarizes, with the main numbers. Biology and devices share one. The cautions of that section apply: the effects are differences in test scores from different comparators, outcomes and delays, they are not ranked or added, and they do not identify the constants of the time model. Appendices~\ref{sec:limits} to~\ref{sec:ai} give the detail.

\paragraph{The limits of the learner.} Published rates differ by orders of magnitude between the senses and memory (Figure~\ref{fig:rates} in Appendix~\ref{sec:limits}). The cones of one eye have a capacity of about 1.6 gigabits a second. Human behavior, deliberate thought included, runs at about 10 bits a second, a figure that a published critique accepts for cognition~\cite{zheng2025,sauerbrei2025} (\Dlab). One estimate puts what can be recovered from memory minutes after reading at about 1.2 bits a second~\cite{landauer1986} (\Dlab). These numbers come from different experiments, random variables and conventions. They are illustrations and not estimates of one channel. Working memory holds three to five chunks when rehearsal is prevented~\cite{cowan2001}\ab\ (\Dlab), and what comes back from memory depends on cues: two cues that each elicited a word less than a fifth of the time elicited it 97 percent of the time together~\cite{rubin1989} (\Clab). With practice and feedback, learners gain at similar rates per practice opportunity, which is not a rate per unit of time, and differ mainly in where they start, a finding that a replication supports and a reanalysis qualifies~\cite{koedinger2023} (\Dlab); \cite{beauchesne2027,lee2026}\ab\ (\Dlab). Readers' judgments of their own comprehension correlate 0.18 with their scores~\cite{yang2023}\ab\ (\Slab). We read these as support for a hypothesis (\Hlab). For a researcher reading an article, sensory intake is unlikely to be the limiting stage. More of the time that can be saved lies in building, storing and retrieving. The knowledge a reader starts with is the largest difference between readers, and it has to be measured by questions.

\paragraph{How understanding forms and lasts.} Prior knowledge predicts who finishes ahead ($r = 0.53$) and, on average, was not found to predict who gains more~\cite{simonsmeier2022} (\Slab), and the help a learner needs falls as knowledge rises: learners with little prior knowledge learn more from high assistance ($d = 0.505$) and those with much from low assistance ($d = -0.428$)~\cite{tetzlaff2025}\ab\ (\Slab). What the reader does matters, by less than is often said once the comparison is fair. Explaining to oneself beats being given the explanation by 0.35~\cite{bisra2018} (\Slab). In classrooms, testing beats restudy by 0.33. Against other elaborative strategies, such as concept maps and summaries, the difference is 0.095 and not significant~\cite{yang2021} (\Slab). In the most direct test, on a full published research article with 213 undergraduates, retrieval practice gave no detectable improvement over rereading and raised load~\cite{redifer2026}\ab\ (\Clab). On four short journal papers, short-answer practice with feedback beat reading the key statements three days later~\cite{kang2007} (\Clab). Spaced retrieval beats massed retrieval by 0.74~\cite{latimier2021}\ab\ (\Slab), and use can be the constraint: in a cluster-randomized trial, reminders to use a spacing application gave no statistically significant difference in completion, and the difference in examination scores stayed within a margin set in advance~\cite{grad2021} (\Clab). Since a language model now supplies an explanation at almost no cost, the relevant comparison is the strong one, and we expect an activity to add between a tenth and a third of a standard deviation of test score over a good AI explanation (\Hlab).

\paragraph{Senses and interfaces.} Reading and listening do not differ reliably on average ($g = 0.07$)~\cite{clintonlisell2022}\ab\ (\Slab). A relevant graphic beside text helps by 0.28 after adjustment~\cite{guo2020} (\Slab). Immersive virtual reality shows a pooled effect of 0.38 against mixed comparisons~\cite{coban2022}\ab\ (\Slab). When the same science simulation was given on a desktop and in a headset, the students in the headset felt more present and learned less ($d = 0.80$, 52 students)~\cite{makransky2019}\ab\ (\Clab). We found no evidence that an input interface improves understanding, and none that a channel makes learning faster in general. Each channel suits particular content: motion for procedures, three dimensions for spatial structure, a diagram for relations used together. A representation can bear on how a unit is built and kept as well as on how fast it is found.

\paragraph{Biology and devices.} These two reviews are outside the method of this paper, and we state only their scope. Acting on the body of a healthy adult moves memory scores a little. After adjustment for selective reporting the point estimates are 0.28 for sleep after learning~\cite{berres2021}, 0.13 to 0.18 for cues replayed in sleep against a published 0.29, with one adjustment model at $-0.05$~\cite{hu2020}, and a loss of 0.46 for a lost night before learning against a published 0.62~\cite{newbury2021} (\Slab). Nearly all of this was measured on word pairs, pictures and simple skills, several estimates are uncertain, and the time such levers take is not counted (Appendix~\ref{sec:body}). For devices, people who offload material to a store do better while the store is there and remember less when it is taken away: unaided recall of offloaded word lists was lower by about one standard deviation~\cite{kelly2019} (\Clab). Scheduled returns raised later scores in professionals. One trial randomized 26{,}258 family physicians and residents to spaced repetition of questions or to none, and the repetition group scored 58.3 against 52.4 percent on rewritten questions at the tenth quarter of the study ($d = 0.26$)~\cite{price2025}\ab\ (\Clab). Rewritten questions on the same topics are not transfer to research tasks, and we found no controlled study of such a device on research articles (Appendix~\ref{sec:device}).

\paragraph{AI assistance.} Averaged over meta-analyses and adjusted for selective reporting, the estimated effect of AI on learning is 0.20, and for generative AI in STEM education 0.08. Both are uncertain and do not establish a positive average benefit~\cite{bartos2026,boolzen2026} (\Slab; the first a preprint). The trials are divided. In a field experiment with nearly a thousand high-school students, open access to a chatbot raised practice scores by 48 percent and lowered the closed-book examination that followed in the same session by 17 percent of the control mean. With a version built as a tutor, examination scores were statistically indistinguishable from the control~\cite{bastani2025} (\Clab). In one university physics course, students scored 0.63 standard deviations higher after a custom tutor used at home than after active learning in class, on a test that followed each lesson at once~\cite{kestin2025} (\Clab), and one of the first large school trials found 0.06 to 0.08 standard deviations a year~\cite{oreopoulos2026khanmigo}\ab\ (\Clab). Some studied forms of unrestricted assistance lowered later unaided performance, others raised it, and the effect varies with design, task and population. An assisted answer says little about what the reader could do unaided beforehand (Proposition~\ref{prop:answer}).
\section{The limits of the learner}\label{sec:limits}

The model of Section~\ref{sec:model} separates exposure from building, storing and retrieving. This appendix collects published rates and limits for the stages on that path. The rates come from different experiments, random variables, coding conventions and time scales. They are illustrations that are not commensurate. They are not estimates of one channel, and they are not a calibrated bound on the comprehension of research. We use them to motivate where the model looks for time that can be saved, and they do not decide it.

\subsection{Rates along the path from page to memory}\label{sec:limits-rates}

\begin{figure}[!htb]
\centering
\includegraphics[width=0.92\textwidth]{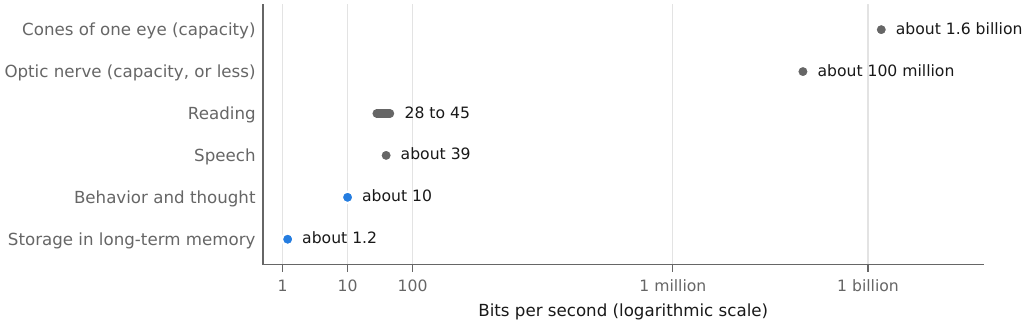}
\caption{Published information rates for stages on the path from the page to memory, in bits per second on a logarithmic scale (\Dlab). Each point is a published estimate from the sources of Table~\ref{tab:limits}, and none is computed here. The points come from different experiments, random variables, coding conventions and time scales, and a bit is defined differently at each stage. They are illustrations that are not commensurate: they are not estimates of one channel, and the figure is not a calibrated bound on the comprehension of research. The two sensory points are capacities, and the optic nerve figure is an upper value.}
\label{fig:rates}
\end{figure}

Table~\ref{tab:limits} lists published rates and limits that bear on reading a research article. Figure~\ref{fig:rates} places six of the rates on one logarithmic axis. Three cautions apply. The estimates are rough: one source calls its numbers reliable to within a factor of two~\cite{zheng2025}, and another allows a factor of five in either direction~\cite{landauer1986}. A bit also means something different at each stage. It is channel capacity for the senses, entropy of required choices for behavior and one bit per character for reading. It is conditional entropy of syllables for speech and a log ratio of test accuracy for storage. The rates also come from different experiments, tasks and time scales, so they are not estimates of one channel. The figure shows orders of magnitude, and we take no ratios between its points.

\begin{table}[tp]
\caption{Published rates and limits that bear on understanding a research article. Bits are defined differently in each row, and the rows come from different experiments, tasks and time scales. The rows are illustrations that are not commensurate. They are not estimates of one channel and not a bound on the comprehension of research.}
\label{tab:limits}
\small
\begin{tabularx}{\textwidth}{@{}L{0.12\textwidth}YL{0.15\textwidth}L{0.23\textwidth}@{}}
\toprule
Quantity & Best estimate & Source & What it implies \\
\midrule
Sensory capacity & Cones of one eye: about 1.6 gigabits a second (a capacity). Optic nerve: about 100 megabits a second or less. Hearing was not computed. & \cite{zheng2025} (\Dlab) & Sensory capacity is unlikely to be what limits reading (\Hlab). \\
\addlinespace[2pt]
Silent reading & 238 words a minute for English non-fiction; most adults 175 to 300. About 20 bits a second at one bit a character (\Ilab); 28 to 45 on a count by fixations. & \cite{brysbaert2019} (\Slab); \cite{zheng2025} (\Dlab) & Faculty surveys imply 33 minutes an article (132 hours, 240 articles a year)~\cite{king2009}\ab\ (\Dlab, \Ilab). \\
\addlinespace[2pt]
Speech & About 39 bits a second across 17 languages (170 speakers reading aloud; a syllable measure). & \cite{coupe2019} (\Dlab) & Reading rates are in line with maximum listening speed~\cite{brysbaert2019} (\Slab). \\
\addlinespace[2pt]
Behavior and thought & About 10 bits a second, within a factor of two. A critique accepts this for cognition and not for the whole person. Two unreviewed preprints report up to 42 and above 215 in specialists. & \cite{zheng2025} (\Dlab); \cite{sauerbrei2025}; \cite{wiederhold2025memory,wiederhold2025calc}\ab\ (\Dlab) & Measured rates of behavior are orders of magnitude below sensory capacity. The measures differ. \\
\addlinespace[2pt]
Storage in long-term memory & About 0.4 bits a word and 1.2 bits a second, a minute and a half after reading. One method; within a factor of five. & \cite{landauer1986} (\Dlab) & Stored content is 1/40 to 1/100 of the literal text, by the source's own count. \\
\addlinespace[2pt]
Working memory & Three to five chunks when rehearsal and grouping are prevented. The limit is on temporary bindings between items. & \cite{cowan2001}\ab; \cite{oberauer2019}\ab\ (\Dlab) & The scarce resource is new relations, not new words. \\
\addlinespace[2pt]
Long-term capacity & After 2{,}500 objects in 5.5 hours, people chose the seen object 87 to 92 percent of the time. At least 4.7 bits per synapse (rat hippocampus). & \cite{brady2008}\ab\ (\Clab); \cite{bartol2015}\ab\ (\Dlab) & The store is large. Access is the likelier problem. \\
\addlinespace[2pt]
Cues & Two cues that elicited a word with probability 0.192 and 0.142 alone gave 0.973 together. General knowledge; no study phase. & \cite{rubin1989} (\Clab) & Supply cues. Do not try to enlarge the store. \\
\addlinespace[2pt]
Learning per practice opportunity & About 0.1 log odds per practice opportunity, similar across students. A reanalysis finds the spread in rates sensitive to specification. A replication finds it narrow. & \cite{koedinger2023} (\Dlab); \cite{lee2026}\ab\ (\Dlab); \cite{beauchesne2027}\ab\ (\Dlab) & Learners differ mainly in where they start. How uniform the rates are is disputed. A rate per opportunity is not a rate per unit of time, and a common fitted slope is not a biological limit. \\
\addlinespace[2pt]
Faster intake & Doubling reading speed with equal understanding is unlikely. Blind listeners can learn to follow up to about 22 syllables a second, against about 8 for normal-sighted listeners. & \cite{rayner2016}\ab\ (\Slab); \cite{dietrich2013} (\Dlab) & Intake can be trained in part. That does not show faster storage. \\
\addlinespace[2pt]
Self-knowledge & Judgments of one's own comprehension correlate 0.178 with test scores when no intervention is given. & \cite{yang2023}\ab\ (\Slab) & A reader can barely feel what was understood. \\
\bottomrule
\end{tabularx}
\end{table}

The often-quoted billion bits a second is the capacity of the six million cones of one eye, about 1.6 gigabits a second. The optic nerve carries about 100 megabits a second or less, and the source computes no figure for hearing~\cite{zheng2025} (\Dlab). Both are capacities, rarely reached in normal function. Adults read English non-fiction silently at 238 words a minute (190 studies, 18{,}573 participants)~\cite{brysbaert2019} (\Slab). The reading figure of 28 to 45 bits a second has another basis: 7 to 9 letters per fixation of 200 to 250 milliseconds, at one bit a character~\cite{zheng2025} (\Dlab). At five characters a word that is 340 to 540 words a minute. By the same convention the measured mean of 238 is about 20 bits a second (\Ilab). Speech read aloud in 17 languages carried a mean of 39.15 bits a second on a syllable measure~\cite{coupe2019} (\Dlab), and the true rate is lower~\cite{zheng2025}.

Human behavior carries about 10 bits a second: a typist at 120 words a minute makes 10 keystrokes a second at about one bit each~\cite{zheng2025} (\Dlab). Five of the twelve behaviors that the source tabulates rest on record or leaderboard web pages. A published critique accepts the figure as an upper bound on cognitive processing and rejects it for the whole person, because unconscious control of movement carries more~\cite{sauerbrei2025}. Two preprints, neither peer reviewed, dispute it for cognition as well. From competition records they report above 215 bits a second in mental calculation and up to 42 in short memory tasks~\cite{wiederhold2025calc,wiederhold2025memory}\ab\ (\Dlab). We found no published reply from the original authors. We read the figure as on the order of 10 bits a second, possibly an order of magnitude higher in trained specialists over seconds to minutes, if the two preprints hold. It describes the choices made in the tasks that were measured. It is context, and it is not a calibrated bound on how fast research can be comprehended.

The storage figure rests on one study and one method. In it, 204 adults read paragraphs and, after a further minute and a half of reading, filled in randomly deleted words. They restored 63 percent of the words in text they had read and 48 percent in equivalent text they had not. The gain is $\log_2(0.63/0.48)$, about 0.4 bits per word, or about 1.2 bits a second at 180 words a minute~\cite{landauer1986} (\Dlab). The same paper puts this at as little as 1/40 or even 1/100 of the literal content of the text. We quote that ratio and compute none of our own.

Learners differ in where they start more clearly than in how much they gain per practice opportunity. Across 27 datasets and 1.3 million observations of practice with feedback, students gained about 0.1 log odds per opportunity and needed a median of 7.24 opportunities to reach mastery~\cite{koedinger2023} (\Dlab). A published reanalysis of the same data found the spread in initial knowledge approximately stable. The spread in learning rate grew by a median of 118 percent under one specification and several times under the other~\cite{lee2026}\ab\ (\Dlab). A replication on 1.8 million new interactions (about 366{,}000 after filtering) found interquartile ranges of 2.78 to 12.18 opportunities to reach 80 percent mastery for initial knowledge and 7.01 to 8.25 for learning rate~\cite{beauchesne2027}\ab\ (\Dlab). The head start is established. The uniformity of rates is not. These are rates per practice opportunity and not rates per unit of time: the time that an opportunity takes is not part of the estimate. A common fitted slope describes these datasets of practice with feedback. It is not a biological limit on how fast a person can learn.

\subsection{What the rates suggest together}\label{sec:limits-together}

Set side by side, the published rates differ by orders of magnitude between the senses and memory (Figure~\ref{fig:rates}). The eye can carry $10^8$ to $10^9$ bits a second, reading and speech are measured at tens, behavior at about ten, and about one is recoverable from memory minutes later. These numbers are illustrations. They come from different experiments, random variables, coding conventions and time scales, so they are not estimates of one channel, and they are not a calibrated bound on the comprehension of research. Proposition~\ref{prop:bottleneck} concerns a stipulated chain of stages. It states that raising the capacity of a stage that is not the limiting one does not raise the capacity bound. It does not state that achieved performance below the bound cannot improve. We read the rates as support for a hypothesis (\Hlab): for a researcher reading an article, sensory intake is unlikely to be the limiting stage, and more of the time that can be saved lies in building, storing and retrieving. In the time model, exposure is the term $f/s$ and the later stages are the terms weighted by $1-f$. Exposure in that model means finding and decoding, which is not the same quantity as the capacity of the retina.

The record of speed reading is consistent with this hypothesis (\Ilab). A review judged it unlikely that readers can double or triple their speed, from about 250 to 500 or 750 words a minute, and understand the text as well~\cite{rayner2016}\ab\ (\Slab). Playback speed is the same lever in another medium. Across 110 effect sizes from 24 studies, faster playback of lectures can lower scores on content tests, and the cost is small and often not significant at 1.5 times and slower~\cite{tharumalingam2025}\ab\ (\Slab). In lectures, exposure time can thus be shortened at a cost in score that is small and often not statistically detectable. Neither result shows that building or storing speeds up. Within the time model, Proposition~\ref{prop:levers} caps the modeled gain from exposure alone at $1/(1-\phi)$, where $\phi$ is the share of the reader's own time that is exposure.

Long-term capacity does not appear to be the constraint. After viewing 2{,}500 objects over 5.5 hours, people picked the object they had seen 87 to 92 percent of the time, even against the same object in another state or pose~\cite{brady2008}\ab\ (\Clab). What appears scarce is the binding of new relations. Working memory holds three to five chunks when rehearsal and grouping are prevented~\cite{cowan2001}\ab\ (\Dlab), and the limit falls on temporary bindings between items, not on the items~\cite{oberauer2019}\ab\ (\Dlab).

Retrieval depends on cues. In one experiment a rhyme cue alone elicited the target word with probability 0.192, a category cue alone with 0.142, and both together with 0.973 (127 undergraduates, 110 words)~\cite{rubin1989} (\Clab). The experiment had no study phase. It shows two constraints picking out one item of general knowledge, not recall of new material. For the retrieval gate of Definition~\ref{def:gates} it suggests attaching more than one cue to a unit (\Hlab). The reader has little access to these stages from the inside. Judgments of one's own comprehension correlate 0.178 with test scores when no intervention is given, in a synthesis of 115 studies and 15{,}889 participants~\cite{yang2023}\ab\ (\Slab).

\subsection{Exceptional performers and training}\label{sec:limits-training}

Exceptional performers apply trained strategies to particular material. Six weeks of training in the method of loci, 40 sessions of 30 minutes, moved novices' functional connectivity toward the pattern that separates memory athletes from controls, and gains on lists of 72 words persisted at four months~\cite{dresler2017} (\Clab).

The pooled evidence is weaker. For young adults the estimate that adjusts for publication bias is uncertain: $d = 0.42$, with a 95 percent interval from 0.00 to 0.80 obtained by Bayesian model averaging, for immediate serial recall against rehearsal (13 effect sizes, 936 participants)~\cite{ondrej2025} (\Slab). The same synthesis reports very strong evidence of publication bias, rates the evidence as very low in quality, and includes one correction model that puts the effect at zero. The materials are almost all lists of words or digits.

Programs that claim to raise general capacity fare worse. One review found little evidence that training improves distantly related tasks or everyday cognition~\cite{simons2016}\ab\ (\Slab), and a later one put the overall effect of far transfer at null~\cite{gobet2023}\ab\ (\Slab). We therefore do not count general training of capacity among the levers of the model (\Ilab). This is a choice of scope that rests on the evidence on far transfer. It is not a finding that a reader's rate of learning is fixed. The levers that we model are what the reader is asked to build, and how.

\subsection{The rate of acquiring knowledge}\label{sec:limits-acquire}

We found no published general bound on the rate at which a person acquires conceptual knowledge. The storage estimate above is one measurement by one method, and it is not such a bound. Two published constants are of a related kind. An early review put the fixation of information in long-term memory at about 5 or 10 seconds per chunk~\cite{simon1974}\ab\ (\Dlab). In reading simple texts, each further proposition recalled took about 1.5 seconds of extra reading time, and as much as 4.5 seconds in longer paragraphs. We take these numbers from a later book of which the experiment's first author is a coauthor~\cite{vandijk1983} (\Clab), because we could not obtain the article~\cite{kintsch1973}. The book also reports a challenge: a later study estimated 117 milliseconds to interpret a proposition and judged the earlier figures inflated~\cite{graesser1980} (\Dlab; not read directly).

Neither is a bound on conceptual understanding. Each measures recall of chunks or propositions. Apart from the contested 117 milliseconds, they agree on scale: fixing one simple new unit takes seconds (\Ilab), and the practice data above add several attempts before reliable use. In the model the corresponding quantity is the cost of building a unit, which $q$ reduces and against which $\nu$ is measured. The figures illustrate its scale. They do not set its value, and they are not a rate per unit of time for research material.

\subsection{Reader-relative information: the evidence}\label{sec:limits-reader}

We state a hypothesis (\Hlab): what a paper costs a reader is mainly the part that the reader's knowledge does not already predict. The model offers three ways to lower that cost: skip what the reader knows ($\kappa$), express what is new in units the reader already has ($q$), and repair missing prerequisites so that new relations have something to bind to.

Reading time tracks surprisal, the negative log probability of a word in context~\cite{levy2008}\ab. The effect of predictability on reading time is logarithmic over six orders of magnitude~\cite{smith2013}\ab\ (\Dlab). The relation holds in six reading datasets with probabilities from diverse language models~\cite{shain2024}\ab\ (\Dlab) and in eleven languages of five families~\cite{wilcox2023}\ab\ (\Dlab). A bigger model is not a better stand-in for a reader: surprisal from larger language models predicts human reading times less well~\cite{oh2023}\ab\ (\Dlab). These studies measure the time spent reading words. They do not show that surprisal measures the cost of building a unit of a paper, and Appendix~\ref{app:further} lists the weaknesses of that hypothesis.

Models matched to a group of readers fit that group better. For biology and physics students reading German science texts, language models aligned with the readers' experience fit late reading measures better than a model of higher linguistic accuracy~\cite{skrjanec2026}\ (\Dlab). Experts read in-domain texts faster than novices, and surprisal from expert-adapted models improved the fit to expert reading times beyond a generic model~\cite{skrjanec2023}\ab\ (\Dlab). Work on single readers has used cognitive test scores~\cite{haller2024}\ab, scanpath history~\cite{mooney2026}\ab\ and embeddings of a reader's fixations~\cite{scozzaro2025}\ab. A language model prompted with a researcher's own publications gave the highest accuracy in predicting which terms that researcher knows, and the task remained difficult~\cite{guo2024} (\Dlab).

Experts take in material in larger units~\cite{chase1973,gobet2001}\ab\ and reach long-term memory through retrieval cues held in short-term memory~\cite{ericsson1995}\ab. Experienced users of mathematics scan algebraic expressions by syntactic structure and fixate longer on the symbol that ends a constituent~\cite{jansen2007}\ab\ (\Dlab). That shows reading in structured units. It does not show that an expert reads an equation as one unit, which remains an illustration.

One model result concerns how hard the material should be. For learning algorithms based on stochastic gradient descent, in binary classification, training is fastest at an error rate of about 15.87 percent, the ``85 percent rule''~\cite{wilson2019}\ab\ (\Mlab). The class covers artificial classifiers and neural-network models of animal learning. It contains no human data, and we found no human test that confirms the number. A preprint on motor skill found learning greatest near a 30 percent error rate (192 people)~\cite{alfawakhiri2023}\ab\ (\Clab). A golf-putting experiment found no detectable difference in learning between levels of difficulty, which its authors read as the absence of an optimal difficulty (150 people)~\cite{yamada2026}\ab\ (\Clab). Platform data from French medical students showed an optimal difficulty that differed by specialty~\cite{kandemir2026}\ab\ (\Alab). The evidence is consistent with a range of useful difficulty and does not fix a value for it.

We found no study that conditions a model on one reader's own knowledge record and tests its predictions against that reader's time on research articles.

\subsection{Individual differences and aging}\label{sec:limits-age}

Readers differ, and the model's constants differ with them. Across 77 studies and 6{,}179 participants, span tasks that combine processing and storage (reading span and listening span) correlated 0.41 with global and 0.52 with specific measures of comprehension~\cite{daneman1996} (\Slab). A later synthesis of 197 studies, many of children, found $r = 0.29$ between working memory and reading, and the effect on comprehension was partialed out when decoding and vocabulary were controlled~\cite{peng2018}\ab\ (\Slab).

Age moves speed and knowledge in opposite directions. Speed declines almost linearly from early adulthood, and vocabulary rises until the sixties~\cite{salthouse2019}\ab\ (\Dlab; over 5{,}000 adults in cross-section). Older adults read more slowly across 102 eye-movement experiments~\cite{zhang2022}\ab\ (\Slab) and score 0.80 standard deviations higher on vocabulary across 324 comparisons~\cite{verhaeghen2003}\ab\ (\Slab). Knowledge helps and does not erase age differences. Reading efficiency rose with domain knowledge among older but not younger adults~\cite{miller2009}\ab\ (\Alab). In memory for baseball broadcasts, knowledge helped strongly, and there was no evidence that it narrowed the gap that favored the young~\cite{hambrick2002}\ab\ (\Alab).

We found no meta-analysis of retrieval practice or spacing by adult age. In single studies, testing helped adults of 55 to 65 and students at an immediate and a two-day test, with no detectable difference between the groups~\cite{meyer2013}\ab\ (\Clab). Spacing helped adults of mean age 65 at ten days, though less than younger adults~\cite{simone2013}\ab\ (\Clab).

A second language costs time. Students needed about 20 percent more time to study texts in their second language, with no detectable difference in recognition scores~\cite{dirix2020}\ab\ (\Clab). Among 908 environmental scientists, those from countries of moderate English proficiency reported a median of 46.6 percent more time to read an English-language paper than native speakers, and those from countries of low proficiency 90.8 percent more~\cite{amano2023} (\Dlab; self-report, estimated for researchers with one English-language paper).

\subsection{What this says about the model}\label{sec:limits-model}

These studies motivate candidate mechanisms but do not identify the parameters of the time model. The rates in this appendix come from different experiments, random variables, coding conventions and time scales. They are illustrations that are not commensurate. They are not estimates of one channel, and they are not a calibrated bound on the comprehension of research.

What the rates support is a hypothesis about where to look (\Hlab). Sensory intake is unlikely to be the limiting stage for a researcher reading an article. If that holds, a faster carrier alone does not raise the capacity bound of Proposition~\ref{prop:bottleneck}: raising a stage that is not the limiting one does not raise the bound. Achieved performance below the bound may still improve, and a better representation may act on building and retention as well as on exposure. The ceiling of Proposition~\ref{prop:levers} is a property of the time model and not a measured limit.

The figures of seconds per chunk or proposition, and of several practice opportunities, illustrate the scale of the cost of building a unit. A rate per practice opportunity is not a rate per unit of time, and a common fitted slope is not a biological limit. The training studies reviewed here give no reason to expect that general training lowers that cost. We therefore hypothesize that a larger $q$ has to come from the activity and the explanation (\Hlab). Readers differ in starting knowledge, which the model carries as $\kappa$, more clearly than in rate per opportunity. That experts read in-domain text faster is consistent with $\nu < 1$ and gives no value for it. Self-judgment correlates 0.178 with scores, which is a reason to estimate $\kappa$ from questions (Propositions~\ref{prop:answer}, \ref{prop:locate} and~\ref{prop:window}). Cues bear on the retrieval gate and on Proposition~\ref{prop:channels}. Nothing here bears on $\rho$, $\lambda$ or $r$. Most of this evidence comes from students, word lists and simple texts tested within minutes, and none of these studies measures $f$.
\section{How understanding forms and lasts}\label{sec:learning}

The model of Section~\ref{sec:model} has a term for what the reader already knows ($\kappa$) and a term for how much of the cost of building a new unit a better activity can save ($q$). It also has terms for what is kept ($\rho$) and what keeping it costs ($r$). This appendix asks what the psychology of learning says about each. Effects are standardized mean differences in test score unless stated. They come from different outcomes, comparators and delays, so we do not add them or rank them. Table~\ref{tab:matrix} sets out, for this appendix and the four that follow, who was studied, against what, when the test was given, and whether it was unaided. The sizes are not placed on one scale, because the bodies of evidence differ in all four. In this appendix most come from students, short texts and tests within days. A difference in test score does not give a value of any term of the model, so we use the studies to motivate candidate mechanisms and state each link to a term as a hypothesis. Table~\ref{tab:learning-effects} collects the pooled estimates.

\begin{table}[!htb]
\centering
\caption{The evidence reviewed in Appendices~\ref{sec:learning} to~\ref{sec:ai}, by what was studied (\Ilab, from those appendices). The bodies of evidence differ in who was studied, against what, when the test was given, and whether the person was unaided at the test. For that reason their sizes are not set on one scale in this paper, and no figure aligns them. The last column says where the estimates and their intervals are given.}
\label{tab:matrix}
\small
\begin{tabularx}{\textwidth}{@{}L{2.5cm}L{2.5cm}L{2.8cm}L{2.1cm}L{2.0cm}Y@{}}
\toprule
Body of evidence & Who was studied & Compared with & When tested & Unaided at the test & Estimates and intervals \\
\midrule
What the reader does (Appendix~\ref{sec:learning}) & Mostly students, with short texts & Restudy, an explanation that is given, or another activity & Mostly within days & No assistant at the test, as far as the sources state & Table~\ref{tab:learning-effects} \\
\addlinespace[2pt]
How content is shown, and interfaces (Appendix~\ref{sec:channels}) & Mostly students & Another format or device for the same content & Mostly at once & No assistant at the test, as far as the sources state & The text of the appendix. Table~\ref{tab:channels} gives directions only \\
\addlinespace[2pt]
Body and brain (Appendix~\ref{sec:body}) & Mostly healthy adults. Some syntheses add older or clinical samples, and the implant studies are in patients & Wakefulness, sham, placebo or no intervention & Usually within a day & No assistant at the test. Some effects were measured while a drug or a current was acting & Table~\ref{tab:body}, adjusted beside published \\
\addlinespace[2pt]
The always-carried device (Appendix~\ref{sec:device}) & Students and other adults, and physicians or residents in four studies & No external store, or no scheduled returns & From minutes to two and a half years & Reported apart from performance with the store & The text of the appendix, and Table~\ref{tab:device-ai} for five studies \\
\addlinespace[2pt]
AI assistance (Appendix~\ref{sec:ai}) & Students at school and university, and some professionals & No AI, or another form of help & At once in about a third of the rows of Table~\ref{tab:airct}. In the others from three days to a term later, or not stated & Stated in four rows of that table, and not stated in the others & Table~\ref{tab:airct}, and the text for the pooled averages \\
\bottomrule
\end{tabularx}
\end{table}

\subsection{Three gates and what understanding builds}\label{sec:learning-gates}

Definition~\ref{def:gates} makes the later use of a unit depend on three events: it was understood, it was stored, and it is retrieved and applied when a cue and a task arrive. Each probability is conditional on the gates before it, so the gates multiply, and the lowest one limits the product. Suppose a reader understands 80 percent of the units, stores 60 percent of those, and retrieves and applies 30 percent of what is stored. Ten more points of understanding raise the product from 0.14 to 0.16. Ten more points of retrieval raise it to 0.19 (\Ilab). In this illustration the same ten points buy least at the highest gate and most at the lowest. Every gate still raises the product, so the example is an analogy to Proposition~\ref{prop:bottleneck} and not an instance of it.

Understanding a text means constructing a representation of what it describes, from the text and from what the reader knows~\cite{kintsch1988}\ab. A reader can build a good model of the words and no model of what they describe. We take fluent text to be especially good at producing the first without the second (\Hlab).

Most evidence on media and formats concerns the first gate, because the tests come minutes after study. The second and third gates move with what the reader does. A format can bear on them as well, by changing how a unit is encoded and which cues can later retrieve it. Tests taken minutes after study seldom measure that. In the time model, understanding is paid for in the building term $(1-f)(1-\kappa)(1-q)$. Storage and retrieval are paid for in $r$ and returned through $\rho$.

\subsection{Prior knowledge}\label{sec:learning-prior}

Prior knowledge predicts who finishes ahead. Across 7{,}772 effect sizes from 476 studies, knowledge before instruction correlated with knowledge after it at $r = 0.53$~\cite{simonsmeier2022} (\Slab). On average it does not predict who gains more. The correlation between prior knowledge and normalized gain was $-0.06$, with a 95 percent prediction interval from $-0.69$ to 0.62, and none of the 69 studies behind it was randomized~\cite{simonsmeier2022} (\Slab). Text is an exception. With written instruction, those who knew more gained more ($r = 0.22$)~\cite{simonsmeier2022} (\Slab). Ceilings and measurement error bias normalized gain against high starting scores, so a value near zero does not show equal rates (\Ilab).

Comprehension has a floor. Among 3{,}534 high-school students reading about one topic, topic knowledge and comprehension were weakly related below a threshold of knowledge ($\beta = 0.18$) and strongly related above it ($\beta = 0.81$)~\cite{oreilly2019}\ab\ (\Alab).

Readers differ mainly in where they start. In 27 datasets of practice with feedback (1.3 million observations), learners at the 25th percentile of starting knowledge needed 13.1 practice opportunities to reach 80 percent correct, and those at the 75th percentile needed 3.7. Ordered by learning rate, the 25th and 75th percentiles needed 7.9 and 6.9~\cite{koedinger2023} (\Dlab). A reanalysis of the same data found the spread of starting knowledge stable and the spread of learning rates sensitive to which observations are fitted. That spread grew by a median of 118 percent under one specification and was several times larger under another~\cite{lee2026}\ab\ (\Dlab). A replication on new data (1.8 million interactions, 366{,}000 after filtering) reports interquartile ranges of 2.78 to 12.18 opportunities by starting knowledge and 7.01 to 8.25 by learning rate~\cite{beauchesne2027}\ab\ (\Dlab). The head start is established. The uniformity of rates is not. All three analyses concern skills practiced with feedback, not the reading of papers. Their rates are per practice opportunity and not per unit of time, and a common fitted slope is not a biological limit.

We read these results as follows (\Hlab). Knowledge mostly removes units from the list to be built, which raises $\kappa$. It speeds the building of the rest only when a new unit attaches to a specific prerequisite that the reader has. Below the floor there is nothing to attach to. One experiment agrees: domain knowledge induced by three days of training gave no detectable improvement in the learning of a new topic in that domain~\cite{buchin2025}\ab\ (\Clab).

Help should depend on knowledge. Over 60 studies and 5{,}924 participants, learners with low prior knowledge learned more from high-assistance instruction ($d = 0.505$), and learners with high prior knowledge learned more from low-assistance instruction ($d = -0.428$)~\cite{tetzlaff2025}\ab\ (\Slab). This expertise reversal is the empirical side of Proposition~\ref{prop:grain}: the smaller steps that suit a reader with less knowledge cost a knowledgeable reader.

Wrong knowledge is kept beside the new. Adults who had learned a correct scientific theory still answered more slowly when an earlier intuition conflicted with it~\cite{shtulman2012}\ab\ (\Clab). A text that states a misconception and refutes it raised accurate beliefs by $g = 0.37$ against text without refutation over 67 studies, with a 95 percent prediction interval from $-0.53$ to 1.26~\cite{danielson2025} (\Slab). Corrections also fade. In one experiment the share of errors corrected fell from 86 percent at six minutes to 56 percent at one week~\cite{butler2011} (\Clab). A correction therefore needs a return (Appendix~\ref{sec:learning-last}).

\subsection{Finding out what the reader knows}\label{sec:learning-knowing}

A system that adapts to $\kappa$ must estimate it unit by unit. Asking readers to rate their own knowledge is cheap and weak. Self-ratings of ability correlated with measured performance at a mean of $r = 0.29$ over 22 meta-analyses~\cite{zell2014}\ab\ (\Slab). Readers' judgments of how well they had understood particular texts correlated with their test scores at $r = 0.178$ when no intervention was given, in a synthesis of 115 studies and 15{,}889 participants~\cite{yang2023}\ab\ (\Slab).

Passive signals are weak as well. In a study of 11 computer science researchers who rated the terms in 100 abstracts, language-model prompts that included a researcher's own publications gave the highest accuracy among the methods tested for predicting which terms that researcher would find unfamiliar. The margin was small. The model with information about the individual reached $F_1 = 64.2$ against 62.9 for a majority-class baseline. An oracle that used the ratings of the most similar other researcher reached 71.9~\cite{guo2024} (\Dlab). A publication record helps a little, a stated subfield helps about as much, and the authors describe the task as still difficult.

This leaves the reader's unaided answers. An answer given without help is direct evidence about one unit. Proposition~\ref{prop:answer} shows why help that rescues the answer removes most of what the answer itself says about the reader's unaided ability. How the reader used the help is still evidence, and it is recorded apart (Appendix~\ref{sec:ai-hides}). Propositions~\ref{prop:locate} and~\ref{prop:window} say how few answers are needed. Prerequisites let one answer speak for several units, and a question is worth its time only when the prior probability that the unit is known lies inside a window. School mathematics gives the precedent. With a calibrated domain and at most 16 questions, one system identified which topics a student knew with an area under the curve of 0.89 and left 24 percent of topics uncertain~\cite{matayoshi2024} (\Dlab; the authors work for the vendor).

A new paper has no calibrated domain, so the prior must come from elsewhere. We propose that the best source is a record of what the reader has retrieved unaided from earlier papers (\Hlab). We found no study that conditions a model on one reader's record of unaided answers and predicts that reader's time on a research article.

\subsection{What the reader does}\label{sec:learning-does}

Activities are usually compared with weak alternatives. The comparison that matters now is with a good explanation handed to the reader, because a language model supplies one at almost no cost. Table~\ref{tab:learning-effects} lists the pooled estimates with their comparators.

\begin{table}[t]
\caption{What the reader does: pooled standardized mean differences from meta-analyses (\Slab). Ranges in the last column are 95 percent confidence intervals as printed in the source. Outcomes, comparators and delays differ between rows, so the rows are not ranked and not added. The values are the published pooled estimates, without adjustment for publication bias. A superscript a marks a source read as an abstract only.}
\label{tab:learning-effects}
\small
\begin{tabularx}{\textwidth}{@{}YlY@{}}
\toprule
Activity and comparator & Effect & Basis and qualification \\
\midrule
Explaining to oneself, against a given explanation~\cite{bisra2018} & 0.35 & 6 effects, 573 people; against no explanation 0.67 \\
Testing, against restudy, in classrooms~\cite{yang2021} & 0.33 & $k = 162$; 0.256 to 0.404 \\
Testing, against other elaborative strategies, in classrooms~\cite{yang2021} & 0.095 & $k = 41$; $-0.005$ to 0.194, which includes zero \\
Questions before reading, for the content asked~\cite{sthilaire2024}\ab & 0.54 & $k = 97$; for content not asked 0.04, $k = 91$ \\
Problem solving before instruction, all ages~\cite{sinha2021} & 0.36 & 53 studies; undergraduates 0.28; grades 2 to 5 $-0.09$ \\
Interactive features in a video, against navigation only or none (Appendix~\ref{sec:channels})~\cite{ploetzner2022}\ab & 0.52 & 17 studies, 22 effects \\
Spaced against massed retrieval practice~\cite{latimier2021}\ab & 0.74 & 39 effects (29 studies in the synthesis); expanding against equal gaps 0.034, not significant \\
Teaching after studying with the expectation of teaching~\cite{kobayashi2024}\ab & 0.48 & 39 studies; without the expectation $-0.02$ \\
\bottomrule
\end{tabularx}
\end{table}

Against the strong comparator the gains are modest. Explaining the material to oneself beat receiving an instructional explanation by $g = 0.35$~\cite{bisra2018} (\Slab). In classrooms (222 studies, 48{,}478 students), testing beat restudy by 0.33. It beat other elaborative strategies, such as concept maps, notes and summaries, by 0.095, a difference that was not significant~\cite{yang2021} (\Slab). We therefore expect an activity to add between a tenth and a third of a standard deviation of test score over a good AI explanation (\Hlab). That is a statement about scores and not about time saved.

Asking before telling helps for what was asked. Questions put before reading raised later memory for the questioned content by $g = 0.54$ and for the rest by 0.04~\cite{sthilaire2024}\ab\ (\Slab). A probe therefore teaches as well as measures (\Ilab). Attempting a problem before instruction raised conceptual knowledge and transfer by $g = 0.36$ over all ages. The estimate was 0.28 for undergraduates. It was $-0.09$ for grades 2 to 5 and $-0.03$ for procedural knowledge, so no gain was detected for either~\cite{sinha2021} (\Slab). These are published pooled estimates. Predicting an outcome before seeing it improved the learning of geography facts relative to evaluating the outcome afterwards~\cite{brod2018}\ab\ (\Clab). Among learners who draw, support aimed at integration, as when a sketch is compared with a provided illustration, raised comprehension over unsupported drawing ($g = 0.35$). Support of other kinds did not ($-0.15$, not significant). The synthesis covered 14 studies and 1{,}213 learners in all~\cite{leutner2025}\ab\ (\Slab).

The most direct test of retrieval practice on a research article found no detectable benefit. Among 213 undergraduates learning from a published article, retrieval activities gave no detectable improvement in final test scores over rereading, and they raised cognitive load~\cite{redifer2026}\ab\ (\Clab). Positive results exist on shorter texts and in professionals. On four review papers of about 2{,}500 words, short-answer practice with the correct answers supplied gave 57 percent on short-answer questions three days later, against 46 percent for reading the key statements. Multiple-choice practice without feedback gave no statistically detectable advantage~\cite{kang2007} (\Clab). Among 26{,}258 family physicians and residents randomized to have questions asked again at intervals or not, the group asked again scored 58.0 percent against 43.2 percent at the sixth quarter ($d = 0.62$). On rewritten questions at the tenth quarter, a year after that, it scored 58.3 against 52.4 percent ($d = 0.26$)~\cite{price2025}\ab\ (\Clab). The second measure came a year after the first and used rewritten questions, so the smaller second effect cannot be put down to the rewriting alone.

Two sets of experiments suggest why the results differ. In text whose connections are explicit, retrieval helped. In text whose connections must be inferred, only generative work on the connections helped~\cite{roelle2019}\ab\ (\Clab). Where background knowledge was varied, a testing effect appeared only when feedback was given~\cite{macaluso2025}\ab\ (\Clab). A hard paper outside the reader's field is closer to the second kind of text (\Hlab). The rule that fits these results is to build first and then retrieve: build the model with help matched to the reader's knowledge, and retrieve with feedback once a first explanation holds together (\Rlab).

\subsection{Reading proofs and reading figures}\label{sec:learning-proofs}

Proofs and figures have evidence of their own. One assessment model of proof comprehension separates a local level from a holistic level. The local level covers the meaning, logical status and logical chaining of the statements. The holistic level covers the high-level ideas, the main components or modules, the methods used and the relation to specific examples~\cite{mejiaramos2012}\ab. The levels come apart in measurement. Judgments by 11 experts of 143 written summaries of a proof were reliable and correlated only $r = 0.28$ with a multiple-choice test on the same proof~\cite{davies2020} (\Dlab).

Training in self-explanation, which took 15 to 20 minutes, raised proof comprehension by $d = 0.950$ in a laboratory experiment with 76 mathematics undergraduates and an immediate test~\cite{hodds2014,alcock2015} (\Clab). In a lecture with 107 students the effect was $d = 0.410$ at once and $d = 0.350$ twenty days later on a different proof~\cite{hodds2014} (\Clab). The later test shows that the reading skill lasted. It does not show that a proof was retained. A multimedia resource that supplied the explanations showed no statistically detectable difference from a textbook proof overall (main effect of group, $p = 0.938$) and lost more over two weeks: 2.8 against 1.3 points of 18 (49 students; interaction $p = 0.021$)~\cite{roy2017} (\Clab). Both results come from one university and one or two proofs each.

How experts read proofs is disputed. In eye-movement records of 12 mathematicians and 18 undergraduates checking short proofs, the mathematicians made nearly 50 percent more eye movements between lines, and there was no evidence that either group zoomed out~\cite{inglis2012} (\Dlab). A reanalysis concluded that mathematicians often skim first, and the original authors rejected its assumption~\cite{weber2013,inglis2013}\ab.

For figures, a course built on close analysis of four linked papers from one laboratory raised students' ability to read and analyze data, in a comparison before and after with no control group~\cite{hoskins2007}\ab\ (\Alab).

\subsection{Making it last}\label{sec:learning-last}

The model carries retention as $\rho$ and the time spent on returns as $r$. Among ways to raise scores on a delayed test, spacing is the best supported. Spaced retrieval practice beat massed retrieval practice by a published pooled $g = 0.74$ (39 effect sizes, in a synthesis of 29 studies)~\cite{latimier2021}\ab\ (\Slab). In the two comparisons we found, the form of the schedule made little difference. Expanding and equal gaps did not differ significantly ($g = 0.034$, 54 effect sizes)~\cite{latimier2021}\ab\ (\Slab). In the physician trial of Appendix~\ref{sec:learning-does}, two repetitions beat one and the abstract reports no meaningful difference between the repetition strategies it compared~\cite{price2025}\ab\ (\Clab). These comparisons do not show that gaps, delays or doses can be exchanged freely.

The gap should still grow with the horizon, as Proposition~\ref{prop:gap} states. Among the gaps tested in one experiment on trivia facts with 1{,}354 people, the best for recall was 1 day for a test at 7 days and 21 days for a test at 350 days. Interpolated, the best gaps were about 3 and 27 days, which is 43 and 8 percent of the delay~\cite{cepeda2008} (\Clab).

Use can be the binding constraint (\Ilab). In a cluster-randomized trial in 12 family medicine programs, reminders to use a spaced-education application gave no statistically significant difference in the number of cases completed over 67 weeks. For examination scores the trial set a margin in advance, and the difference with its two-sided 95 percent confidence interval stayed within four percentage points. Of 634 residents, 134 (21 percent) never signed in~\cite{grad2021} (\Clab).

Teaching material back helps under one condition. Compared with studying without expecting to teach, teaching after study gave $g = 0.48$ when the learner had studied expecting to teach and $-0.02$ when the learner had not, over 39 studies~\cite{kobayashi2024}\ab\ (\Slab).

In the model, Proposition~\ref{prop:compound} links retention to the time spent on the next paper: a unit kept from one paper costs the next paper only the time to confirm it. We hypothesize that a few spaced returns with feedback raise $\rho$ (\Hlab). Their time counts in $r$. The schedule can be simple, and the returns must be easy enough to happen.

\subsection{What readers cannot feel}\label{sec:learning-feel}

Readers do not perceive these effects in themselves. In a randomized comparison that used the same materials, students in the active classroom learned more and felt that they had learned less~\cite{deslauriers2019}\ab\ (\Clab). Left to choose, students reread and seldom test themselves~\cite{karpicke2009}\ab\ (\Dlab). Judgments of comprehension track test scores at $r = 0.178$ (Appendix~\ref{sec:learning-knowing}).

The consequence is direct. Where the feeling of learning and measured learning diverge, a system tuned on ratings, satisfaction or time in use will select for fluent delivery and against effortful activity (\Ilab). The measure has to be unaided performance at a delay, which is the objective set in Section~\ref{sec:model}.

\subsection{What does not help}\label{sec:learning-not}

Matching instruction to a preferred learning style is not supported. One review found no adequate evidence base for using learning-style assessments in educational practice~\cite{pashler2008}\ab\ (\Slab). A later meta-analysis found an average benefit of matching of $g = 0.31$, and only 26 percent of outcomes showed the crossover pattern that the hypothesis requires~\cite{clintonlisell2024}\ab\ (\Slab).

More formats made from one source should not be expected to help by number alone (\Ilab). A summary, a podcast and a mind map made from one text by one model share that text's errors of fact and its omissions. This is a dependence of fidelity: no number of formats corrects an error that all of them inherit. It does not by itself make the reader's memory failures across the formats perfectly dependent. Different formats can supply different encoding and retrieval routes. Proposition~\ref{prop:channels} gives the gain under one stated structure of dependence, in which formats add when they fit different content or supply different cues. Whether a second format helps a given reader on a given task is a question for a test with matched content and time.

Structure handed to the reader saves time or effort more reliably than it adds learning. Students given a concept map of a scientific text read the text faster, with no statistically detectable difference in knowledge gained (groups of 50 and 44)~\cite{disch2025}\ab\ (\Clab). An infographic and a plain-language summary of a systematic review showed no detectable difference in knowledge in three randomized trials~\cite{buljan2018}\ab\ (\Clab). Plain-language summaries are an exception for lay readers. They raised understanding, and they also raised the credibility that readers granted~\cite{kerwer2021}\ab\ (\Clab). Reading interfaces that surface definitions, highlight key passages or simplify sections made reading faster or easier in three laboratory studies of 19 to 27 people~\cite{head2021,fok2023,august2023} (\Clab). Where comprehension or accuracy was tested against a control, no statistically detectable difference was found. One of the three reports a non-inferiority test, in which 24 readers scored no worse~\cite{august2023} (\Clab). We found no delayed or unaided test in any of them. We read structure as the frame and expect the gain to come from what the reader does inside it (\Hlab).

\subsection{What this says about the model}\label{sec:learning-model}

These studies motivate candidate mechanisms but do not identify the parameters of the time model. A standardized difference in test score gives no value of $s$, $q$, $\rho$ or $r$, because many effects on time are compatible with the same difference in score. Each assignment below is a hypothesis (\Hlab), and an intervention may act on other parameters as well.

Starting knowledge varies widely between readers and its spread survives reanalysis, while the spread of rates per practice opportunity is disputed. The model carries starting knowledge as $\kappa$, and we treat it as the first quantity to measure. Self-report tracks it at a correlation of 0.18 to 0.29, which is a reason to measure it by unaided probes (Propositions~\ref{prop:locate} and~\ref{prop:window}).

Against strong comparators (a given explanation, restudy, other elaborative strategies) an activity adds about 0.1 to 0.35 standard deviations of test score, in published pooled estimates. We hypothesize that activities act mainly on the cost of building a unit, $q$. They may also act on retention, and they take time of their own. The expertise reversal suggests that help should fall as knowledge rises (Proposition~\ref{prop:grain}).

Spaced returns raise scores on delayed tests, expanding and equal gaps did not differ detectably, the best gap depends on the delay until the test, and in one trial unused returns were the limit. We hypothesize that returns act on $\rho$ at a cost in $r$ (Propositions~\ref{prop:gap} and~\ref{prop:compound}).

A provided concept map and reading interfaces shortened reading or search, with no statistically detectable difference in immediate comprehension in small studies and no delayed test. That pattern is consistent with an effect on exposure, through $s$, which is the case that Proposition~\ref{prop:levers} describes. It does not exclude effects on building or retention that these tests could not detect. Formats made from one source share that source's errors of fact. That is a dependence of fidelity, and it does not show that a second format adds nothing (Proposition~\ref{prop:channels}).

Most estimates come from students, simple material and tests within days. The most direct test, on a full research article, found no detectable benefit of retrieval practice. A test on short published review papers was positive when feedback was given. The trials of Section~\ref{sec:program} have to measure time and delayed performance directly.
\section{Senses and interfaces}\label{sec:channels}

Appendix~\ref{sec:limits} gave reasons to think that sensory intake is not the limiting stage of comprehension. By Proposition~\ref{prop:bottleneck}, raising a stage that is not the limiting one does not raise the capacity bound. Achieved performance below the bound may still improve, and a representation can change how content is built and later retrieved as well as how fast it is delivered. The question for each channel is therefore what content it fits, more than how fast it delivers. The paper's central scenario assigns a change of representation to the exposure term $f/s$ only. That is a simplification, and here the assignment is a hypothesis. This appendix asks what the studies show for each channel, for which content, and what the newer interfaces add.
Table~\ref{tab:matrix} in Appendix~\ref{sec:learning} says how this body of evidence differs from the others in who was studied, against what and when. The sizes reviewed here are not ranked against those of the other appendices.

\subsection{Eyes and ears}\label{sec:channels-eyes}

On average, no reliable difference in comprehension between reading and listening was found. Across 46 studies and 4{,}687 participants of all ages the pooled difference was $g = 0.07$ in favor of reading and was not statistically reliable. Reading was better when the reader set the pace ($g = 0.13$) and when the test asked for inference ($g = 0.36$)~\cite{clintonlisell2022}\ab\ (\Slab). A research article is read at the reader's own pace and calls for inference. Audio added to text was tested in 30 studies. It gave $g = 0.41$ when the experimenter set the pace, and no reliable effect when readers did ($g = 0.06$, 95 percent confidence interval $-0.07$ to 0.19)~\cite{clintonlisell2023} (\Slab).

One randomized crossover trial compared an AI-generated podcast of a journal article with reading the article. Sixty residents enrolled, and the paired analysis used the 28 who completed both arms. The AI arm received an interactive audio podcast and a written briefing document, so the trial does not test audio alone. Scores on a five-point multiple-choice quiz showed no statistically detectable difference (4.2 with the AI materials against 3.9 with reading, $p = .28$)~\cite{hanson2025}\ab\ (\Clab). The authors claim non-inferiority without a stated margin, and 28 people with a five-point quiz cannot exclude a meaningful difference. The report is a preprint posted in December 2025. A DOI registration record created in November 2026 points to an accepted manuscript at a journal, which we could not confirm on the journal's own page. A published protocol plans a similar comparison in 60 residents, with article complexity as a factor, and has no results yet~\cite{stadler2025}\ab.

The display matters a little. Reading on a screen scored below reading on paper ($g = -0.21$) across 54 studies and 171{,}055 participants. The advantage of paper grew under time pressure and held for informational texts, not for narrative-only texts~\cite{delgado2018}\ab\ (\Slab).

A relevant graphic beside text helps. The published estimate is $g = 0.39$ across 39 studies of school-age to college readers, and a trim-and-fill adjustment for missing studies lowers it to 0.28~\cite{guo2020} (\Slab). The reason offered is computational. A diagram organizes information by location, so much of what an inference needs is explicit in one place~\cite{larkin1987}\ab. That account is a theoretical analysis with worked examples, not an experiment.

Animation beat static pictures by $g = 0.23$ (95 percent confidence interval 0.12 to 0.33) across 61 studies and 7{,}036 learners~\cite{berney2016}\ab\ (\Slab). An earlier synthesis of 26 studies found $d = 0.37$ overall, and $d = 1.06$ (95 percent confidence interval 0.72 to 1.40) when the knowledge to be acquired was procedural-motor~\cite{hoffler2007}\ab\ (\Slab). Motion earns its place when the motion is the content (\Ilab). Questions and other enhanced interaction features inside a video added $g = 0.52$ over videos with navigation controls only or with none, in a meta-analysis of 17 studies~\cite{ploetzner2022}\ab\ (\Slab). The video has to pause while the question is shown. If it keeps playing, attention splits and learning is impeded.

An opinion review of perceptual learning argues that training one sense at a time does not engage multisensory mechanisms~\cite{shams2008}\ab. For conceptual material, the design principles for combining words and pictures shrink under joint modeling. A 2025 synthesis fitted all principles together to 591 effects from 181 studies in 92 articles. In that model, placing words next to the picture they explain (contiguity) stood at $g = 0.13$ and segmenting at 0.19, neither distinguishable from zero, and eight principles in all showed non-significant effects~\cite{cromley2025} (\Slab). Two limits apply. The synthesis covers one research group's own studies, and its authors set their 0.13 against 0.74 in a wider review~\cite{noetel2022}. Tested alone, contiguity was significant at $g = 0.53$. We read these practices as cheap to follow, with published effects that should not be added (\Ilab).

\subsection{Virtual and augmented reality}\label{sec:channels-vr}

The pooled effect of immersive virtual reality is small and depends on the comparison. One meta-analysis covered 48 studies (39 of them randomized), 105 results and 3{,}179 students, published from 2016 to September 2020. The overall effect was $g = 0.38$, and it differed by educational level, by field, and by whether the comparison was computer-based or traditional~\cite{coban2022}\ab\ (\Slab). We saw the subgroup values only in a secondary summary and do not print them. The abstract gives no bias-adjusted estimate. An earlier meta-analysis of 35 studies compared headsets with desktop virtual reality and other traditional instruction. It found an effect of 0.24, larger against lectures or real-world practice~\cite{wu2020}\ab\ (\Slab).

The cleanest test held the content fixed. Fifty-two university students learned from the same science simulation on a desktop display or in a headset, with on-screen text or with text and narration. In the headset they reported more presence ($d = 1.30$), learned less ($d = 0.80$), and showed higher cognitive load on an electroencephalographic measure ($d = 0.59$)~\cite{makransky2019}\ab\ (\Clab). Immersion added load without adding content (\Ilab).

One study tested reading inside a headset. Fifty-one university students read the same text about sarcoma on a paper pamphlet or on a virtual pamphlet in an immersive hospital room. The headset group scored higher on a test of transfer, and reading in the headset took more cognitive effort and was less time-efficient~\cite{baceviciute2021}\ab\ (\Clab). We read only the abstract and so report no effect sizes. Better transfer at more time does not show that the same delayed quality is reached in less active time (\Ilab).

For spatial memory the result is positive. Forty people memorized faces placed in a virtual palace, viewed in a headset and on a desktop. Recall after a two-minute break was 84.05 percent in the headset against 75.24 percent on the desktop ($p = 0.0017$)~\cite{krokos2019} (\Clab). For the method of loci itself the evidence in young adults is uncertain. The model-averaged estimate that adjusts for publication bias is $d = 0.42$, with a 95 percent interval from 0.00 to 0.80, from 936 participants, for immediate serial recall against rehearsal. The interval comes from Bayesian model averaging. The source prints it as a ``95\% CI'' and does not say in words which kind it is. The evidence of publication bias is very strong, and one adjustment model gives zero~\cite{ondrej2025} (\Slab). The material is almost all lists of words or digits, and the evidence is rated low to very low in quality.

Anatomy is the model case of spatial content, and the evidence there is split. One meta-analysis of virtual and augmented reality in physiology and anatomy pooled 8 studies and 626 participants. Knowledge scores did not differ significantly (a gain of 2.9 percentage points, 95 percent confidence interval $-2.9$ to 8.6)~\cite{moro2021}\ab\ (\Slab). A later one pooled 27 studies and 2{,}199 health sciences students and found a standardized gain of 0.40 (95 percent confidence interval 0.22 to 0.60). The gain was 1.00 against didactic lectures, 0.32 against textbooks and atlases, and 0.52 for use as a supplemental or complementary resource~\cite{garciarobles2024}\ab\ (\Slab).

Other syntheses fit this pattern. Training in virtual, augmented or mixed reality showed no detectable difference in outcome from training in a non-simulated control environment~\cite{kaplan2021}\ab\ (\Slab). For practical skills in science and engineering, virtual reality gave $g = 0.48$ across 37 studies~\cite{yang2024}\ab\ (\Slab). A systematic review of 36 studies concluded that virtual reality often adds extraneous load and hinders novices, and that augmented reality serves novices better~\cite{poupard2025}\ab\ (\Slab). For augmented reality, 61 studies gave $d = 0.64$~\cite{garzon2019}\ab\ (\Slab). Of 92 primary studies of augmented reality, however, 80 percent compare it with another medium, and few test how and when it works~\cite{buchner2023}\ab\ (\Slab). We found no bias-adjusted or three-level meta-analysis of headset learning from 2023 to 2026.

Our verdict is an inference (\Ilab). We found no evidence that virtual reality makes learning faster in general. It can help where the content is spatial or procedural, such as anatomy or a practical skill. Even there it helps most clearly as a supplement and against a lecture. For conceptual content the two matched studies disagree on learning and agree on added effort. For an argument or a derivation we expect immersion to add load without adding content (\Hlab). We found no study of virtual or augmented reality on the comprehension of a research article, and none with experts as readers.

\subsection{Touch, trained hearing and gesture}\label{sec:channels-touch}

The skin is a narrower channel than the eye or the ear. Maximal information transfer is roughly 40 to 60 bits a second for speech by ear and for reading and sign language by eye, and roughly half that for reading by touch~\cite{reed1998}\ab\ (\Dlab). What the skin carries depends on the code. Vibrotactile patterns that encode in both space and time gave the best estimated transfer~\cite{novich2015}\ab\ (\Clab).

Touch can teach a motor code. In one study 12 people played an online game while letters were spoken to them, for four hours of exposure over four sessions. For half of them each letter was also tapped in its Morse pattern by the bone-conduction transducer of a head-worn display. The tapped group then keyed a pangram in Morse code with 94 percent accuracy, against 53 percent for the group that heard the letters without taps~\cite{seim2016} (\Clab). This is passive learning of a motor code, shown in half of a sample of 12. We found no evidence that it extends to concepts.

Hearing can be trained well beyond ordinary rates. Blind listeners can learn to understand speech at up to about 22 syllables a second, against about 8 for normal-sighted listeners~\cite{dietrich2013} (\Dlab). The figure is background in an imaging study of 14 blind and 12 sighted people, which itself used 8 and 16 syllables a second. Such training widens intake. We found nothing that shows it raises what is stored. A meta-analysis of 24 studies and 110 effects found that faster playback of lectures can lower test scores, with a cost that is small and often non-significant at 1.5 times and slower~\cite{tharumalingam2025}\ab\ (\Slab). The minutes saved are minutes of intake (\Ilab).

Gesture helps comprehension. A meta-analysis of 83 independent samples found a moderate benefit to the comprehension of spoken information when learners produced or observed gestures, and a larger one when they produced them~\cite{dargue2019}\ab\ (\Slab). The abstract gives no pooled number. The outcome is comprehension, not memory for actions.

\subsection{Brain-computer interfaces}\label{sec:channels-bci}

Implanted interfaces now decode attempted speech, so far in single participants. One person with amyotrophic lateral sclerosis reached 62 words a minute, with a word error rate of 23.8 percent on a 125{,}000-word vocabulary. The authors set this against 160 words a minute for natural conversation~\cite{willett2023} (\Dlab). The highest large-vocabulary rate we found is a median of 78 words a minute, at a median word error rate of 25 percent~\cite{metzger2023}\ab\ (\Dlab). A published correction to that article concerns the ordering of neural channels in its data files and states that real-time decoding performance was unaffected~\cite{metzger2024correction} (\Dlab). A 2026 article reports independent use at home. Over nearly two years one man with the same disease used an interface for more than 3{,}800 hours with no researchers present. He averaged 56 words a minute and labeled 92 percent of sentences as decoded at least mostly correctly~\cite{card2026}\ab\ (\Dlab). These are output channels for people who cannot speak.

Input is far behind. In the human studies we read, arrays of 96 to 100 electrodes in the visual cortex of blind volunteers evoke spots of light. With 96 electrodes implanted for six months, one participant could identify some letters and recognize object boundaries~\cite{fernandez2021}\ab\ (\Dlab). In two volunteers the reported visual experience could be predicted from recorded neural activity~\cite{grani2025} (\Dlab). That is far from text.

Even a perfect input channel would feed the same later stages (\Ilab). By Proposition~\ref{prop:bottleneck}, raising a stage that is not the limiting one does not raise the capacity bound, and Appendix~\ref{sec:limits} gives reasons to think that sensory intake is not the limiting stage in reading. If that holds, a channel that bypassed the eye would raise a stage that does not limit. This is a hypothesis about the bound (\Hlab) and not a measurement, because the rates behind it come from different experiments and are not commensurate. We found no evidence that an input interface improves understanding, and we do not count a brain-computer interface among the levers studied in this paper.

\subsection{A channel for each kind of content}\label{sec:channels-content}

The evidence assigns channels to kinds of content, not to people (\Rlab). A mechanism calls for text with a simple causal diagram, followed by the reader's own explanation (Appendix~\ref{sec:learning}). A procedure that moves calls for a short, segmented video. A quantitative result calls for the original figure, frequencies in place of conditional probabilities~\cite{mcdowell2017}\ab\ (\Slab), and the reader's one-sentence conclusion before the author's. A structure calls for a provided organizer that the reader later rebuilds from memory. An argument calls for a map of claims and evidence built with feedback. In a quasi-experiment, twelve weeks of argument mapping raised scores on a standard reasoning test by 0.71~\cite{cullen2018} (\Alab).

The support is uneven. For structure, provided organizers beat learner-made ones on transfer in two of three experiments ($d = 0.43$ and 0.84) and showed no significant difference on retention~\cite{stull2007}\ab\ (\Clab). Mapping from memory before free recall beat the reverse order at two weeks in 60 high school students~\cite{lechuga2024}\ab\ (\Clab). On a scientific text, students given a concept map read faster, with no statistically detectable difference in knowledge gained, in groups of 50 and 44~\cite{disch2025}\ab\ (\Clab). No assignment here rests on a trial with full research articles and expert readers. Table~\ref{tab:channels} gives the verdict by channel.

\begin{table}[t]
\caption{Where each channel helps and where it does not (\Ilab, from the evidence in this appendix). Most of the evidence comes from students and from immediate tests. ``Does not'' means that no benefit was detected or that we found no evidence. A superscript a marks a source read as an abstract or record only.}
\label{tab:channels}
\small
\begin{tabularx}{\textwidth}{@{}L{2.7cm}YYL{2.2cm}@{}}
\toprule
Channel or interface & Where it helps & Where it does not & Sources \\
\midrule
Self-paced text with a fitting figure & Concepts, arguments and results. The default for a research article. & Motion and three-dimensional shape. & \cite{clintonlisell2022}\ab, \cite{guo2020} \\
\addlinespace[2pt]
Audio & Literal content, with no reliable difference from reading. Time when the eyes are busy. & Inference, where reading scored higher. No reliable added effect with self-paced text. & \cite{clintonlisell2022}\ab, \cite{clintonlisell2023} \\
\addlinespace[2pt]
Animation and video & Procedures and processes that move. Better with questions inside, if the video pauses. & Static relations. & \cite{berney2016,hoffler2007,ploetzner2022}\ab \\
\addlinespace[2pt]
Virtual reality & Spatial memory. Spatial and procedural content, as a supplement. Transfer from a text read in a headset, at more effort and time (one study). & A conceptual simulation that a desktop can show (less learned, one study). & \cite{krokos2019}, \cite{garciarobles2024,makransky2019,baceviciute2021}\ab \\
\addlinespace[2pt]
Augmented reality & Positive pooled effects, mostly against another medium. & How and when it works is seldom tested. & \cite{garzon2019,buchner2023}\ab \\
\addlinespace[2pt]
Touch & A motor code (one study of 12 people). & Concepts (no evidence found). & \cite{reed1998}\ab, \cite{seim2016} \\
\addlinespace[2pt]
Faster playback and trained fast listening & Intake, at a small cost up to 1.5 times. & Storage and understanding (no gain shown). & \cite{tharumalingam2025}\ab, \cite{dietrich2013} \\
\addlinespace[2pt]
Gesture & Comprehension of spoken information, more when produced. & Not tested on research articles. & \cite{dargue2019}\ab \\
\addlinespace[2pt]
Brain-computer interface & Output for people who cannot speak. & Input of knowledge (no evidence found). & \cite{metzger2023,card2026,fernandez2021}\ab \\
\bottomrule
\end{tabularx}
\end{table}

\subsection{What this says about the model}\label{sec:channels-model}

These studies motivate candidate mechanisms but do not identify the parameters of the time model. The outcomes are test scores, mostly of students on immediate tests. A difference in score gives no value of the exposure factor $s$, and nothing here measures $f$.

Moving the same content to another carrier showed no reliable average difference in comprehension. That is not a demonstration of equivalence. A representation that fits the content showed gains in score: 0.28 for a relevant graphic after a trim-and-fill adjustment, a published pooled 0.23 for animation, and 1.06 where the content is a motor procedure. The paper's central scenario assigns a change of representation to exposure, through $s$. That assignment is a hypothesis (\Hlab). A diagram or an animation may also act on the cost of building a unit and on later retrieval, and so on $q$ and $\rho$.

Lecture playback is the one case in which time is set directly. At 1.5 times, listening time falls by a third (\Ilab), at a cost in score that is small and often not significant. That describes lectures. It gives no value of $s$ for the reading of research articles. Within the time model, a gain through $s$ alone cannot exceed $1/(1-\phi)$, where $\phi$ is the share of the reader's own time that is exposure (Proposition~\ref{prop:levers}).

Trained listening, a headset and a neural interface act on sensory intake. If intake is not the limiting stage, they do not raise the capacity bound of Proposition~\ref{prop:bottleneck}. Achieved performance below that bound may still improve, and whether it does has to be tested.

Formats made from one source share that source's selection and its errors of fact. This is a dependence of fidelity. It does not by itself make a reader's memory failures across formats perfectly dependent, and different formats can supply different encoding and retrieval routes. Proposition~\ref{prop:channels} holds for its stated structure of dependence. Gains from several formats should not be multiplied, and a gain of zero should not be inferred from the shared source alone.
\section{The body: biology and medicine}\label{sec:body}

This appendix is supporting material. It lies outside the computational contribution of the paper and is kept for completeness. Its levers are not part of the method evaluated in the paper.

The appendix asks what acting on the body or brain of a healthy adult does to learning or memory. For each lever we ask at which gate of Definition~\ref{def:gates} its effect was measured: whether a unit is understood, whether it is stored, or whether it can be retrieved and applied. The gate suggests a symbol, as a hypothesis. A lever on understanding would act on $q$, the share of the cost of building a new unit that is saved. A lever on storage or retrieval would act on $\rho$, the share of knowledge kept from one paper to the next. A lever may act on more than one, and the sizes below are differences in test score that give no value of either symbol.

We looked for the best synthesis on each lever and, where there was none, the best controlled study. Table~\ref{tab:body} gives one row per lever. Sizes are standardized mean differences unless stated. Where a source corrects its own estimate for selective reporting, the adjusted value stands beside the published one. The rows differ in outcome, comparison group and delay, so the table shows a range of sizes and does not rank the levers.

The rows fall into groups. The first rows are states of the body that need no purchase: sleep, rest and exercise. They take time, and when they are added for the purpose of learning that time has an opportunity cost, which this appendix does not count. The next are attempts to steer sleep with cues or sounds, and then drugs and nutrients. After them come currents applied through the skin and electrodes placed in the brain. The last rows cover training, meditation, time of day, stress and expectancy.

Table~\ref{tab:matrix} in Appendix~\ref{sec:learning} says how this body of evidence differs from the others in who was studied, against what and when. The sizes below are not ranked against those of the other appendices.

{\footnotesize
\begin{longtable}{@{}L{0.12\textwidth}L{0.52\textwidth}L{0.15\textwidth}L{0.15\textwidth}@{}}
\caption{Acting on the body or brain of a healthy adult: evidence, readiness and reading. Sizes are standardized mean differences ($g$, $d$ or SMD, as in the source) unless stated. Ranges in parentheses are 95 percent confidence intervals unless called prediction intervals. Prediction intervals are at 95 percent where the source states a level. For brief wakeful rest the source states none. ``Adjusted'' means adjusted in the source for selective reporting. Outcomes, comparison groups and delays differ between rows, so the rows are not ranked. ``No purchase cost'' means that nothing has to be bought. The time that a lever takes, and what else that time could be used for, are not counted in this table. The mark \ab\ means that the source was read as an abstract or record only.}\label{tab:body}\\
\toprule
Lever & Best evidence found & Readiness and risk & Reading \\
\midrule
\endfirsthead
\multicolumn{4}{@{}l@{}}{Table~\thetable\ (continued)}\\
\toprule
Lever & Best evidence found & Readiness and risk & Reading \\
\midrule
\endhead
\midrule
\multicolumn{4}{@{}r@{}}{Continued on the next page}\\
\endfoot
\bottomrule
\endlastfoot
Sleep after learning &
Episodic memory, mainly healthy adults, against equal time awake: $g = 0.44$ over 823 effects from 271 samples; 0.28 after adjustment (0.07 to 0.48 in the preprint version)~\cite{berres2021} (\Slab). Stories, three experiments, 12-hour interval: no evidence of an effect on sentence recognition (386 people) or free recall (96); less distortion in cued recall (192)~\cite{mak2024} (\Clab). Young adults learning detailed facts with a nap (27), a break (27) or cramming (30): after a week the nap kept a significant advantage over the break and cramming did not~\cite{cousins2019}\ab\ (\Clab). &
No purchase cost. Time not counted here. Risks not reviewed here. &
Protect it. 0.28 after adjustment, with a wide interval. No evidence of an effect for stories. \\
\addlinespace
Sleep, insight and inference &
Insight: more than twice as many people found a hidden rule after sleep as after wakefulness~\cite{wagner2004}\ab\ (\Clab). In 62 people sleep gave no detectable benefit beyond an incubation period~\cite{brodt2018}\ab\ (\Clab). A systematic review reports many nulls and no clear consensus~\cite{lerner2019}\ab\ (\Slab). Naps: 83 percent found the rule after at least 15 seconds of stage N1 sleep, against 30 percent of those who stayed awake (103 people)~\cite{lacaux2021}\ab; in a preregistered study of 90, stage N2 and not N1 raised insight~\cite{lowe2025}\ab\ (both \Alab: the stage was observed, not assigned). Inference: 93 against 69 percent on the most distant pairs (56 people)~\cite{ellenbogen2007}\ab\ (\Clab). Gist and false memory: no detectable overall effect in a meta-analysis~\cite{newbury2019}\ab\ (\Slab) or in a preregistered 2026 study~\cite{nagel2026}\ab\ (\Clab). &
No purchase cost. Time not counted here. &
Mixed. We found no preregistered direct replication of the first result. \\
\addlinespace
Lost sleep &
Sleep deprivation before learning: a loss of $g = 0.62$ (55 effects, 31 reports), 0.46 after trim and fill. After learning: 0.28 (130 effects, 45 reports), 0.17 after trim and fill. Egger tests significant in both. 95 percent prediction intervals $-0.07$ to 1.31 and $-0.32$ to 0.87~\cite{newbury2021} (\Slab). &
Often avoidable. Sleep time not counted here. &
A loss to avoid. Larger before learning than after. \\
\addlinespace
Brief wakeful rest &
Healthy adults: $g = 0.20$ (0.12 to 0.27) over 97 effects; prediction interval $-0.21$ to 0.60. With nine outliers removed: 0.15, prediction interval 0.01 to 0.29. Egger test not significant for adults~\cite{parra2026} (\Slab). &
No purchase cost. Rest time not counted here. &
Takes minutes of rest, not counted here. May be nil in a given setting. \\
\addlinespace
A bout of exercise &
42 experiments. Before encoding: $d = 0.23$ (0.13 to 0.34; Egger test significant). During: $-0.04$. After: 0.33 ($I^2 = 89$ percent), carried by recognition (0.62); free recall (0.19) and cued recall (0.14) not significant. No adjusted value~\cite{qazi2024} (\Slab). An earlier synthesis (25 articles): before 0.11, not significant; during $-0.12$, a significant cost; early consolidation 0.47 (0.28 to 0.67)~\cite{loprinzi2019} (\Slab). Three 5-minute exercise breaks in a 50-minute video lecture: better attention, and better learning on immediate and delayed tests; sample size and delay are not in the abstract~\cite{fenesi2018}\ab\ (\Clab). &
No purchase cost. Exercise time not counted here. Risks not reviewed here. &
If used, place it after study or in breaks. Rests on recognition tests. A test needs no equipment. \\
\addlinespace
Long-term exercise training &
Umbrella review of 24 meta-analyses of randomized trials on cognition: $d = 0.22$ (0.16 to 0.28); 0.13 after accounting for active controls and baseline differences; 0.05 ($-0.09$ to 0.14) after correction for publication bias~\cite{ciria2023}\ab\ (\Slab). A 2026 author correction changes the count of primary studies from 109 to 100 and no estimate~\cite{ciria2026correction} (\Dlab). &
No purchase cost. Training time not counted here. &
Near zero for cognition after adjustment, with an interval that includes zero. \\
\addlinespace
Memory cues replayed in sleep: laboratory &
$g = 0.29$ (0.21 to 0.38) over 91 experiments, 212 effects and 2{,}004 people; mean sample 22, mean age 23; $I^2 = 71$ percent. Adjusted: 0.18 by trim and fill, 0.13 by a three-parameter selection model, $-0.05$ under severe one-tailed selection. Effective in non-REM sleep, not in REM sleep or awake~\cite{hu2020} (\Slab). &
Laboratory EEG. A replication planned for 600 people had posted no results that we could find~\cite{manybeds2024} (\Dlab). &
Adjusted estimates run from $-0.05$ to 0.18. Simple material. \\
\addlinespace
Memory cues replayed in sleep: at home &
One night, 24 adults, consumer EEG headband, within-subject with no separate control group: accuracy on cued pseudowords rose 8.6 percent (corrected $P = 0.048$); no significant change on uncued ones~\cite{salfi2025} (\Clab). Three unsupervised nights, 66 adults: a benefit only in a subgroup, and a cost in those whom the words disturbed~\cite{goldi2019}\ab\ (\Clab\ for cueing, \Alab\ for the subgroups). Odour cues for vocabulary in a school setting: $d$ between 0.6 and 1.2~\cite{neumann2020}\ab\ (\Clab). &
Consumer headbands exist. Cues can disturb sleep. &
Tested outside the laboratory. The evidence is thin. \\
\addlinespace
Memory cues replayed in sleep: a lecture &
50 undergraduates, a college-level microeconomics lecture cued in slow-wave sleep, double-blind against control noise. Next day, transfer items rose by 18.6 percentage points ($d = 0.63$, $P = 0.050$); trained items did not differ reliably ($P = 0.13$). No detectable benefit at nine months, when scores were at floor~\cite{gao2020} (\Clab). Puzzles: 57 people solved 31.7 percent of cued and 20.5 percent of uncued ones~\cite{sanders2019}\ab\ (\Clab); a corrigendum redraws one figure and changes no reported number~\cite{sanders2020corrigendum} (\Dlab). &
One laboratory. &
The one test of transfer from a lecture that we found. No detectable benefit at nine months. \\
\addlinespace
Sounds timed to slow brain waves &
First shown in 2013~\cite{ngo2013}\ab\ (\Clab). Two experiments with 12 and 19 people enhanced slow waves and spindles, with no detectable gain in memory~\cite{henin2019} (\Clab). One meta-analysis (11 experiments, 177 people): $g = 0.25$, $P = 0.07$~\cite{wunderlin2021}\ab\ (\Slab). Another (12 studies, 206 people) finds a yearly decline, from a predicted $d = 0.99$ in 2013 to $-0.39$ in 2021, and estimates that 34 percent of subjects were not blind~\cite{harlow2023} (\Slab). A third was retracted in 2025; the notice calls its results invalid~\cite{stanyer2022retracted,stanyer2026retraction} (\Dlab). One night at home, 34 people: slow waves enhanced, no detectable effect on memory~\cite{baldassarri2026}\ab\ (\Clab). &
Headbands are sold. One meta-analysis judged the evidence insufficient to recommend commercial devices~\cite{wunderlin2021}\ab. &
The effect has shrunk year by year. Not a basis for design. \\
\addlinespace
New content played during sleep &
Word pairs played at slow-wave peaks left associations that guided forced choices on an implicit test after waking~\cite{zust2019}\ab\ (\Clab). &
Laboratory. &
Implicit traces only. Not a route to understanding. \\
\addlinespace
Caffeine after study &
One laboratory study: better memory discrimination a day later ($P = 0.05$), an inverted-U dose response, no significant difference in basic recognition~\cite{borota2014} (\Clab). A corrigendum marks one test as one-tailed and changes the $P$ value of the main effect of caffeine from 0.001 to 0.05~\cite{borota2014corrigendum} (\Dlab). A follow-up detected no effect, and its test of nonsuperiority ruled out medium and large gains~\cite{aust2020}\ab\ (\Clab). &
Risks not reviewed here. &
Not confirmed. \\
\addlinespace
Prescription stimulants &
Healthy, rested adults: modafinil 0.12 (0.02 to 0.21; 14 studies); methylphenidate 0.21 (24 studies), with recall 0.43 (0.20 to 0.65; four studies); d-amphetamine no detectable effect (10 studies). Egger tests not significant~\cite{roberts2020} (\Slab). An earlier synthesis of 48 studies calls the effect probably modest~\cite{ilieva2015}\ab\ (\Slab). Knapsack problem, 40 adults, double-blind crossover: all three drugs raised effort and lowered the value attained~\cite{bowman2023} (\Clab). In 13 students an amphetamine gave $d = 0.11$ on a reading index and 0.17 on story recall, neither significant~\cite{weyandt2018} (\Clab). &
Risks not reviewed here. &
Small on memory. More effort and worse work on a hard problem. \\
\addlinespace
Nicotine &
41 double-blind, placebo-controlled laboratory studies of acute effects: gains in six domains, among them short-term episodic memory accuracy and working memory response time; sizes 0.16 to 0.44~\cite{heishman2010}\ab\ (\Slab). &
A drug. Harms not reviewed here. &
Acute performance, not learning. \\
\addlinespace
Nutrition and supplements &
Creatine, eight trials: memory 0.29 (0.04 to 0.53), carried by older adults (0.88); 0.03 ($-0.14$ to 0.20) at ages 11 to 31~\cite{prokopidis2023}\ab. Omega-3, 24 trials in adults and school-age children, healthy or with attention deficit and related disorders: no detectable improvement on any cognitive measure, except short-term memory in those with low omega-3 status~\cite{cooper2015}\ab. Glucose, 37 trials: an effect only on immediate word recall in parallel designs (0.61; 0.20 to 1.02); 24 studies at high risk of bias~\cite{garcia2021}\ab\ (all \Slab). &
Risks not reviewed here. &
No detectable gain for young adults. \\
\addlinespace
Reopening plasticity &
24 young men, placebo-controlled crossover: in the first arm, 5.09 correct pitch identifications on valproate and 3.50 on placebo, with chance at 3 of 18~\cite{gervain2013} (\Clab). In mice, psychedelic drugs reopened the critical period for social reward learning~\cite{nardou2023} (\Clab). &
Risks not reviewed here. Animal evidence. &
Speculative. Nothing on conceptual learning. \\
\addlinespace
Direct current stimulation (tDCS) &
Single sessions, healthy adults aged 18 to 50: none of 59 analyses significant~\cite{horvath2015}\ab\ (\Slab); three letters debate it~\cite{price2015,horvath2015reply,chhatbar2015}\ab. Other syntheses in healthy adults: episodic memory close to zero~\cite{galli2019}\ab; working memory not significant after bias correction, except with training~\cite{mancuso2016}\ab; no evidential value by p-curve~\cite{medina2017}\ab\ (all \Slab). One outlier, on language or mathematics (246 effects): $d = 0.71$ for electrical stimulation during learning and 0.21 during the test; no adjusted value in the abstract~\cite{simonsmeier2018}\ab\ (\Slab). Adults aged 65 and over, with and without mild cognitive impairment (10 trials, 1{,}761 people): 0.16 immediately after; memory alone not significant; nothing significant at one month~\cite{li2024}\ab\ (\Slab). &
Headsets are sold. United States guidance treats a memory claim as not low risk (Appendix~\ref{sec:body-devices}). &
Weak in healthy adults. \\
\addlinespace
Alternating current stimulation (tACS) &
102 studies, 2{,}893 people in healthy, aging and neuropsychiatric populations, 304 effects: $g = 0.29$ (0.21 to 0.37), $I^2 = 66$ percent; long-term memory 0.26. After trim and fill 0.28, with the Egger test still significant and 67 significant effects where 34 were expected~\cite{grover2023} (\Slab). Fourteen randomized trials in older adults: memory gains in Alzheimer's disease, no significant effect in healthy older adults~\cite{tang2025}\ab\ (\Slab). &
Research. &
Uncertain for healthy learners. \\
\addlinespace
Temporal interference &
Non-invasive stimulation focused on the hippocampus. One cohort of 21: more correct recalls of face and name pairs during stimulation than sham ($P = 0.007$). An earlier cohort of 20: no detectable difference~\cite{violante2023} (\Clab). A 2026 preprint, two experiments of 32 young adults each, motor sequence learning: stimulation during rest enhanced short offline gains, stimulation during practice did not, and the effect did not carry over to 24 hours at the group level~\cite{pan2026temporal}\ab\ (\Clab). We found no replication of the memory result. &
Early research. &
Two small cohorts, one positive. \\
\addlinespace
Vagus nerve stimulation at the ear &
Healthy people, 19 studies: $g = 0.21$, with significant effects on executive function and on accuracy~\cite{ridgewell2021}\ab\ (\Slab). A 2026 synthesis that adds clinical samples (30 studies with data, more than 1{,}500 people): 0.41 (0.30 to 0.53), 0.34 after trim and fill; working memory and attention 0.19. It notes that some studies in earlier syntheses have been retracted~\cite{liu2026} (\Slab). &
Consumer devices exist. A safety review covered 177 studies. In the 35 that allowed a comparison, no difference in the risk of adverse events against controls was detected, and 55 percent of the 177 did not say whether any occurred~\cite{kim2022}\ab\ (\Slab). &
Small. Mainly executive function. \\
\addlinespace
Deep brain stimulation &
Seven patients with depth electrodes, six given entorhinal stimulation: stimulation during learning improved memory for locations; hippocampal stimulation did not~\cite{suthana2012} (\Clab). Later studies: stimulation of the entorhinal region and hippocampus impaired memory on spatial and verbal tasks~\cite{jacobs2016}\ab\ and disrupted the temporal order of what was encoded~\cite{goyal2018}\ab\ (\Clab). Closed-loop stimulation of lateral temporal cortex, 25 patients: relative probability of recall up 15 percent ($P = 0.02$)~\cite{ezzyat2018} (\Clab). &
Neurosurgical patients only. &
Mixed even in patients. \\
\addlinespace
Hippocampal prosthesis &
Eight patients with epilepsy: model-derived stimulation improved short-term memory by 37 percent and retention of visual information by 35 percent~\cite{hampson2018} (\Clab). Fourteen patients: significant changes in 22.4 percent of patient and category combinations, increases almost 2 to 1 over decreases~\cite{roeder2024} (\Clab). &
Invasive. &
Far from healthy use, if it ever arrives. \\
\addlinespace
Brain training &
Gains on trained tasks; little evidence of gains on distant tasks or everyday performance~\cite{simons2016}\ab\ (\Slab). A later review puts the overall effect on far transfer at null~\cite{gobet2023}\ab\ (\Slab). &
Consumer products. &
No far transfer found. Do not build on it. \\
\addlinespace
Meditation &
Mindfulness programs and cognitive function in adults, 45 randomized studies, 2{,}238 people: $g = 0.15$ (0.05 to 0.24); better than inactive comparators and not detectably better than active ones~\cite{whitfield2022}\ab\ (\Slab). &
Risks not reviewed here. &
No detectable gain over an active control. \\
\addlinespace
Time of day &
A narrative review with no pooled estimate: performance is best when the time of testing matches a person's peak of circadian arousal, most of all on effortful, analytical tasks. We found no meta-analysis of time of day and learning~\cite{may2023}\ab\ (\Slab). &
No purchase cost. Rescheduling has an opportunity cost, not counted here. &
Plausible for scheduling hard reading. Size unknown. \\
\addlinespace
Stress &
113 studies, 6{,}216 people: stress before or during encoding impaired memory and stress after encoding improved it, with exceptions that depend on timing and context; stress just before or during retrieval impaired it~\cite{shields2017}\ab\ (\Slab). &
Not a lever to apply. &
Timing matters for storage and for retrieval. \\
\addlinespace
Expectancy and placebo &
75 adults: no detectable change in performance from expectation; perceived improvement differed by $d = 1.16$~\cite{winkler2019}\ab\ (\Clab). Open-label placebos in non-clinical samples, 17 studies, outcomes mostly not cognitive: self-reported outcomes 0.43 (13 studies), objective outcomes $-0.02$ (8 studies)~\cite{spille2023}\ab\ (\Slab). &
Present in every row. &
Use active controls and objective tests. \\
\end{longtable}
}

\subsection{What the evidence says}\label{sec:body-evidence}

\paragraph{The pooled estimates are small, and several are uncertain.}
After adjustment for selective reporting, the pooled point estimates of gains lie mostly between about 0.1 and 0.3 standard deviations. Sleep after learning gives 0.28~\cite{berres2021}, memory cues replayed in sleep 0.13 to 0.18~\cite{hu2020}, and alternating current stimulation 0.28 in mixed populations~\cite{grover2023} (all \Slab). These are point estimates after adjustment, and their uncertainty is wide. The adjusted 95 percent confidence interval for sleep runs from 0.07 to 0.48 in the preprint version of the synthesis, and one adjustment model for memory cues gives $-0.05$ (Table~\ref{tab:body}). Published pooled estimates whose sources report no adjustment lie in the same range: 0.20 for wakeful rest~\cite{parra2026}, 0.12 for modafinil and 0.21 for methylphenidate~\cite{roberts2020}, and 0.21 for vagus nerve stimulation at the ear~\cite{ridgewell2021}\ab\ (all \Slab). Unadjusted overall estimates reach about 0.45: 0.44 for sleep~\cite{berres2021}, 0.47 for exercise in early consolidation~\cite{loprinzi2019}, 0.43 for methylphenidate on recall in four studies~\cite{roberts2020}, and 0.41 (0.34 after adjustment) for vagus nerve stimulation in a 2026 synthesis that adds clinical samples~\cite{liu2026} (all \Slab). Subgroup estimates in Table~\ref{tab:body} go higher.

Adjustment and replication both pull the numbers down. Trim and fill takes the cost of a lost night before learning from 0.62 to 0.46~\cite{newbury2021} (\Slab). Correction for publication bias takes long-term exercise training from 0.22 to 0.05~\cite{ciria2023}\ab\ (\Slab). The pooled effect of sounds timed to slow waves has declined with each year of publication~\cite{harlow2023} (\Slab). The statistics of the caffeine result were corrected to weaker values~\cite{borota2014corrigendum} (\Dlab), and a follow-up detected no effect, with a test of nonsuperiority that ruled out medium and large gains~\cite{aust2020}\ab\ (\Clab).

The averages hide spread, and they depend on who was tested. Heterogeneity is high, with $I^2$ of 71 percent for memory cues in sleep~\cite{hu2020} and 66 percent for alternating current stimulation~\cite{grover2023} (\Slab). Alternating current stimulation improved memory in Alzheimer's disease and had no significant effect in healthy older adults~\cite{tang2025}\ab\ (\Slab). The estimate of 0.16 for direct current stimulation comes from adults aged 65 and over, with and without mild cognitive impairment, and memory alone was not significant~\cite{li2024}\ab\ (\Slab). Creatine gives 0.88 in older adults and 0.03 at ages 11 to 31~\cite{prokopidis2023}\ab\ (\Slab).

\paragraph{Most were measured at the second gate.}
Nearly all of these effects were measured on memory for word pairs, pictures, locations or simple skills, and usually within a day. That is the second gate of Definition~\ref{def:gates}: storing what was already understood. At the third gate, stress just before or during retrieval impairs memory~\cite{shields2017}\ab\ (\Slab). A handful of studies used lectures, prose or problems. They are mostly small, and they are mixed. None shows a lasting gain in understanding.

Three of them bear on understanding directly. Cueing a microeconomics lecture during slow-wave sleep raised next-day scores on transfer items by 18.6 percentage points in a study of 50 undergraduates ($d = 0.63$, $P = 0.050$). No benefit was detectable at nine months, when scores were at floor~\cite{gao2020} (\Clab). Exercise breaks during a 50-minute video lecture improved learning on immediate and delayed tests~\cite{fenesi2018}\ab\ (\Clab). Against these, three experiments on stories found no evidence that sleep affects sentence recognition, scored for wording, meaning and inference, or free recall~\cite{mak2024} (\Clab). Only cued recall showed less distortion after sleep.

Other tests on problems and school material are no firmer. Studies of insight and inference after sleep are mixed (Table~\ref{tab:body}). In one study of 57 people, 31.7 percent of puzzles cued during sleep were solved the next day, against 20.5 percent of uncued ones~\cite{sanders2019}\ab\ (\Clab). Three stimulant drugs raised effort and lowered the quality of that effort on a knapsack problem in 40 adults~\cite{bowman2023} (\Clab). One synthesis reports 0.71 for electrical stimulation during the learning of language or mathematics~\cite{simonsmeier2018}\ab\ (\Slab), in conflict with three syntheses of direct current stimulation in healthy adults that find effects near zero or no evidential value~\cite{galli2019,mancuso2016,medina2017}\ab\ (\Slab).

\paragraph{Three levers need no purchase.}
Sleep, a short rest and a bout of exercise need no equipment and no purchase. They are not free of cost. When they are added for the purpose of learning they take time, and that time has an opportunity cost that the estimates here do not count. We did not review their risks. Their pooled effects are small and uneven. The prediction interval for wakeful rest, whose level the source does not state, runs from $-0.21$ to 0.60~\cite{parra2026} (\Slab). The case for exercise after study rests on recognition tests: free recall and cued recall were not significant, heterogeneity was high ($I^2$ near 89 percent), and the source gives no adjusted value~\cite{qazi2024} (\Slab). Two syntheses disagree on exercise before encoding (0.23 against 0.11, not significant) and during it (no detectable effect against a small cost)~\cite{qazi2024,loprinzi2019} (\Slab).

For sleep, the plain advice is to avoid a loss. A night without sleep costs 0.46 before learning and 0.17 after it, both after a trim-and-fill adjustment~\cite{newbury2021} (\Slab). A schedule can place study before sleep, a rest or exercise after study, and hard reading at the reader's best time of day (\Rlab). Rearranging what a person already does adds no purchase cost, and it can still have an opportunity cost. A rest or a bout of exercise that is added for the purpose of learning takes time, and that time has to be counted. For time of day we found a narrative review and no meta-analysis of learning~\cite{may2023}\ab\ (\Slab). We found no test of these choices on research articles, so their value for a researcher is a hypothesis (\Hlab).

One further lever needs a device. Replaying cues from study during sleep has a pooled effect of 0.29 (0.27 in slow-wave sleep), or 0.13 to 0.18 after adjustment~\cite{hu2020} (\Slab). The source gives several adjusted values, and we quote trim and fill (0.18), the method also used for lost sleep, and the three-parameter selection model (0.13). Of the three studies of cueing outside the laboratory in Table~\ref{tab:body}, two were done at home. One covered one night in 24 adults and had no separate control group~\cite{salfi2025} (\Clab). In the other, which was unsupervised, cueing helped only a subgroup and harmed those whose sleep it disturbed~\cite{goldi2019}\ab\ (\Clab\ for cueing, \Alab\ for the subgroups). A replication planned for 600 people had posted no results that we could find~\cite{manybeds2024} (\Dlab).

\paragraph{The direct levers are surgical and go in both directions.}
Direct stimulation of the brain shows that memory can be moved from outside. All of that evidence comes from neurosurgical patients with implanted electrodes. Entorhinal stimulation during learning improved memory for locations in a series of seven patients, six of whom received it~\cite{suthana2012} (\Clab). Later studies found that stimulation of the entorhinal region and the hippocampus impaired memory~\cite{jacobs2016,goyal2018}\ab\ (\Clab). Closed-loop stimulation of lateral temporal cortex raised the relative probability of recall by 15 percent in 25 patients~\cite{ezzyat2018} (\Clab).

A hippocampal prosthesis improved short-term memory by 37 percent and retention of visual information by 35 percent in eight patients with epilepsy~\cite{hampson2018} (\Clab). In fourteen patients, performance changed significantly in 22.4 percent of patient and category combinations, and increases were almost twice as common as decreases~\cite{roeder2024} (\Clab). About one significant change in three was therefore a loss (\Ilab).

Outside surgery the evidence is thinner. A quantitative review of single sessions of direct current stimulation in healthy adults found no significant effect in any of 59 analyses~\cite{horvath2015}\ab\ (\Slab). Temporal interference improved recall in one cohort of 21, and an earlier cohort of 20 showed no detectable difference~\cite{violante2023} (\Clab). Drugs that may reopen plasticity rest on one study of pitch learning in 24 men~\cite{gervain2013} (\Clab) and on work in mice~\cite{nardou2023} (\Clab). None of this applies to a healthy reader today.

\paragraph{Expectancy explains part of what is reported.}
People who expect enhancement report it. In 75 adults, expectation gave no detectable change in performance, while perceived improvement differed by $d = 1.16$~\cite{winkler2019}\ab\ (\Clab). Across studies of open-label placebos in non-clinical samples, self-reported outcomes moved by 0.43 and objective outcomes by $-0.02$, and most outcomes were not cognitive~\cite{spille2023}\ab\ (\Slab). We found no pooled estimate of placebo effects specific to cognitive enhancement.

The syntheses in Table~\ref{tab:body} show the same pattern. Accounting for active controls and baseline differences takes the effect of exercise training from 0.22 to 0.13~\cite{ciria2023}\ab\ (\Slab). Meditation programs beat inactive comparators and show no detectable advantage over active ones~\cite{whitfield2022}\ab\ (\Slab), and one meta-analysis estimates that 34 percent of subjects in studies of sleep sounds were not blind~\cite{harlow2023} (\Slab). The synthesis on stimulants concludes that the benefit users perceive is not supported by the evidence~\cite{roberts2020} (\Slab). A fair test of any lever in this appendix needs an active control and an objective test at a delay (\Rlab).

Taken together, we found no shortcut to faster understanding. The evidence is consistent with small aids to keeping what was understood, several of them uncertain after adjustment, and with one loss that can often be avoided. The aids take time that this appendix does not count.

\subsection{Consumer devices and regulation}\label{sec:body-devices}

Three kinds of consumer device touch this appendix: sleep headbands, current stimulation headsets and ear stimulators. In guidance of 6 January 2026, the United States Food and Drug Administration says that it does not intend to examine low risk general wellness products, and it counts sleep management and enhancing learning capacity among general wellness claims~\cite{fda2026wellness} (\Dlab). The same guidance lists a neurostimulation product that claims to improve memory as not low risk, because of the electrical stimulation. The European Union reclassified brain stimulation equipment without a medical purpose as class III in 2022~\cite{eu2022reclassification} (\Dlab), and that step is contested~\cite{baeken2023}\ab. A 2026 safety update reports no serious adverse events from low intensity electrical stimulation across more than 300{,}000 sessions, with mild ones common~\cite{antal2026}\ab\ (\Slab). For ear stimulators we found no regulator statement specific to devices sold for cognition.

\subsection{What this says about the model}\label{sec:body-model}

These studies motivate candidate mechanisms but do not identify the parameters of the time model. This appendix is supporting material, and its levers are not part of the method evaluated in the paper.

Most of the effects found were measured on memory for simple material within a day, which is the second gate. We therefore hypothesize that a lever on the body, where it acts at all, acts mainly on retention, which the model carries as $\rho$, the share of knowledge kept from one paper to the next (\Hlab). Stress also bears on the third gate. Effects on other parameters are possible. We found no evidence that a lever on the body changes $f$, $s$ or $q$, and the few tests on lectures, stories and problems are mostly small, and mixed.

The direction of the pooled estimates is upward for sleep, rest and exercise after study, and downward for lost sleep. The point estimates are about 0.1 to 0.3 standard deviations, adjusted where the source adjusts (Table~\ref{tab:body}), and they were measured mostly on simple material and within a day. In the synthesis of memory cues the mean sample was 22 people and the mean age 23~\cite{hu2020} (\Slab). A standardized difference in a memory score gives no value of $\rho$. We found no source that converts such a size into a change in $\rho$ for research articles, and we assign no value of $\rho$ to any lever in this appendix.

Sleep, rest and exercise also take time. When they are added for the purpose of learning, that time and its opportunity cost belong in the time budget, and this appendix does not count them.

The evidence bears on Proposition~\ref{prop:compound}, where $\rho$ sets how much retained knowledge shortens the next paper. It bears on Proposition~\ref{prop:bottleneck} only conditionally: if understanding is the limiting stage, raising storage does not raise the capacity bound, and achieved performance below the bound may still change.
\section{The always-carried device}\label{sec:device}

This appendix is supporting material. It lies outside the computational contribution of the paper and is kept for completeness. The device and its functions are not part of the method evaluated in the paper.

The appendix asks whether a device that a person always carries (a phone, a watch, an earbud, glasses) can improve what a researcher knows, keeps and can retrieve from research articles. Four outcomes are kept apart throughout: what the person can do unaided, what the person can do with the external store at hand, whether the person keeps using the device (adherence), and retrieval in real use as opposed to retrieval on a test. The evidence has two halves. As a store, a device raises performance while it is at hand, and in several experiments reliance on a trusted store lowered what its owner could recall without it. As a scheduler, a device may act on the storage gate of Definition~\ref{def:gates}, if it is used. As a source of cues, it may act on the retrieval gate. Here the evidence is early.

\subsection{A good store and a risk to memory}\label{sec:device-store}

When people expect to have information later, they recall less of it and more of where it is kept. In one experiment of a 2011 paper, people who believed the computer would erase what they typed recalled 0.29 to 0.31 of the statements, and those who believed it would save them recalled 0.19 to 0.22. In another, people recalled where statements were kept (0.49) better than the statements themselves (0.23), though only the first recall was cued~\cite{sparrow2011} (\Clab, 60 people in the first of these).

The replication record is mixed. A different experiment in that paper, on reaction times to internet-related words, did not replicate in a large replication project~\cite{camerer2018}\ab\ (\Clab) or in a closer design, a 2020 journal article with 89 people analyzed~\cite{hesselmann2020} (\Clab). We found one published replication of the memory result. It found the effect only when a practice phase had shown saving to be reliable, and not when saving had been shown to be unreliable~\cite{schooler2021}\ab\ (\Clab). We found no preregistered direct replication of the memory experiments.

Offloading is a physical action that lowers the demand of a task~\cite{risko2016}\ab\ (\Dlab). It raises performance while the aid is present. A meta-analysis of 75 effects from 65 experiments puts the gain in task performance at $g = 1.20$ (95 percent confidence interval 1.02 to 1.39). The gain was larger when offloading was required (1.64) than when it was chosen (0.96), and offloading narrowed differences between people~\cite{burnett2026} (\Slab). That is a published pooled estimate of performance with the aid present. It measures what a person can do with the store, not what the person can do unaided. Many of the studies are at ceiling, and the funnel plot is asymmetric.

A cost to unaided performance appeared when the aid was removed. Undergraduates wrote word lists down and used the paper at recall. On the fourth list, half learned before study that the paper would be gone, and half only after. The second group recalled 0.36 and 0.35 of the items, against 0.49 and 0.51 for the first ($d = 0.92$ and $1.20$)~\cite{kelly2019} (\Clab, two experiments of 64 people each, immediate test).

Whether the loss can be counteracted depends on the condition. In a pattern-copy task, people who were forced to offload fully and were told of the memory test could ``almost completely counteract'' the loss. When offloading was a free choice, it still harmed memory although the test was announced~\cite{grinschgl2021} (\Clab, three experiments of 172 people each). In the 2011 experiment, an instruction to remember had no significant effect~\cite{sparrow2011} (\Clab). Knowing before study that the store would be gone did protect memory~\cite{kelly2019} (\Clab). An attempt made without the store is therefore better supported than a warning (\Ilab).

Habitual use points the same way in one observational study. Among 50 regular drivers, more lifetime use of GPS went with worse spatial memory in unaided navigation, and among 13 retested after three years, more use went with a steeper decline~\cite{dahmani2020} (\Alab). The correlations are small (for example $r = -0.22$, with a one-tailed 95 percent bootstrap confidence interval, bias-corrected and accelerated, from $-0.41$ to $-0.01$), several measures were not significant, and the design cannot show cause.

\subsection{AI assistants and memory}\label{sec:device-ai}

A language model is a store that also answers. Five studies from 2025 bear on what its users keep (Table~\ref{tab:device-ai}).

\begin{table}[t]
\caption{Five studies from 2025 on AI assistants and what their users keep. Outcomes, comparators and populations differ, so the rows cannot be compared in size.}
\label{tab:device-ai}
\small
\begin{tabularx}{\textwidth}{@{}L{2.9cm}YYY@{}}
\toprule
Study and label & Sample and design & Finding & Limits \\
\midrule
Essay writing with EEG, preprint~\cite{kosmyna2025}\ab\ (\Clab) & 54 people in three groups; 18 in the fourth session & Model users ``struggled to accurately quote their own work'' & Not peer reviewed; 18 in the crossover session; many EEG comparisons; a comment questions the analyses and reporting~\cite{stankovic2025} \\
Survey~\cite{gerlich2025} (\Alab) & 666 respondents in the United Kingdom, recruited on social media; 50 interviews & Use of AI tools and critical thinking, $r = -0.68$ & Cross-sectional self-report; no memory measure; a correction replaces one table of an analysis of variance and leaves the correlation unchanged~\cite{gerlich2025correction} \\
Randomized trial~\cite{barcaui2025}\ab\ (\Clab) & 120 students; surprise test at 45 days & 57.5 percent correct after study with a chatbot, 68.5 percent after traditional study ($d = 0.68$) & About 85 of 120 analyzed; one author; one course \\
Seven experiments~\cite{melumad2025}\ab\ (\Clab) & 10{,}462 people; a model's synthesis against web search & Learners from syntheses ``reported developing shallower knowledge'' & Self-report and quality of advice; no memory test \\
Survey~\cite{lee2025critical}\ab\ (\Alab) & 319 knowledge workers & Higher confidence in generative AI went with less critical thinking & Self-report; an association \\
\bottomrule
\end{tabularx}
\end{table}

Two widely cited items are the weakest: a preprint with 18 people in its key session, and a cross-sectional survey with no memory measure. The stronger designs are one randomized trial with a test at 45 days and seven experiments without a memory test. None concerns researchers reading research articles. The direction agrees with the offloading experiments, and the size for researchers is unknown. Appendix~\ref{sec:ai} takes up the controlled trials of AI and learning.

\subsection{What devices have shown}\label{sec:device-shown}

\paragraph{Capture and cueing.} The evidence for wearable capture is small. In a single-case design, a patient with Korsakoff's syndrome recalled events better when a wearable camera had recorded them. Her mood did not improve, and the study ended early at her request~\cite{svanberg2014}\ab\ (\Clab, one patient).

One research prototype uses a language model and a bone-conduction headset to whisper a fact during a conversation. In 20 people, against a plainer assistant, it cut the time spent on the device. Against no device, every system condition gave higher self-rated confidence in recall (43.1 without a system, 75.4 to 80.0 with one) and lower rated naturalness of the conversation (5.75 without, 4.25 to 4.55 with, $p < .01$)~\cite{zulfikar2024} (\Clab). The memory outcome is self-rated confidence with the system at hand. That is neither unaided memory nor a test of retrieval in real use, and confidence is not learning.

A 2025 prototype on smart glasses models the wearer's working memory from sensor signals to decide when to offer help. In 12 people it sent 130 messages, and a baseline without the model sent 332. People responded positively to 32 of the first and 31 of the second, and rated frustration was lower (2.32 against 3.14). No memory or learning outcome was measured~\cite{pu2025} (\Clab).

\paragraph{Prompts after scientific passages.} The closest test on scientific material used a smartwatch. Across five experiments, 238 undergraduates read four expository passages of 582 to 1{,}080 words. During the next 50 minutes a watch delivered, every five minutes, a question and then its answer, or a restated fact, for two of the passages. In the first experiment (12 people), prompted material scored 0.92 against 0.53 for unprompted material on the multiple-choice test that followed ($d = 1.82$). Two days later, test prompts, restatements and no prompts gave 0.68, 0.69 and 0.47 in one experiment and 0.75, 0.59 and 0.49 in another, so a test beat a restatement in one of the two. The benefit held on people's own phones (0.90 against 0.62)~\cite{cleary2021} (\Clab).

The readers were undergraduates, and the passages were not research articles. The prompts fell within an hour of reading, in the laboratory. The test items were identical to the prompts. No significant effect on inference questions was found in the second, third or fourth experiment. A prompt on the wrist works as a second exposure to a stated fact. The experiments measure unaided performance on a test. They show nothing about understanding, about whether people keep using such prompts, or about retrieval in daily life.

\paragraph{Scheduling and adherence.} Spaced returns raised later test scores (Appendix~\ref{sec:learning}), also in professionals. One trial randomized 26{,}258 family physicians and residents to be asked questions again at intervals or not. Scores were 58.0 against 43.2 percent at the sixth quarter ($d = 0.62$), and 58.3 against 52.4 percent on rewritten questions a year later ($d = 0.26$)~\cite{price2025}\ab\ (\Clab).

Whether people keep using a schedule is a separate question from what the returns do when they are used, and use can be the constraint (\Ilab). Among clinicians who enrolled in e-mailed spaced questions, 87 percent completed the program in one trial (48 of 55, over a mean of 38 weeks in a trial of 52 weeks)~\cite{kerfoot2014} (\Dlab). In another, 1{,}470 urologists retired a median of 98 percent of the questions over 34 weeks~\cite{kerfoot2012}\ab\ (\Dlab). A published erratum to the second article restores a concluding sentence that had been left out of its abstract and changes no number~\cite{kerfoot2012erratum} (\Dlab). Among learners in an open online course who were offered retrieval prompts, 102 of 523 used one even once, and retrieval practice had no significant effect~\cite{davis2018} (\Clab). In a cluster-randomized trial in 12 family medicine programs, alerts to use a spaced-learning application gave no statistically significant difference in the completion of cases over 67 weeks. For examination scores the trial set a limit in advance, and the difference with its two-sided 95 percent confidence interval stayed within four percentage points. Of 634 residents, 134 never signed in~\cite{grad2021} (\Clab). We found no data on adherence for researchers.

We found no controlled study of an always-carried device on research articles. The nearest cases are the smartwatch experiments and a preprint in which an AI-generated podcast of a journal article, with a briefing document, showed no statistically detectable difference from reading on a five-point quiz in 28 residents (Appendix~\ref{sec:channels-eyes})~\cite{hanson2025}\ab\ (\Clab). A published protocol for a similar comparison has no results yet~\cite{stadler2025}\ab.

\subsection{Six functions and one limit}\label{sec:device-functions}

The limits of Appendix~\ref{sec:limits} and the evidence above support six functions for a researcher's device (\Rlab).

\begin{enumerate}
\item \textbf{Keep a ledger.} For each unit, keep three records apart: what the person showed unaided before any help, what happened with help (requests for hints, kinds of error, time to correction, success after a faded hint), and later independent checks. Only the first and the third count as evidence of unaided ability. The ledger is the system's estimate of the reader's state in the model of Section~\ref{sec:model}, and it travels from paper to paper.
\item \textbf{Divide the work.} Keep in the head what one must think with: the claim, the reason to believe it, the logic of the method, the condition under which it fails. Keep in the device what one can look up: values, names, parameters, citations. The cost of offloading falls on what is offloaded, so this choice is the design decision. It separates what the person should be able to do unaided from what the person does with the store.
\item \textbf{Supply cues at the moment of use.} Retrieval depends on cues, and two cues together can be far more than additive (Appendix~\ref{sec:limits}, shown for general knowledge). A device that holds the paper and the ledger can supply the cue that the situation lacks. Retrieval with a supplied cue is assisted retrieval in real use. It is a different outcome from unaided retrieval on a test, and the two are recorded apart.
\item \textbf{Schedule short unaided returns.} Use time that would otherwise be idle, and count it: returns are learner time, the $r$ of the model. Returns can be placed around the sleep and exercise that a person already takes (Appendix~\ref{sec:body}). That adds no purchase cost, and we found no test of its value. Design for adherence first, since alerts alone gave no detectable rise in use~\cite{grad2021} (\Clab).
\item \textbf{Ask before telling.} When the goal is learning, require an attempt before the answer. When the goal is only the answer, say so and give it.
\item \textbf{Measure itself.} Sample unaided performance at a delay. Record continued use and retrieval in real use as outcomes of their own. An answer given with help says little about what the person could do unaided beforehand (Proposition~\ref{prop:answer}), and it is never counted as proof of unaided ability. How the help was used is still evidence, and the help also changes what the person knows.
\end{enumerate}

One limit we state as a hypothesis (\Hlab). Understanding cannot be offloaded. To think with a concept, a person must hold it and relate it to other things in working memory (Appendix~\ref{sec:limits}). A device can bring the concept back. It cannot do the relating.

\subsection{What this says about the model}\label{sec:device-model}

These studies motivate candidate mechanisms but do not identify the parameters of the time model. This appendix is supporting material, and the device is not part of the method evaluated in the paper.

The four outcomes stay apart. Unaided ability: recall of offloaded word lists was lower by $d = 0.92$ and $1.20$ when the loss of the store was announced only after study, in undergraduates on an immediate test~\cite{kelly2019} (\Clab). Ability with the store: offloading raised task performance with the aid present by a published pooled $g = 1.20$~\cite{burnett2026} (\Slab). Adherence: use ran from 102 of 523 course learners~\cite{davis2018} (\Clab) to 48 of 55 enrolled clinicians~\cite{kerfoot2014} (\Dlab). Retrieval in real use: no device reviewed here measured it.

The links to the model are hypotheses (\Hlab), and each lever may act on other parameters as well. By the hypothesis above, a device leaves the first gate to the reader. Scheduled returns may act on retention, $\rho$, at a cost in return time, $r$. In physicians, questions asked again at intervals gave $d = 0.26$ on rewritten questions at the tenth quarter~\cite{price2025}\ab\ (\Clab). That is a difference in test score, and it gives no value of $\rho$. Delivery by a carried device is shown only for stated facts, in students, within an hour of reading. A device that answers first is a store that is relied on. It may lower what is kept without it, as in the offloading experiments, and we found no test of whether that changes $\rho$ for a researcher. The $r$ that is realized depends on adherence. Cues at the moment of use may act on the retrieval gate, which no device reviewed here has tested, and we found no estimate of the gain from a supplied cue. The evidence bears on Propositions~\ref{prop:gap}, \ref{prop:compound} and~\ref{prop:answer}. We found no value measured on researchers reading research articles.
\section{AI as tutor and as hazard}\label{sec:ai}

AI adds to what a researcher must read. It can also teach the reader. The evidence on that second use is young. Much of it comes from tests taken minutes after the help was given, and it is divided. This appendix asks three things of it: whether AI help raises later unaided performance, whether some forms of help lower it, and what an assisted interaction reveals about the reader. The supported statement is mixed. Some studied forms of unrestricted assistance lowered later unaided performance, others raised it, and the effect varies with design, task and population. In the model the first question is linked to the share of building cost saved ($q$) and the second to what is kept ($\rho$). Both links are hypotheses.

\subsection{Averages}\label{sec:ai-averages}

Pooled averages shrink when publication bias is taken into account. A 2026 preprint combined 1{,}840 effect sizes from 67 meta-analyses of AI and learning. The unadjusted average was 0.629 standard deviations (95 percent credible interval 0.572 to 0.685, from a Bayesian model-averaged analysis without adjustment). The bias-adjusted average was 0.196 (95 percent credible interval 0.000 to 0.323), about a third of the unadjusted value, with a prediction interval, at 95 percent by the labels of the source's figures, from $-1.521$ to 1.908~\cite{bartos2026} (\Slab, preprint). Subgroup analyses did not identify moderators with consistent benefits.

A meta-analysis of generative AI in STEM education shows the same shrinkage. Over 49 studies and 59 effect sizes, the unadjusted effect was 0.839 (95 percent confidence interval 0.53 to 1.15), with a prediction interval from $-1.52$ to 3.20, whose level the source does not state. After adjustment the estimate was 0.076 (95 percent credible interval $-0.37$ to 0.79), and the adjusted model favored the absence of an overall effect~\cite{boolzen2026} (\Slab). A widely cited meta-analysis of 51 studies that reported 0.867~\cite{wang2025retracted}\ab\ was retracted on 22 April 2026. The retraction note cites discrepancies in the meta-analysis that undermined the editor's confidence in its validity and conclusions, and it records that the authors did not respond~\cite{wang2026retraction} (\Dlab).

The adjusted averages of 0.08 and 0.20 are uncertain. Each is the output of a model of publication bias and not an experimentally established value, and the two reviews pool different outcomes, comparators, populations and delays. Their intervals reach zero or extend below it, and the prediction intervals include harm. They do not establish a positive average benefit, and no average of test scores can set $q$. The effect in a new setting depends on something that the average does not capture. The trials suggest that the design of the help is part of it (\Hlab).

\subsection{Who does the work}\label{sec:ai-work}

Table~\ref{tab:airct} lists the trials of generative AI and learning that we checked against the article or, where marked, against its abstract or record. Its last row is an observational study of clinicians who used a detection aid, which is not generative AI.

{\small
\setlength{\LTcapwidth}{\textwidth}
\begin{longtable}{@{}L{2.25cm}L{3.0cm}L{2.8cm}L{2.6cm}L{4.65cm}@{}}
\caption{Trials of generative AI and learning checked for this paper against the article or, where marked, its abstract or record. All are randomized unless marked. The last row is an observational study of a detection aid, not of generative AI. SD is standard deviation. Learners, tasks, comparators and delays differ, so the effects cannot be compared in size. A superscript a marks a row read from the abstract or record only.}
\label{tab:airct}\\
\toprule
Study & Learners and setting & What the AI did & Outcome and delay & Result \\
\midrule
\endfirsthead
\multicolumn{5}{@{}l}{Table~\thetable, continued}\\
\toprule
Study & Learners and setting & What the AI did & Outcome and delay & Result \\
\midrule
\endhead
\bottomrule
\endfoot
\bottomrule
\endlastfoot
High-school mathematics~\cite{bastani2025} & Nearly 1{,}000 students, grades 9 to 11, one school; about fifty classes randomized & Open chat, or a tutor version with guardrails, during practice & Closed-book exam without AI, same 90-minute session & Practice: up 48 percent (open), 127 percent (tutor). Exam: $-0.054$ on a 0 to 1 scale for open chat, 17 percent of the control mean; $-0.004$ for the tutor (\Clab) \\
\addlinespace[2pt]
Software developers~\cite{shen2026} & 52 people with over a year of Python, learning a new library & Coding assistance during the task & 27-point quiz straight after the task, same session & 4.15 points lower with AI (15.4 percent of the scale; $d = 0.74$, $p = 0.010$); no detectable difference in task time (\Clab, preprint) \\
\addlinespace[2pt]
University physics~\cite{kestin2025} & 194 undergraduates, one course; crossover, two lessons & Custom tutor used at home; comparison was active learning in class & Test straight after each lesson; no delayed test & 0.63 SD higher with the tutor; median 49 minutes on the tutor, 60 minutes of class taken as learning time (\Clab) \\
\addlinespace[2pt]
Undergraduates, equal time~\cite{contractor2026} & 211 undergraduates, proctored & Access to AI during study & Unaided test at once and at one week & 0.28 SD at once ($p = 0.021$); 0.21 SD at one week ($p = 0.068$) (\Clab, preprint) \\
\addlinespace[2pt]
Timing of access~\cite{fischer2025} & 334 university students; 25 minutes of study & Tutor open from the start, or after 10 minutes of reading alone & Unaided, incentivized test after study & Against no tutor: open 0.34 SD ($p < 0.01$), delayed 0.13 (not significant); open above delayed by 0.21 ($p = 0.066$) (\Clab, working paper) \\
\addlinespace[2pt]
Questions against explanations~\cite{asher2026} & 400 adults recruited online; preregistered & Four kinds of feedback after each attempt, one Socratic & Transfer questions, immediate & Socratic 0.24 SD above explanations on practiced objectives ($p = 0.048$), not beyond; 13.3 against 6.8 to 7.3 minutes (\Clab, preprint) \\
\addlinespace[2pt]
Assistant to human tutors~\cite{wang2024copilot}\ab & 900 tutors, 1{,}800 school students; preregistered & Advised the human tutor & Mastery of topics; delay not stated & 4 percentage points more likely to master topics ($p < 0.01$); 9 points with lower-rated tutors (\Clab, preprint) \\
\addlinespace[2pt]
Drafts approved by a tutor~\cite{learnlm2025}\ab & 165 students, five secondary schools; exploratory & Drafted messages that a human tutor approved & New problems on later topics & 66.2 percent solved, against 60.7 percent with human tutors alone (\Clab, preprint) \\
\addlinespace[2pt]
School tutor, two years~\cite{oreopoulos2026khanmigo}\ab & 18 middle schools in one US state; cluster-randomized & Tutor set to coach rather than give answers & Mathematics achievement by term & 1.3 national percentile ranks per term; about 0.06 to 0.08 SD per school year (\Clab, working paper) \\
\addlinespace[2pt]
Practice with mastery~\cite{oreopoulos2026}\ab & More than 6{,}000 middle-school students & AI added to practice software, with or without a mastery rule & Assessment one week later & AI raised next-attempt correctness; mastery alone gave no detectable gain in delayed learning; AI inside the mastery rule gave marginally significant gains (\Clab, working paper) \\
\addlinespace[2pt]
Secondary school, Nigeria~\cite{desimone2025}\ab & First-year senior secondary students; six weeks & General chatbot & English, AI knowledge, digital skills; delay not stated & 0.31 SD overall; 0.23 SD in English (\Clab, working paper) \\
\addlinespace[2pt]
Chatbot, 45 days~\cite{barcaui2025}\ab & 120 undergraduates randomized, about 85 analyzed & Free use of a chatbot during study & Surprise test at 45 days & 57.5 percent correct with the chatbot, 68.5 without ($d = 0.68$, $p = 0.002$) (\Clab, single author) \\
\addlinespace[2pt]
Reading with notes~\cite{kreijkes2026}\ab & 405 students aged 14 to 15; preregistered & Language model alone, notes alone, or both & Comprehension and retention at three days & Notes alone and notes with the model both beat the model alone (\Clab) \\
\addlinespace[2pt]
Novice programmers~\cite{kazemitabaar2023}\ab & 69 novices aged 10 to 17; controlled experiment, assignment not stated in the abstract & Code generator during practice & Tests one week later & Slightly better with the generator; not significant (\Clab) \\
\addlinespace[2pt]
Endoscopists, observational~\cite{budzyn2025}\ab & Four endoscopy centers; retrospective, not randomized & Polyp detection aid during colonoscopy & Adenoma detection without AI, before and after exposure & 28.4 percent before (226 of 795), 22.4 percent after (145 of 648); difference $-6.0$ points, 95 percent confidence interval $-10.5$ to $-1.6$ (\Alab) \\
\end{longtable}
}

The clearest contrast comes from a trial that randomized two designs of the help against a control. In high-school mathematics, an open chat interface raised practice scores by 48 percent and lowered the closed-book exam by 17 percent of the control mean, about 0.19 control standard deviations by our arithmetic (\Ilab). A tutor version with guardrails raised practice scores by 127 percent, and its exam scores were statistically indistinguishable from the control ($-0.004$ on the 0 to 1 scale)~\cite{bastani2025} (\Clab). The published correction to that article changes one author's affiliation and no number~\cite{bastani2025correction} (\Dlab). The exam came in the same 90-minute session as the practice, so the loss was measured within minutes.

Software developers who had AI assistance while learning a new library scored 4.15 points of 27 lower on a quiz taken straight after the task~\cite{shen2026} (\Clab, preprint, version 3). Open access did not lower unaided scores in every trial. It raised unaided scores when study time was held equal~\cite{contractor2026} (\Clab) and during 25 minutes of study with a tutor at hand~\cite{fischer2025} (\Clab). It lowered them in the high-school and developer trials and in a surprise test at 45 days~\cite{barcaui2025}\ab\ (\Clab). These studies differ in task (solving exercises against reading to learn), in the control of time, and in the test.

Two preregistered laboratory experiments found no detectable effect of language models on overall learning. In exploratory analyses and a field study, use that substituted for the learner's work widened the range of topics covered and lowered understanding of each, and use that complemented it raised understanding~\cite{lehmann2024}\ab\ (\Clab\ for the null, \Alab\ for the split; preprint). There is a counterexample: people who practiced writing with an AI tool exerted less effort and still wrote better in later tests without it~\cite{lira2025}\ab\ (\Clab, preprint). A reading that fits several of the trials is that help which does the task for the learner raises the assisted score and lowers the unaided one. The analyses of how learners used the tools are not randomized, so this reading remains a hypothesis (\Hlab).

Help built as a tutor can do well, within limits. In a university physics course, a custom tutor that asked, sequenced and explained gave post-test scores 0.63 standard deviations above active learning in class by linear regression, with a median of 49 minutes on the tutor against a class in which 60 minutes were taken as learning time~\cite{kestin2025} (\Clab). The tutor lesson was done at home and the comparison in class. There were two lessons, each test followed its lesson at once, and the authors report a ceiling effect.

In a two-year trial in 18 middle schools, a tutor set to coach rather than give answers raised mathematics scores by about 0.06 to 0.08 standard deviations per school year. The authors describe the gains as resembling those from practice without AI, report that the median student messaged the tutor on a third of practice days, and name engagement as the binding constraint~\cite{oreopoulos2026khanmigo}\ab\ (\Clab, working paper).

Many outcomes are immediate. Of the fourteen trials in Table~\ref{tab:airct}, five tested within the session~\cite{bastani2025,shen2026,kestin2025,asher2026,fischer2025}. Five others tested learners after three to 45 days. One found a gain of 0.21 standard deviations at one week with $p = 0.068$~\cite{contractor2026}. Of the other four, read from abstracts, one found a marginally significant gain in one arm, one found no significant difference, and in two the group that relied on the AI scored lower~\cite{oreopoulos2026,kazemitabaar2023,barcaui2025,kreijkes2026}\ab\ (all \Clab). The remaining four measured mastery or achievement during or at the end of a program, two of them with no stated delay~\cite{wang2024copilot,learnlm2025,oreopoulos2026khanmigo,desimone2025}\ab\ (\Clab).

Evidence on skill outside education is thinner. In one retrospective, observational study at four endoscopy centers, adenoma detection in colonoscopies done without AI fell from 28.4 to 22.4 percent after exposure to an AI aid for polyp detection~\cite{budzyn2025}\ab\ (\Alab). A correction to that article appeared online on 11 September 2025 and in the issue of November 2025~\cite{budzyn2025erratum}. It says that one covariate, the indication for colonoscopy, had been left out of the multivariable analysis in a table of the supplement. The corrected analysis changes the entries for two variables there, the period after the introduction of AI and age over 60, and the notice says that the interpretation of the data is not affected. The two proportions given here are those of the abstract on the publisher's page on 7 December 2026, which postdates the correction. The comparison is of the periods before and after exposure. It does not identify a causal effect on unaided skill.

Whether a tutor should question or explain is open. In a preregistered experiment with 400 adults, Socratic correction of the learner's own errors scored 9 percentage points (0.24 standard deviations) above the average of the explanation-only conditions on transfer questions aligned with the practice ($p = 0.048$). It took 13.3 minutes against 6.8 to 7.3 and gave no detectable advantage beyond the practiced objectives. The authors found no evidence that personalized explanations did better than generic ones, and neither reliably beat seeing the correct answer~\cite{asher2026} (\Clab, preprint, immediate test).

A smaller experiment with 50 people in three conditions found unrestricted help better than Socratic hints on an immediate test of factual knowledge, and its authors attribute the result to the immediate test~\cite{deffarges2026}\ab\ (\Clab). The target of Section~\ref{sec:model} is the same delayed quality in less active time, and a Socratic gain that takes nearly twice the time may not serve it (\Ilab). A different question was tested with 334 university students: a tutor open from the start against the same tutor opened after ten minutes of reading alone. Open access scored 0.21 standard deviations higher ($p = 0.066$)~\cite{fischer2025} (\Clab, working paper). That trial did not test Socratic questioning.

\subsection{AI tools for reading papers}\label{sec:ai-reading}

Tools built for reading research papers have been tested for ease more than for learning. Interfaces that surface definitions, highlight key passages or simplify sections were evaluated in laboratory studies of 19 to 27 people~\cite{head2021,fok2023,august2023} (\Dlab). In the three reports that tested comprehension or accuracy against a control, reading became faster or easier and no statistically detectable difference in comprehension was found~\cite{head2021,fok2023,august2023} (\Clab, small samples). One of the three reports a non-inferiority test, in which 24 readers scored no worse~\cite{august2023} (\Clab). Our search, which was by topic and was not registered (Appendix~\ref{app:sources}), found no delayed, unaided test of any reading tool on research articles with researchers as readers. Such tests exist for school students and general texts~\cite{kreijkes2026}\ab\ (\Clab).

Time saved with no detectable change in comprehension is consistent with an effect on exposure alone, a larger $s$. It does not show that $s$ is the only term affected. The samples were small, the tests were immediate, and effects on building or retention were not measured. In these studies the tools made reading shorter or easier, and none tested what the reader can do later. One experiment adds a caution about fit, in 195 college-age adults reading standardized test passages. When readers were split by admission-test scores, a Socratic chatbot helped the weaker readers and an AI summary hurt the stronger ones, on an immediate test~\cite{etkin2025} (\Clab for the tools, \Alab for the split).

\subsection{Fidelity and fluency}\label{sec:ai-fluency}

AI derivatives of a paper carry errors of a particular kind. In 4{,}900 summaries of scientific texts by ten language models, most models stated the results more broadly than the originals did. Measured as the excess of summaries with generalized conclusions over the originals, three of the ten models overgeneralized in 26 to 73 percent of cases across prompts, and the models with the lowest rates in $-1$ to 20 percent. On 100 medical articles summarized by three of the models, the odds of a generalized conclusion were 4.85 times those of expert-written summaries (95 percent confidence interval 3.06 to 7.70)~\cite{peters2025} (\Dlab; models tested up to March 2025).

A summary that widens a claim teaches a unit that the paper does not contain. Every format made from that summary inherits the same error. That is a dependence of fidelity (Proposition~\ref{prop:channels}). It says nothing about whether the reader's memory failures across those formats are dependent. Prior knowledge is no full protection: readers who know the right answer still absorb errors from text~\cite{fazio2013} (\Clab).

Fluency can then hide the errors and the gaps. People who used AI on 20 logical reasoning problems scored three points above a norm population and overestimated their own score by four points, with 246 participants in the first study and 452 in a replication~\cite{fernandes2026}\ab\ (\Alab). Longer explanations from a language model raised users' confidence even when the added length did not improve the accuracy of the answers~\cite{steyvers2025}\ab\ (\Clab). The illusion of explanatory depth, the belief that one understands a mechanism until asked to explain it, is far stronger for explanatory knowledge than for facts, procedures or narratives~\cite{rozenblit2002}\ab\ (\Clab). A research paper is mostly explanatory knowledge.

The consequence for the model is about measurement. A reader's report that a unit was understood cannot stand in for the first gate of Definition~\ref{def:gates}. An unaided answer, graded within a stated contract, is better evidence of it.

\subsection{Language models as graders}\label{sec:ai-graders}

A system that tests the reader needs a grader, and a language model is the convenient one. Its measured reliability is uneven. On judgments of preference, one strong model agreed with people in over 80 percent of cases, the same level as agreement between people~\cite{zheng2023}\ab\ (\Dlab). In another study only the best and largest models reached reasonable alignment with people, and assigned scores could still differ by up to 5 points~\cite{thakur2025}\ab\ (\Dlab). A study across 20 evaluation tasks found substantial variance across models and datasets~\cite{bavaresco2025}\ab\ (\Dlab).

The failures have a pattern. Without a reference answer, judges showed high agreement with experts only on questions that the judges could answer correctly themselves~\cite{krumdick2025}\ab. By changing only the order in which two answers were presented, one model could be made to beat another on 66 of 80 tested queries~\cite{wang2023evaluators}\ab. Judges favored their own output~\cite{panickssery2024}\ab, one audit lists 12 potential biases~\cite{ye2024}\ab, and in science, language-model judges strongly favored hypotheses generated by language models when rating novelty~\cite{bao2026}\ab\ (these five \Dlab; the first and the last are preprints). For mathematical proofs, automatic graders are reported to correlate well with human evaluations~\cite{luong2025}\ab\ (\Dlab).

An executable checker differs in kind, and it is not free of error. A proof assistant, a test suite or a recomputed value returns the same verdict for the same answer, whatever the order and whoever wrote it. That property is determinism. It is not the same as a correct verdict about what the reader knows. A checker gives a verdict within a stated contract: the claim, the assumptions, the answer domain, the checker, the tolerance, the scope, and how a failure is to be read.

The limits differ by kind of checker. A test suite can accept a wrong program because its tests are incomplete. A numerical check depends on its tolerance and on floating-point behavior. A simulation checks behavior within its model, not whether the model represents the world. A proof checker verifies a formal statement under declared axioms. It does not check that the statement matches the paper, or that the item tests the intended concept. Recomputing a reported statistic checks the arithmetic and not the identification of the result.

A checker can grade a prediction and cannot grade a free explanation. Proposition~\ref{prop:answer} gives the cost of a grading error, whether it comes from a language model or from a checker used outside its contract: each error removes information about the reader, as help that rescues an answer does. Section~\ref{sec:design} therefore uses an executable checker as the grader wherever one exists for the task, within its stated contract (\Rlab).

\subsection{What assistance hides}\label{sec:ai-hides}

Proposition~\ref{prop:answer} states what help costs the measurement. Suppose a reader would answer half of a set of questions unaided, and help rescues nine in ten of the rest. The observed success rate is 95 percent. One unaided answer then carries as much information about what the reader knows as nineteen assisted answers (\Mlab). The calculation counts only whether each answer was right.

An assisted answer says little about what the reader could do unaided beforehand. Other parts of the assisted interaction are evidence: requests for hints, kinds of error, time to correction, and success after a faded hint. In one tutoring system the help that students needed predicted later examination scores better than right and wrong alone~\cite{feng2009}\ab\ (\Dlab). Help also changes what the reader knows, so the state to be estimated after help is not the state before it.

The high-school trial shows the gap in data: practice scores with AI rose while the unaided exam fell in one arm and showed no detectable change in the other~\cite{bastani2025} (\Clab). When the strength of the help is not known, the correctness of assisted answers alone does not determine what the reader knows, however many of them a system sees (\Mlab). The reader sees the same fluent successes and can be misled in the same direction.

Three rules follow (\Rlab). First, ask for a short attempt before help. Learners who try a problem before instruction learn more on conceptual knowledge and transfer (a published pooled $g = 0.36$ over 166 comparisons, and 0.28 for undergraduates)~\cite{sinha2021} (\Slab). The attempt is itself an unaided answer. It is evidence before help, and it takes seconds.

Second, give full help, adapted to what the reader knows, and record what happens with it: requests for hints, kinds of error, time to correction, and success after a faded hint. That record is evidence about the reader and about what the help taught. It is kept apart from the evidence before help. The trials are mixed on withholding help. With guardrails that withheld answers, the exam showed no detectable loss in one trial~\cite{bastani2025} (\Clab). Socratic questioning beat explanations in one experiment~\cite{asher2026} (\Clab) and lost to unrestricted help in another~\cite{deffarges2026}\ab\ (\Clab). Ten minutes of enforced reading before the tutor opened showed no detectable advantage over open access, which scored 0.21 standard deviations higher ($p = 0.066$)~\cite{fischer2025} (\Clab). A short attempt is not that arm. It takes seconds and the help follows at once, and its effect in this setting is a hypothesis (\Hlab).

Third, test unaided, later, on a changed problem, and record the result as an independent check. Where an executable checker exists for the task, the third step can be graded within that checker's contract, without a human grader (Section~\ref{sec:design}).

The record therefore keeps three things apart: evidence before help, what happened with help, and later independent checks. An assisted answer is never counted as proof of unaided ability. We found no trial of the three rules together on research articles.

\subsection{What this says about the model}\label{sec:ai-model}

These studies motivate candidate mechanisms but do not identify the parameters of the time model. The evidence is divided and fixes no size. Some studied forms of unrestricted assistance lowered later unaided performance, others raised it, and the effect varies with design, task and population. Impaired learning is not the general result of AI help in these trials.

AI built as a tutor raised test scores in some trials. One trial found 0.63 standard deviations on an immediate test in one course, with a median of 49 minutes on the tutor against a class in which 60 minutes were taken as learning time~\cite{kestin2025} (\Clab). A two-year school trial found 0.06 to 0.08 per school year~\cite{oreopoulos2026khanmigo}\ab\ (\Clab). We hypothesize that such help acts on the cost of building a unit, $q$ (\Hlab). It may also act on exposure and on retention, and a difference in test score gives no value of $q$.

Open access to an AI that can do the task lowered unaided scores in two trials within the session~\cite{bastani2025,shen2026} (\Clab) and in one test at 45 days~\cite{barcaui2025}\ab\ (\Clab), and raised them in two others~\cite{contractor2026,fischer2025} (\Clab). That the losses come from substitution is a hypothesis (\Hlab). If it holds and the loss lasts, the model would carry it as a lower $\rho$, and so a lower $\kappa$ for the next paper (Proposition~\ref{prop:compound}). We found no trial that measures that change.

In the studies found, reading interfaces changed time or effort, with no statistically detectable difference in comprehension. That is consistent with a change in $s$ alone and does not exclude effects on other terms (\Ilab). One experiment on test passages found changes in comprehension that depended on the reader~\cite{etkin2025} (\Alab). Within the time model, a gain through $s$ alone is bounded by $1/(1-\phi)$, where $\phi$ is the share of the reader's own time that is exposure (Proposition~\ref{prop:levers}). A summary that widens a claim puts an error of fact into every format made from it. That is a dependence of fidelity (Proposition~\ref{prop:channels}), and it does not by itself make the reader's memory failures across formats dependent.

The correctness of an assisted answer carries little information about what the reader could do unaided, and each grading error removes more (Proposition~\ref{prop:answer}). Unaided ability, and $\kappa$ with it, therefore has to be estimated from evidence before help and from later independent checks. What happened with help is kept as a separate record. It is evidence about the reader and about what the help taught, and an assisted answer is never counted as proof of unaided ability. A checker's verdict holds within its stated contract. The learners are mostly students, the material is mostly coursework, and many tests are immediate. None of the trials measures $\rho$ for researchers reading research articles.
\section{Documents, results and knowledge: the detail}
\label{sec:detail}

This appendix gives the detail behind Section~\ref{sec:problem}: the growth in documents, the size of single results, what is known about whether knowledge grows as fast as documents, and a small exercise of our own on title phrases. It is supporting material. Nothing in the model or the simulations depends on it.

\subsection{More documents, with more help from AI}
\label{sec:problem-size}

AI now helps write a large share of papers. Peer-reviewed estimates from shifts in word use put the share of 2024 biomedical abstracts processed with a language model at 13.5 percent or more~\cite{kobak2025}\ab, and the share of text modified by a language model in computer science papers at up to 22 percent by September 2024~\cite{liang2025}\ab\ (\Dlab). Three 2026 preprints report much higher figures for the following two years: 77 percent of open-access biomedical papers in 2025, and 89 percent of those from December 2025, measured on full texts~\cite{holzwarth2026}; 54 percent of astronomy papers in 2025, with a stated systematic error that could raise the figure~\cite{saad2026}; and, in mathematics, a rise in arXiv submissions that disclose AI use from 4.75 percent in March 2026 to 24.14 percent by 20 August, across 32{,}944 submissions~\cite{jin2026} (\Dlab, preprints). Disclosure is a lower bound on use.

Authors who use these tools publish more. In 2.1 million preprints, authors whose abstracts showed language-model use raised their output by 23.7 to 89.3 percent, depending on field and background, and complex writing stopped being a sign of quality~\cite{kusumegi2025} (\Alab). Across 41.3 million papers from 1980 to 2025, scientists who used AI as a research method published about three times as many papers as those who did not~\cite{hao2026}\ab\ (\Alab).

Systems with no human author at the keyboard add to the count. One public system ran for more than 417 hours from 12 February 2026 and produced over 166 papers with code and with review reports that were themselves written by a machine~\cite{pal2026} (\Dlab, preprint). A system that couples language-model agents to an automated laboratory reported new interactions in yeast that it had proposed and then tested~\cite{brunnsaker2026}\ab\ (\Dlab). The first fully AI-generated paper was accepted at a peer-reviewed workshop in 2025, and the same report notes that the list of AI discoveries confirmed by experiment remains short~\cite{sajadieh2026} (\Dlab).

The proof of the Riemann hypothesis described in Section~\ref{sec:problem} is an extreme case and not an isolated one. In September 2026 Anthropic reported that its model had written 13 million lines of Lean in 11 days to formalize the known proof of Fermat's Last Theorem~\cite{anthropic2026fermat} (\Dlab, company report). In the same month OpenAI reported that a system of about 10{,}000 agents had produced a 166-page argument for blowup in the Navier-Stokes equations with a smooth external force, with a Lean formalization, a claim that remains debated~\cite{openai2026navier,openai2026blowup,skuse2026riemann} (\Dlab, company report). In October it released 722 mathematical manuscripts at once, in 372 families of related results, and later described them as ``a form of raw research data'' to be turned into scientific understanding by outside groups~\cite{openai2026mathrepo,openai2026communities} (\Dlab, company report).

Other fields show scale of other kinds. One model predicted 2.2 million crystal structures, of which 381{,}000 were classed as newly stable and 736 had been made independently in a laboratory at publication~\cite{merchant2023} (\Dlab), and a later analysis found little evidence that the predictions were at once new, credible and useful~\cite{cheetham2024}\ab. A public database holds predicted structures for more than 214 million proteins~\cite{varadi2024}\ab\ (\Dlab). One automated research system reports executing an average of 42{,}000 lines of code and reading 1{,}500 papers in a run, with about four in five of its statements judged accurate by independent scientists~\cite{mitchener2025}\ab\ (\Dlab, preprint). Results of that size are not read line by line. People read the papers that rest on them. Table~\ref{tab:disciplines} sets out, for each discipline, what now arrives, why it is hard to understand, and what can be checked by execution.

\begin{table}[!htb]
\centering
\caption{What AI adds to each discipline, why it is hard for a human reader, and what can be checked by execution. The entries are this paper's reading of the examples cited in the text and of general practice in each field (\Ilab). A check of the kind in the last column gives a verdict within a stated scope (Section~\ref{sec:design-truth}).}
\label{tab:disciplines}
\small
\begin{tabularx}{\textwidth}{@{}L{2.2cm}YYY@{}}
\toprule
Discipline & What arrives & Why it is hard to understand & What can be checked by execution \\
\midrule
Mathematics & Formal proofs of millions of lines. Hundreds of manuscripts at once. & Length. The idea is buried in the formal text. No refereed argument in human language. & The proof assistant: every step can be checked and every dependency traced. \\
\addlinespace[2pt]
Computer science & Papers written with or by AI, with code. Software that was not read by a person before release. & Volume. Results that depend on configuration. Fluent text around untested claims. & The code: run it, test it, change an input. \\
\addlinespace[2pt]
Physics & Long derivations, AI-proposed designs, results that rest on simulation. & Many steps between assumption and result. Designs that work without a stated intuition. & Limiting cases, dimensional checks, a simulation. \\
\addlinespace[2pt]
Chemistry and materials & Millions of candidate structures. Automated laboratories. & Scale. Several representations of the same object. & Computed properties, balanced reactions, spectra. \\
\addlinespace[2pt]
Biology and medicine & Hundreds of millions of predicted structures. Closed-loop laboratories. Papers with many methods. & Dense figures, statistics, and methods from several fields in one paper. & Deposited data and code: recompute a figure or a statistic. \\
\addlinespace[2pt]
Work across fields & All of the above in one article. & Two vocabularies. Prerequisites that the reader does not know are missing. & The checks of each part. \\
\bottomrule
\end{tabularx}
\end{table}

\subsection{Documents and measures of knowledge}
\label{sec:problem-velocity}

Over the history of modern science the number of publications has grown at about 4.10 percent a year, which doubles it every 17.3 years~\cite{bornmann2021} (\Dlab). The available proxies for new knowledge move more slowly. A method that counts the unique phrases in a fixed quota of article titles finds that periods of growth in this ``cognitive extent'' do not necessarily coincide with growth in publication volume~\cite{milojevic2015}\ab\ (\Dlab). Applied to one large index from 1900 to 2020, it finds a slowing, and in some years stagnation, since the mid-2000s, with physics, astronomy and biology still expanding and medicine stagnating or contracting~\cite{milojevic2023} (\Dlab, an invited essay). In citation networks that expanded exponentially, one measure of knowledge grew linearly~\cite{kang2024}\ab\ (\Dlab, preprint). Economists report that research effort is rising while research productivity falls: holding to Moore's law now takes more than 18 times the researchers it took in the early 1970s~\cite{bloom2020}\ab\ (\Dlab). New inventors face a growing burden of prior knowledge, which lengthens training and narrows expertise~\cite{jones2009}\ab\ (\Alab). In very large fields, new papers rarely displace the most cited ones~\cite{chu2021} (\Alab). A finding that papers and patents have become less likely to break with the past~\cite{park2023}\ab\ is contested: a reanalysis attributes a part of the measured decline to records that wrongly show no references, the authors have replied that the decline survives, and other critiques exist~\cite{holst2026,park2026reply,macher2024,petersen2024}\ab. We do not rest the argument on it.

AI appears to widen the gap. Across more than 26{,}000 full texts in eight fields, the share of a paper's text that resembles recent work was stable near 0.43 percent from 2015 to 2020 and reached 1.34 percent in 2025, and a quarter of 2025 papers contained at least one such passage~\cite{doronarad2026} (\Dlab, preprint). In grant proposals, more involvement of a language model went with lower semantic distinctiveness from recently funded work~\cite{qian2026}\ab\ (\Alab). The study that finds users of AI methods publishing three times as much also finds the volume of topics studied shrinking by 4.63 percent~\cite{hao2026}\ab\ (\Alab). In a controlled experiment outside science, ideas from a language model made individual stories more creative and the set of stories less diverse~\cite{doshi2024} (\Clab). Of the 722 manuscripts released at once in October 2026, 350 were companion papers within a family: consequences, alternative proofs, and companion arguments~\cite{openai2026mathrepo} (\Dlab, \Ilab).

The measures are proxies: words in titles, resemblance of text, citation patterns, counts of researchers. None counts units of knowledge. We found no count, for any field, of the new claims, methods or results that appear in a year against the documents that appear. Question Q9 of Table~\ref{tab:questions} proposes the direct count.

\subsection{An exercise on title phrases}
\label{sec:compute-titles}

One of the measures above counts the distinct phrases in a fixed quota of title phrases~\cite{milojevic2015}\ab. We applied a simplified version of it to five arXiv categories from 2016 to 2026 (\Dlab): astrophysics of galaxies, materials science, combinatorics, machine learning, and computation and language.

\emph{Method.} For each category, each year, and each month from January to November, we recorded the number of records first submitted in that month and listed in the category, and took the titles of one block of up to 150 consecutive records that starts at a random position. That gives up to 1{,}650 titles for a category and year. Titles were cut into phrases at punctuation and at general words such as ``study'' and ``method'', plurals were folded into singulars, and of a longer phrase the last three words were kept. For each category and year we drew 4{,}000 phrases at random from the sample, 200 times, and counted the distinct phrases among them. We also computed the share of those phrases that do not occur in quotas drawn from the three preceding years.

\begin{table}[!htb]
\centering
\caption{Documents and the variety of title phrases in five arXiv categories (\Dlab). Records are those first submitted from January to November of the year and listed in the category. Distinct phrases are counted in a quota of 4{,}000 title phrases, as a mean over 200 draws. The last two columns give the share of a year's phrases that do not occur in quotas from the three preceding years.}
\label{tab:titles}
\small
\begin{tabularx}{\textwidth}{@{}Yrrrrrrrr@{}}
\toprule
 & \multicolumn{3}{c}{Records} & \multicolumn{3}{c}{Distinct phrases} & \multicolumn{2}{c}{Share new} \\
\cmidrule(lr){2-4}\cmidrule(lr){5-7}\cmidrule(l){8-9}
Category & 2016 & 2026 & Ratio & 2016 & 2026 & Change & 2022 & 2026 \\
\midrule
Astrophysics of galaxies & 4{,}390 & 7{,}205 & 1.6 & 2{,}801 & 2{,}923 & +4\% & 0.49 & 0.52 \\
Materials science & 4{,}084 & 9{,}462 & 2.3 & 3{,}050 & 3{,}364 & +10\% & 0.61 & 0.67 \\
Combinatorics & 3{,}443 & 10{,}617 & 3.1 & 2{,}938 & 3{,}032 & +3\% & 0.51 & 0.56 \\
Machine learning & 3{,}219 & 55{,}254 & 17.2 & 3{,}175 & 3{,}514 & +11\% & 0.67 & 0.74 \\
Computation and language & 1{,}548 & 27{,}588 & 17.8 & 2{,}978 & 3{,}341 & +12\% & 0.62 & 0.71 \\
\bottomrule
\end{tabularx}
\end{table}

\begin{figure}[!htb]
\centering
\includegraphics[width=\textwidth]{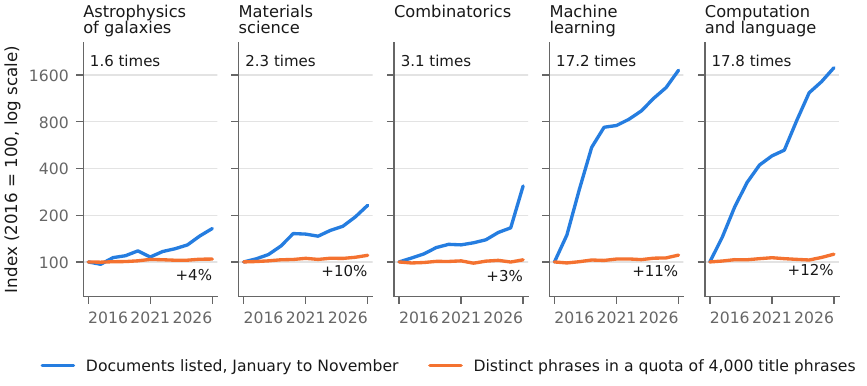}
\caption{Documents and the variety of title phrases in five arXiv categories, 2016 to 2026 (\Dlab). Blue: records first submitted from January to November and listed in the category, as an index with 2016 at 100, on a logarithmic scale. Orange: distinct phrases in a quota of 4{,}000 title phrases, on the same index. The band around the orange line, where visible, runs from the 2.5th to the 97.5th percentile over 200 random draws of the quota. It shows the variation from sampling the quota. It is not a confidence interval for any measure of knowledge. The labels give the change from 2016 to 2026.}
\label{fig:titles}
\end{figure}

\emph{Results.} Between 2016 and 2026 the records listed from January to November grew by a factor of 1.6 in astrophysics of galaxies, 2.3 in materials science, 3.1 in combinatorics, and 17 to 18 in machine learning and in computation and language (Table~\ref{tab:titles}, Figure~\ref{fig:titles}). Over the same years the number of distinct phrases in a quota of 4{,}000 title phrases grew by 3 to 12 percent. The growth in documents was not steady. In combinatorics the monthly count stayed below 620 through 2024 and 2025 and then rose within 2026 from 537 in January to 1{,}486 in November, while the phrase measure moved by 3 percent.

A second quantity qualifies the first. The share of a year's phrases that do not occur in the quotas of the three preceding years rose between 2022 and 2026 in all five categories, by 3 to 9 points. Titles in 2026 use more wording that is new to their category than titles in 2022 did.

\emph{What the exercise supports.} It is an exercise in lexical variety and not a measurement of the growth of knowledge. It supports a narrow statement (\Ilab): the variety of phrases in a fixed number of title phrases grew by a few percent while the number of documents grew by multiples, and the wording of titles turned over faster at the end of the period. It does not show that knowledge grew by a few percent, and it does not show that most new papers are redundant for any reader. A fixed quota, repeated technical language, the rules that cut phrases and the saturation of a vocabulary can all give a slowly growing count of distinct strings while the underlying concepts change quickly. Eight limits apply. The sample in each month is one block of consecutive submissions, which is a cluster sample by date and not a random sample. The list of general words was written by hand, and the level of the measure depends on it, though it is applied in the same way to every year. December is left out, because 2026 was not complete. The count is bounded by the quota and sits at 70 to 88 percent of it, so differences are compressed near the ceiling. Titles grew longer in four of the five categories, from 3.0 to 3.8 phrases a title in computation and language, so a quota draws on fewer titles in later years. Months are weighted equally, although they differ in volume. The bands in the figure show the variation between quotas drawn from the titles collected, and not the uncertainty about the population of titles. And the measure counts words. A new name for an old idea raises it, and a new idea stated in familiar words does not. The exercise has not been validated against the judgments of experts about concepts, and nothing in the main text rests on it.
\section{Extensions of the proposal, and precedents}
\label{sec:extensions}

This appendix holds three proposals that follow from the model and lie beyond the method of Section~\ref{sec:design}. It gives the evidence and detail behind two parts of the method, eight further mechanisms with a test of each, and a table of open questions. It reviews the reports of large savings of time in training that bear on Section~\ref{sec:targets}. It ends with a table of short answers to the questions that motivated the work. All of it is proposal or review. None of it is evaluated here.

\subsection{Comprehension-ready results}
\label{sec:design-standard}

If a machine writes the result, the machine can be asked to deliver it ready to be understood (\Rlab). A \emph{comprehension-ready} result would carry three things beside its text. The first is its unit graph, with every claim tied to its evidence and its assumptions. The second is its executable checks: the proof, the code, the data, or the simulation that make its claims testable. The third is a small set of probes that test a reader, each with a check and the contract of that check (Section~\ref{sec:design-truth}).

Related proposals and precedents come from several directions. Proposals for what AI-generated research should carry include typed graphs of claims and evidence~\cite{ma2026}, mandatory logs and code~\cite{luo2025}, and disclosure of tools with formal proofs where feasible~\cite{alper2026}\ab. Novelty relative to what a user has already seen is an old idea in information retrieval~\cite{zhang2002,carbonell1998}\ab. The division of knowledge within a group has been studied as transactive memory~\cite{wegner1987}\ab\ and, in software, as the number of people whose loss would stall a project, which is two or fewer for most of 133 systems studied~\cite{avelino2016}\ab\ (\Dlab).

The first two parts have been proposed by others, for the purpose of verification. Typed graphs of claims, evidence, assumptions and definitions have been proposed as ``blueprints'' for AI-era research~\cite{ma2026}, after the blueprints that structure large formalization projects~\cite{massot2020}. Logs and code have been proposed as a mandatory accompaniment of AI-generated papers~\cite{luo2025}. A declaration endorsed by the International Mathematical Union asks authors to disclose tools and to give formal proofs where feasible~\cite{alper2026}\ab. One mathematician's rule is that a result should not be published unless its authors can give a clear, expert-level talk on it~\cite{tao2026age}, which is a test of understanding graded by people. One proposal asks that every machine proof admit a projection fitted to the limits of a human verifier~\cite{yu2025truth}. What is added here is the third part, and the purpose: the probes turn a package built for checking a result into one built for learning it, and they let the local understanding of a reader, the authors included, be scored without a human grader, within the scope of the checks. Explanation and far transfer still need a rubric and expert judgment.

\subsection{A map of who has shown understanding of what}
\label{sec:design-collective}

Proposition~\ref{prop:coverage} separates three things that a verified result can have or lack: a machine check, people who can use each of its units, and people who can use each of its links. The second and third can be recorded. A \emph{coverage map} of a result marks, for each unit and each link, whether someone has shown, unaided and at a delay, that they can use it. It is the collective counterpart of the reader state $K$. Existing maps of this kind infer knowledge from authorship: who wrote which file, or who is cited for which lemma. In software such maps show that most projects rest on one or two people~\cite{avelino2016}\ab. A map built from demonstrated understanding would show something authorship cannot: the parts of a large result for which no one has yet shown understanding, and the joins between parts that no one person has been shown to span. An empty cell in such a map means that nothing has been assessed. It does not mean that nobody understands the part. And holding both ends of a link is not yet understanding the link, so a link needs evidence of its own (Proposition~\ref{prop:coverage}).

Three uses follow (\Rlab). A reading group can be formed from the members' frontiers, each member taking the part nearest their knowledge and teaching it to the others, since teaching what one has studied in order to teach helps (Appendix~\ref{sec:learning}). People who hold the parts on either side of an uncovered link can be brought together to cover it. And a field can see the lag between the day a result is verified and the day someone has shown understanding of it, which is the quantity that Section~\ref{sec:problem} argues now matters.

A record of demonstrated understanding has value, so it will be gamed. Learners game tutoring systems when the system can be made to give the answer, and the frequency of gaming predicts later test scores about as strongly as prior knowledge does~\cite{baker2004}\ab\ (\Alab). The checks behind any such record must vary from one occasion to the next and must each carry a contract. A sparse record should not be used to rank individuals. The record belongs to the reader (Section~\ref{sec:caveats}).

\subsection{One stack, six layers}
\label{sec:design-stack}

The disciplines reviewed in this paper fit together as layers. Each is thought to act mainly on one gate, as a hypothesis, and rests on evidence of a different strength (Table~\ref{tab:stack}).

\begin{table}[!htb]
\centering
\caption{The understanding stack (\Hlab). The gate named for each layer is the one on which it is thought to act most. A layer may act on others as well.}
\label{tab:stack}
\small
\begin{tabularx}{\textwidth}{@{}L{1.5cm}YL{2.2cm}Y@{}}
\toprule
Layer & What it does & Gate & Strength of the evidence \\
\midrule
Body & Protects sleep, places a rest or a bout of exercise after study, and later perhaps cues during sleep. & Stored & Pooled effects on memory scores are small and several are uncertain. Few studies on educational material. None on research articles. The time is not counted. \\
\addlinespace[2pt]
Content & Units and dependencies, rewritten relative to the reader, each in the channel that fits it. & Understood & Good for channels. Reader-relative rewriting is untested. \\
\addlinespace[2pt]
Activity & Attempt, help, and explanation by the reader, with an executable check where one exists. & Understood, stored & Good in general. Thin on research articles. \\
\addlinespace[2pt]
Memory & Spaced unaided returns on the units that shorten the next paper. & Stored, retrieved & Strong for spacing. Weak on whether people do it. \\
\addlinespace[2pt]
Device & A record of what the reader has shown, cues at the moment of use, and scheduling. & Retrieved & Early. One positive set of experiments on scientific passages, with students. \\
\addlinespace[2pt]
Collective & A map of who has shown understanding of what. A standard for machine-written results. & All, across people & New. No evidence yet. \\
\bottomrule
\end{tabularx}
\end{table}

\subsection{Choosing an order or a route: the evidence}
\label{sec:extensions-paths}

Order has a theory and a long record of trials. A prerequisite structure defines which states of knowledge are possible and, at each state, which units the learner is ready for~\cite{falmagne1990}\ab. A review of reinforcement learning for instructional sequencing found that over half of the studies beat their baselines, and that the method worked best where it was constrained by ideas from cognitive psychology~\cite{doroudi2019}\ab\ (\Slab). A meta-analysis of 15 studies concluded that the best-known system built on knowledge spaces ``was as good, but not better than, traditional classroom teaching''~\cite{fang2019}\ab\ (\Slab). Routes are less studied. Comparing cases teaches more than studying them one at a time ($d = 0.50$ over 57 experiments, smaller at a delay)~\cite{alfieri2013}\ab\ (\Slab). In a logic tutor, choosing the type of worked example by a policy fitted to the learner improved test performance (113 students)~\cite{tithi2026adaptive}\ab\ (\Clab, preprint). We found no study of choosing among alternative derivations or proofs of one result according to what the learner knows. The reader should not be left to choose alone: learner control over the path within educational technology has an effect near zero ($g = 0.05$)~\cite{karich2014}\ab\ (\Slab), and matching instruction to a preferred style has no adequate support~\cite{pashler2008}\ab\ (\Slab). What the evidence supports as a selector is prior knowledge (Appendix~\ref{sec:learning}). So the system proposes the path from what the reader has shown, and the reader is free to overrule it.

\subsection{Memory, discrimination and cues: the detail}
\label{sec:extensions-memory}

Four elements of the method bear on whether what is learned can be used later (Section~\ref{sec:design-memory}). Each extends a principle reviewed in Appendix~\ref{sec:learning}, and we found no test of any of them on research articles.

\emph{Returns scheduled by expected use.} A return is scheduled for a unit when the expected benefit of keeping it justifies the return's time, and a unit of little later use is retired. Predictions of recall should come from the history of each unit and reader. Half-life regression and model-based scheduling are the baselines to compare with, and a fixed schedule is the simplest one~\cite{settles2016,tabibian2019}. Both were developed on vocabulary.

\emph{Relearning to a criterion, with transfer as the criterion.} Successive relearning means practicing to a criterion in each of several separate sessions. In three experiments with 431 college students learning to solve four types of probability problems, it gave a small advantage over reaching the same criterion in one session, on new problems one week later (pooled $d = 0.28$, 95 percent confidence interval 0.08 to 0.49)~\cite{rawson2020}\ab\ (\Clab). In these experiments the gain was modest, so the criterion at each return should be a varied application or a counterexample and not a repeated answer.

\emph{Discrimination.} A researcher often fails because the wrong concept comes to mind, not because none does. After a first explanation the reader is given two problems that look alike and need different principles, and is asked which applies and why, with cases where the result does not hold. Interleaving of this targeted kind has support that depends on the material. A meta-analysis of 59 studies found a moderate average advantage of interleaved over blocked presentation ($g = 0.42$): 0.67 for paintings, 0.34 for mathematical tasks, no significant effect for expository texts, and an advantage of blocking for words ($g = -0.39$), with a larger advantage when categories were more alike~\cite{brunmair2019}\ab\ (\Slab). So the method interleaves confusable concepts and does not alternate unrelated texts.

\emph{Cues, and readiness for the next paper.} A changed problem that names the theorem still supplies a strong cue. Delayed tasks should form a ladder: new numbers, changed wording, a new surface domain, a problem that does not name the concept, and use together with another paper, with confidence recorded before feedback. A separate outcome is readiness to learn. In three small classroom experiments, students who first analyzed contrasting cases and then heard a lecture or read a text made more accurate predictions about a new experiment a week later than students who read about or summarized the same material before the lecture~\cite{schwartz1998} (\Clab). The analogue here is to give all groups, at the delay, the same new segment that depends on the earlier paper, with the same limited help, and to measure what they learn from it and the active time it takes, beside a control segment that does not depend on it.

\subsection{Further mechanisms to test}
\label{sec:extensions-mechanisms}

Eight mechanisms follow from the results of Section~\ref{sec:compute} and are not developed in the method. Each names a source of wasted time or failed retrieval, and a test that could show that the remedy fails (\Rlab). None is evaluated here, and none is promised to give a large gain.

\emph{A robust objective for diagnosis.} A mixture of two models of the reader can still be confidently wrong when both leave out the same prerequisite or misconception. A robust rule would skip a unit only when the probability that the reader lacks it is small under every model in a plausible set, and would teach or check a unit of high consequence otherwise. The test is at a fixed tolerated rate of units wrongly skipped, weighted by their cost: does the rule save time against teaching everything and against the mixture? Its cost is teaching more than is needed.

\emph{Diagnosis that also teaches.} The simulation holds the reader's knowledge fixed during the questions. A question with feedback, an attempted solution and a correction also change what the reader knows, so their value has two parts, information and learning. A model of that kind needs a transition for each kind of action. It also needs a separate unaided channel, so that the system does not count its own teaching as evidence of mastery. The test compares a policy that only diagnoses with one that minimizes total time to a delayed target. The advantage has to survive when the time of feedback and the rate of false mastery are counted.

\emph{Capabilities, and cases that nearly fit.} Understanding often fails at choosing the right result and not at recalling it. For each important unit the reader model would hold separate capabilities: to recognize it, to explain it, to check its assumptions, to apply it, to reject a case that nearly fits, and to combine it with another result. The items are pairs of cases that differ only in the assumption that decides whether the result applies, asked at a delay without naming the concept. A method that raises recall of a formula and not the choice among cases earns no credit on this measure.

\emph{Returns allocated by expected need.} A calendar of returns can assign more reviews than a reader will do. A budget of review time would be allocated by the expected value of each unit in the reader's coming tasks, the risk that it is forgotten, the time of the review, and the uncertainty of all three. A floor would keep rare and important units from permanent neglect. The comparison is with a fixed budget of reviews and with an established memory scheduler~\cite{settles2016,tabibian2019}. The workload of maintenance and the elapsed delay should be reported beside the active time.

\emph{Response time, without rewarding haste.} A right answer after a long search, a quick right explanation and a quick guess suggest different degrees of fluency. Accuracy, latency and abstention can be modeled jointly, with the difficulty of the item and the pace of the person separated~\cite{vanderlinden2007}\ab. The test is whether latency improves the next teaching decision beyond correctness alone at equal diagnostic time. The gain has to survive when latency reflects distraction or care and not knowledge. Slower reading is not evidence of a gap.

\emph{Consolidation across papers.} The time model draws every paper from one stock. It cannot tell when three papers restate one concept, use different notation for it, or attach different boundary conditions. A concept map across papers, with provenance and with separate links for each capability, would merge claims only after checking their assumptions and would keep disagreements as disagreements. A simulation can compare repeated teaching, exact merging and uncertain merging, by the number of distinct capabilities acquired and the distinctions lost. The same map guards against reading a high paper throughput as growth in knowledge.

\emph{The model of the reader as an investment.} A detailed graph and a history of answers cost time to build, and they go stale. Whether to ask about the reader, inspect a link, repair the graph or teach directly can be decided by the saving each is expected to bring later. The cost is charged to the first paper and spread over the papers that follow. The comparison is among a scalar model from the start, a graph model from the start, and a policy that acquires detail of the graph only when it can change a decision of consequence. Section~\ref{sec:compute-search} found that a simple model comes level with the graph model after about twenty questions when the graph is wrong, which is the reason to treat this as a decision.

\emph{The frontier of quality against time.} An intervention should be judged by where it moves the curve of delayed, unaided quality against total active time at a fixed horizon, with its uncertainty and against a strong baseline. One ratio of score to time is not enough. The curve should carry the probability of missing the required quality and the cost of the repair that follows. First acquisition, recovery, maintenance and assisted productivity are separate outcomes on it. An assistant tied to the source may be worth using even if it leaves memory unchanged, and that is a different benefit from learning.

Of these, we would test first the avoidance of needless teaching under calibrated uncertainty, the repair of prerequisites of high value, varied application with corrective feedback, and returns that readers keep up. They should be tested together against a strong baseline. Effect sizes from different literatures should not be multiplied, and neither should the favorable levers of the model.

\subsection{Open questions}
\label{sec:extensions-questions}

Table~\ref{tab:questions} lists ten questions that the review and the simulations leave open, with a first test of each (Section~\ref{sec:program}).

\begin{table}[!htb]
\centering
\caption{Open questions, a first test of each, and the kind of result that would count against the method. A result counts against a component only with an interval that excludes the least gain of interest, from a design able to detect it.}
\label{tab:questions}
\small
\begin{tabularx}{\textwidth}{@{}L{0.66cm}YYY@{}}
\toprule
 & Question & First test & What would count against the method \\
\midrule
Q1 & How is a researcher's time on a paper divided between exposure and building, and does exposure time fall as the reader knows more? & Timed readings with logged attention, in two fields, by readers who know the topic well and less well. & Exposure above half of the reader's time: delivery would then be the main lever ($f$, $\phi$). \\
\addlinespace[2pt]
Q2 & How much of a paper does a researcher still hold when the next paper in the field arrives, and at one week and one month? & Unaided probes on read papers at fixed calendar delays, with separate panels of readers, or separate items and an estimate of the effect of the earlier test. & Retention near one without returns: little to gain from them ($\rho$). \\
\addlinespace[2pt]
Q3 & Does a reader-relative version reach the same unaided, delayed quality in less active time? & A set of papers, each in a relative and a standard version, with randomized time budgets and a test at one week. & An interval for the saving of time that excludes the least saving of interest. \\
\addlinespace[2pt]
Q4 & Do predict-and-check tasks beat a good AI explanation on delayed transfer at equal time? & Two disciplines with linked code or data, tasks with contracts, equal active time. & No detectable advantage, with an interval that excludes a tenth of a standard deviation. \\
\addlinespace[2pt]
Q5 & Do short unaided returns shorten later papers by more than they cost? & A sequence of at least six related papers, with and without returns, all return time counted. & No net saving over the sequence, or returns that readers do not do. \\
\addlinespace[2pt]
Q6 & Does a graph model of the reader predict held-out answers and time better than a scalar level, or than length and general difficulty? & Fit both on unaided answers from one set of readers and papers. Predict another set. & No better prediction on held-out readers and papers: the simpler model should be used. \\
\addlinespace[2pt]
Q7 & Do checks with contracts measure what experts mean by understanding? & Reliability of the items, their slip and guess rates, and their agreement with expert judgment of explanations. & Poor agreement with experts on the capability the items claim to test. \\
\addlinespace[2pt]
Q8 & Does choosing the route by what the reader knows save time against a fixed route, at equal coverage? & Two routes to one goal, assigned by the record or fixed, with a delayed test. & No saving at equal delayed quality. \\
\addlinespace[2pt]
Q9 & In a field, how many new units appear in a year, against new documents? & Units extracted from one field's papers over ten years, with a sample checked by hand. & New units growing as fast as documents: triage would matter less. \\
\addlinespace[2pt]
Q10 & Can a filter tell which documents add nothing new for a reader without hiding what was needed? & Experts mark what they needed from a month of papers. Compare with the filter, weighting each miss by its value. & A loss of valued units that outweighs the time saved (Proposition~\ref{prop:triage}). \\
\bottomrule
\end{tabularx}
\end{table}

\subsection{Precedents for large savings of time, and cautions}
\label{sec:targets-precedents}

Large savings of time have been reported in training, and the reports need care.

A digital tutor built for the United States Navy taught information technology in 16 weeks. Its graduates were compared with graduates of a 35-week classroom course and with fleet technicians who averaged 9.1 years of experience, 12 people in each group~\cite{fletcher2014iitsec,fletcher2012} (\Alab). On hands-on troubleshooting, teams of tutor graduates solved 74 percent of the problems they attempted, against 51 percent for the fleet teams and 38 percent for the classroom graduates, effect sizes of 0.74 and 1.03. On a written knowledge test the effect sizes were 3.66 and 4.15. The fleet technicians did better on a security exercise, not significantly. The groups were not formed by random assignment, the tutor group also had about two hours a day of study hall with an instructor, and the assessor was independent of the builder and paid by the sponsor. We found no replication outside the developer's own programs, and we could not obtain the final report of the assessment~\cite{fletcher2014}.

A university statistics course taught with an online course and two class meetings a week in 8 weeks, against 15 for the standard course, gave examination scores that its authors report as equal or better, with 22 students in the accelerated group and 42 in the comparison~\cite{lovett2008} (\Clab). The builders of an earlier family of tutors reported, for their best cases, the same proficiency as conventional instruction in a third of the time~\cite{anderson1995}\ab\ (\Dlab). In one university physics course, students scored higher on an immediate test after a custom AI tutor used at home than after active learning in class, with a median of 49 minutes on the tutor against a class in which 60 minutes were taken as learning time (Appendix~\ref{sec:ai}).

Large claims have also shrunk. The finding that one-to-one tutoring is worth two standard deviations~\cite{bloom1984}\ab\ has not been replicated, and a recent review puts the typical effect of a well-designed tutoring program at about a third of a standard deviation on broad tests~\cite{vonhippel2024}. A review put human tutoring at 0.79 and intelligent tutoring systems at 0.76 against no tutoring~\cite{vanlehn2011}\ab\ (\Slab). A meta-analysis of 50 evaluations of intelligent tutoring systems found a median of 0.66, larger on tests written by the evaluators than on standardized ones~\cite{kulik2016}\ab\ (\Slab). A meta-analysis of randomized trials of tutoring found 0.29~\cite{nickow2024}\ab\ (\Slab), and one of the first large school trials of an AI tutor found 0.06 to 0.08 standard deviations a year (Appendix~\ref{sec:ai}).

None of these precedents concerns expert readers and research articles, and none measures the speed of Equation~\eqref{eq:speed} with a delayed, unaided test on changed problems. They report that the time to a fixed level of skill has been roughly halved in training with a well-built tutor and a narrow test. They do not show that this is possible for a researcher reading in a field they know.

\subsection{Short answers to the questions behind this work}
\label{sec:answers}

Table~\ref{tab:answers} gives short answers to the questions with which the work began. Each answer is a reading of the evidence in the appendix named, and numbers from the model rest on assumed constants.

\begin{table}[!htb]
\centering
\caption{The questions this work began with, and short answers. The answers are readings of the evidence reviewed in the appendices and of the model. None is a finding of an experiment in this paper.}
\label{tab:answers}
\small
\begin{tabularx}{\textwidth}{@{}L{4.3cm}YL{1.3cm}@{}}
\toprule
Question & Short answer & Where \\
\midrule
What limits the speed of understanding? & Probably not the senses and not the size of memory. Published rates, which are not commensurate, put thought near ten bits a second and storage near one, with three to five chunks held at once. Cues and prior knowledge decide what comes back. & \ref{sec:limits} \\
\addlinespace[2pt]
How do understanding and retention work? & Three gates: understood, stored, retrieved and applied. Understanding is a model built from the text and from prior knowledge. Retrieval depends on cues. & \ref{sec:model}, \ref{sec:learning} \\
\addlinespace[2pt]
What improves them? & Attempt before help, explain, retrieve unaided, space the returns, fit help to what the reader knows. Over a good explanation the expected gains are a tenth to a third of a standard deviation in test score. & \ref{sec:learning} \\
\addlinespace[2pt]
What do medicine and neuroscience add? & Small and partly uncertain gains in memory scores from sleep, cues in sleep, exercise timing and stimulation, at a cost in time that is not counted. Little that bears on understanding. Invasive methods are for patients. & \ref{sec:body} \\
\addlinespace[2pt]
Which sensory input is fastest? Can virtual reality help? & No channel is shown to be faster in general. Each suits particular content. In one comparison a headset lowered learning of conceptual content. & \ref{sec:channels} \\
\addlinespace[2pt]
Can an always-carried device help? & For scheduling returns, possibly, if people keep using it. Cues at the moment of use are untested on a device. Reliance on a store lowered unaided recall in several experiments. We found no controlled study on research articles. & \ref{sec:device} \\
\addlinespace[2pt]
How should new ideas be restructured? & As units with prerequisites, rewritten relative to the reader, in steps sized to the reader, tied to the source, with checks that carry a contract. This is a proposal. & \ref{sec:design} \\
\addlinespace[2pt]
Are there different paths to the same knowledge? & Yes: paths differ in order, route and mode. Prior knowledge is the selector the evidence supports. Under independence, and with the reader read correctly, a choice among three routes of ten units saves 11 to 23 percent in the model. Dependence between units can raise that saving or lower it. & \ref{sec:theory}, \ref{sec:compute}, \ref{sec:design} \\
\addlinespace[2pt]
Is knowledge moving fast, or only the documents? & Documents are growing faster than the available proxies for new knowledge, and some studies suggest AI widens the gap. The proxies do not count knowledge. & \ref{sec:problem}, \ref{sec:detail} \\
\addlinespace[2pt]
Is a doubling a credible goal? & Not established. In the model, with assumed constants, all five levers give a paper throughput of 2.23 and a new-unit index of 1.46 with returns at 0.04 of a reading, and 1.81 and 1.18 at the 0.13 of the proposed schedule. The result for returns depends on their cost and on which output is read. We found no measurement of speed, in the sense of time to the same delayed quality, for researchers and research articles. & \ref{sec:compute}, \ref{sec:targets} \\
\bottomrule
\end{tabularx}
\end{table}

\end{document}